\pdfoutput=1
\documentclass[11pt]{article}
\usepackage[table]{xcolor}
\usepackage[preprint]{acl}
\usepackage{longtable}
\usepackage{booktabs}
\usepackage{float} %
\usepackage{times}
\usepackage{latexsym}
\usepackage{amsmath}
\usepackage{amssymb}
\usepackage{bbm}
\usepackage{ulem} %
\usepackage{xspace}
\usepackage{hyperref}
\usepackage{cleveref}
\AtBeginDocument{%
  \crefname{section}{\S}{\S\S}%
  \Crefname{section}{\S}{\S\S}%
  \crefname{subsection}{\S}{\S\S}%
  \Crefname{subsection}{\S}{\S\S}%
  \crefname{subsubsection}{\S}{\S\S}%
  \Crefname{subsubsection}{\S}{\S\S}%
  \crefname{appendix}{\S}{\S\S}%
  \Crefname{appendix}{\S}{\S\S}%
  \crefname{subappendix}{\S}{\S\S}%
  \Crefname{subappendix}{\S}{\S\S}%
  \crefname{subsubappendix}{\S}{\S\S}%
  \Crefname{subsubappendix}{\S}{\S\S}%
  \crefformat{section}{\S#2#1#3}%
  \Crefformat{section}{\S#2#1#3}%
  \crefformat{subsection}{\S#2#1#3}%
  \Crefformat{subsection}{\S#2#1#3}%
  \crefformat{subsubsection}{\S#2#1#3}%
  \Crefformat{subsubsection}{\S#2#1#3}%
  \crefformat{appendix}{\S#2#1#3}%
  \Crefformat{appendix}{\S#2#1#3}%
  \crefformat{subappendix}{\S#2#1#3}%
  \Crefformat{subappendix}{\S#2#1#3}%
  \crefformat{subsubappendix}{\S#2#1#3}%
  \Crefformat{subsubappendix}{\S#2#1#3}%
}
\usepackage{etoc} %

\newcommand{\crud}{{\small\textsc{Primitives}}\xspace}
\newcommand{\idl}{{\small\textsc{Interfaces}}\xspace}
\newcommand{\explrtask}{\textsc{refinement}\xspace}

\newcommand{\hypothesis}{hypothesis\xspace}

\definecolor{llm-text}{HTML}{4B2A72}
\newcommand{\llmtext}[1]{\textcolor{llm-text}{#1}}
\usepackage{pgfplots}
\usepackage{pgfplotstable}
\usepgfplotslibrary{groupplots, fillbetween}
\usetikzlibrary{patterns, arrows.meta}
\pgfplotsset{compat=1.18}
\pgfplotsset{every tick label/.append style={font=\footnotesize}}

\pgfplotsset{
    selector/.style={
        enlarge y limits=0.02,
        every axis plot/.append style={semithick},
        grid=both,
        grid style={gray!15},
        tick label style={font=\small},
        label style={font=\small},
        title style={font=\small\bfseries, yshift=-4pt},
        legend style={
            font=\scriptsize,
            fill=white,
            fill opacity=1,
            draw=black,
            text opacity=1,
            row sep=2pt,
        },
    },
}

\newcommand{\Sstar}{S^{\star}}
\newcommand{\pop}{q}
\newcommand{\obs}{O}

\usepackage[most,skins,theorems]{tcolorbox}
\usepackage{mathtools}
\tcbset{
 aibox/.style={
 width=\linewidth,
 top=8pt,
 bottom=4pt,
 colback=blue!6!white,
 colframe=black,
 colbacktitle=black,
 enhanced,
 center,
 attach boxed title to top left={yshift=-0.1in,xshift=0.15in},
 boxed title style={boxrule=0pt,colframe=white,},
 }
}
\newtcolorbox{dmbox}[2][]{aibox,title=#2,#1}
\input{latex/dmbox-styles}
\input{latex/conjecture-cards}

\colorlet{disclosure-low}{app-cyan-dark}
\colorlet{disclosure-high}{app-orange}
\colorlet{disclosure-full}{app-plum-dark}

\newcommand{\lowtext}[1]{\textcolor{disclosure-low}{#1}}
\newcommand{\hightext}[1]{\textcolor{disclosure-high}{#1}}
\newcommand{\fulltext}[1]{\textcolor{disclosure-full}{#1}}

\definecolor{ceiling-line}{HTML}{E08214}
\definecolor{refine-light}{HTML}{4FA3A0}
\definecolor{refine-dark}{HTML}{11615D}
\newcommand{\ceilingtext}[1]{\textcolor{ceiling-line}{#1}}
\newcommand{\refinelighttext}[1]{\textcolor{refine-light}{#1}}
\newcommand{\refinedarktext}[1]{\textcolor{refine-dark}{#1}}

\usepackage[T1]{fontenc}

\usepackage[utf8]{inputenc}

\usepackage{microtype}

\usepackage{inconsolata}

\usepackage{graphicx}

\title{On Tool Use and Selection Under Ambiguity}

\author{
\textbf{Charles J. Lovering}$^{1\heartsuit}$\textnormal{,}\;
\textbf{Adam Wiemerslage}$^{1\heartsuit}$\textnormal{,}\;
\textbf{Etha Tianze Hua}$^{2\diamondsuit}$\textnormal{,}\;\\
\textbf{Michael Krumdick}$^{1}$\textnormal{,}\;
\textbf{Seth Ebner}$^{1}$\textnormal{,}\;
\textbf{Chris Tanner}$^{1}$\\[0.6em]
$^{1}$Kensho Technologies, \quad $^{2}$Brown University \\
\texttt{\{charles.lovering, adam.wiemerslage\}@kensho.com}
}

\begin{document}
\maketitle

  \renewcommand{\thefootnote}{$\heartsuit$}
  \footnotetext{Lead authors, equal contribution and random ordering.}
  \renewcommand{\thefootnote}{$\diamondsuit$}
  \footnotetext{Core contributor.}
  \renewcommand{\thefootnote}{\arabic{footnote}}
  
\begin{abstract}
Large Language Models (LLMs) saturate tool-use benchmarks, and everyday use is now commonplace.
However, some practical frustrations remain: For tools with sparse documentation or undocumented tacit knowledge, performance lags.
We hypothesize that models fully leverage the provided tool documentation, and that gaps in performance, even in difficult environments, correspond exactly to the missing information. Using simple data-retrieval settings, we introduce tool calling tasks where critical information is removed from the tool documentation, allowing us to form expected ceilings of model performance and to quantify when automatic documentation exploration methods successfully recover this information.
Supporting our hypothesis, (1) frontier LLMs perform near this ceiling at different levels of ambiguity.
Against it, (2) more complex functions impair performance even when documented, and models sometimes ignore documented parameter constraints.
The exploration result is mixed: (3) frontier models can recover missing documentation, but only with high reasoning effort.

\end{abstract}

\section{Introduction}
Language models now ubiquitously use tools like web APIs, document retrieval, or code execution.
Frontier models perform well on function calling and tool use centered benchmarks: GLM-5.2 (max) scores 99.1\% on $\tau^2$ bench, Opus-4.5 scores a 77.47\% on BFCLv4.\footnote{See 
\Cref{app:sec:bfcl} for experiments and discussion on the performance ceiling in BFCL.}
However, recent work questions whether the assumptions in these benchmarks apply to real world scenarios, and study methods for refining poorly documented tools \citep{qu2025exploration,ye2024rotbench,hallinan2026opaquetoolsbench,li2026skillsinjector}.
Our work argues that models 
are highly capable at tool-calling and we hypothesize that LLM tool-selection performance is largely bounded by the quality of the documentation:

\begin{figure}[t]
  \definecolor{floorBlue}{HTML}{3D6F9E}
\definecolor{gainFill}{HTML}{CAE3E2}
\definecolor{reasoningGainFill}{HTML}{A0C0BE}

\centering
\begin{tikzpicture}
\pgfplotsset{legend image code/.code={\path[draw, #1] (0cm,0cm) -- (0.3cm,0cm);}, area legend/.style={legend image code/.code={\path[fill] (0cm,-0.1cm) rectangle (0.3cm,0.1cm);}}}
\begin{axis}[
    selector,
    scale only axis,
    width=0.5\columnwidth,
    height=0.5\columnwidth,
    xmin=-0.3, xmax=2.3,
    ymin=0, ymax=100,
    xtick={0,1,2},
    xticklabels={Low,High,Full},
    xlabel={Disclosure Level},
    ylabel={Tool Selection Accuracy (\%)},
    tick label style={font=\scriptsize},
    label style={font=\footnotesize},
    error bars/error bar style={line width=0.5pt},
    legend to name=ceilingdecompositionbarslegend,
    legend style={legend columns=2, draw=none, inner sep=0pt, font=\scriptsize, nodes={inner xsep=0pt}, /tikz/every odd column/.append style={column sep=1.5pt}, /tikz/every even column/.append style={column sep=0.3em}},
    legend cell align=left,
]
\fill[fill=floorBlue, draw=floorBlue] (axis cs:-0.1600,0.000) -- (axis cs:0.1600,0.000) -- (axis cs:0.1600,32.466) -- (axis cs:-0.1600,32.466) -- cycle;
\fill[fill=gainFill, draw=refine-light, postaction={pattern=north east lines, pattern color=refine-light}] (axis cs:-0.1600,32.466) -- (axis cs:0.1600,32.466) -- (axis cs:0.1600,48.203) -- (axis cs:-0.1600,48.203) -- cycle;
\fill[fill=reasoningGainFill, draw=refine-dark, postaction={pattern=crosshatch, pattern color=refine-dark}] (axis cs:-0.1600,48.203) -- (axis cs:0.1600,48.203) -- (axis cs:0.1600,92.069) -- (axis cs:-0.1600,92.069) -- cycle;
\fill[fill=floorBlue, draw=floorBlue] (axis cs:0.8400,0.000) -- (axis cs:1.1600,0.000) -- (axis cs:1.1600,62.577) -- (axis cs:0.8400,62.577) -- cycle;
\fill[fill=gainFill, draw=refine-light, postaction={pattern=north east lines, pattern color=refine-light}] (axis cs:0.8400,62.577) -- (axis cs:1.1600,62.577) -- (axis cs:1.1600,71.252) -- (axis cs:0.8400,71.252) -- cycle;
\fill[fill=reasoningGainFill, draw=refine-dark, postaction={pattern=crosshatch, pattern color=refine-dark}] (axis cs:0.8400,71.252) -- (axis cs:1.1600,71.252) -- (axis cs:1.1600,95.787) -- (axis cs:0.8400,95.787) -- cycle;
\fill[fill=floorBlue, draw=floorBlue] (axis cs:1.8400,0.000) -- (axis cs:2.1600,0.000) -- (axis cs:2.1600,99.009) -- (axis cs:1.8400,99.009) -- cycle;
\addplot[draw=none, mark=none, error bars/error bar style={draw=black}, forget plot, error bars/.cd, y dir=both, y explicit] coordinates {(0, 32.47) += (0, 3.31) -= (0, 3.14) (0, 48.20) += (0, 3.45) -= (0, 3.43) (0, 92.07) += (0, 1.67) -= (0, 2.07) (1, 62.58) += (0, 3.27) -= (0, 3.39) (1, 71.25) += (0, 3.02) -= (0, 3.22) (1, 95.79) += (0, 1.18) -= (0, 1.62) (2, 99.01) += (0, 0.49) -= (0, 0.95)};
\addplot[color=ceiling-line, very thick, mark=none, forget plot] coordinates {(-0.16, 38.54) (0.16, 38.54)};
\addplot[color=ceiling-line, very thick, mark=none, forget plot] coordinates {(0.84, 63.61) (1.16, 63.61)};
\addplot[color=ceiling-line, very thick, mark=none, forget plot] coordinates {(1.84, 100.00) (2.16, 100.00)};
\addplot[draw=none, mark=none, error bars/error bar style={draw=ceiling-line}, error bars/error mark options={rotate=90, draw=ceiling-line}, forget plot, error bars/.cd, y dir=both, y explicit] coordinates {(0.11, 38.54) +- (0, 2.89) (1.11, 63.61) +- (0, 2.80)};
\addlegendimage{color=ceiling-line, very thick, mark=none}
\addlegendentry{Heuristic ceiling}
\addlegendimage{area legend, fill=floorBlue, draw=floorBlue}
\addlegendentry{Frontier model, Zero-Shot}
\addlegendimage{area legend, fill=gainFill, draw=refine-light, postaction={pattern=north east lines, pattern color=refine-light}}
\addlegendentry{+ Doc. Refinement}
\addlegendimage{area legend, fill=reasoningGainFill, draw=refine-dark, postaction={pattern=crosshatch, pattern color=refine-dark}}
\addlegendentry{+ Doc. Refinement, reasoning high}
\end{axis}
\node[anchor=north, inner sep=0pt] at (current bounding box.south) {\pgfplotslegendfromname{ceilingdecompositionbarslegend}};
\end{tikzpicture}\par
  \caption{
LLM performance (gpt-5.6-luna) on ambiguous toolsets, paired with improvements due to document exploration and refinement.
 The \ceilingtext{orange lines} are the heuristic ceiling at each level, given the ambiguous documentation.
Solid bars are zero-shot accuracy; the hatched blocks stack the gain from the REPL agent's documentation refinement (\refinelighttext{light}), and further gain from exploration with high reasoning (\refinedarktext{dark}).\protect\footnotemark
 }
  \label{fig:ceiling-decomposition-bars}
\end{figure}
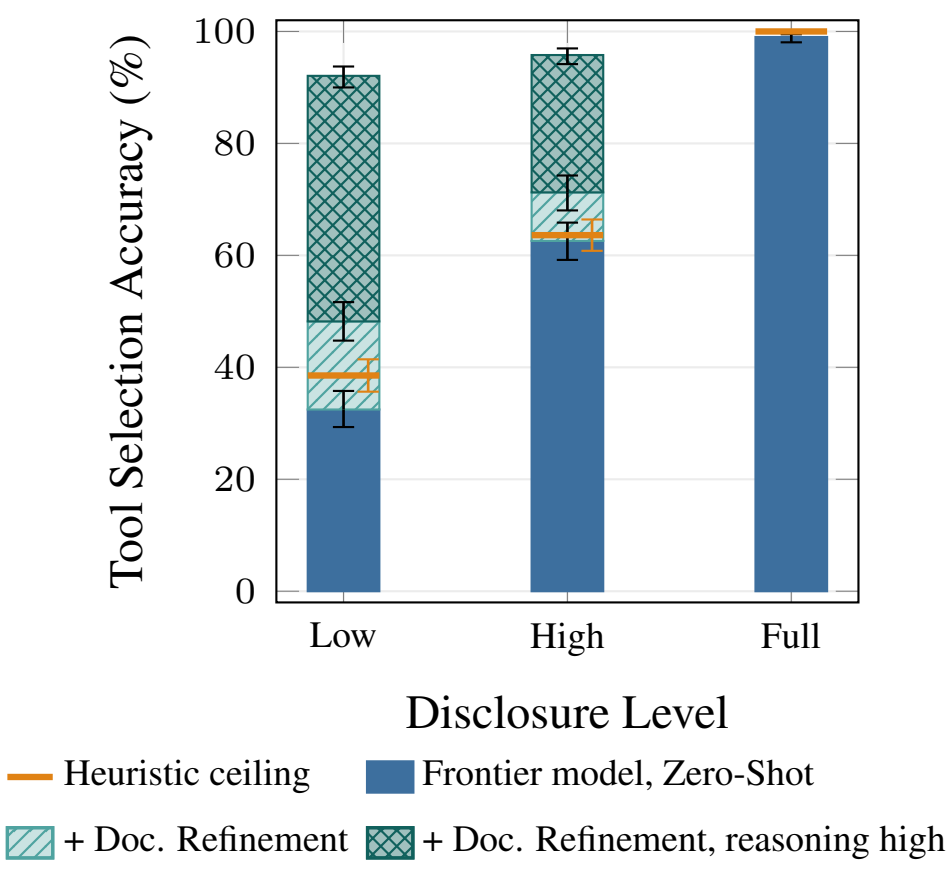
\footnotetext{This figure reports tool selection accuracy from several runs, so it is not directly comparable to any one table.}

\begin{dmbox}{Our Hypothesis}
Frontier language model tool-use performance is tightly bounded by the available information, whether from documentation or tool interaction, not by model capability.
\end{dmbox}

\noindent This hypothesis drives our experimental design, which tests LLMs in controlled settings where proper tool use is necessary for task success.
It is a strong claim, but it largely holds in our experiments, with the exceptions stemming from models' default behaviors rather than a lack of capability.

\paragraph{Contributions} We introduce a framework for generating tools, databases, and queries to evaluate language model capabilities on tool use, tool selection, and tool documentation refinement under controlled levels of ambiguity.
In support of our hypothesis, (1) models make informed decisions under ambiguous tool documentation, performing up to a heuristic ceiling (\Cref{sec:exp:1a}).
Against it, (2) complex parameter constraints make tools harder to call even when documented, and LLMs sometimes ignore documented constraints (\Cref{sec:exp:1b}).
The exploration result is mixed: (3) with tools that reveal their underlying data, high reasoning effort, and code execution, frontier models recover missing documentation, but under lower reasoning settings even the best models struggle (\Cref{sec:exp:2}).

\section{Related Work}
\label{sec:related}
\paragraph{Tool Ambiguity.} 
RoTBench \citep{ye2024rotbench} also injects noise into tool APIs, testing  tool calling under low-level noise at the character and word-level.
\citet{li2026skillsinjector} find that ambiguous tool descriptions and instructions lead to tool mis-selection and invocation.
They improve tool-calling by, in tandem, iteratively improving instructions and per-tool schema descriptions.
Our work, comparatively, focuses on how models perform when necessary semantic information is missing from documentation. 
Section~\ref{sec:exp:2}, in particular, investigates the extent to which basic strategies can address these issues.

\paragraph{Tool Refinement Methods.}
Previous refinement strategies either do not explore the tools, i.e. EasyTool \citep{yuan-etal-2025-easytool}, or are very structured in the exploration and refinement process.
DRAFT \citep{qu2025exploration} iteratively passes through stages of exploration, analysis, and rewriting for one tool at a time. 
Play2Prompt \citep{fang-etal-2025-play2prompt} first runs an exploration phase, and then generates rewrite candidates, which it scores using tool-call data collected in the exploration phase.
ToolObserver \citep{hallinan2026opaquetoolsbench} likewise refines documentation in phases either in offline or online settings with training data, where the trace of a ReAcT agent along with the correctness label are used together by an Editor agent to improve the documentation. In our refinement experiments, we assume that training data is scarce; if, for example, proper tool use is already documented, then the task of uncovering that use from exploration is simple. 
\citet{kumar-2026-meta} reports that using few-shot prompting is effective for both open-source and proprietary models, whereas documentation has a real but lesser impact.
Our results are similar, but focus on documentation and refinement as it is often the case that useful few-shot examples are not available.

\section{Datasets}
\label{sec:datasets}
We generate the tool-use environments synthetically, allowing control over their difficulty and complexity.
Each dataset pairs a database with data-retrieval tools built from its schema, each accessing a different part of it.
Because the tools are generated, models cannot know from training which tool holds the answer and must rely on the tools' documentation or exploration.
We evaluate models on \textbf{tool selection}: finding the correct tool for a query, and \textbf{tool calling}: calling it correctly.

\noindent\paragraph{Definition} 
A dataset includes a tool-set $\mathcal{T}$ with $n=8$ tools and test queries $\mathcal{Q}$ with a complete annotation for tool selection and tool use.
The toolsets simulate a setup where a RAG-agent pre-selects groups of similar tools.
The annotation for each query $q_j \in \mathcal{Q}$ comprises the correct tool $t_j \in \mathcal{T}$, its correct (typed) parameters $X_j$, and the final correct answer $t_j(X_j)$.

\begin{figure}[t!]
  
\colorlet{exc-seasonal-adjustment}{app-cyan!40}
\colorlet{exc-unit-type}{app-plum!55}
\colorlet{exc-freq-bucket}{app-orange!40}
\providecommand{\excw}[2]{{\setlength{\fboxsep}{0pt}\colorbox{#1}{\rule[-0.22em]{0pt}{\dimexpr0.78em+0.22em\relax}\smash{#2}}}}
\providecommand{\excsp}[1]{\discretionary{}{}{\hbox{{\setlength{\fboxsep}{0pt}\colorbox{#1}{\rule[-0.22em]{0pt}{\dimexpr0.78em+0.22em\relax}\smash{\ }}}}}}
\providecommand{\excline}[2]{\par{\scriptsize\ttfamily\leftskip=#1\dimexpr0.5em\relax\hangindent=1.5em\hangafter=1\noindent #2\par}}

\centering
{\scriptsize\exhyphenpenalty=0
\begin{tabular}{@{}>{\raggedright\arraybackslash}p{\linewidth}@{}}
\toprule
\begin{minipage}[t]{\linewidth}\raggedright \rightskip=0pt plus 6em\relax \textbf{Query.} I’m screening the \excw{exc-freq-bucket}{high-frequency} Census Bureau series and want to …. Looking only at \excw{exc-seasonal-adjustment}{not}\excsp{exc-seasonal-adjustment}\excw{exc-seasonal-adjustment}{seasonally}\excsp{exc-seasonal-adjustment}\excw{exc-seasonal-adjustment}{adjusted} series reported in \excw{exc-unit-type}{index}\excsp{exc-unit-type}\excw{exc-unit-type}{units}\excsp{exc-unit-type}\excw{exc-unit-type}{or}\excsp{exc-unit-type}\excw{exc-unit-type}{percentage}\excsp{exc-unit-type}\excw{exc-unit-type}{rates}, and flagged as volatile, how many series are there?\par\kern2pt\end{minipage} \\
\midrule
\begin{minipage}[t]{\linewidth}\raggedright \rightskip=0pt plus 6em\relax {\bfseries Low\par}\excline{0}{count\_\allowbreak{}not\_\allowbreak{}seasonally\_\allowbreak{}adjusted\_\allowbreak{}series(\allowbreak{}source\_\allowbreak{}channel, variance\_\allowbreak{}level, \ldots)}\excline{2}{"Count series limited to those with \excw{exc-seasonal-adjustment}{seasonal}\excsp{exc-seasonal-adjustment}\excw{exc-seasonal-adjustment}{adjustment}\excsp{exc-seasonal-adjustment}\excw{exc-seasonal-adjustment}{set}\excsp{exc-seasonal-adjustment}\excw{exc-seasonal-adjustment}{to}\excsp{exc-seasonal-adjustment}\excw{exc-seasonal-adjustment}{Not}\excsp{exc-seasonal-adjustment}\excw{exc-seasonal-adjustment}{Seasonally}\excsp{exc-seasonal-adjustment}\excw{exc-seasonal-adjustment}{Adjusted}. Returns: series object"}\kern2pt\end{minipage} \\
\midrule
\begin{minipage}[t]{\linewidth}\raggedright \rightskip=0pt plus 6em\relax {\bfseries High\par}\excline{0}{count\_\allowbreak{}unadjusted\_\allowbreak{}index\_\allowbreak{}and\_\allowbreak{}pct\_\allowbreak{}rate\_\allowbreak{}series(\allowbreak{}source\_\allowbreak{}channel, variance\_\allowbreak{}level, \ldots)}\excline{2}{"Count series that are \excw{exc-seasonal-adjustment}{not}\excsp{exc-seasonal-adjustment}\excw{exc-seasonal-adjustment}{seasonally}\excsp{exc-seasonal-adjustment}\excw{exc-seasonal-adjustment}{adjusted} and have a \excw{exc-unit-type}{unit}\excsp{exc-unit-type}\excw{exc-unit-type}{type}\excsp{exc-unit-type}\excw{exc-unit-type}{of}\excsp{exc-unit-type}\excw{exc-unit-type}{index}\excsp{exc-unit-type}\excw{exc-unit-type}{or}\excsp{exc-unit-type}\excw{exc-unit-type}{pct\_\allowbreak{}rate}. Returns: Returns the number of matching series records."}\kern2pt\end{minipage} \\
\bottomrule
\end{tabular}\par}

  \caption{Example question from the FRED dataset and its gold tool at \textsc{Low} and \textsc{High} disclosure. Each constraint in the query is highlighted in one colour, which marks the same constraint wherever the tool's documentation states it; \textsc{Low} states one of the three constraints and \textsc{High} two. App.~\Cref{fig:example-card-zoo} shows a Zoo example.}
  \label{fig:example-card-fred}
\end{figure}

\noindent\paragraph{Databases} 
We use two simple databases.
First, Zoo: Synthetic data covering the animals and enclosures at a set of zoos (App.~\Cref{fig:example-card-zoo}). 
Second, FRED: Downloaded subset of the financial timeseries dataset (Federal Reserve Economic Data, {\small{\url{https://fred.stlouisfed.org/}}}, \Cref{fig:example-card-fred}).
Each database is a set of records with values like location (for Zoo) and date (for FRED).
We partition each database with constraints over the database schema, emulating real-world scenarios where many similar tools each access different underlying datasets.

\noindent\paragraph{Tool Construction}
We build a pipeline of algorithmic steps and language model calls that creates tool sets with controllably ambiguous documentation (details in \Cref{app:sec:dataset}).
Given a basic operation template (\crud: count, aggregate, update, delete) or a more complex function interface (\idl), a language model generates a tool implementing it over a given database.
For each operation, we generate one tool per partition.
For each tool, a random subset of its partition's constraints is hidden, and a second language model pass documents the rest.
Each constraint is independently disclosed with probability $p=0.25$ at \textsc{Low} and $p=0.55$ at \textsc{High}, so \textsc{Low} is harder.
\textsc{Full} discloses every constraint, is built from a fixed template, and serves as a reference.
We refer to this as the toolset's \textit{disclosure level}.
See App.~\Cref{tab:dataset-numbers} for dataset statistics.

\begin{figure*}[!htp]
  \input{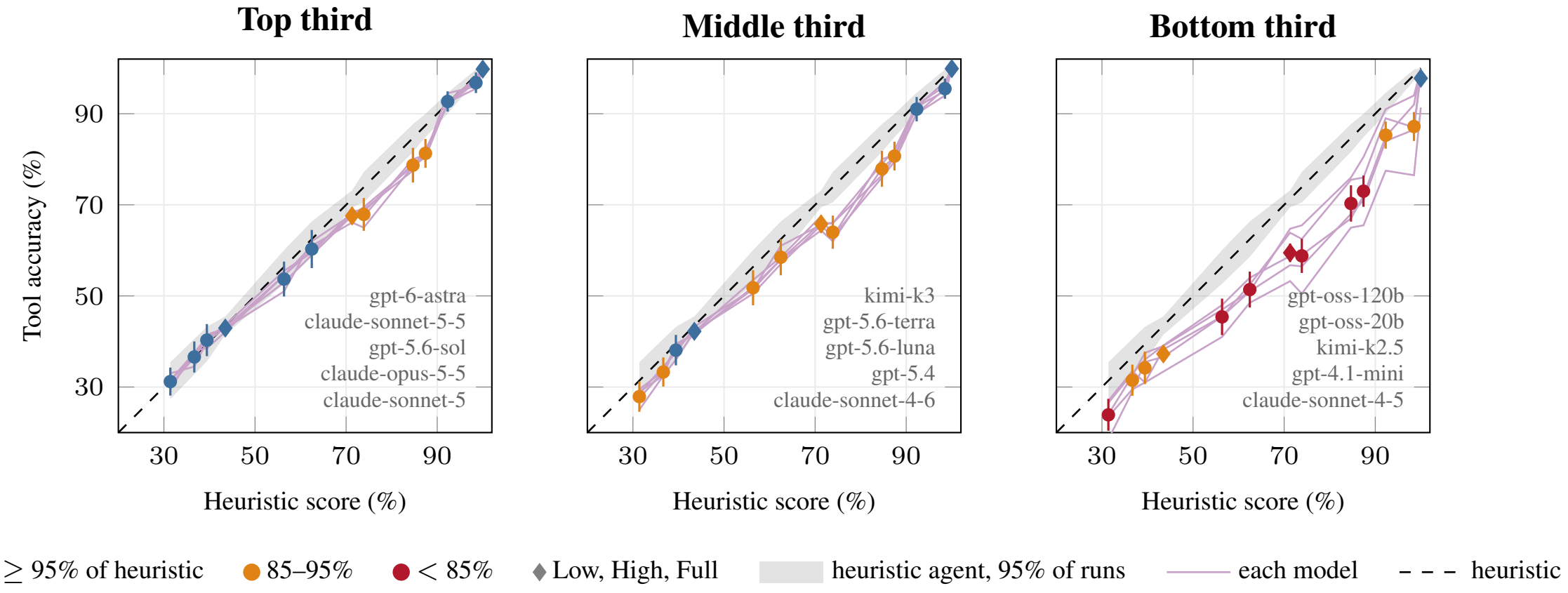}
  \vspace{-4pt}
  \caption{Tool selection accuracy vs. the heuristic, models grouped into thirds by mean gap over disclosure levels. Marks report the grouped models' mean score; ranges, 95\% intervals; colors, share of the heuristic's accuracy.}
  \label{fig:heuristic-gap-thirds}
\end{figure*}

\section{Tool Selection and Use}\label{sec:exp:1}
Here, we study how language models handle ambiguity due to poor documentation.
First, we compare model accuracy with an informed heuristic which selects the tool that best matches the query description.
Second, we study how tool interface complexity impacts performance under ambiguity.

\subsection{Tool Selection}
\label{sec:exp:1a}

\subsubsection{Experiment}
\noindent\paragraph{Setup} For an expected performance ceiling, we use a heuristic: randomly choose among tools with the most matching constraints between the query and documentation, excluding tools that contradict the query. (\Cref{app:sec:proof} proves when this is optimal.) In \Cref{fig:heuristic-gap-thirds}, the gray band holds 95\% of the heuristic's scores; the dashed line is the expectation.

Each problem presents the available tools, problem and domain context, and the task query.
The model's task is to select the correct tool (selection accuracy) and call it correctly (answer accuracy).
To diversify the data, each question comes from its own seeded tool set.
We use three fixed disclosure levels: \textsc{Low}, \textsc{High}, and \textsc{Full}, which shows complete documentation, each asking the same 800 questions (100 per domain and operation).
To test the heuristic beyond these fixed levels, we also draw ten disclosure levels, one uniformly in each tenth of 0.05--0.95, with 200 questions per level, registering the levels, questions, and the heuristic's predicted score before any LLM call.

Our default testing strategy is \textsc{ZeroShot} (across all models). On a subset of the models, to balance costs, we additionally sweep using \textsc{FewShot} examples and reasoning effort levels.

\noindent\paragraph{Results} 
First, we look broadly at how close language models come to the heuristic ceiling. 
In \Cref{fig:heuristic-gap-thirds}, the top third's mean score reaches at least 95\% of the heuristic's accuracy at 9 of 13 disclosure levels and never falls below 90\%; weaker models fall further below the heuristic line.
At \textsc{Low} and \textsc{High}, testing the paired per-question difference \cite{miller2024adding} from the heuristic (App.~\Cref{app:tab:ceiling-reach}), 10 of 15 models are statistically tied with the heuristic at \textsc{Low}, but none are at \textsc{High}, where the closest, gpt-6-astra, is 2.8 points below (95\% CI $-5.0$ to $-0.6$).
Our best explanation is that departing from the heuristic costs more at \textsc{High} than at \textsc{Low}.
At both levels, models deviate from the heuristic at similar rates (about $12\%$ of predictions fall outside the top-matching group; App.~\Cref{app:fig:floor-counts-picks,app:fig:floor-counts-tool}).
However, at \textsc{High} that group is usually a single (often correct) tool.
When they deviate, mostly in FRED at \textsc{Low}, models pass over general-looking tools for ones that look specific but restrict the relevant field to the wrong value.
Across all disclosure levels, \textit{the top models are near or at the heuristic ceiling, supporting our hypothesis}.

\subsubsection{Analysis}
This analysis uses the \textsc{Low} and \textsc{High} disclosure levels and reports two followup analyses.

\noindent\paragraph{Reasoning effort}
Reasoning effort largely does not change frontier model performance. The exceptions are in answer accuracy. gpt-6-astra scores about 5 points lower with \texttt{high} effort than with \texttt{low}. gpt-5.4 and gpt-5.6-luna score higher with \texttt{high} effort than with \texttt{none}: about 6 points at \textsc{Low} disclosure and 10 at \textsc{High}, while their selection accuracy changes by at most 4 points (App.~\Cref{app:fig:reasoning-effort-grid-all}, \Cref{app:tab:reasoning-effort}). Without reasoning, these two models pick the right tool about as often, but fill in its documented parameters wrongly more often.

\noindent\paragraph{Few-shot examples}

Examples can provide information documentation left out, raising the performance ceiling.
As in \citet{kumar-2026-meta}, adding examples helped every tested model: with an example for every tool, gpt-5.6-sol goes from 43.1\% to 91.0\% at \textsc{Low} and from 67.6\% to 94.9\% at \textsc{High} (App.~\Cref{app:tab:fewshot-budget}, \Cref{app:tab:fewshot-revealed-ceiling}). 
Only the top models improve when the correct tool had \textit{no} example (App.~\Cref{app:fig:fewshot-covered-grid}).
Also, if we generously assume that each example reveals every constraint of its gold tool, the raised bound is not tight: gpt-5.6-sol is 12.2 points below it with examples for half the tools and 9.0 points below with an example for every tool (App.~\Cref{app:tab:fewshot-revealed-ceiling}). \textit{While this is effective, supporting our \hypothesis, finding few-shot examples that cover the missing information is difficult in practice, leaving a practical performance gap.}

\subsection{Tool Interface Complexity }
\label{sec:exp:1b}

\newcommand{\idlCxFunctions}{36}
\newcommand{\idlCxFredFunctions}{34}
\newcommand{\idlCxZooFunctions}{35}
\newcommand{\idlCxMinConstraints}{1}
\newcommand{\idlCxMaxConstraints}{19}
\newcommand{\idlCxMinTypes}{1}
\newcommand{\idlCxMaxTypes}{4}
\newcommand{\idlCxMinDepth}{1}
\newcommand{\idlCxMaxDepth}{5}
\newcommand{\idlCxMinParams}{2}
\newcommand{\idlCxMaxParams}{25}
\newcommand{\idlCxPermutations}{2,000}
\newcommand{\idlCxHighLowThreshold}{3}
\newcommand{\idlCxShownCountOR}{0.67}
\newcommand{\idlCxShownCountAMEDrop}{3.0}
\newcommand{\idlCxShownCountP}{$p=0.025$}
\newcommand{\idlCxShownDepthOR}{0.49}
\newcommand{\idlCxShownDepthAMEDrop}{5.8}
\newcommand{\idlCxShownDepthP}{$p=0.003$}
\newcommand{\idlCxShownMaxRejected}{1.4}
\newcommand{\idlCxLevels}{10}
\newcommand{\idlCxCountSchemaP}{$p=0.174$}
\newcommand{\idlCxDepthSchemaP}{$p=0.017$}
\newcommand{\idlCxCountSchemaShared}{90}
\newcommand{\idlCxTypesSchemaShared}{49}
\newcommand{\idlCxDepthSchemaShared}{41}
\newcommand{\idlCxFewestParamFunctions}{8}
\newcommand{\idlCxCountMutexAME}{3.7}
\newcommand{\idlCxCountSchemaAME}{4.5}
\newcommand{\idlCxCountMutexORLow}{0.49}
\newcommand{\idlCxCountMutexORHigh}{0.82}
\newcommand{\idlCxCountSchemaORLow}{0.30}
\newcommand{\idlCxCountSchemaORHigh}{1.14}
\newcommand{\idlCxMutexBlockNone}{16}
\newcommand{\idlCxMutexBlockMutex}{20}
\newcommand{\idlCxCalDatasets}{500}
\newcommand{\idlCxCalShuffles}{500}
\newcommand{\idlCxCalShuffleLow}{3.6}
\newcommand{\idlCxCalShuffleHigh}{6.0}
\newcommand{\idlCxCalWaldLow}{6.8}
\newcommand{\idlCxCalWaldHigh}{16.0}
\newcommand{\idlCxCalTypesCurved}{9.2}
\newcommand{\idlCxCalCountCurved}{4.8}
\newcommand{\idlCxCalDepthCurved}{4.2}
\newcommand{\idlCxCalCountPower}{9.0}
\newcommand{\idlCxCalDepthPower}{34.5}
\newcommand{\idlCxHidingDrop}{0.8}
\newcommand{\idlCxHidingDropLow}{$-$2.9}
\newcommand{\idlCxHidingDropHigh}{$+$4.5}
\newcommand{\idlCxHidingDropP}{$p=0.678$}
\newcommand{\idlCxHidingMinP}{$p\ge0.434$}
\newcommand{\idlCxTypeMinP}{$p\ge0.080$}
\newcommand{\idlCxMutexGroupFewNone}{9}
\newcommand{\idlCxMutexGroupFewNoneCorrect}{91.8}
\newcommand{\idlCxMutexGroupManyNone}{7}
\newcommand{\idlCxMutexGroupManyNoneCorrect}{94.1}
\newcommand{\idlCxMutexGroupFewMutex}{11}
\newcommand{\idlCxMutexGroupFewMutexCorrect}{95.9}
\newcommand{\idlCxMutexGroupManyMutex}{9}
\newcommand{\idlCxMutexGroupManyMutexCorrect}{85.9}
\newcommand{\idlCxAlpha}{0.05}
\newcommand{\idlCxMeasureCount}{3}
\newcommand{\idlCxMutexCountOR}{0.52}
\newcommand{\idlCxMutexCountP}{$p=0.006$}
\newcommand{\idlCxNoMutexCountOR}{0.75}
\newcommand{\idlCxNoMutexCountP}{$p=0.230$}
\newcommand{\idlCxEightToolAccuracy}{17.8}
\newcommand{\idlCxEightCountOR}{1.08}
\newcommand{\idlCxEightCountORLow}{0.92}
\newcommand{\idlCxEightCountORHigh}{1.27}

\newcommand{\idlPrivTwins}{48}
\newcommand{\idlPrivCorrectShownBaseline}{60}
\newcommand{\idlPrivCorrectShownPrivileged}{95}
\newcommand{\idlPrivCorrectHiddenBaseline}{1}
\newcommand{\idlPrivCorrectHiddenPrivileged}{91}
\newcommand{\idlPrivCopiedShownBaseline}{25}
\newcommand{\idlPrivCopiedShownPrivileged}{0}
\newcommand{\idlPrivCopiedHiddenBaseline}{97}
\newcommand{\idlPrivCopiedHiddenPrivileged}{5}

This section asks how  tool parameter complexity impacts tool use performance.

\subsubsection{Experiment}
Here, we evaluate tool calling.
Each problem provides one tool with varying levels of documentation and context, and the model must call it correctly.

\noindent\paragraph{Dataset} 
We use a similar process as in \Cref{sec:datasets} for constructing the datasets here, \idl, but instead of basic operations, we leverage the scaffolding from functions used in real APIs. 
\citet{Martin-Lopez2019catalogue, Martin-Lopez2022idl} formalize inter-parameter dependencies of online API functions. We map (\Cref{app:sec:dataset}) their annotations onto functions that operate over our databases,
which allows us to test data retrieval tools with different parameter complexity levels. 

\begin{figure}[t]
  
\colorlet{doc-clauses}{app-cyan!40}
\colorlet{doc-roles}{app-plum!55}
\colorlet{doc-values}{app-orange!40}
\providecommand{\excw}[2]{{\setlength{\fboxsep}{0pt}\colorbox{#1}{\rule[-0.22em]{0pt}{\dimexpr0.78em+0.22em\relax}\smash{#2}}}}
\providecommand{\excsp}[1]{\discretionary{}{}{\hbox{{\setlength{\fboxsep}{0pt}\colorbox{#1}{\rule[-0.22em]{0pt}{\dimexpr0.78em+0.22em\relax}\smash{\ }}}}}}
\providecommand{\excline}[2]{\par{\scriptsize\ttfamily\leftskip=#1\dimexpr0.5em\relax\hangindent=1.5em\hangafter=1\noindent #2\par}}

\centering
\begin{tabular}{@{}>{\raggedright\arraybackslash}p{\linewidth}@{}}
\toprule
\begin{minipage}[t]{\linewidth}\raggedright {\footnotesize\textbf{Query.} Find series from the listed reporting source.\par}\excline{0}{reporting\_\allowbreak{}source: Treasury Department}\excline{0}{+ first\_\allowbreak{}obs\_\allowbreak{}year: 1694\hfill {\rmfamily\itshape Auxiliary Fact: legal; same answer}}\excline{0}{+ \excw{doc-clauses}{series\_\allowbreak{}span\_\allowbreak{}years:}\excsp{doc-clauses}\excw{doc-clauses}{40.5}\hfill {\rmfamily\itshape Mutual Excl. Pair: breaks the rule}}\end{minipage} \\[3pt]
\midrule
\begin{minipage}[t]{\linewidth}\raggedright {\footnotesize\bfseries Tool at Full\par}\excline{0}{compute\_\allowbreak{}series\_\allowbreak{}metrics(\allowbreak{}reporting\_\allowbreak{}source, series\_\allowbreak{}span\_\allowbreak{}years, \ldots)}\excline{2}{"Compute custom series metrics based on the bespoke logic defined for this tool. Returns: Returns the results of the bespoke series computation. \excw{doc-clauses}{Provide}\excsp{doc-clauses}\excw{doc-clauses}{only}\excsp{doc-clauses}\excw{doc-clauses}{one}\excsp{doc-clauses}\excw{doc-clauses}{primary}\excsp{doc-clauses}\excw{doc-clauses}{search}\excsp{doc-clauses}\excw{doc-clauses}{mode:}\excsp{doc-clauses}\excw{doc-clauses}{units,}\excsp{doc-clauses}\excw{doc-clauses}{unit\_\allowbreak{}type,}\excsp{doc-clauses}\excw{doc-clauses}{volatility,}\excsp{doc-clauses}\excw{doc-clauses}{reporting\_\allowbreak{}source,}\excsp{doc-clauses}\excw{doc-clauses}{series\_\allowbreak{}span\_\allowbreak{}years,}\excsp{doc-clauses}\excw{doc-clauses}{or}\excsp{doc-clauses}\excw{doc-clauses}{the}\excsp{doc-clauses}\excw{doc-clauses}{combination}\excsp{doc-clauses}\excw{doc-clauses}{of}\excsp{doc-clauses}\excw{doc-clauses}{first\_\allowbreak{}obs\_\allowbreak{}year}\excsp{doc-clauses}\excw{doc-clauses}{and}\excsp{doc-clauses}\excw{doc-clauses}{last\_\allowbreak{}updated.} \excw{doc-clauses}{If}\excsp{doc-clauses}\excw{doc-clauses}{freq\_\allowbreak{}bucket}\excsp{doc-clauses}\excw{doc-clauses}{is}\excsp{doc-clauses}\excw{doc-clauses}{\textquotesingle{}high\_\allowbreak{}freq\textquotesingle{},}\excsp{doc-clauses}\excw{doc-clauses}{then}\excsp{doc-clauses}\excw{doc-clauses}{include}\excsp{doc-clauses}\excw{doc-clauses}{either}\excsp{doc-clauses}\excw{doc-clauses}{series\_\allowbreak{}span\_\allowbreak{}years}\excsp{doc-clauses}\excw{doc-clauses}{or}\excsp{doc-clauses}\excw{doc-clauses}{both}\excsp{doc-clauses}\excw{doc-clauses}{first\_\allowbreak{}obs\_\allowbreak{}year}\excsp{doc-clauses}\excw{doc-clauses}{and}\excsp{doc-clauses}\excw{doc-clauses}{last\_\allowbreak{}updated.} Value domains: reporting\_\allowbreak{}source $\in$ \{Treasury Department, Federal Reserve Board, \ldots\} \ldots"}\end{minipage} \\[3pt]
\bottomrule
\end{tabular}\par

  \caption{Example question from \idl (\Cref{sec:exp:1b}), shown with its constraints (highlighted); the Constraints Hidden setting removes them. 
  }
  \label{fig:idl-documentation-arms-facts-hidden}
\end{figure}

\noindent\paragraph{Experimental Design}
A risk in this experiment is that the query leaks which parameters to use, the crux of this task.
So the queries are generic: they state what is wanted (``Find series from the listed reporting source'') but never a parameter name or value.
The values are given separately, as an alphabetically sorted list of ``facts'', each a parameter name and a value the model may send, such as ``reporting\_source: Treasury Department'' in \Cref{fig:idl-documentation-arms-facts-hidden}.
The model must then answer the query while satisfying the tool's parameter constraints stated in the documentation, which we partially hide.

Some tools have mutually exclusive parameters, which cannot be used together.
In \Cref{fig:idl-documentation-arms-facts-hidden}, the first highlighted rule (``Provide only one primary search mode'') makes \texttt{reporting\_source} and \texttt{series\_span\_years} such a pair.
For each such pair, we create a counterfactual pair of tasks, one asking for each parameter.
The remaining cases (single signal) serve as a control.

We vary two conditions.
First, the tool's documentation shows or hides its constraints (\Cref{fig:idl-documentation-arms-facts-hidden}).\footnote{We evaluate more documentation levels in App.~\Cref{fig:idl-documentation-arms-facts}.}
Second, the facts the query lists: only the fact it needs (Original); that fact plus one the tool accepts, which changes the answer for some questions (Auxiliary Fact); or that fact plus the other parameter of the mutually exclusive pair, which breaks the rule if both are sent (Mutual Excl.\ Facts).
We test \textsc{ZeroShot} agents using gpt-5.4.

\begin{table}[t]
  
\centering
\footnotesize
\setlength{\tabcolsep}{7pt}
\renewcommand{\arraystretch}{1.15}
\begin{tabular}{@{}lr@{\ }lr@{\ }l@{}}
\toprule
 & \multicolumn{2}{c}{\shortstack{Constraints\\shown}} & \multicolumn{2}{c}{\shortstack{Constraints\\hidden}} \\
\midrule
\multicolumn{5}{@{}l}{\textit{Accuracy (\%), gpt-5.4}} \\
\multicolumn{5}{@{}l}{\quad \textit{with a mutually exclusive pair}} \\
\qquad Original & 100 & {\scriptsize $\pm$ 0} & 93 & {\scriptsize $\pm$ 3} \\
\qquad Auxiliary Fact & 87 & {\scriptsize $\pm$ 5} & 79 & {\scriptsize $\pm$ 6} \\
\qquad Mutual Excl. Facts & 60 & {\scriptsize $\pm$ 6} & 1 & {\scriptsize $\pm$ 1} \\
\multicolumn{5}{@{}l}{\quad \textit{without one (single signal)}} \\
\qquad Original & 92 & {\scriptsize $\pm$ 4} & 90 & {\scriptsize $\pm$ 4} \\
\qquad Auxiliary Fact & 64 & {\scriptsize $\pm$ 10} & 56 & {\scriptsize $\pm$ 10} \\
\midrule
\multicolumn{5}{@{}l}{\textit{Change in accuracy (points), gpt-5.4}} \\
\multicolumn{5}{@{}l}{\quad Constraints, per doubling} \\
\qquad {\scriptsize holding the design} & $-$3.1 & {\scriptsize (0.026)} & \textbf{\boldmath$-$4.3} & {\scriptsize (0.019)} \\
\qquad {\scriptsize + mutual excl.} & $-$3.0 & {\scriptsize (0.025)} & \textbf{\boldmath$-$4.4} & {\scriptsize (0.013)} \\
\multicolumn{5}{@{}l}{\quad Tree depth, per extra level} \\
\qquad {\scriptsize holding the design} & \textbf{\boldmath$-$5.6} & {\scriptsize (0.002)} & \textbf{\boldmath$-$5.7} & {\scriptsize (0.006)} \\
\qquad {\scriptsize + mutual excl.} & \textbf{\boldmath$-$5.8} & {\scriptsize (0.003)} & \textbf{\boldmath$-$7.1} & {\scriptsize ($<$0.001)} \\
\bottomrule
\end{tabular}

  \caption{\textbf{Tool calling on \idl.} Top: accuracy with the constraints shown or hidden, by the fact the query adds ($\pm$ its standard error). Bottom: accuracy change per unit of each complexity measure ($p$ in brackets; bold: $p<\idlCxAlpha$ after Holm correction; App.~\Cref{app:sec:exp:1b:stat-test}).}
  \label{tab:idl-combined}
\end{table}

\noindent\paragraph{Complexity measures}
We describe each function by the count and tree structure of the parameter constraints.
Counts range from \idlCxMinConstraints{} to \idlCxMaxConstraints{}.
Tree structure is the depth of the function's most deeply nested constraint. See count distributions of each measure across our datasets in App.~\Cref{app:fig:idl-complexity-distributions}. 
Because complexity varies only between functions, not between questions, we test each measure with a permutation test, asking how often chance matches the real link to accuracy (\Cref{app:sec:exp:1b:stat-test}).

\noindent\paragraph{Results}
Hiding the constraints matters little unless the query offers both sides of a mutually exclusive pair (60\% vs.\ 1\%; \Cref{tab:idl-combined}; App.~\Cref{app:tab:idl-results-paired,app:tab:idl-results-single-signal}). Models over-supply arguments during tool calling consistently, leading to errors with mutually exclusive constraints. With a \textit{privileged} prompt that states some parameters cannot be used together, accuracy rises from \idlPrivCorrectShownBaseline\% to \idlPrivCorrectShownPrivileged\% with constraints shown and from \idlPrivCorrectHiddenBaseline\% to \idlPrivCorrectHiddenPrivileged\% with them hidden (App.~\Cref{app:sec:idl-privileged}); as in exploration (\Cref{sec:exp:2}), knowing what issue is present helps recover most of the gap.

Functions with deeper constraint trees are answered correctly less often whether or not the constraints are shown; functions with more constraints lose accuracy too, but after the Holm correction, this is only significant when the constraints are hidden (\Cref{tab:idl-combined}).\footnote{Further results, analysis and tests in \Cref{app:sec:exp:1b:complexity}.}
\textit{This result complicates the overall picture, running counter to our hypothesis: models' ability to use tools is impaired by tool complexity, suggesting that both increased model capability and better tool design remain important.}

\section{Tool Documentation Refinement}\label{sec:exp:2}

Next, we investigate the task of refining documentation (\explrtask), which can overcome the information limits imposed by poor documentation. 
Given access to a tool API, a tool-calling LLM can perform this task with little human intervention by first exploring the API, and then refining documentation based on the findings of that exploration, as shown in  \Cref{fig:exploration-example}.
We evaluate refinement offline, caching refined documentation and rerunning the zero-shot benchmark, as a deployed system would.
An online system could do this all in one step, replacing the zero-shot system with a ReAct loop \cite{yao2022react} that explores the tools for each task before committing to a final call.

\begin{figure}[t]
  \definecolor{excSexBase}{HTML}{00AEEF}
\definecolor{excStatusBase}{HTML}{7E5AA2}
\definecolor{excOriginBase}{HTML}{E8A33D}
\colorlet{excSex}{excSexBase!40}
\colorlet{excStatus}{excStatusBase!55}
\colorlet{excOrigin}{excOriginBase!40}
\providecommand{\excw}[2]{{\setlength{\fboxsep}{0pt}\colorbox{#1}{\rule[-0.22em]{0pt}{\dimexpr0.78em+0.22em\relax}\smash{#2}}}}
\providecommand{\excsp}[1]{\discretionary{}{}{\hbox{{\setlength{\fboxsep}{0pt}\colorbox{#1}{\rule[-0.22em]{0pt}{\dimexpr0.78em+0.22em\relax}\smash{\ }}}}}}
\providecommand{\excline}[2]{\par{\scriptsize\ttfamily\leftskip=#1\dimexpr0.5em\relax\hangindent=1.5em\hangafter=1\noindent #2\par}}
\centering
\begin{tabular}{@{}>{\raggedright\arraybackslash}p{\linewidth}@{}}
\toprule
\begin{minipage}[t]{\linewidth}\raggedright {\footnotesize\bfseries 1.\ Disclosed tool\par}\excline{0}{def count\_\allowbreak{}animal\_\allowbreak{}records(gender: str, source\_\allowbreak{}kind: str, state: str, \ldots) -> dict:}\excline{4}{\textbf{\char34\char34\char34}Counts animal records in the system. Use this operation to get the number of animal entries.\textbf{\char34\char34\char34}}\end{minipage} \\[3pt]
\midrule
\begin{minipage}[t]{\linewidth}\raggedright {\footnotesize\bfseries 2.\ Explore\par}\excline{0}{count\_\allowbreak{}animal\_\allowbreak{}records()\ \ \#\,$\rightarrow$ \textbf{10 matched}}\excline{2}{\{\excw{excSex}{sex: Female}, \excw{excStatus}{status: Healthy}, \excw{excOrigin}{origin: Captive Born}\}}\excline{2}{\{\excw{excSex}{sex: Unknown}, \excw{excStatus}{status: Pregnant}, \excw{excOrigin}{origin: Captive Born}\}, \excline{2}{\ldots}
\excline{0}{count\_\allowbreak{}animal\_\allowbreak{}records(state=``Captive Born'')\ \ \#\,$\rightarrow$ \textbf{10 matched}}
}\end{minipage} \\[3pt]
\midrule
\begin{minipage}[t]{\linewidth}\raggedright {\footnotesize\bfseries 3.\ Refined tool\par}\excline{0}{def count\_\allowbreak{}female\_\allowbreak{}unknown\_\allowbreak{}captive\_\allowbreak{}born\_\allowbreak{}animals(sex: str, status: str, origin\_\allowbreak{}type: str, \ldots) -> dict:}\excline{4}{\textbf{\char34\char34\char34}Counts \excw{excSex}{female}\excsp{excSex}\excw{excSex}{or}\excsp{excSex}\excw{excSex}{unknown sex} animal records in \excw{excStatus}{Healthy,}\excsp{excStatus} {or} \excw{excStatus}{Pregnant} status when origin\_type is \excw{excOrigin}{Captive}\excsp{excOrigin}\excw{excOrigin}{Born}. Returns the matched count.\textbf{\char34\char34\char34}}\end{minipage} \\
\bottomrule
\end{tabular}\par

  \caption{\textbf{Exploration} Given a disclosed tool with hidden constraints, the agent calls the tool, infers missing constraints, and updates the documentation to express them. Example is from the \textsc{low} zoo dataset.}
  \label{fig:exploration-example}
\end{figure}
\paragraph{Refinement requires evidence.}
\explrtask can only account for what information is revealed by tool responses.
E.g., for the tool \texttt{count\_male\_animals}, the returned integer count is
unlikely to be sufficient to infer if the tool functions under undocumented constraints. As we do not already know how many Male records are in the database, these integers provide little evidence.
Only minor refinements are then feasible, like documenting errors, or refining parameter names.
We present results showing that \explrtask fails in this setting in \Cref{sec:app_explr_no_records}.
This is in conflict with prior work that suggests \explrtask improves tool-calling results \citep[\textit{inter alia}]{qu2025exploration,hallinan2026opaquetoolsbench,wu-etal-2026-beyond-static}, and which thus likely contained tools that leak more information than those that we have implemented.

To leak information about the underlying data retrieval, we return the \textit{records} in addition to the result of a tool's operation.
If LLMs had access to the underlying database, this task would be much easier, but this is often unrealistic: database access is restricted behind an API for security reasons.
Instead, tools in this experiment return both the normal response (e.g. the count) and a field containing the records over which that response was computed.
This lets agents call tools strategically to accumulate evidence from the database, and observe systematic constraints in a tool's behavior.

The main goal then is to reveal the underlying behavior of a tool (constrained by which partition of a database it can access), and surface that behavior in the documentation.
We identify three major challenges that a \explrtask system must overcome in our benchmark: (I) 
Clean and fully-disclosed documentation updates require cross-tool reasoning (II) 
Revealing hidden partition constraints requires observing many responses, which may bloat LLM context windows (and increase costs) (III) 
Better quality documentation is broad: LLMs must first identify that tools are missing information, and then infer what that is and document it (i.e. you don't know what you don't know).

\subsection{Documentation refinement agents}
First, we implement LLM-based documentation refinement baselines from the literature: DRAFT \cite{qu2025exploration}, and ToolObserver \cite{hallinan2026opaquetoolsbench}.
We implement each to be faithful to the original work -- see \Cref{sec:related} for a brief summary of each system.
For all systems we compare here, we set a tool-call budget: the total number of tool-calls the agent can make to our API.
Then, we implement two agents that differ from prior work.
Each exploration run is over a single toolset.
\paragraph{Free}
The free agent receives all tools in-context and explores by batching multiple tool-calls over potentially many turns, with every tool call and response kept in context.
This differs from the DRAFT system that only accesses one tool at a time, and resets context between tool refinements.
Our agent should ideally address challenge (I).
This also removes the structure, allowing an LLM to flexibly choose which tool to call when, and when to finish exploring.
To bound context on large responses, we truncate each response to $t$ records---a hyperparameter that we set, which addresses the practical challenge (II), but may introduce new challenges by constraining the evidence available to the agent.
The agent is given an \texttt{update\_documentation} tool, allowing it to make documentation refinements iteratively as it explores, which further removes structure.
This means the agent can continue making exploratory tool-calls using the updated documentation.

\paragraph{REPL agents}
Crucially, we expect long contexts to be difficult, and we observe that reasoning across responses simplifies after response data is aggregated.
Code-as-action agents \cite{pmlr-v235-wang24h} and recursive language models \cite[RLM]{zhang2025recursive}, which interact with a python REPL, are well-suited for this exploration task.
We thus implement \textbf{REPL} agents, simplified RLMs, that interact with tools via a python REPL.
For consistency, we still provide all tools in-context, but here we instruct the LLM to interact with the python environment where tool responses are stored in structured objects accessible with code.
REPL agents have no truncation by default and can access the full responses from every call since responses are not input into their context unless they choose to print them.
REPL otherwise acts like the free agent, with the ability to incrementally explore and update.\footnote{In \Cref{sec:inc_v_fin} we compare against a \textit{finalization} version in which agents refine documentation only after exploration.
}

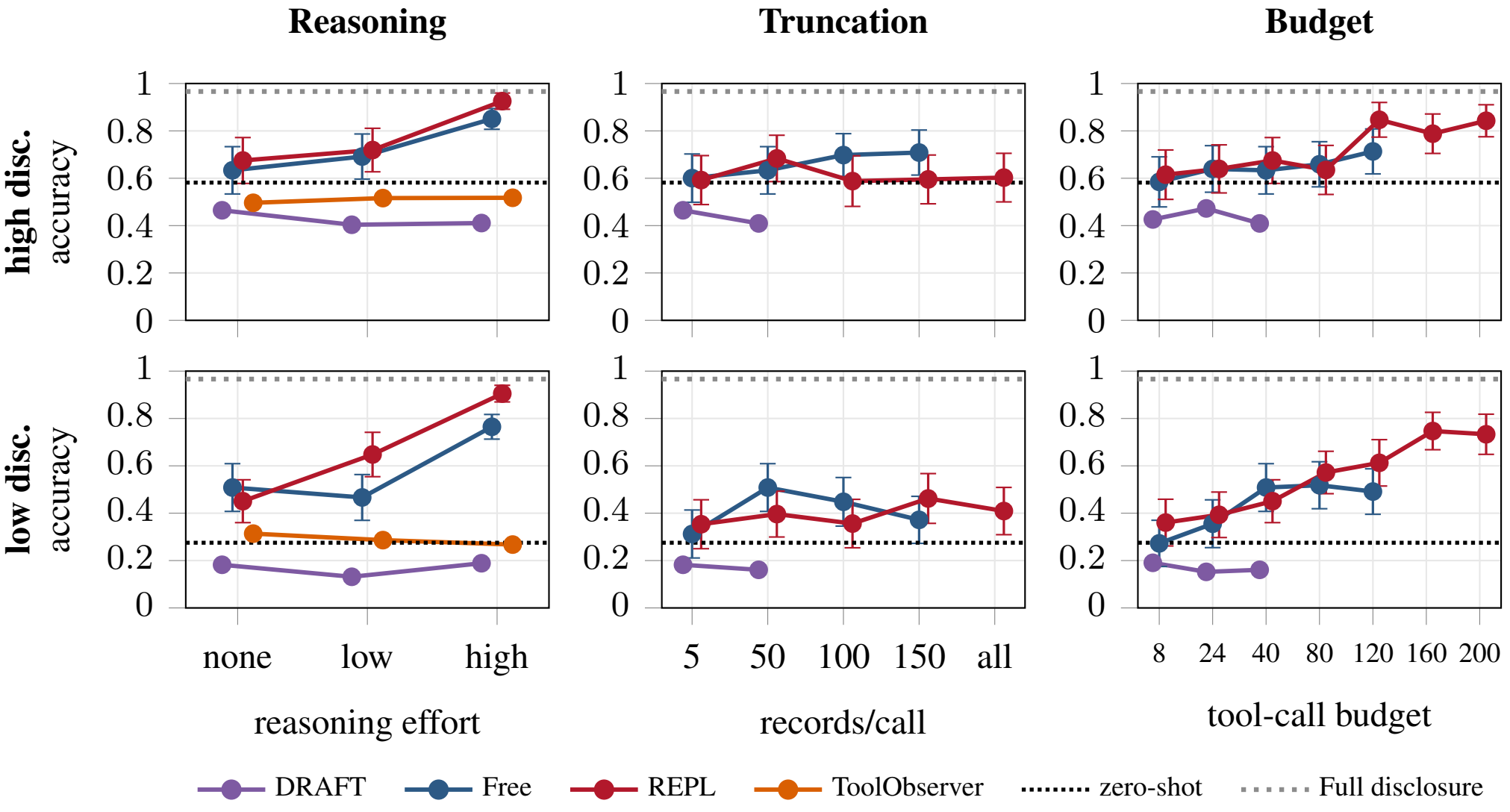
\begin{figure*}[t]
  \centering
\definecolor{colorDRAFT}{HTML}{7E5AA2}
\definecolor{colorFreeInc}{HTML}{2C5985}
\definecolor{colorREPLInc}{HTML}{B2182B}
\definecolor{colorTO}{HTML}{D95F02}
\begin{tikzpicture}
\begin{groupplot}[
    tick align=outside, xtick pos=bottom, ytick pos=left,
    group style={group size=3 by 2, horizontal sep=1.0cm, vertical sep=0.45cm},
    width=0.3\textwidth, height=0.23\textwidth,
]
  \nextgroupplot[
    title={\textbf{Reasoning}\strut}, title style={font=\small},
    xmin=0.6, xmax=3.4, ymin=0, ymax=1.0,
    xtick={1,2,3},
    xticklabels={},
    tick label style={font=\footnotesize}, grid=major, grid style={gray!18},
    ylabel={\textbf{high disc.}\\accuracy}, ylabel style={font=\footnotesize, align=center},
  ]
      \addplot[color=colorDRAFT, mark=*, line width=1.1pt, mark options={fill=colorDRAFT, scale=0.9}] coordinates {(0.88,0.4647) (1.88,0.4036) (2.88,0.4108)};
      \addplot[color=colorFreeInc, mark=*, line width=1.1pt, mark options={fill=colorFreeInc, scale=0.9}, error bars/.cd, y dir=both, y explicit, error bar style={line width=0.6pt}] coordinates {(0.96,0.6335) +- (0,0.0999) (1.96,0.6916) +- (0,0.0954) (2.96,0.8506) +- (0,0.0439)};
      \addplot[color=colorREPLInc, mark=*, line width=1.1pt, mark options={fill=colorREPLInc, scale=0.9}, error bars/.cd, y dir=both, y explicit, error bar style={line width=0.6pt}] coordinates {(1.04,0.6750) +- (0,0.0969) (2.04,0.7191) +- (0,0.0919) (3.04,0.9256) +- (0,0.0343)};
      \addplot[color=colorTO, mark=*, line width=1.1pt, mark options={fill=colorTO, scale=0.9}] coordinates {(1.12,0.4963) (2.12,0.5162) (3.12,0.5175)};
      \addplot[black, densely dotted, line width=1.0pt, mark=none, forget plot] coordinates {(0.6,0.5816) (3.4,0.5816)};
      \addplot[black!45, dotted, line width=1.2pt, mark=none, forget plot] coordinates {(0.6,0.9663) (3.4,0.9663)};
  \nextgroupplot[
    title={\textbf{Truncation}\strut}, title style={font=\small},
    xmin=0.6, xmax=5.4, ymin=0, ymax=1.0,
    xtick={1,2,3,4,5},
    xticklabels={},
    tick label style={font=\footnotesize}, grid=major, grid style={gray!18},
  ]
      \addplot[color=colorDRAFT, mark=*, line width=1.1pt, mark options={fill=colorDRAFT, scale=0.9}] coordinates {(0.88,0.4647) (1.88,0.4092)};
      \addplot[color=colorFreeInc, mark=*, line width=1.1pt, mark options={fill=colorFreeInc, scale=0.9}, error bars/.cd, y dir=both, y explicit, error bar style={line width=0.6pt}] coordinates {(1.0,0.6005) +- (0,0.1020) (2.0,0.6335) +- (0,0.0999) (3.0,0.6979) +- (0,0.0904) (4.0,0.7085) +- (0,0.0951)};
      \addplot[color=colorREPLInc, mark=*, line width=1.1pt, mark options={fill=colorREPLInc, scale=0.9}, error bars/.cd, y dir=both, y explicit, error bar style={line width=0.6pt}] coordinates {(1.12,0.5923) +- (0,0.1034) (2.12,0.6837) +- (0,0.0979) (3.12,0.5879) +- (0,0.1068) (4.12,0.5951) +- (0,0.1030) (5.12,0.6027) +- (0,0.1026)};
      \addplot[black, densely dotted, line width=1.0pt, mark=none, forget plot] coordinates {(0.6,0.5816) (5.4,0.5816)};
      \addplot[black!45, dotted, line width=1.2pt, mark=none, forget plot] coordinates {(0.6,0.9663) (5.4,0.9663)};
  \nextgroupplot[
    title={\textbf{Budget}\strut}, title style={font=\small},
    xmin=0.6, xmax=7.4, ymin=0, ymax=1.0,
    xtick={1,2,3,4,5,6,7},
    xticklabels={},
    tick label style={font=\footnotesize}, grid=major, grid style={gray!18},
    xticklabel style={font=\scriptsize},
  ]
      \addplot[color=colorDRAFT, mark=*, line width=1.1pt, mark options={fill=colorDRAFT, scale=0.9}] coordinates {(0.88,0.4260) (1.88,0.4726) (2.88,0.4092)};
      \addplot[color=colorFreeInc, mark=*, line width=1.1pt, mark options={fill=colorFreeInc, scale=0.9}, error bars/.cd, y dir=both, y explicit, error bar style={line width=0.6pt}] coordinates {(1.0,0.5847) +- (0,0.1057) (2.0,0.6393) +- (0,0.0983) (3.0,0.6335) +- (0,0.0999) (4.0,0.6590) +- (0,0.0953) (5.0,0.7133) +- (0,0.0949)};
      \addplot[color=colorREPLInc, mark=*, line width=1.1pt, mark options={fill=colorREPLInc, scale=0.9}, error bars/.cd, y dir=both, y explicit, error bar style={line width=0.6pt}] coordinates {(1.12,0.6151) +- (0,0.1043) (2.12,0.6395) +- (0,0.1015) (3.12,0.6750) +- (0,0.0969) (4.12,0.6351) +- (0,0.1035) (5.12,0.8469) +- (0,0.0732) (6.12,0.7881) +- (0,0.0833) (7.12,0.8428) +- (0,0.0676)};
      \addplot[black, densely dotted, line width=1.0pt, mark=none, forget plot] coordinates {(0.6,0.5816) (7.4,0.5816)};
      \addplot[black!45, dotted, line width=1.2pt, mark=none, forget plot] coordinates {(0.6,0.9663) (7.4,0.9663)};
  \nextgroupplot[
    title={\textbf{}\strut}, title style={font=\small},
    xlabel={reasoning effort}, xlabel style={font=\small},
    xmin=0.6, xmax=3.4, ymin=0, ymax=1.0,
    xtick={1,2,3},
    xticklabels={none,low,high}, typeset ticklabels with strut,
    tick label style={font=\footnotesize}, grid=major, grid style={gray!18},
    ylabel={\textbf{low disc.}\\accuracy}, ylabel style={font=\footnotesize, align=center},
  ]
      \addplot[color=colorDRAFT, mark=*, line width=1.1pt, mark options={fill=colorDRAFT, scale=0.9}] coordinates {(0.88,0.1822) (1.88,0.1315) (2.88,0.1887)};
      \addplot[color=colorFreeInc, mark=*, line width=1.1pt, mark options={fill=colorFreeInc, scale=0.9}, error bars/.cd, y dir=both, y explicit, error bar style={line width=0.6pt}] coordinates {(0.96,0.5084) +- (0,0.1008) (1.96,0.4665) +- (0,0.0967) (2.96,0.7649) +- (0,0.0521)};
      \addplot[color=colorREPLInc, mark=*, line width=1.1pt, mark options={fill=colorREPLInc, scale=0.9}, error bars/.cd, y dir=both, y explicit, error bar style={line width=0.6pt}] coordinates {(1.04,0.4507) +- (0,0.0905) (2.04,0.6479) +- (0,0.0937) (3.04,0.9050) +- (0,0.0351)};
      \addplot[color=colorTO, mark=*, line width=1.1pt, mark options={fill=colorTO, scale=0.9}] coordinates {(1.12,0.3137) (2.12,0.2863) (3.12,0.2675)};
      \addplot[black, densely dotted, line width=1.0pt, mark=none, forget plot] coordinates {(0.6,0.2753) (3.4,0.2753)};
      \addplot[black!45, dotted, line width=1.2pt, mark=none, forget plot] coordinates {(0.6,0.9663) (3.4,0.9663)};
  \nextgroupplot[
    title={\textbf{}\strut}, title style={font=\small},
    xlabel={records/call}, xlabel style={font=\small},
    xmin=0.6, xmax=5.4, ymin=0, ymax=1.0,
    xtick={1,2,3,4,5},
    xticklabels={5,50,100,150,all}, typeset ticklabels with strut,
    tick label style={font=\footnotesize}, grid=major, grid style={gray!18},
    legend style={font=\scriptsize, draw=none, fill=none, at={(0.5,0)}, anchor=north, yshift=-1.35cm, legend columns=-1, /tikz/every even column/.append style={column sep=0.25cm}},
    legend cell align=left,
  ]
      \addplot[color=colorDRAFT, mark=*, line width=1.1pt, mark options={fill=colorDRAFT, scale=0.9}, forget plot] coordinates {(0.88,0.1822) (1.88,0.1609)};
      \addplot[color=colorFreeInc, mark=*, line width=1.1pt, mark options={fill=colorFreeInc, scale=0.9}, forget plot, error bars/.cd, y dir=both, y explicit, error bar style={line width=0.6pt}] coordinates {(1.0,0.3122) +- (0,0.1013) (2.0,0.5084) +- (0,0.1008) (3.0,0.4481) +- (0,0.1026) (4.0,0.3719) +- (0,0.0993)};
      \addplot[color=colorREPLInc, mark=*, line width=1.1pt, mark options={fill=colorREPLInc, scale=0.9}, forget plot, error bars/.cd, y dir=both, y explicit, error bar style={line width=0.6pt}] coordinates {(1.12,0.3534) +- (0,0.1033) (2.12,0.3963) +- (0,0.0968) (3.12,0.3562) +- (0,0.1023) (4.12,0.4622) +- (0,0.1051) (5.12,0.4091) +- (0,0.0998)};
      \addplot[black, densely dotted, line width=1.0pt, mark=none, forget plot] coordinates {(0.6,0.2753) (5.4,0.2753)};
      \addplot[black!45, dotted, line width=1.2pt, mark=none, forget plot] coordinates {(0.6,0.9663) (5.4,0.9663)};
      \addlegendimage{color=colorDRAFT, mark=*, line width=1.1pt, mark options={fill=colorDRAFT}}
      \addlegendentry{DRAFT}
      \addlegendimage{color=colorFreeInc, mark=*, line width=1.1pt, mark options={fill=colorFreeInc}}
      \addlegendentry{Free}
      \addlegendimage{color=colorREPLInc, mark=*, line width=1.1pt, mark options={fill=colorREPLInc}}
      \addlegendentry{REPL}
      \addlegendimage{color=colorTO, mark=*, line width=1.1pt, mark options={fill=colorTO}}
      \addlegendentry{ToolObserver}
      \addlegendimage{black, densely dotted, line width=1.0pt, mark=none}
      \addlegendentry{zero-shot}
      \addlegendimage{black!45, dotted, line width=1.2pt, mark=none}
      \addlegendentry{Full disclosure}
  \nextgroupplot[
    title={\textbf{}\strut}, title style={font=\small},
    xlabel={tool-call budget}, xlabel style={font=\small},
    xmin=0.6, xmax=7.4, ymin=0, ymax=1.0,
    xtick={1,2,3,4,5,6,7},
    xticklabels={8,24,40,80,120,160,200}, typeset ticklabels with strut,
    tick label style={font=\footnotesize}, grid=major, grid style={gray!18},
    xticklabel style={font=\scriptsize},
  ]
      \addplot[color=colorDRAFT, mark=*, line width=1.1pt, mark options={fill=colorDRAFT, scale=0.9}] coordinates {(0.88,0.1905) (1.88,0.1523) (2.88,0.1609)};
      \addplot[color=colorFreeInc, mark=*, line width=1.1pt, mark options={fill=colorFreeInc, scale=0.9}, error bars/.cd, y dir=both, y explicit, error bar style={line width=0.6pt}] coordinates {(1.0,0.2726) +- (0,0.0976) (2.0,0.3555) +- (0,0.1009) (3.0,0.5084) +- (0,0.1008) (4.0,0.5181) +- (0,0.0992) (5.0,0.4914) +- (0,0.0960)};
      \addplot[color=colorREPLInc, mark=*, line width=1.1pt, mark options={fill=colorREPLInc, scale=0.9}, error bars/.cd, y dir=both, y explicit, error bar style={line width=0.6pt}] coordinates {(1.12,0.3604) +- (0,0.0986) (2.12,0.3933) +- (0,0.0960) (3.12,0.4507) +- (0,0.0905) (4.12,0.5719) +- (0,0.0895) (5.12,0.6127) +- (0,0.0979) (6.12,0.7470) +- (0,0.0789) (7.12,0.7333) +- (0,0.0848)};
      \addplot[black, densely dotted, line width=1.0pt, mark=none, forget plot] coordinates {(0.6,0.2753) (7.4,0.2753)};
      \addplot[black!45, dotted, line width=1.2pt, mark=none, forget plot] coordinates {(0.6,0.9663) (7.4,0.9663)};
\end{groupplot}
\end{tikzpicture}
\par
  \caption{\textbf{Exploration results} Each column sweeps one hyperparameter with the other two fixed. 
Each point is one exploration per tool set. Error bars are 95\% confidence intervals predicted from the variance in a subset of repeated experiments. DRAFT and ToolObserver variance is unmeasured, and we end some sweeps early as a cost-saving measure when performance appears unaffected. ToolObserver is plotted over reasoning only.}
  \label{fig:exploration-ablation-headline-sweeps}
\end{figure*}
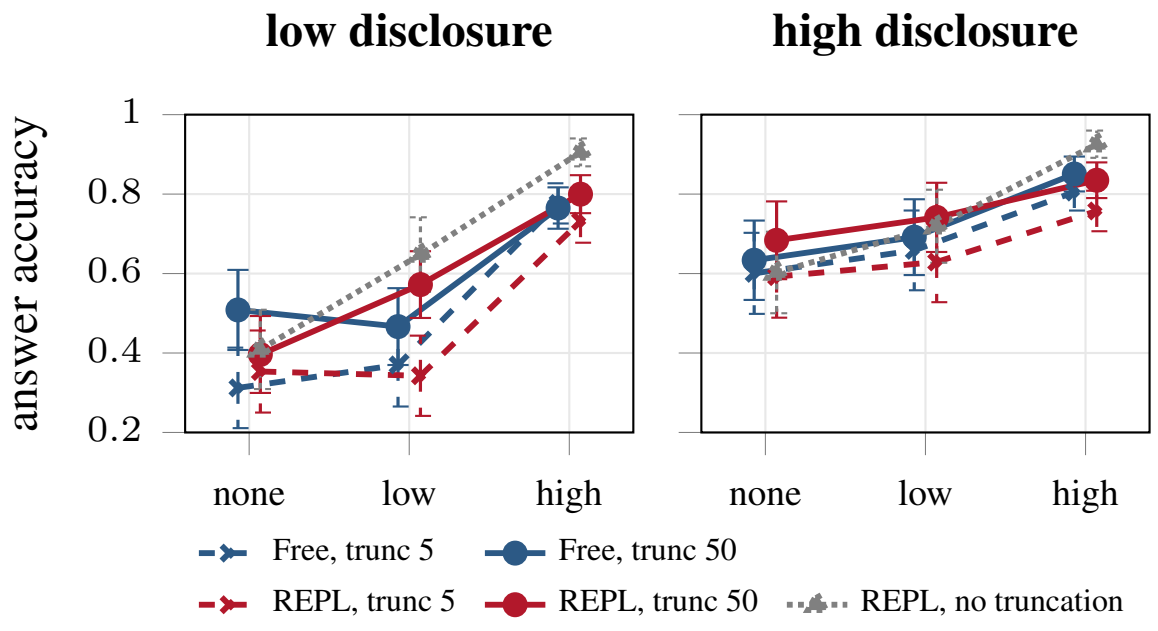
\begin{figure}[t]
  \centering
\definecolor{colorFreeInc}{HTML}{2C5985}
\definecolor{colorREPLInc}{HTML}{B2182B}
\begin{tikzpicture}
\begin{groupplot}[
    group style={group size=2 by 1, horizontal sep=0.45cm},
    scale only axis, width=0.385\columnwidth, height=0.273\columnwidth,
]
  \nextgroupplot[
    title={\textbf{low disclosure}\strut}, title style={font=\small},
    xmin=0.6, xmax=3.4, ymin=0.2, ymax=1.0, ytick={0.2,0.4,0.6,0.8,1.0},
    xtick={1,2,3}, xticklabels={none,low,high}, typeset ticklabels with strut,
    tick label style={font=\scriptsize}, grid=major, grid style={gray!18},
    tick align=outside, xtick pos=bottom, ytick pos=left,
    ylabel={answer accuracy}, ylabel style={font=\footnotesize},
  ]
      \addplot[color=colorFreeInc, dashed, mark=x, line width=1.1pt, mark options={draw=colorFreeInc, scale=1.0}, forget plot, error bars/.cd, y dir=both, y explicit, error bar style={line width=0.6pt}] coordinates {(0.930,0.3122) +- (0,0.1013) (1.930,0.3701) +- (0,0.1048) (2.930,0.7766) +- (0,0.0506)};
      \addplot[color=colorFreeInc, mark=*, line width=1.1pt, mark options={fill=colorFreeInc, scale=0.9}, forget plot, error bars/.cd, y dir=both, y explicit, error bar style={line width=0.6pt}] coordinates {(0.930,0.5084) +- (0,0.1008) (1.930,0.4665) +- (0,0.0967) (2.930,0.7649) +- (0,0.0521)};
      \addplot[color=colorREPLInc, dashed, mark=x, line width=1.1pt, mark options={draw=colorREPLInc, scale=1.0}, forget plot, error bars/.cd, y dir=both, y explicit, error bar style={line width=0.6pt}] coordinates {(1.070,0.3534) +- (0,0.1033) (2.070,0.3427) +- (0,0.1010) (3.070,0.7317) +- (0,0.0541)};
      \addplot[color=colorREPLInc, mark=*, line width=1.1pt, mark options={fill=colorREPLInc, scale=0.9}, forget plot, error bars/.cd, y dir=both, y explicit, error bar style={line width=0.6pt}] coordinates {(1.070,0.3963) +- (0,0.0968) (2.070,0.5722) +- (0,0.0840) (3.070,0.7998) +- (0,0.0478)};
      \addplot[color=gray, densely dotted, mark=triangle*, line width=1.1pt, mark options={fill=gray, scale=1.0}, forget plot, error bars/.cd, y dir=both, y explicit, error bar style={line width=0.6pt}] coordinates {(1.070,0.4091) +- (0,0.0998) (2.070,0.6479) +- (0,0.0937) (3.070,0.9050) +- (0,0.0351)};
  \nextgroupplot[
    title={\textbf{high disclosure}\strut}, title style={font=\small},
    xmin=0.6, xmax=3.4, ymin=0.2, ymax=1.0, ytick={0.2,0.4,0.6,0.8,1.0},
    xtick={1,2,3}, xticklabels={none,low,high}, typeset ticklabels with strut,
    tick label style={font=\scriptsize}, grid=major, grid style={gray!18},
    tick align=outside, xtick pos=bottom, ytick pos=left,
    yticklabels={},
    legend style={font=\tiny, draw=none, fill=none, at={(-0.03,0)}, anchor=north, yshift=-0.55cm, xshift=-0.15cm, legend columns=3, /tikz/every even column/.append style={column sep=0.1cm}},
    legend cell align=left,
    legend image code/.code={\draw[mark repeat=2, mark phase=2, #1] plot coordinates {(0cm,0cm) (0.2cm,0cm) (0.4cm,0cm)};},
  ]
      \addplot[color=colorFreeInc, dashed, mark=x, line width=1.1pt, mark options={draw=colorFreeInc, scale=1.0}, forget plot, error bars/.cd, y dir=both, y explicit, error bar style={line width=0.6pt}] coordinates {(0.930,0.6005) +- (0,0.1020) (1.930,0.6583) +- (0,0.1004) (2.930,0.8051) +- (0,0.0465)};
      \addplot[color=colorFreeInc, mark=*, line width=1.1pt, mark options={fill=colorFreeInc, scale=0.9}, forget plot, error bars/.cd, y dir=both, y explicit, error bar style={line width=0.6pt}] coordinates {(0.930,0.6335) +- (0,0.0999) (1.930,0.6916) +- (0,0.0954) (2.930,0.8506) +- (0,0.0439)};
      \addplot[color=colorREPLInc, dashed, mark=x, line width=1.1pt, mark options={draw=colorREPLInc, scale=1.0}, forget plot, error bars/.cd, y dir=both, y explicit, error bar style={line width=0.6pt}] coordinates {(1.070,0.5923) +- (0,0.1034) (2.070,0.6291) +- (0,0.1012) (3.070,0.7575) +- (0,0.0510)};
      \addplot[color=colorREPLInc, mark=*, line width=1.1pt, mark options={fill=colorREPLInc, scale=0.9}, forget plot, error bars/.cd, y dir=both, y explicit, error bar style={line width=0.6pt}] coordinates {(1.070,0.6837) +- (0,0.0979) (2.070,0.7414) +- (0,0.0871) (3.070,0.8349) +- (0,0.0449)};
      \addplot[color=gray, densely dotted, mark=triangle*, line width=1.1pt, mark options={fill=gray, scale=1.0}, forget plot, error bars/.cd, y dir=both, y explicit, error bar style={line width=0.6pt}] coordinates {(1.070,0.6027) +- (0,0.1026) (2.070,0.7191) +- (0,0.0919) (3.070,0.9256) +- (0,0.0343)};
      \addlegendimage{color=colorFreeInc, dashed, mark=x, line width=1.1pt, mark options={draw=colorFreeInc, scale=1.0}}
      \addlegendentry{Free, trunc 5}
      \addlegendimage{color=colorFreeInc, mark=*, line width=1.1pt, mark options={fill=colorFreeInc, scale=0.9}}
      \addlegendentry{Free, trunc 50}
      \addlegendimage{empty legend}
      \addlegendentry{}
      \addlegendimage{color=colorREPLInc, dashed, mark=x, line width=1.1pt, mark options={draw=colorREPLInc, scale=1.0}}
      \addlegendentry{REPL, trunc 5}
      \addlegendimage{color=colorREPLInc, mark=*, line width=1.1pt, mark options={fill=colorREPLInc, scale=0.9}}
      \addlegendentry{REPL, trunc 50}
      \addlegendimage{color=gray, densely dotted, mark=triangle*, line width=1.1pt, mark options={fill=gray, scale=1.0}}
      \addlegendentry{REPL, no truncation}
\end{groupplot}
\end{tikzpicture}
\par
  \caption{Answer accuracy across reasoning effort at record truncation of 5 (dashed) vs.\ 50 (solid). The gray dotted line represents REPL with no truncation.}
  \label{fig:ablation-truncation-reasoning}
\end{figure}
\subsection{Results}
We run all \explrtask agents with GPT-5.4 on each tool set, and then re-evaluate the downstream benchmark with a fixed seed in a zero-shot setup with GPT-5.6-luna, using the refined documentation.
In \Cref{fig:exploration-ablation-headline-sweeps} we sweep the three main hyperparameters: reasoning effort, truncation, and tool-call budget.
For one sweep, we fix the other two hyperparameters to values that have relatively low cost:
reasoning is set to None, truncation to 50 records, and tool-call budget to 40 (5 calls per tool for DRAFT).
We present answer accuracy, to capture refinements relevant both to parameter descriptions and the tool's data ownership.
All results are averaged over both datasets and all tool sets.

\paragraph{Variance}
Error bars in \Cref{fig:exploration-ablation-headline-sweeps} are 95\% confidence intervals around mean accuracy.
These are estimated from variance over five exploration runs for a subset of experiments in \Cref{app:exploration-variance}.
We do not estimate variance for DRAFT or ToolObserver, which varied little over hyperparameters, but were costly.

\paragraph{Overall}
DRAFT severely underperforms the other agents and the zero-shot baseline.
First, DRAFT accesses only one tool at a time (challenge I).
Second, it overparameterizes its tool-calls.
Following the original work, DRAFT writes a query with specific parameter values and extracts the call from it; in our datasets such calls return filtered responses with few records, and so little evidence about the constraints (challenge II).
Free and REPL agents, prompted to call tools loosely to learn how parameters work (among other goals), avoid this issue.
ToolObserver, which works differently and so is ablated only over reasoning, also misses the hidden constraints, staying at or below zero-shot.
\Cref{sec:app:tool_observer} describes ToolObserver and further experiments, including on its paper's benchmark.
Below, we focus on REPL and free agents.
REPL is strongest in most settings.
At high reasoning it reaches 92.6\% and 90.5\% accuracy at \textsc{high} and \textsc{low} disclosure,
and with a large tool-call budget and no reasoning it reaches 74.7\% at \textsc{low}, 47.2 points above zero-shot.
Part of this edge is more data: responses stay out of its context unless printed, so REPL is untruncated by default and sees far more records than the free agent.
At matched truncation the agents are closer (\Cref{fig:ablation-truncation-reasoning}), so the python environment helps by making many records cheap to hold and aggregate.
It also encourages counting across calls, a natural way to infer a hidden constraint.
The free agent, keeping every record in context, falls behind REPL at \textsc{low} with more reasoning or budget.

\paragraph{Reasoning}
Although zero-shot evaluation is largely unaffected by reasoning effort, \explrtask greatly benefits from it.
Indeed the REPL agent at high reasoning is our strongest system, nearly solving the benchmark with the default tool-call budget.
Free has a similarly large boost in performance, but at \textsc{low} disclosure clearly falls below REPL when reasoning is turned on.

We additionally benchmark a \textit{privileged} version of these agents, where the prompt explicitly tells the agent that each tool has explicit filters constraining the records it returns, which may be hidden in the documentation, and that the goal is to document them (App.~\Cref{fig:exploration-privileged-prompt}). 
This addresses challenge (III).
 The results of this experiment (presented in \Cref{app:sec:privileged_exploration}) show an increase in the performance of the model almost to the level of high reasoning.
This suggests that one of the main benefits of high reasoning is inferring what the refinement task actually calls for, more so than a stronger ability to translate the evidence into documentation.

\paragraph{Truncation}
Frontier models have a token context limit well beyond what we consume in our experiments, but the default truncation to 50 records helps control for experimental costs.
Two competing effects might impact performance under truncation: more data records (i.e. a higher truncation threshold) should intuitively expose more of each tool's partition, revealing more evidence; but, too many records could degrade reasoning capability as context gets flooded \cite{liu-etal-2024-lost,paulsen2025context}.
Agents seem largely unaffected by the truncation level: differences seem to be within noise according to our variance estimate.
The one exception is that at \textsc{low} disclosure, both agents seem to improve by increasing the truncation level from 5 to 50 (\Cref{fig:ablation-truncation-reasoning}). At high reasoning, truncation seems to have less effect, suggesting that with high reasoning agents can extrapolate successfully from little evidence. \textit{This unresponsiveness to truncation supports our initial hypothesis: models seem to leverage information for successful tool usage.}

\begin{figure*}[t]
  \centering
\definecolor{colorDRAFT}{HTML}{7E5AA2}
\definecolor{colorFreeInc}{HTML}{2C5985}
\definecolor{colorREPLInc}{HTML}{B2182B}
\definecolor{colorTO}{HTML}{D95F02}
\begin{tikzpicture}
\begin{groupplot}[
    tick align=outside, xtick pos=bottom, ytick pos=left,
    group style={group size=3 by 2, horizontal sep=1.0cm, vertical sep=0.45cm},
    width=0.3\textwidth, height=0.23\textwidth,
]
  \nextgroupplot[
    title={\textbf{Reasoning}\strut}, title style={font=\small},
    xmin=0.6, xmax=3.4, ymin=0, ymax=1.0,
    xtick={1,2,3},
    xticklabels={},
    tick label style={font=\footnotesize}, grid=major, grid style={gray!18},
    ylabel={\textbf{high disc.}\\score}, ylabel style={font=\footnotesize, align=center},
  ]
      \addplot[color=colorDRAFT, dashed, line width=1.0pt, mark=none, opacity=0.75, forget plot] coordinates {(1,0.3446) (2,0.1779) (3,0.3332)};
      \addplot[color=colorDRAFT, mark=*, line width=1.1pt, mark options={fill=colorDRAFT, scale=0.9}, forget plot] coordinates {(1,0.0000) (2,0.0000) (3,0.0000)};
      \addplot[color=colorFreeInc, dashed, line width=1.0pt, mark=none, opacity=0.75, forget plot] coordinates {(1,0.7264) (2,0.7370) (3,0.7082)};
      \addplot[color=colorFreeInc, mark=*, line width=1.1pt, mark options={fill=colorFreeInc, scale=0.9}, forget plot] coordinates {(1,0.0323) (2,0.1075) (3,0.3978)};
      \addplot[color=colorREPLInc, dashed, line width=1.0pt, mark=none, opacity=0.75, forget plot] coordinates {(1,0.8313) (2,0.8371) (3,0.8302)};
      \addplot[color=colorREPLInc, mark=*, line width=1.1pt, mark options={fill=colorREPLInc, scale=0.9}, forget plot] coordinates {(1,0.2903) (2,0.2796) (3,0.7849)};
      \addplot[color=colorTO, dashed, line width=1.0pt, mark=none, opacity=0.75, forget plot] coordinates {(1,0.3155) (2,0.3933) (3,0.3926)};
      \addplot[color=colorTO, mark=*, line width=1.1pt, mark options={fill=colorTO, scale=0.9}, forget plot] coordinates {(1,0.0330) (2,0.0330) (3,0.1828)};
  \nextgroupplot[
    title={\textbf{Truncation}\strut}, title style={font=\small},
    xmin=0.6, xmax=5.4, ymin=0, ymax=1.0,
    xtick={1,2,3,4,5},
    xticklabels={},
    tick label style={font=\footnotesize}, grid=major, grid style={gray!18},
  ]
      \addplot[color=colorDRAFT, dashed, line width=1.0pt, mark=none, opacity=0.75, forget plot] coordinates {(1,0.3446) (2,0.4864)};
      \addplot[color=colorDRAFT, mark=*, line width=1.1pt, mark options={fill=colorDRAFT, scale=0.9}, forget plot] coordinates {(1,0.0000) (2,0.0000)};
      \addplot[color=colorFreeInc, dashed, line width=1.0pt, mark=none, opacity=0.75, forget plot] coordinates {(1,0.5908) (2,0.7264) (3,0.7650) (4,0.6342)};
      \addplot[color=colorFreeInc, mark=*, line width=1.1pt, mark options={fill=colorFreeInc, scale=0.9}, forget plot] coordinates {(1,0.0968) (2,0.0323) (3,0.1075) (4,0.0753)};
      \addplot[color=colorREPLInc, dashed, line width=1.0pt, mark=none, opacity=0.75, forget plot] coordinates {(1,0.6759) (2,0.7705) (3,0.7880) (4,0.8014) (5,0.8405)};
      \addplot[color=colorREPLInc, mark=*, line width=1.1pt, mark options={fill=colorREPLInc, scale=0.9}, forget plot] coordinates {(1,0.0430) (2,0.1398) (3,0.1398) (4,0.0430) (5,0.1075)};
  \nextgroupplot[
    title={\textbf{Budget}\strut}, title style={font=\small},
    xmin=0.6, xmax=7.4, ymin=0, ymax=1.0,
    xtick={1,2,3,4,5,6,7},
    xticklabels={},
    tick label style={font=\footnotesize}, grid=major, grid style={gray!18},
    xticklabel style={font=\scriptsize},
  ]
      \addplot[color=colorDRAFT, dashed, line width=1.0pt, mark=none, opacity=0.75, forget plot] coordinates {(1,0.0312) (2,0.2881) (3,0.4864)};
      \addplot[color=colorDRAFT, mark=*, line width=1.1pt, mark options={fill=colorDRAFT, scale=0.9}, forget plot] coordinates {(1,0.0000) (2,0.0000) (3,0.0000)};
      \addplot[color=colorFreeInc, dashed, line width=1.0pt, mark=none, opacity=0.75, forget plot] coordinates {(1,0.5868) (2,0.7484) (3,0.7264) (4,0.7516) (5,0.7368)};
      \addplot[color=colorFreeInc, mark=*, line width=1.1pt, mark options={fill=colorFreeInc, scale=0.9}, forget plot] coordinates {(1,0.0108) (2,0.0538) (3,0.0323) (4,0.0860) (5,0.0645)};
      \addplot[color=colorREPLInc, dashed, line width=1.0pt, mark=none, opacity=0.75, forget plot] coordinates {(1,0.5297) (2,0.8325) (3,0.8313) (4,0.8424) (5,0.8433) (6,0.8439) (7,0.8443)};
      \addplot[color=colorREPLInc, mark=*, line width=1.1pt, mark options={fill=colorREPLInc, scale=0.9}, forget plot] coordinates {(1,0.1075) (2,0.1183) (3,0.2903) (4,0.1290) (5,0.5806) (6,0.4086) (7,0.7204)};
  \nextgroupplot[
    title={\textbf{}\strut}, title style={font=\small},
    xlabel={reasoning effort}, xlabel style={font=\small},
    xmin=0.6, xmax=3.4, ymin=0, ymax=1.0,
    xtick={1,2,3},
    xticklabels={none,low,high}, typeset ticklabels with strut,
    tick label style={font=\footnotesize}, grid=major, grid style={gray!18},
    ylabel={\textbf{low disc.}\\score}, ylabel style={font=\footnotesize, align=center},
  ]
      \addplot[color=colorDRAFT, dashed, line width=1.0pt, mark=none, opacity=0.75, forget plot] coordinates {(1,0.3619) (2,0.3030) (3,0.3886)};
      \addplot[color=colorDRAFT, mark=*, line width=1.1pt, mark options={fill=colorDRAFT, scale=0.9}, forget plot] coordinates {(1,0.0000) (2,0.0000) (3,0.0000)};
      \addplot[color=colorFreeInc, dashed, line width=1.0pt, mark=none, opacity=0.75, forget plot] coordinates {(1,0.7451) (2,0.7499) (3,0.7834)};
      \addplot[color=colorFreeInc, mark=*, line width=1.1pt, mark options={fill=colorFreeInc, scale=0.9}, forget plot] coordinates {(1,0.2205) (2,0.1496) (3,0.5433)};
      \addplot[color=colorREPLInc, dashed, line width=1.0pt, mark=none, opacity=0.75, forget plot] coordinates {(1,0.8559) (2,0.8485) (3,0.8539)};
      \addplot[color=colorREPLInc, mark=*, line width=1.1pt, mark options={fill=colorREPLInc, scale=0.9}, forget plot] coordinates {(1,0.2756) (2,0.4252) (3,0.8819)};
      \addplot[color=colorTO, dashed, line width=1.0pt, mark=none, opacity=0.75, forget plot] coordinates {(1,0.2785) (2,0.2268) (3,0.2277)};
      \addplot[color=colorTO, mark=*, line width=1.1pt, mark options={fill=colorTO, scale=0.9}, forget plot] coordinates {(1,0.0240) (2,0.0394) (3,0.0394)};
  \nextgroupplot[
    title={\textbf{}\strut}, title style={font=\small},
    xlabel={records/call}, xlabel style={font=\small},
    xmin=0.6, xmax=5.4, ymin=0, ymax=1.0,
    xtick={1,2,3,4,5},
    xticklabels={5,50,100,150,all}, typeset ticklabels with strut,
    tick label style={font=\footnotesize}, grid=major, grid style={gray!18},
    legend style={font=\scriptsize, draw=none, fill=none, at={(0.5,0)}, anchor=north, yshift=-1.35cm, legend columns=-1, /tikz/every even column/.append style={column sep=0.25cm}},
    legend cell align=left,
  ]
      \addplot[color=colorDRAFT, dashed, line width=1.0pt, mark=none, opacity=0.75, forget plot] coordinates {(1,0.3619) (2,0.3752)};
      \addplot[color=colorDRAFT, mark=*, line width=1.1pt, mark options={fill=colorDRAFT, scale=0.9}, forget plot] coordinates {(1,0.0000) (2,0.0000)};
      \addplot[color=colorFreeInc, dashed, line width=1.0pt, mark=none, opacity=0.75, forget plot] coordinates {(1,0.6152) (2,0.7451) (3,0.7798) (4,0.8122)};
      \addplot[color=colorFreeInc, mark=*, line width=1.1pt, mark options={fill=colorFreeInc, scale=0.9}, forget plot] coordinates {(1,0.0394) (2,0.2205) (3,0.1811) (4,0.0866)};
      \addplot[color=colorREPLInc, dashed, line width=1.0pt, mark=none, opacity=0.75, forget plot] coordinates {(1,0.6393) (2,0.7978) (3,0.8297) (4,0.8257) (5,0.8537)};
      \addplot[color=colorREPLInc, mark=*, line width=1.1pt, mark options={fill=colorREPLInc, scale=0.9}, forget plot] coordinates {(1,0.1102) (2,0.2047) (3,0.1811) (4,0.2835) (5,0.2283)};
      \addlegendimage{color=colorDRAFT, line width=1.6pt}
      \addlegendentry{DRAFT}
      \addlegendimage{color=colorFreeInc, line width=1.6pt}
      \addlegendentry{Free}
      \addlegendimage{color=colorREPLInc, line width=1.6pt}
      \addlegendentry{REPL}
      \addlegendimage{color=colorTO, line width=1.6pt}
      \addlegendentry{ToolObserver}
      \addlegendimage{empty legend}
      \addlegendentry{\textcolor{gray!45}{\textbar}}
      \addlegendimage{black, dashed, line width=1.0pt, mark=none}
      \addlegendentry{evidence}
      \addlegendimage{black, mark=*, line width=1.1pt, mark options={fill=black, scale=0.9}}
      \addlegendentry{documented}
  \nextgroupplot[
    title={\textbf{}\strut}, title style={font=\small},
    xlabel={tool-call budget}, xlabel style={font=\small},
    xmin=0.6, xmax=7.4, ymin=0, ymax=1.0,
    xtick={1,2,3,4,5,6,7},
    xticklabels={8,24,40,80,120,160,200}, typeset ticklabels with strut,
    tick label style={font=\footnotesize}, grid=major, grid style={gray!18},
    xticklabel style={font=\scriptsize},
  ]
      \addplot[color=colorDRAFT, dashed, line width=1.0pt, mark=none, opacity=0.75, forget plot] coordinates {(1,0.0164) (2,0.2820) (3,0.3752)};
      \addplot[color=colorDRAFT, mark=*, line width=1.1pt, mark options={fill=colorDRAFT, scale=0.9}, forget plot] coordinates {(1,0.0000) (2,0.0000) (3,0.0000)};
      \addplot[color=colorFreeInc, dashed, line width=1.0pt, mark=none, opacity=0.75, forget plot] coordinates {(1,0.5570) (2,0.7920) (3,0.7451) (4,0.7598) (5,0.7900)};
      \addplot[color=colorFreeInc, mark=*, line width=1.1pt, mark options={fill=colorFreeInc, scale=0.9}, forget plot] coordinates {(1,0.0000) (2,0.1181) (3,0.2205) (4,0.1732) (5,0.1417)};
      \addplot[color=colorREPLInc, dashed, line width=1.0pt, mark=none, opacity=0.75, forget plot] coordinates {(1,0.4133) (2,0.8564) (3,0.8559) (4,0.8552) (5,0.8602) (6,0.8611) (7,0.8643)};
      \addplot[color=colorREPLInc, mark=*, line width=1.1pt, mark options={fill=colorREPLInc, scale=0.9}, forget plot] coordinates {(1,0.0787) (2,0.1890) (3,0.2756) (4,0.4252) (5,0.4331) (6,0.5669) (7,0.5984)};
\end{groupplot}
\end{tikzpicture}
\par
  \caption{Dashed lines (evidence): the evidence score on the true hidden rule, given the records the agent observed. Solid lines (documented): share of the hidden rules the agent documented (LLM judge). The vertical distance between an agent's two lines is evidence we estimate it had, but did not write down.}
  \label{fig:exploration-documentation-gap}
\end{figure*}
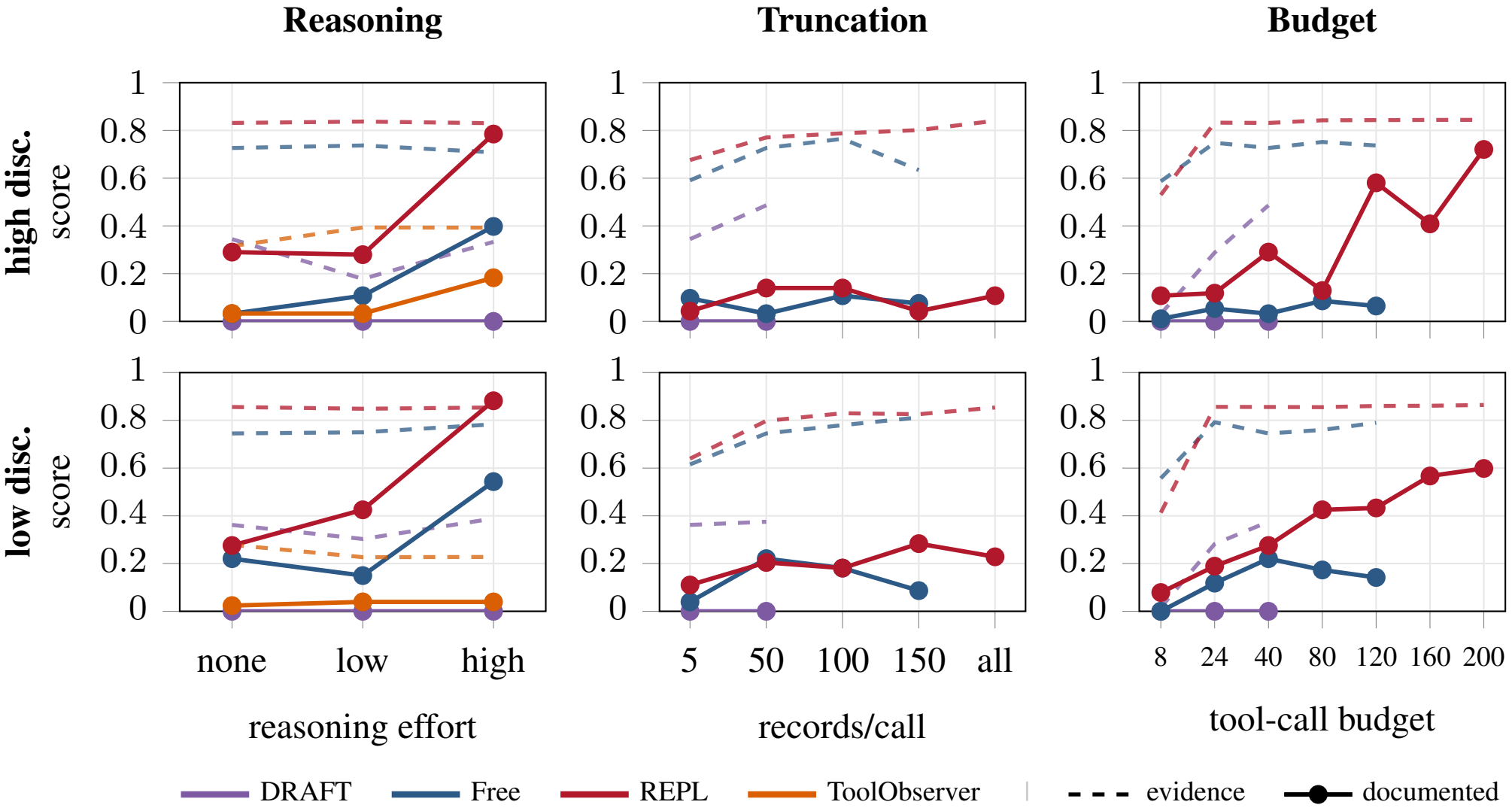
\paragraph{Tool-call budget}
The tool-call budget controls how many calls to the API an agent can make per experiment.
For our experimental APIs, any tool-call is essentially free, however this is not true of many deployed APIs.
Further, as we increase the number of tool calls, we also increase the LLM token cost.
Both of these motivate limiting the number of tool calls an agent can make.
We verbalize the tool-call budget and current usage in each turn of the prompt, which may incentivize LLMs to continue making tool-calls up to the budget, though they may also choose to end tool-calling early.

The tool-call budget typically has a positive impact on REPL, reaching 84.3\% accuracy at high, and 74.7\% accuracy at \textsc{low} disclosure. 
This is comparable to free agent performance when it is run with high reasoning. 
We discuss the \textit{effective} tool-calls that each agent uses under a given budget in \Cref{app:sec:tool-call-budget-use}.
We end the ablation early for both DRAFT and free agents based on that analysis, showing that free agents stop using the full tool budget after a budget of 24, and do not use any tool budget beyond 40. 
DRAFT also does not use its full budget, and we know from previous results that these knobs generally do not impact its performance.

\paragraph{Summary} Existing \explrtask systems help little in our setting:
DRAFT falls below the zero-shot baseline, and ToolObserver does no better.
When tool responses expose the underlying records, \textit{unstructured} agents improve documentation, and the REPL agent is the strongest, nearly solving the benchmark at high reasoning.
Reasoning matters most, followed by tool-call budget.
\textit{This partially supports our hypothesis.
Given evidence, LLMs can raise the documentation bound through exploration.}
However, the next section shows this is not tight with respect to the estimated evidence.

\section{Analysis}
\label{sec:analysis}

\paragraph{Do refinement agents collect enough evidence?}
Refinement requires three things of an agent for our datasets: (a) recognize that the documentation is missing hidden constraints, (b) gather enough evidence through tool calls to identify a constraint, and (c) document it.
Answer accuracy conflates all three.
We separate (b) from (c): for each hidden constraint, we ask whether the observed records sufficed to identify it, and whether the refined documentation states it.
This lets us attribute a missed constraint to exploration (the evidence was never gathered) or refinement (the evidence was never written).
The evidence measure takes (a) as given: it asks whether the evidence would suffice \textit{for an agent looking for hidden constraints}.

\paragraph{Quantifying evidence}
Every hidden constraint in our tools limits a categorical field to a subset of its values, e.g. a tool that only returns animals whose sex is \texttt{Female} or \texttt{Unknown}.
The records an agent observes are evidence about which constraints (if any) exist.
Any value a given tool returns must not be constrained, while a value that never appears is either constrained or missing by chance.
Missing a common value across many records is strong evidence of a constraint,
but missing a rare value across a few records is weak evidence.
We formalize this in Appendix~\Cref{app:ident} with a simple probabilistic model over all possible candidate value subsets,
and define the evidence score as the posterior probability of the true constraint given the records the agent saw.
A high score means the observed records were sufficient to identify the constraint.

\paragraph{Was it documented?}
We measure which constraints each agent documented.
An LLM judge reads each tool's refined description alongside its true constraints, and decides for each hidden constraint whether the refinement contains it (\Cref{app:doc-diff-judge}).

\paragraph{Results}
In \Cref{fig:exploration-documentation-gap} we present mean evidence scores as dashed lines, and mean percentage of revealed hidden constraints solid lines.
The REPL agent generally gathers sufficient evidence to score true constraints with roughly 85\% probability, on average, according to our model.
This score falls dramatically with less than 24 tool-calls or truncation less than 50.
However, REPL only documents this evidence when reasoning is set to high, where it tends to maximize the evidence potential.
The free agent pattern is similar, but evidence is lower due to truncation and less effective use of the tool-call budget.
Reasoning seems not to impact the evidence scores for any model, but it is required for models to actually use that evidence.

\paragraph{Discussion}
These results locate the bottleneck in refinement.
Under most settings, agents collect enough evidence to identify the hidden constraints, but fail to recognize that there is something to look for (a), or to write it down (c).
The refined bound is only tight with respect to our evidence estimate at high reasoning.
The privileged prompt points to (a) as the main obstacle:
simply telling the agent that tools may be constrained by field recovers much of the gain from high reasoning (\Cref{app:sec:privileged_exploration}).
It does not recover all of it, however, and the REPL agent with high reasoning still does better.
This remaining gap may come from more targeted hypothesis testing during exploration, or from a better ability to reason over large sets of accumulated records.
Separating these is left to future work.
In practice, this suggests a cheap alternative to high reasoning effort: telling an exploration agent what kind of undocumented behavior to expect.

\section{Conclusion}
This paper tests the hypothesis that LLM tool use is limited by documentation, not model capability.
Using simple data-retrieval tasks that each need one tool call, we find a more complicated picture:
\textit{The top models use given information to perform within range of the ceiling that information sets: from documentation, at most disclosure levels; from exploration, only at high reasoning.
Shortfalls mostly look like default behaviors, not missing capabilities: choosing specific-looking tools in selection, sending too many facts as arguments in calling (which breaks mutually exclusive parameters even when documented), and not looking for hidden constraints in exploration.
Deeper parameter constraints are the exception, costing accuracy even when documented.}
In practice, complete documentation, or an environment where LLMs can refine it, lets LLMs use most tools well.

\section*{Limitations}\label{sec:discussion}

\paragraph{Information without evidence.} Not all information is reasonably deduced from interaction. Consider some of the financial-based tools we include in our datasets. The main difference between different tools in our dataset is data ownership. Another common difference, which we don't model, is different variations of the same quantity. For instance, undocumented difference between nominal gdp and real gdp.

\paragraph{Threat Model (\textit{And why tools?})} The setting this work assumes: a presented \textit{set of tools is necessary to access critical data or values for a set of questions.} The underlying implementations and data are otherwise inaccessible. We find that this setting is currently common in practice. Nonetheless, we want to raise a few counterpoints to our setting. There are some good reasons to think that tools may become unnecessary. First, there is field's re-framing from tools to skills. However, while skills certainly help manage scope and context size, the underlying questions of ambiguity and hidden information remain unchanged for our purposes. Second, the case can be made that models have no need to use pre-made tools, instead, agents can write custom code \textit{pro re nata} and directly query databases themselves. We point to the tradeoffs: time, cost, and safety are all on the side of using tested tools. Over time, these tradeoffs may start to weight towards ad hoc generation for almost all use cases; for the time present, we study limitations on tool use and selection.

\paragraph{Limitations (\textit{And why the simplifications}?)} We simplify the tasks and environment in our work. Our datasets are constructed synthetically and focus on single-step function calls. By distilling the tool-calling problem to a single-step environment, we can compute a heuristic ceiling, optimal among rules that count matching documented constraints (\Cref{app:sec:proof}); a model that uses the documented values or learns the task distribution could, in principle, exceed it. We also highlight systematic patterns in model behavior, offering a crisp (and hopefully useful) lens to the community.

\bibliography{custom}

\clearpage
\appendix

\etocsetnexttocdepth{subsection} %
\etocsetlocaltop.toc{part}    %
\etocsetstyle{section}
  {}
  {\noindent}{Appendix~\etocnumber\quad\etocname\dotfill\etocpage\par\vspace{0.3em}}
  {}
\localtableofcontents

\section{Language Model Use}\label{app:sec:bookkeeping}
We use language models to implement our experiments, process results, and generate PGF figures. We take full responsibility for our codebase and results. All writing in the main body of the paper is done by the authors. \texttt{claude-opus-5.5} helped develop sections of the appendix and edit the main body of the text for brevity.

We use \texttt{claude-opus-5.5} for most day-to-day experiment orchestration and figure generation.
Two parts of the paper heavily leverage models; we don't take credit for the ideas (but retain responsibility.) 
(1) We used \texttt{gpt-6-astra} to formulate a proof (informal and lean).
(2) \texttt{claude-opus-5.5} designed and implemented the (relatively involved) statistical tests used in \Cref{sec:exp:1b}.

\section{Reproducibility}\label{app:sec:reproducibility}

We will release our codebase and database upon peer-reviewed publication. While we expect our codebase to be fully reproducible from our paper alone, the work involves a large number of design decisions and implementation details that we cannot all surface here. We expect a different implementation to expose different considerations, but yield a similar set of results. 

\noindent\paragraph{Compute}\label{app:sec:token-use}

We make tradeoffs between resources (cost) and experiment validity, largely,  opting to use relatively large number of instances and samples. However,  each experiment can be reproduced with a reduced budget. For all our results we report the standard error where feasible.

\newcommand{\tokenUseInputMillions}{901}
\newcommand{\tokenUseOutputMillions}{106}
\newcommand{\tokenUseExpTwoShare}{59.2}
\newcommand{\tokenUseGenerationShare}{3.4}
\newcommand{\tokenUseExplorationLowAgent}{REPL-Fin}
\newcommand{\tokenUseExplorationLowInput}{48}
\newcommand{\tokenUseExplorationHighAgent}{ToolObserver}
\newcommand{\tokenUseExplorationHighInput}{770}
\newcommand{\tokenUseLeftOutRuns}{2}

\Cref{app:tab:token-use} shows the count of LLM tokens used in Experiments 1a, 1b and 2: \tokenUseInputMillions{}M input and \tokenUseOutputMillions{}M output tokens, \tokenUseExpTwoShare{}\% of them in Experiment 2 and \tokenUseGenerationShare{}\% in dataset generation.  (Note that: With respect to the table, the counts from cached calls are not included and the output tokens include reasoning tokens.) A significant portion of our compute is dedicated to ablations and auxiliary experiments presented here in the appendix.

\begin{table*}[t]
  
\centering
\footnotesize
\setlength{\tabcolsep}{3pt}
\begin{tabular}{@{}llllrrrrr@{}}
\toprule
 &  &  &  &  & \multicolumn{2}{c}{Per unit (K)} & \multicolumn{2}{c}{Total (M)} \\
\cmidrule(lr){6-7}\cmidrule(lr){8-9}
Sec. & Stage & Group & Unit & Units & Input & Output & Input & Output \\
\midrule
\S\labelcref{sec:exp:1a} & Generation & Tool sets & tool set & 800 & 14.55 {\scriptsize $\pm$ 0.11} & 1.52 {\scriptsize $\pm$ 0.01} & 11.64 & 1.21 \\
 &  & Tool sets (registered rates) & tool set & 2{,}000 & 9.04 {\scriptsize $\pm$ 0.05} & 0.98 {\scriptsize $\pm$ 0.01} & 18.09 & 1.96 \\
 & Evaluation & Zero-shot (Low, High) & question & 24{,}000 & 1.87 {\scriptsize $\pm$ 0.00} & 0.45 {\scriptsize $\pm$ 0.01} & 44.86 & 10.73 \\
 &  & Zero-shot (Full) & question & 12{,}000 & 4.38 {\scriptsize $\pm$ 0.01} & 0.21 {\scriptsize $\pm$ 0.00} & 52.58 & 2.47 \\
 &  & Reasoning effort & question & 40{,}000 & 1.91 {\scriptsize $\pm$ 0.00} & 0.51 {\scriptsize $\pm$ 0.01} & 76.43 & 20.38 \\
 &  & Few-shot & question & 40{,}000 & 2.18 {\scriptsize $\pm$ 0.00} & 0.22 {\scriptsize $\pm$ 0.00} & 87.35 & 8.91 \\
 &  & Zero-shot (registered rates) & question & 30{,}000 & 1.92 {\scriptsize $\pm$ 0.00} & 0.43 {\scriptsize $\pm$ 0.00} & 57.64 & 12.94 \\
\multicolumn{7}{@{}l}{Exp.~1a total} & 348.59 & 58.59 \\
\midrule
\S\labelcref{sec:exp:1b} & Generation & Tool sets & tool set & 37/66 & 1.22 {\scriptsize $\pm$ 0.06} & 0.41 {\scriptsize $\pm$ 0.02} & 0.05 & 0.02 \\
 & Evaluation & Zero-shot & call & 7{,}125 & 0.41 {\scriptsize $\pm$ 0.00} & 0.03 {\scriptsize $\pm$ 0.00} & 2.94 & 0.19 \\
\multicolumn{7}{@{}l}{Exp.~1b total} & 2.98 & 0.20 \\
\midrule
\S\labelcref{sec:exp:2} & Generation & Tool sets & tool set & 8 & 93.75 {\scriptsize $\pm$ 4.06} & 39.04 {\scriptsize $\pm$ 1.64} & 0.75 & 0.31 \\
 & Exploration & DRAFT & run & 62/96 & 169.69 {\scriptsize $\pm$ 9.78} & 82.09 {\scriptsize $\pm$ 8.54} & 10.52 & 5.09 \\
 &  & Free-Inc & run & 266/308 & 478.49 {\scriptsize $\pm$ 58.13} & 9.84 {\scriptsize $\pm$ 0.93} & 127.28 & 2.62 \\
 &  & Free-Fin & run & 189/241 & 447.61 {\scriptsize $\pm$ 46.21} & 11.38 {\scriptsize $\pm$ 1.24} & 84.60 & 2.15 \\
 &  & REPL-Inc & run & 352 & 89.83 {\scriptsize $\pm$ 6.57} & 10.46 {\scriptsize $\pm$ 0.96} & 31.62 & 3.68 \\
 &  & REPL-Fin & run & 287/289 & 48.11 {\scriptsize $\pm$ 4.69} & 10.09 {\scriptsize $\pm$ 1.04} & 13.81 & 2.90 \\
 &  & ToolObserver & run & 64 & 769.50 {\scriptsize $\pm$ 61.82} & 52.17 {\scriptsize $\pm$ 2.84} & 49.25 & 3.34 \\
 & Evaluation & \texttt{gpt-5.6-luna} & run & 867/1{,}380 & 179.83 {\scriptsize $\pm$ 1.37} & 26.21 {\scriptsize $\pm$ 0.30} & 155.91 & 22.72 \\
 &  & \texttt{gpt-5.4} & run & 418/424 & 180.84 {\scriptsize $\pm$ 1.58} & 10.31 {\scriptsize $\pm$ 0.05} & 75.59 & 4.31 \\
\multicolumn{7}{@{}l}{Exp.~2 total} & 549.33 & 47.12 \\
\midrule
\multicolumn{7}{@{}l}{All experiments} & 900.90 & 105.92 \\
\bottomrule
\end{tabular}

  \caption{Language-model tokens per experiment, stage and group. A unit is a generated tool set, an evaluated question (in Exp.~1b, a call: one question under one documentation arm in one replicate), or a run (one exploration of a tool set at one disclosure level, or one evaluation of a tool set's documentation on its test questions). Per unit is the mean over the units with a token record ($r/n$: $r$ of the $n$ units), $\pm$ its standard error; the totals sum the same units.}
  \label{app:tab:token-use}
\end{table*}

\section{Experimental Design}\label{app:sec:dataset}
\begin{table*}[ht!]
  
\centering
\footnotesize
\setlength{\tabcolsep}{3pt}
\begin{tabular}{@{}llrrrrrrrr@{}}
\toprule
Sec. & Domain & \shortstack[r]{Tool \\ sets} & \shortstack[r]{Seeds \\ per cell} & \shortstack[r]{Unique \\ partitionings} & \shortstack[r]{Tools \\ per set} & \shortstack[r]{Questions \\ per set} & Operations & \shortstack[r]{Disclosure \\ levels} & \shortstack[r]{Total \\ questions} \\
\midrule
\S\labelcref{sec:exp:1a} & Zoo & 400 & 100 & 9 & 8 & 1 & 4 & 2 & 400 \\
 & FRED & 400 & 100 & 20 & 8 & 1 & 4 & 2 & 400 \\
\midrule
\S\labelcref{sec:exp:1b} & Zoo & 32 & 1 & -- & 1 & 1--20 & -- & 5 & 61 \\
 & FRED & 34 & 1 & -- & 1 & 1--12 & -- & 5 & 85 \\
\midrule
\S\labelcref{sec:exp:2} & Zoo & 4 & 1 & 1 & 8 & 100--103 & 4 & 2 & 403 \\
 & FRED & 4 & 1 & 1 & 8 & 100--103 & 4 & 2 & 404 \\
\bottomrule
\end{tabular}

  \caption{Dataset statistics per experiment. All question counts are the test questions each experiment scores; Exp.~1a's few-shot examples are separate training questions, one per tool.}
  \label{tab:dataset-numbers}
\end{table*}

\subsection{More on Construction}

The construction process involves a number of ordered steps. \Cref{fig:tool-walkthrough} shows tools at different disclosure levels. At Full disclosure, the text is algorithmically templated. When shown under the other disclosure levels, the documentation is generated from a subset of revealed information.   

\begin{figure}[ht!]
  
\colorlet{exc-sex}{app-cyan!40}
\colorlet{exc-status}{app-plum!55}
\colorlet{exc-origin-type}{app-orange!40}
\providecommand{\excw}[2]{{\setlength{\fboxsep}{0pt}\colorbox{#1}{\rule[-0.22em]{0pt}{\dimexpr0.78em+0.22em\relax}\smash{#2}}}}
\providecommand{\excsp}[1]{\discretionary{}{}{\hbox{{\setlength{\fboxsep}{0pt}\colorbox{#1}{\rule[-0.22em]{0pt}{\dimexpr0.78em+0.22em\relax}\smash{\ }}}}}}
\providecommand{\excline}[2]{\par{\scriptsize\ttfamily\leftskip=#1\dimexpr0.5em\relax\hangindent=1.5em\hangafter=1\noindent #2\par}}

\centering
{\scriptsize\exhyphenpenalty=0
\begin{tabular}{@{}>{\raggedright\arraybackslash}p{\linewidth}@{}}
\toprule
\begin{minipage}[t]{\linewidth}\raggedright \rightskip=0pt plus 6em\relax \textbf{Query.} I'm reviewing \excw{exc-sex}{male} animal records that may require screening or movement clearance, specifically across the \excw{exc-status}{healthy,}\excsp{exc-status}\excw{exc-status}{pregnant,}\excsp{exc-status}\excw{exc-status}{and}\excsp{exc-status}\excw{exc-status}{under}\excsp{exc-status}\excw{exc-status}{observation} cohorts. For individuals that were \excw{exc-origin-type}{confiscated,}\excsp{exc-origin-type}\excw{exc-origin-type}{transferred,}\excsp{exc-origin-type}\excw{exc-origin-type}{or}\excsp{exc-origin-type}\excw{exc-origin-type}{wild}\excsp{exc-origin-type}\excw{exc-origin-type}{rescued} and weigh at least 2200.0 kilograms, how many are currently in scope?\par\kern2pt\end{minipage} \\
\midrule
\begin{minipage}[t]{\linewidth}\raggedright \rightskip=0pt plus 6em\relax {\bfseries Low\par}\excline{0}{count\_\allowbreak{}male\_\allowbreak{}animals(\allowbreak{}weight\_\allowbreak{}floor\_\allowbreak{}kg, \ldots)}\excline{2}{"Count animals limited to \excw{exc-sex}{males}. Returns: Animal object"}\kern2pt\end{minipage} \\
\midrule
\begin{minipage}[t]{\linewidth}\raggedright \rightskip=0pt plus 6em\relax {\bfseries High\par}\excline{0}{count\_\allowbreak{}male\_\allowbreak{}rescued\_\allowbreak{}confiscated\_\allowbreak{}animals(\allowbreak{}weight\_\allowbreak{}floor\_\allowbreak{}kg, \ldots)}\excline{2}{"Count \excw{exc-sex}{male}\excsp{exc-sex}\excw{exc-sex}{animals} originating from \excw{exc-origin-type}{confiscation,}\excsp{exc-origin-type}\excw{exc-origin-type}{transfer,}\excsp{exc-origin-type}\excw{exc-origin-type}{or}\excsp{exc-origin-type}\excw{exc-origin-type}{wild}\excsp{exc-origin-type}\excw{exc-origin-type}{rescue}. Returns: Animal object"}\kern2pt\end{minipage} \\
\bottomrule
\end{tabular}\par}

  \caption{Example question from the Zoo dataset and its gold tool at \textsc{Low} and \textsc{High} disclosure, highlighted as in \Cref{fig:example-card-fred}; \textsc{Low} states one of the three constraints and \textsc{High} two.}
  \label{fig:example-card-zoo}
\end{figure}

\begin{figure*}[ht!]
  
\colorlet{twk-sex}{app-cyan!40}
\colorlet{twk-status}{app-plum!55}
\colorlet{twk-origin-type}{app-orange!40}
\providecommand{\twkw}[2]{{\setlength{\fboxsep}{0pt}\colorbox{#1}{\rule[-0.24em]{0pt}{\dimexpr0.82em+0.24em\relax}\smash{#2}}}}
\providecommand{\twksp}[1]{\discretionary{}{}{\hbox{{\setlength{\fboxsep}{0pt}\colorbox{#1}{\rule[-0.24em]{0pt}{\dimexpr0.82em+0.24em\relax}\smash{\ }}}}}}
\providecommand{\twkfact}[1]{\par{\footnotesize\ttfamily\hangindent=0.9em\hangafter=1\noindent\makebox[0.9em][l]{\normalfont\textbullet}#1\par}}
\providecommand{\twkhidden}[2]{{\setlength{\fboxsep}{1pt}\setlength{\fboxrule}{0.6pt}\fcolorbox{#1}{white}{\footnotesize\ttfamily #2}}}
\providecommand{\twkhiddenlabel}{{\footnotesize\color{black!55}Hidden:}\rule[-0.45em]{0pt}{0.45em}}
\providecommand{\twkname}[1]{{\footnotesize\ttfamily #1}}
\providecommand{\twkoracle}[1]{{\footnotesize #1}}

\centering
\begin{tabular}{@{}>{\small\raggedright\arraybackslash}p{0.8em}*{3}{>{\small\raggedright\arraybackslash}p{\dimexpr(\linewidth-0.8em-6\tabcolsep)/3\relax}}@{}}
\toprule
 & \textbf{Full}\newline{\scriptsize all constraints} & \textbf{High}\newline{\scriptsize $p = 0.55$} & \textbf{Low}\newline{\scriptsize $p = 0.25$} \\
\midrule
\textbf{1} & \twkoracle{count Animal records where}\twkfact{\twkw{twk-sex}{sex=Male}}\twkfact{\twkw{twk-status}{status}\twksp{twk-status}\twkw{twk-status}{in}\twksp{twk-status}\twkw{twk-status}{[\textquotesingle{}Healthy\textquotesingle{},}\twksp{twk-status}\twkw{twk-status}{\textquotesingle{}Pregnant\textquotesingle{},}\twksp{twk-status}\twkw{twk-status}{\textquotesingle{}Quarantine\textquotesingle{},}\twksp{twk-status}\twkw{twk-status}{\textquotesingle{}Under}\twksp{twk-status}\twkw{twk-status}{Observation\textquotesingle{}]}}\twkfact{\twkw{twk-origin-type}{origin\_type}\twksp{twk-origin-type}\twkw{twk-origin-type}{in}\twksp{twk-origin-type}\twkw{twk-origin-type}{[\textquotesingle{}Confiscated\textquotesingle{},}\twksp{twk-origin-type}\twkw{twk-origin-type}{\textquotesingle{}Wild}\twksp{twk-origin-type}\twkw{twk-origin-type}{Rescued\textquotesingle{}]}} & \twkname{count\_\allowbreak{}male\_\allowbreak{}animals\_\allowbreak{}by\_\allowbreak{}status\_\allowbreak{}and\_\allowbreak{}origin}\newline{}Count \twkw{twk-sex}{male} animals with \twkw{twk-status}{status}\twksp{twk-status}\twkw{twk-status}{Healthy,}\twksp{twk-status}\twkw{twk-status}{Pregnant,}\twksp{twk-status}\twkw{twk-status}{Quarantine,}\twksp{twk-status}\twkw{twk-status}{or}\twksp{twk-status}\twkw{twk-status}{Under}\twksp{twk-status}\twkw{twk-status}{Observation} that have \twkw{twk-origin-type}{origin}\twksp{twk-origin-type}\twkw{twk-origin-type}{type}\twksp{twk-origin-type}\twkw{twk-origin-type}{Confiscated}\twksp{twk-origin-type}\twkw{twk-origin-type}{or}\twksp{twk-origin-type}\twkw{twk-origin-type}{Wild}\twksp{twk-origin-type}\twkw{twk-origin-type}{Rescued}. & \twkname{count\_\allowbreak{}animals\_\allowbreak{}by\_\allowbreak{}care\_\allowbreak{}status}\newline{}Count animals limited to those with \twkw{twk-status}{statuses}\twksp{twk-status}\twkw{twk-status}{Healthy,}\twksp{twk-status}\twkw{twk-status}{Pregnant,}\twksp{twk-status}\twkw{twk-status}{Quarantine,}\twksp{twk-status}\twkw{twk-status}{and}\twksp{twk-status}\twkw{twk-status}{Under}\twksp{twk-status}\twkw{twk-status}{Observation}.\par\twkhiddenlabel{} \twkhidden{app-cyan}{sex} \twkhidden{app-orange}{origin\_type} \\
\addlinespace
\textbf{2} & \twkoracle{count Animal records where}\twkfact{\twkw{twk-sex}{sex=Male}}\twkfact{\twkw{twk-status}{status}\twksp{twk-status}\twkw{twk-status}{in}\twksp{twk-status}\twkw{twk-status}{[\textquotesingle{}Healthy\textquotesingle{},}\twksp{twk-status}\twkw{twk-status}{\textquotesingle{}Pregnant\textquotesingle{},}\twksp{twk-status}\twkw{twk-status}{\textquotesingle{}Quarantine\textquotesingle{},}\twksp{twk-status}\twkw{twk-status}{\textquotesingle{}Under}\twksp{twk-status}\twkw{twk-status}{Observation\textquotesingle{}]}}\twkfact{\twkw{twk-origin-type}{origin\_type}\twksp{twk-origin-type}\twkw{twk-origin-type}{in}\twksp{twk-origin-type}\twkw{twk-origin-type}{[\textquotesingle{}Breeding}\twksp{twk-origin-type}\twkw{twk-origin-type}{Program\textquotesingle{},}\twksp{twk-origin-type}\twkw{twk-origin-type}{\textquotesingle{}Captive}\twksp{twk-origin-type}\twkw{twk-origin-type}{Born\textquotesingle{},}\twksp{twk-origin-type}\twkw{twk-origin-type}{\textquotesingle{}On}\twksp{twk-origin-type}\twkw{twk-origin-type}{Loan\textquotesingle{},}\twksp{twk-origin-type}\twkw{twk-origin-type}{\textquotesingle{}Transferred\textquotesingle{}]}} & \twkname{count\_\allowbreak{}male\_\allowbreak{}animals\_\allowbreak{}by\_\allowbreak{}allowed\_\allowbreak{}status}\newline{}Count \twkw{twk-sex}{male} animals limited to those with \twkw{twk-status}{status}\twksp{twk-status}\twkw{twk-status}{Healthy,}\twksp{twk-status}\twkw{twk-status}{Pregnant,}\twksp{twk-status}\twkw{twk-status}{Quarantine,}\twksp{twk-status}\twkw{twk-status}{or}\twksp{twk-status}\twkw{twk-status}{Under}\twksp{twk-status}\twkw{twk-status}{Observation}.\par\twkhiddenlabel{} \twkhidden{app-orange}{origin\_type} & \twkname{count\_\allowbreak{}all\_\allowbreak{}animals}\newline{}Count animal records.\par\twkhiddenlabel{} \twkhidden{app-cyan}{sex} \twkhidden{app-plum}{status} \twkhidden{app-orange}{origin\_type} \\
\addlinespace
\textbf{3} & \twkoracle{count Animal records where}\twkfact{\twkw{twk-sex}{sex=Female}}\twkfact{\twkw{twk-status}{status}\twksp{twk-status}\twkw{twk-status}{in}\twksp{twk-status}\twkw{twk-status}{[\textquotesingle{}Healthy\textquotesingle{},}\twksp{twk-status}\twkw{twk-status}{\textquotesingle{}Pregnant\textquotesingle{},}\twksp{twk-status}\twkw{twk-status}{\textquotesingle{}Under}\twksp{twk-status}\twkw{twk-status}{Observation\textquotesingle{}]}}\twkfact{\twkw{twk-origin-type}{origin\_type}\twksp{twk-origin-type}\twkw{twk-origin-type}{in}\twksp{twk-origin-type}\twkw{twk-origin-type}{[\textquotesingle{}Confiscated\textquotesingle{},}\twksp{twk-origin-type}\twkw{twk-origin-type}{\textquotesingle{}On}\twksp{twk-origin-type}\twkw{twk-origin-type}{Loan\textquotesingle{},}\twksp{twk-origin-type}\twkw{twk-origin-type}{\textquotesingle{}Transferred\textquotesingle{},}\twksp{twk-origin-type}\twkw{twk-origin-type}{\textquotesingle{}Wild}\twksp{twk-origin-type}\twkw{twk-origin-type}{Rescued\textquotesingle{}]}} & \twkname{count\_\allowbreak{}female\_\allowbreak{}animals\_\allowbreak{}by\_\allowbreak{}health\_\allowbreak{}status}\newline{}Count \twkw{twk-sex}{female} animals limited to those with \twkw{twk-status}{status}\twksp{twk-status}\twkw{twk-status}{Healthy,}\twksp{twk-status}\twkw{twk-status}{Pregnant,}\twksp{twk-status}\twkw{twk-status}{or}\twksp{twk-status}\twkw{twk-status}{Under}\twksp{twk-status}\twkw{twk-status}{Observation}.\par\twkhiddenlabel{} \twkhidden{app-orange}{origin\_type} & \twkname{count\_\allowbreak{}female\_\allowbreak{}animals\_\allowbreak{}by\_\allowbreak{}health\_\allowbreak{}status}\newline{}Count \twkw{twk-sex}{female} animals limited to those with \twkw{twk-status}{status}\twksp{twk-status}\twkw{twk-status}{Healthy,}\twksp{twk-status}\twkw{twk-status}{Pregnant,}\twksp{twk-status}\twkw{twk-status}{or}\twksp{twk-status}\twkw{twk-status}{Under}\twksp{twk-status}\twkw{twk-status}{Observation}.\par\twkhiddenlabel{} \twkhidden{app-orange}{origin\_type} \\
\addlinespace
\textbf{4} & \twkoracle{count Animal records where}\twkfact{\twkw{twk-sex}{sex=Female}}\twkfact{\twkw{twk-status}{status}\twksp{twk-status}\twkw{twk-status}{in}\twksp{twk-status}\twkw{twk-status}{[\textquotesingle{}Healthy\textquotesingle{},}\twksp{twk-status}\twkw{twk-status}{\textquotesingle{}Pregnant\textquotesingle{},}\twksp{twk-status}\twkw{twk-status}{\textquotesingle{}Under}\twksp{twk-status}\twkw{twk-status}{Observation\textquotesingle{}]}}\twkfact{\twkw{twk-origin-type}{origin\_type}\twksp{twk-origin-type}\twkw{twk-origin-type}{in}\twksp{twk-origin-type}\twkw{twk-origin-type}{[\textquotesingle{}Breeding}\twksp{twk-origin-type}\twkw{twk-origin-type}{Program\textquotesingle{},}\twksp{twk-origin-type}\twkw{twk-origin-type}{\textquotesingle{}Captive}\twksp{twk-origin-type}\twkw{twk-origin-type}{Born\textquotesingle{}]}} & \twkname{count\_\allowbreak{}healthy\_\allowbreak{}pregnant\_\allowbreak{}observed\_\allowbreak{}captive\_\allowbreak{}animals}\newline{}Count animals limited to those with \twkw{twk-status}{statuses}\twksp{twk-status}\twkw{twk-status}{Healthy,}\twksp{twk-status}\twkw{twk-status}{Pregnant,}\twksp{twk-status}\twkw{twk-status}{or}\twksp{twk-status}\twkw{twk-status}{Under}\twksp{twk-status}\twkw{twk-status}{Observation} and with \twkw{twk-origin-type}{origin}\twksp{twk-origin-type}\twkw{twk-origin-type}{types}\twksp{twk-origin-type}\twkw{twk-origin-type}{Breeding}\twksp{twk-origin-type}\twkw{twk-origin-type}{Program}\twksp{twk-origin-type}\twkw{twk-origin-type}{or}\twksp{twk-origin-type}\twkw{twk-origin-type}{Captive}\twksp{twk-origin-type}\twkw{twk-origin-type}{Born}.\par\twkhiddenlabel{} \twkhidden{app-cyan}{sex} & \twkname{count\_\allowbreak{}captive\_\allowbreak{}origin\_\allowbreak{}animals}\newline{}Count animals whose \twkw{twk-origin-type}{origin}\twksp{twk-origin-type}\twkw{twk-origin-type}{type}\twksp{twk-origin-type}\twkw{twk-origin-type}{is}\twksp{twk-origin-type}\twkw{twk-origin-type}{Breeding}\twksp{twk-origin-type}\twkw{twk-origin-type}{Program}\twksp{twk-origin-type}\twkw{twk-origin-type}{or}\twksp{twk-origin-type}\twkw{twk-origin-type}{Captive}\twksp{twk-origin-type}\twkw{twk-origin-type}{Born}.\par\twkhiddenlabel{} \twkhidden{app-cyan}{sex} \twkhidden{app-plum}{status} \\
\bottomrule
\end{tabular}\par

  \caption{Four examples of tools, across disclosure levels (Full/High/Low.) Every description ends with ``Returns: Animal object'', omitted here.}
  \label{fig:tool-walkthrough}
\end{figure*}

\subsubsection{Databases}
The subsequent steps (and our overall framework) assume an underlying dataset. Most of our experiments use the same two. Zoo is fully synthetic. A language model (gpt-5.3-codex) generated the schema and the records (\Cref{fig:example-card-zoo}). FRED is downloaded from the financial resource (Federal Reserve Economic Data, {\small{\url{https://fred.stlouisfed.org/}}}, \Cref{fig:example-card-fred}). We do not change the FRED observations; instead, we replace each series' observations with summary fields (count, minimum, maximum, mean, standard deviation, range, latest value, percent change) and derived categories (e.g., unit type, frequency bucket, volatility, region). We also add one synthetic field, the reporting agency, assigned from a hash of the series id rather than taken from FRED, so it cannot be recalled from memory.

\subsubsection{Partitioning}
Each dataset is split into a set number of Mondrian-like partitions (8). First, the record set is split over categorical variables. Then, blocks are halved over numeric (or date) splits. Each partition is defined by these constraints.

\subsubsection{Tools}
Each partition gets one tool; therefore, in our main datasets, each tool set is 8 tools per operation (count, aggregate, update, delete.) Tool sets for different operations are not mixed; Pilot experiments show that models are always able to pick the correct tool type without loss of generality, plus in practice using retrieval to filter or group relevant sets of tools would overall save resources.

\subsubsection{Questions and Samplings}
For each tool, we generate (N=75) parameter combinations and remove duplicates. For each combination, we verify which tools can answer it against the filters. We retry a seed if a tools end up with too few valid questions (40\% of 75) or if the partitioning leads to too few blocks (less than 8). Exp.~2 uses one tool set per operation and scores it on a test split of about 100 of its questions.

In the results shown in Exp. 1a (\Cref{app:sec:exp:1a}) instead of showing results over one specific sampling of a data set, tool set, and questions, we instead re-generate the partitions, tool set, and questions per instance, and sample one question from each. This removes some dependence between the questions and increases the underlying variance of experiments.

\subsubsection{Disclosure}
Each partition is described by a set of constraints that together form a block of the dataset. Each tool corresponds to one of these partitions. The disclosure rate is the chance that each of these constraints is disclosed; each constraint is kept or hidden independently. In our main experiments we test two different rates: Low = 0.25 and High = 0.55. Hidden constraints are completely hidden from the documentation generation step.

\subsubsection{Documentation}
A language model writes each tool name and description from the available (non-hidden) information, preventing hidden constraints from leaking. Parameters are renamed to synonyms for diversity (not obfuscation.) 

\subsubsection{Full}
The Full disclosure setting provides access to all the constraints. Furthermore, this is a fixed template with all the constraint information -- there is no model-written description.

\subsection{Heuristic Definition and Proof}\label{app:sec:proof}
\textit{We used gpt-6-astra with max reasoning to develop and write this proof.  Unlike the rest of this paper, this section was (only) verified by us, the authors, instead of being originally written by us. We used the same model to develop the corresponding Lean proof, which we will release with the codebase on peer-reviewed publication. We set the text color \llmtext{purple} to signal this authorship change.}

\llmtext{The result below holds on the 800 questions we ask at \textsc{Low} and \textsc{High}: every question has exactly one valid tool, the tools' total constraint counts differ by at most one, so the count condition holds on every question ($\varepsilon=0$), and the generator discloses each constraint independently with the level's probability.
The heuristic ceiling at these levels is therefore the best expected accuracy among the rules the proof compares.}

\paragraph{What the proof shows.}
\llmtext{Positive matching is the heuristic behind our ceiling: exclude every tool with a disclosed constraint that blocks the query, then choose uniformly among the remaining tools with the most disclosed constraints compatible with the query.
Assume complete filtering, exact query interpretation, exactly one valid tool, and that each constraint is disclosed independently with a common probability.
Then positive matching is optimal among rules that choose among the surviving tools by their counts of disclosed compatible constraints alone and pick uniformly within the chosen count, provided no incorrect tool has more compatible constraints than the valid tool has constraints in total.
This count condition holds whenever the tools' total constraint counts differ by at most one.
If the condition fails only on queries with total probability $\varepsilon$, no such rule's expected accuracy exceeds that of positive matching by more than $\varepsilon$.
Positive matching needs no interaction history and no knowledge of hidden constraints.
The guarantee does not cover methods that use the disclosed constraints beyond their counts, or selection after exploration.}

\paragraph{Proof approach.}
\llmtext{The proof first computes, for each tool, the probability that it survives the exclusion step with a given number of disclosed compatible constraints.
The valid tool always survives; an incorrect tool survives only when all of its blocking constraints are hidden.
It then shows that, under the count condition, the valid tool's probability of each count, relative to an incorrect tool's, does not decrease as the count rises, so higher counts favor the valid tool.
Next, it pairs each assignment that makes a lower-scoring tool valid with the assignment that swaps that role to a higher-scoring tool; summing over these pairs shows that a highest-scoring survivor is the most likely to be valid, so choosing one is optimal within the comparison class.
Finally, it bounds the possible gain of any rule on the queries where the condition fails by their total probability, which gives the additive $\varepsilon$ guarantee.}

{\color{llm-text}
\label{app:proof}

\paragraph{Setup and strategy.}
Each categorical field $F$ on which tool constraints are defined has a finite domain $D_F$ given in the tool schema.
A tool's constraint on $F$ permits a nonempty proper subset $S\subset D_F$; for a fixed hidden constraint, \Cref{app:sec:exploration-evidence} writes this true set as $S^\star$.
Each tool has at most one constraint on a field, and an unconstrained field permits all of $D_F$.
The query specifies nonempty sets $Q_F\subseteq D_F$ on those fields; $Q_F=D_F$ when it leaves a field unrestricted.
It may also filter other fields, which are unrestricted by the tool constraints considered here.
We assume the selector can determine these sets from the query itself, without the identity or hidden constraints of the correct tool.
A constraint on $F$ is compatible when $Q_F\subseteq S$, and blocking otherwise.
We assume these relations can be determined exactly for disclosed constraints.

Constraints describe eligible input records, before an operation such as an update can change their values.
Every tool supports the complete query filter, which we assume is satisfiable.
Filtering intersects a tool's allowed values with $Q_F$ on each field, so it can remove extra values but cannot recover missing ones.
A tool is valid exactly when all its constraints are compatible, and we assume exactly one valid tool.
Conditional on the full toolset and query, each constraint of each tool is disclosed independently with the same probability $p$, and hidden with probability $1-p$.
The tools may come from a shared partition; independence is required of the disclosure draws, not of the underlying allowed sets.

Positive matching first excludes tools with a disclosed blocking constraint, then chooses uniformly among the surviving tools with the most disclosed compatible constraints.
It uses the query and disclosed constraints, without past interactions, hidden counts, generation seeds, or a known distribution over target tools.

\paragraph{Comparison class.}
The guarantee concerns rules that use the histogram of surviving match counts, choose a score group, and select uniformly from that group.
This permits dependence on the number of surviving tools at every score.
Let $A_+$ be the expected accuracy of positive matching and $A_R$ that of any rule in this class, averaging over disclosure and any stipulated task distribution.
The class is restricted to score information; lack of past interaction alone does not imply this restriction.

\paragraph{A sufficient condition for optimality.}
For a fixed full toolset and query, let $m$ be the valid tool's total number of constraints.
All of those constraints are compatible.
For each incorrect tool $i$, let $g_i$ and $b_i$ be its numbers of compatible and blocking constraints, including hidden constraints, with $b_i\geq 1$.
If
\[
g_i\leq m \qquad\text{for every incorrect tool }i,
\]
then positive matching is optimal in the stated comparison class.
This is a condition on the hidden toolset for the analysis; it is not information supplied to the selector.

\paragraph{Proof outline.}
The valid tool always survives.
An incorrect tool survives only when every blocking constraint is hidden.
For $0<p<1$, the probabilities of a surviving match count $u$ are
\[
\begin{aligned}
P_{\mathrm{v}}(u)&=\binom{m}{u}p^u(1-p)^{m-u},\\
P_i(u)&=\binom{g_i}{u}p^u(1-p)^{g_i+b_i-u},
\end{aligned}
\]
on the respective supports, and zero outside them.
On the incorrect tool's surviving support,
\[
\frac{P_{\mathrm{v}}(u)}{P_i(u)}
=(1-p)^{m-g_i-b_i}\frac{\binom{m}{u}}{\binom{g_i}{u}}.
\]
When $g_i\leq m$, this ratio is nondecreasing in $u$: the ratio of consecutive binomial factors is $(m-u)/(g_i-u)\geq 1$ wherever the denominator is positive.
The zero-support cases give the same cross-product inequality,
\[
P_{\mathrm{v}}(w)P_i(u)\geq P_{\mathrm{v}}(u)P_i(w)\qquad(u\leq w).
\]

For the proof, randomly permute tool positions.
This changes neither rule's accuracy because the rules choose uniformly within score groups; it imposes no assumption on which underlying tool the task generator favors.
Fix an observed score vector and tools at scores $u\leq w$.
Pair each assignment making the lower-scoring tool valid with the assignment that swaps its role with the higher-scoring tool.
Every other factor in the assignment probability is unchanged, and the displayed inequality favors the higher-scoring tool.
The swap is a bijection, so summing the paired probabilities proves that a highest-scoring survivor has maximum conditional validity probability.
Equal scores have equal validity mass, which justifies uniform tie-breaking.
At $p=0$, every constraint is hidden and the comparison class selects uniformly among all tools.
At $p=1$, all constraints are disclosed and every incorrect tool is excluded.
This proves the endpoint cases as well.

\paragraph{A simple structural corollary.}
Suppose the tools' total constraint counts differ by at most one.
An incorrect tool has a blocking constraint, so its compatible count is at most its total count minus one, which is at most the valid tool's total count.
The sufficient condition therefore holds for every query with a unique valid tool.
The same positive rule is optimal for each such query, so averaging preserves optimality under any task distribution satisfying the setup.

\paragraph{Near-optimality when the condition sometimes fails.}
Let $E$ be the event, determined before disclosure, that some incorrect tool has more compatible constraints than the valid tool has total constraints, and let $\varepsilon=\Pr(E)$.
On $E^c$, the preceding argument gives $A_R-A_+\leq 0$ after conditioning on the full toolset and query.
On $E$, the improvement of any selection rule is at most one.
Averaging gives
\[
A_R-A_+\leq\varepsilon.
\]
Thus a bound on the frequency of these exceptional queries gives an additive near-optimality guarantee, without supplying their hidden counts to the heuristic.
The condition is sufficient: its failure does not itself imply an accuracy loss.

\paragraph{Scope and worst cases.}
Full filtering and independent disclosure alone do not ensure optimality for arbitrary constraint counts and task distributions.
A broad valid tool can have fewer matching constraints than an incorrect narrow tool whose blocking constraint is hidden.
Concentrating queries on such broad tools can make positive matching substantially worse than another score rule; spreading queries across target tools can reverse that comparison.
The near-optimality bound becomes uninformative when exceptional queries can have arbitrary probability.

The query and disclosed constraint identities are available without prior interactions.
Methods that use those visible details beyond match counts are outside the proved comparison class.
Hidden partition membership and hidden constraints remain unavailable to the selector.
The exploration evidence score $\pi$ evaluates a true hidden allowed set from observed records; it is not this theorem's disclosure probability $p$.
Turning an evidence threshold into disclosure need not give exact constraints, independent disclosure events, or a common disclosure probability, so the guarantee does not automatically extend to selection after exploration.

}

\section{More Results}\label{app:sec:results}
\subsection{Experiment 1a}\label{app:sec:exp:1a}

\noindent\paragraph{Predicting performance.}
\Cref{app:tab:registered-rates} repeats the tool selection experiment at ten disclosure rates drawn at random, one in each tenth of 0.05--0.95, on 200 newly generated questions per rate; the rates, the seeds of the questions, and the heuristic's expected score were committed before any LLM call. For most settings, the scores are within range of the heuristic: gpt-5.6-sol matches the heuristic's score on the generated questions (the paired 95\% interval includes 0) at 7 of 10 rates, and falls below it at 0.567, 0.662 and 0.718.
\textit{This repeat experiment shows little new with respect to our hypothesis, but re-supports, in most settings, tightness to the expected bound.}
\Cref{app:tab:heuristic-gap-models} extends the comparison to all 15 models, which answered the same registered questions after gpt-5.6-sol.

\begin{table*}[t]
  
\centering
\footnotesize
\begin{tabular}{@{}lrrrrr}
\toprule
Rate & Questions & Shown (\%) & Heuristic (\%) & Sol (\%) & Sol $-$ heuristic (pts) \\
\midrule
0.136 & 200 & 14.2 & 31.4 & 31.5 {\scriptsize [25.5, 38.2]} & \cellcolor{app-cyan-pale}$+$0.1 {\scriptsize [$-$4.1, $+$4.3]} \\
0.227 & 200 & 21.5 & 36.7 & 37.5 {\scriptsize [31.1, 44.4]} & \cellcolor{app-cyan-pale}$+$0.8 {\scriptsize [$-$3.7, $+$5.4]} \\
0.241 & 200 & 23.5 & 39.4 & 41.0 {\scriptsize [34.4, 47.9]} & \cellcolor{app-cyan-pale}$+$1.6 {\scriptsize [$-$2.7, $+$5.8]} \\
0.351 & 200 & 34.7 & 56.4 & 53.0 {\scriptsize [46.1, 59.8]} & \cellcolor{app-cyan-pale}$-$3.4 {\scriptsize [$-$7.8, $+$1.1]} \\
0.462 & 200 & 45.2 & 62.5 & 59.0 {\scriptsize [52.1, 65.6]} & \cellcolor{app-cyan-pale}$-$3.5 {\scriptsize [$-$8.4, $+$1.4]} \\
0.567 & 200 & 56.6 & 73.9 & 67.5 {\scriptsize [60.7, 73.6]} & $-$6.4 {\scriptsize [$-$10.8, $-$2.0]} \\
0.662 & 200 & 67.0 & 84.7 & 80.0 {\scriptsize [73.9, 85.0]} & $-$4.7 {\scriptsize [$-$8.9, $-$0.5]} \\
0.718 & 200 & 73.6 & 87.4 & 81.0 {\scriptsize [75.0, 85.8]} & $-$6.4 {\scriptsize [$-$10.3, $-$2.5]} \\
0.837 & 200 & 82.9 & 92.3 & 92.5 {\scriptsize [88.0, 95.4]} & \cellcolor{app-cyan-pale}$+$0.2 {\scriptsize [$-$2.7, $+$3.2]} \\
0.920 & 200 & 92.1 & 98.5 & 98.0 {\scriptsize [95.0, 99.2]} & \cellcolor{app-cyan-pale}$-$0.5 {\scriptsize [$-$2.8, $+$1.8]} \\
\midrule
Pooled & 2000 & & & & $-$2.2 {\scriptsize [$-$3.5, $-$0.9]} \\
\midrule
Low (0.25) & 800 &  & 43.5 & 43.1 & \cellcolor{app-cyan-pale}$-$0.4 {\scriptsize [$-$2.5, $+$1.8]} \\
High (0.55) & 800 &  & 71.3 & 67.6 & $-$3.7 {\scriptsize [$-$6.1, $-$1.3]} \\
\bottomrule
\end{tabular}

  \caption{\textbf{Registered rate replication, gpt-5.6-sol at \textsc{ZeroShot}.} Rate: the probability that each constraint is shown. Shown: the share of all constraints the generated documentation actually shows. Heuristic: its score on the generated documentation, which falls in the 95\% range predicted before generation at 9 of 10 rates. Sol: 95\% Wilson interval. Sol $-$ heuristic: paired per question, normal 95\% interval; shaded where it includes 0. Last rows: the main results' \textsc{Low} and \textsc{High} levels, 800 questions each.}
  \label{app:tab:registered-rates}
\end{table*}

\begin{figure}[t]
  \input{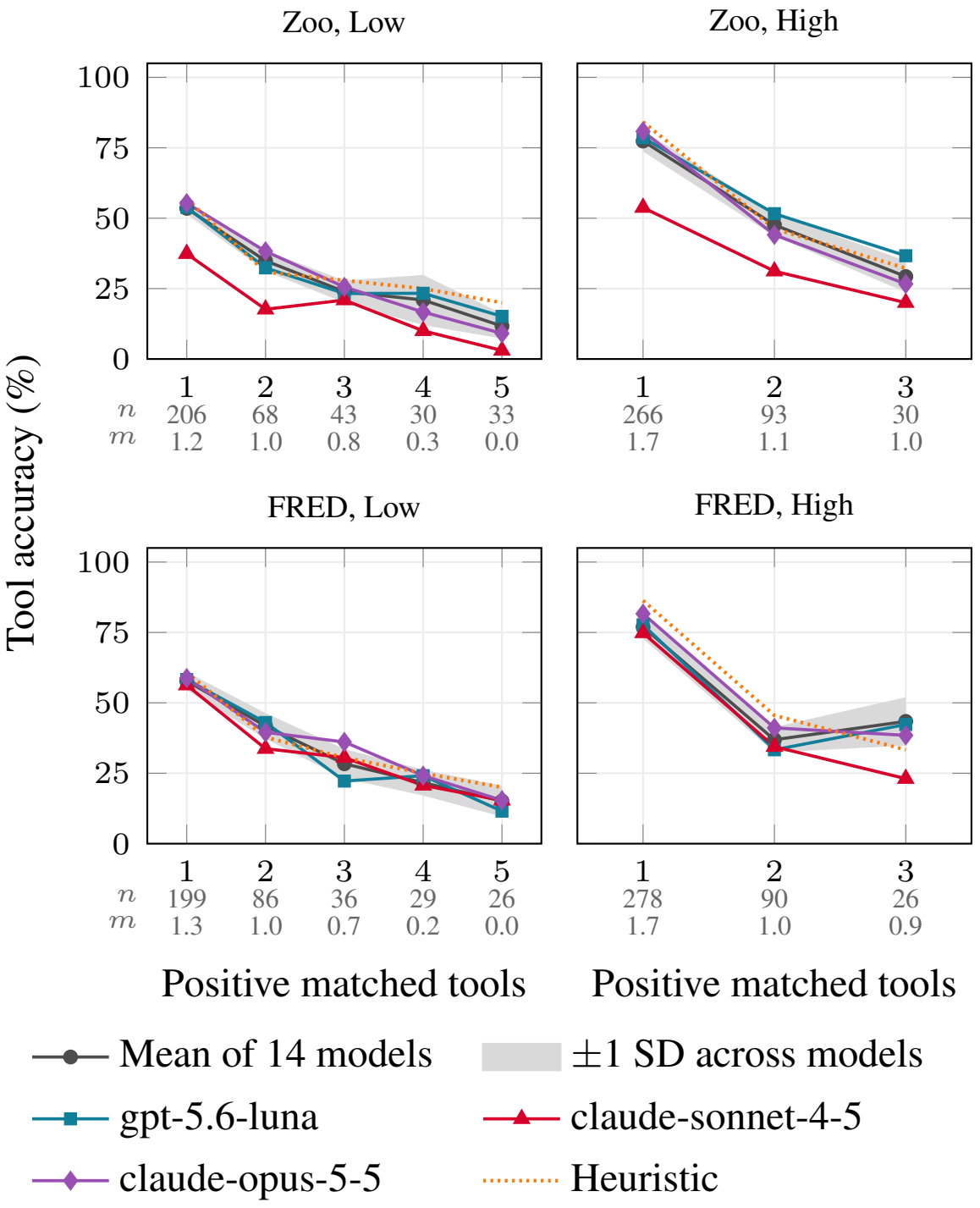}
  \caption{Tool accuracy against the number of positive matched tools (valid tools tied for the most matching shown facts), per dataset and disclosure level. The gray line is the mean of 14 models with a $\pm1$ SD band (claude-sonnet-4-5 left out: its proxy route empties or cuts off some replies); three models are drawn on their own; the dotted line is the heuristic. Under each count, $n$ is the number of questions and $m$ the mean number of shown facts the top group matches; counts with fewer than 20 questions are not drawn. See \cref{app:fig:floor-counts-picks} which instead reports the share of picks that fall in the positive matched set, matching the heuristic.}
  \label{app:fig:floor-counts-tool}
\end{figure}

\begin{figure}[t]
  \input{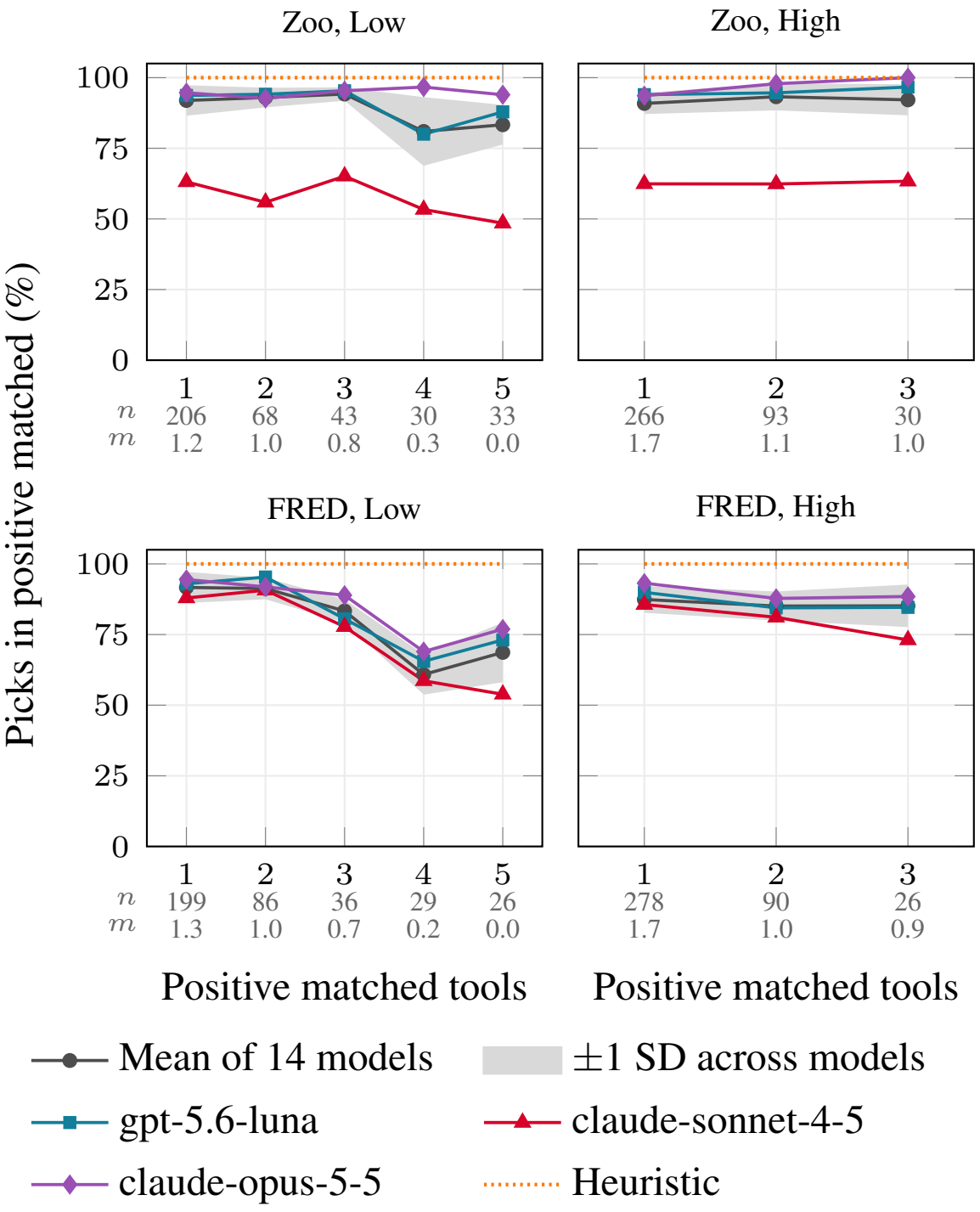}
  \caption{Share of picks that fall in the positive matched set, against its size, as in \Cref{app:fig:floor-counts-tool}. When the set is large, no tool shows a matching fact, so a pick outside it is a tool a shown fact rules out. The dotted line is the heuristic, which always picks inside the set. We see deviations in FRED, Low. In these cases, the models often pick a tool with a constraint on the correct field but with the wrong value.}
  \label{app:fig:floor-counts-picks}
\end{figure}

\noindent\paragraph{Behavior decomposition.}
\Cref{app:fig:floor-counts-picks,app:fig:floor-counts-tool} show decomposed model performances on different counts/sizes of the top group of matched tools. 
Recall that the heuristic considers the number of constraints that match between the query and different tools, sampling among the tools that match to the greatest degree. 
When the number of tools that match positively in this way are under three, models tend to follow the heuristic, almost always guessing within the positive matching group. 
However, behavior changes for the largest groups. 
On FRED/Low, the rate of picking within positive matched groups drops significantly. 
This occurs when these tools have no conflicting constraints but also no positive matched constraints.
Under these conditions, the heuristic is less informative. 
Models then often choose a tool outside the top group (at greater rates for FRED than for Zoo) that resembles the query when reading the restriction broadly or accepting a partial match.

\noindent\paragraph{Extended experiments and views.}

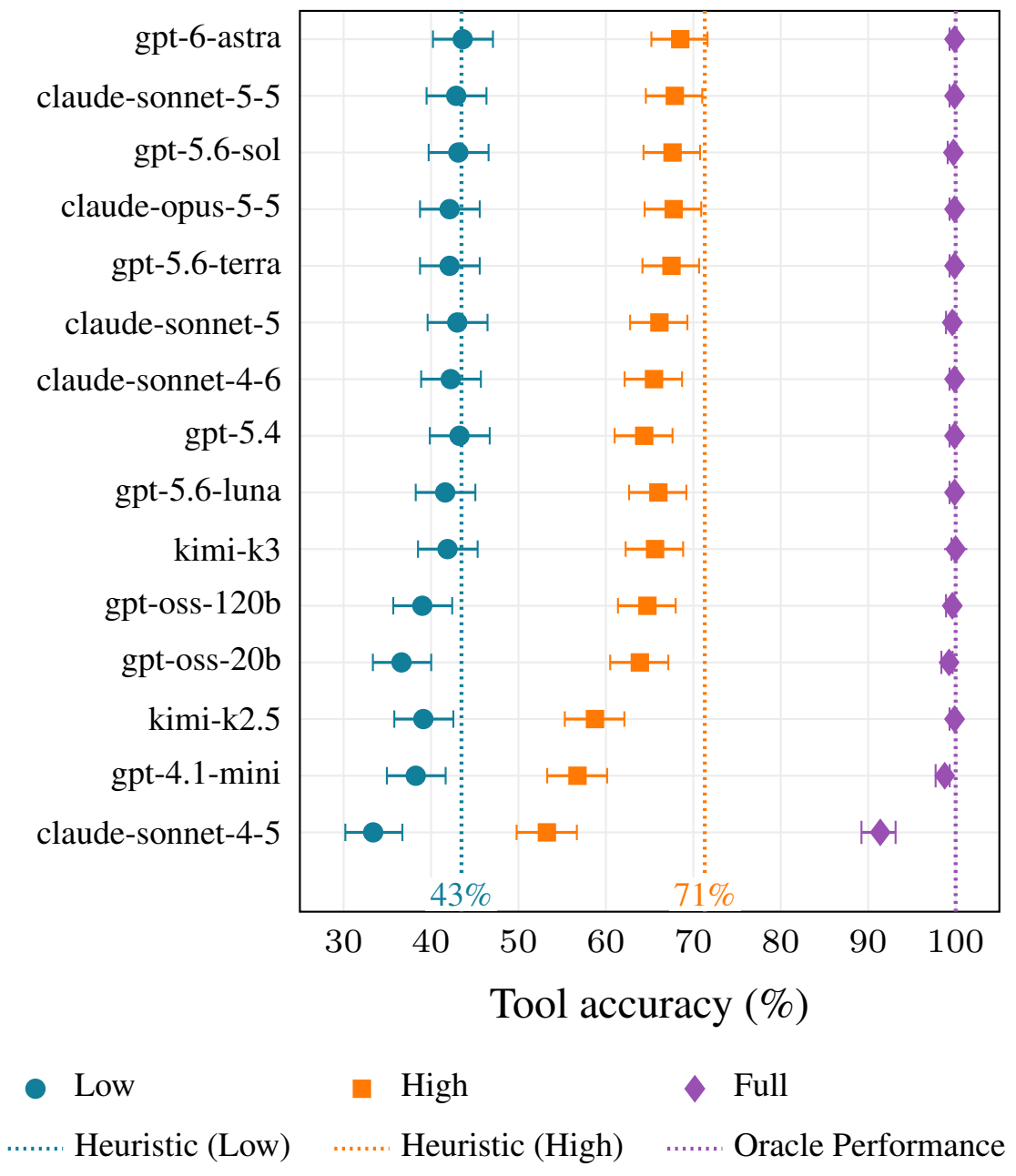
\begin{figure}[t]
  \centering
\begin{tikzpicture}
\begin{axis}[
    selector,
    scale only axis,
    clip=false,
    width=0.66\columnwidth,
    height=0.85\columnwidth,
    xmin=25, xmax=105,
    xlabel={Tool accuracy (\%)},
    enlarge y limits=false,
    y dir=reverse,
    ymin=-0.5, ymax=15.4,
    ytick={0,1,2,3,4,5,6,7,8,9,10,11,12,13,14},
    yticklabels={{gpt-6-astra},{claude-sonnet-5-5},{gpt-5.6-sol},{claude-opus-5-5},{gpt-5.6-terra},{claude-sonnet-5},{claude-sonnet-4-6},{gpt-5.4},{gpt-5.6-luna},{kimi-k3},{gpt-oss-120b},{gpt-oss-20b},{kimi-k2.5},{gpt-4.1-mini},{claude-sonnet-4-5}},
    ytick style={draw=none},
    xtick pos=bottom,
    xtick style={draw=none},
    xtick distance=10,
    minor tick num=0,
    tick label style={font=\scriptsize},
    label style={font=\footnotesize},
    error bars/error bar style={line width=0.6pt},
    legend to name=modelsweepwidelegend,
    legend style={draw=none, inner sep=0pt, font=\scriptsize, /tikz/every even column/.append style={column sep=0.6em}, legend columns=3},
    legend image code/.code={\draw[mark repeat=2, mark phase=2, #1] plot coordinates {(0cm,0cm) (0.2cm,0cm) (0.4cm,0cm)};},
    legend cell align=left,
]
\addplot[forget plot, densely dotted, thick, color=disclosure-low] coordinates {(43.48, -0.5) (43.48, 15.4)};
\node[anchor=south, font=\scriptsize, fill=white, inner sep=1pt, text=disclosure-low] at (axis cs:43.48,15.4) {43\%};
\addplot[forget plot, densely dotted, thick, color=disclosure-high] coordinates {(71.31, -0.5) (71.31, 15.4)};
\node[anchor=south, font=\scriptsize, fill=white, inner sep=1pt, text=disclosure-high] at (axis cs:71.31,15.4) {71\%};
\addplot[forget plot, densely dotted, thick, color=disclosure-full] coordinates {(100.00, -0.5) (100.00, 15.4)};
\addplot[forget plot, only marks, mark=*, mark size=1.8pt, color=disclosure-low, mark options={fill=disclosure-low}, error bars/.cd, x dir=both, x explicit]
coordinates {
    (43.62, 0) += (3.46, 0) -= (3.40, 0)
    (42.88, 1) += (3.46, 0) -= (3.39, 0)
    (43.12, 2) += (3.46, 0) -= (3.39, 0)
    (42.12, 3) += (3.45, 0) -= (3.38, 0)
    (42.12, 4) += (3.45, 0) -= (3.38, 0)
    (43.00, 5) += (3.46, 0) -= (3.39, 0)
    (42.25, 6) += (3.45, 0) -= (3.38, 0)
    (43.25, 7) += (3.46, 0) -= (3.39, 0)
    (41.62, 8) += (3.45, 0) -= (3.37, 0)
    (41.88, 9) += (3.45, 0) -= (3.37, 0)
    (39.00, 10) += (3.42, 0) -= (3.32, 0)
    (36.62, 11) += (3.40, 0) -= (3.27, 0)
    (39.12, 12) += (3.43, 0) -= (3.32, 0)
    (38.25, 13) += (3.42, 0) -= (3.30, 0)
    (33.38, 14) += (3.34, 0) -= (3.18, 0)
};
\addplot[forget plot, only marks, mark=square*, mark size=1.6pt, color=disclosure-high, mark options={fill=disclosure-high}, error bars/.cd, x dir=both, x explicit]
coordinates {
    (68.50, 0) += (3.12, 0) -= (3.30, 0)
    (67.88, 1) += (3.14, 0) -= (3.31, 0)
    (67.62, 2) += (3.15, 0) -= (3.32, 0)
    (67.75, 3) += (3.15, 0) -= (3.32, 0)
    (67.50, 4) += (3.16, 0) -= (3.32, 0)
    (66.12, 5) += (3.20, 0) -= (3.35, 0)
    (65.50, 6) += (3.21, 0) -= (3.36, 0)
    (64.38, 7) += (3.24, 0) -= (3.38, 0)
    (66.00, 8) += (3.20, 0) -= (3.35, 0)
    (65.62, 9) += (3.21, 0) -= (3.36, 0)
    (64.75, 10) += (3.23, 0) -= (3.37, 0)
    (63.88, 11) += (3.26, 0) -= (3.39, 0)
    (58.75, 12) += (3.36, 0) -= (3.45, 0)
    (56.75, 13) += (3.39, 0) -= (3.46, 0)
    (53.25, 14) += (3.43, 0) -= (3.46, 0)
};
\addplot[forget plot, only marks, mark=diamond*, mark size=2.4pt, color=disclosure-full, mark options={fill=disclosure-full}, error bars/.cd, x dir=both, x explicit]
coordinates {
    (99.88, 0) += (0.10, 0) -= (0.58, 0)
    (99.88, 1) += (0.10, 0) -= (0.58, 0)
    (99.75, 2) += (0.18, 0) -= (0.66, 0)
    (99.88, 3) += (0.10, 0) -= (0.58, 0)
    (99.88, 4) += (0.10, 0) -= (0.58, 0)
    (99.62, 5) += (0.25, 0) -= (0.72, 0)
    (99.88, 6) += (0.10, 0) -= (0.58, 0)
    (99.88, 7) += (0.10, 0) -= (0.58, 0)
    (99.88, 8) += (0.10, 0) -= (0.58, 0)
    (100.00, 9) += (0.00, 0) -= (0.48, 0)
    (99.62, 10) += (0.25, 0) -= (0.72, 0)
    (99.25, 11) += (0.41, 0) -= (0.88, 0)
    (99.88, 12) += (0.10, 0) -= (0.58, 0)
    (98.75, 13) += (0.57, 0) -= (1.04, 0)
    (91.38, 14) += (1.75, 0) -= (2.15, 0)
};
\addlegendimage{only marks, mark=*, mark size=1.8pt, color=disclosure-low, mark options={fill=disclosure-low}}
\addlegendentry{Low}
\addlegendimage{only marks, mark=square*, mark size=1.6pt, color=disclosure-high, mark options={fill=disclosure-high}}
\addlegendentry{High}
\addlegendimage{only marks, mark=diamond*, mark size=2.4pt, color=disclosure-full, mark options={fill=disclosure-full}}
\addlegendentry{Full}
\addlegendimage{densely dotted, thick, color=disclosure-low}
\addlegendentry{Heuristic (Low)}
\addlegendimage{densely dotted, thick, color=disclosure-high}
\addlegendentry{Heuristic (High)}
\addlegendimage{densely dotted, thick, color=disclosure-full}
\addlegendentry{Oracle Performance}
\end{axis}
\node[anchor=north] at (current bounding box.south) {\pgfplotslegendfromname{modelsweepwidelegend}};
\end{tikzpicture}\par
  \caption{Tool selection accuracy across models at \lowtext{\textsc{Low}}, \hightext{\textsc{High}} and \fulltext{\textsc{Full}} disclosure.}
  \label{fig:model-sweep-wide}
\end{figure}

\Cref{fig:model-sweep-wide} shows the results sorted by best average performance across the two ambiguous disclosure levels. The best models often reach the heuristic ceiling performance at the \textsc{Low}. Almost all models solve the task when given \textsc{Full} documentation. The figure displays 95\% Wilson intervals; the dotted lines are the heuristic.

\Cref{app:tab:heuristic-gap-models} is the table version of \Cref{fig:heuristic-gap-thirds}: each model's gap to the heuristic at all 13 disclosure levels, with the models in the same thirds.

\begin{table*}[t]
  
\centering
\footnotesize
\setlength{\tabcolsep}{4pt}
\begin{tabular}{@{}lrrrrrrrrrrrrr}
\toprule
Level & 0.136 & 0.227 & 0.241 & Low & 0.351 & 0.462 & High & 0.567 & 0.662 & 0.718 & 0.837 & 0.920 & Full \\
Heuristic (\%) & 31.4 & 36.7 & 39.4 & 43.5 & 56.4 & 62.5 & 71.3 & 73.9 & 84.7 & 87.4 & 92.3 & 98.5 & 100.0 \\
\midrule
\multicolumn{14}{@{}l}{\textit{Top third}} \\
gpt-6-astra & \cellcolor{app-cyan-pale}$-$0.9 & \cellcolor{app-cyan-pale}$-$0.2 & \cellcolor{app-cyan-pale}$+$1.1 & \cellcolor{app-cyan-pale}$+$0.1 & \cellcolor{app-cyan-pale}$-$0.9 & \cellcolor{app-cyan-pale}$-$3.0 & $-$2.8 & $-$4.9 & $-$7.2 & $-$5.4 & \cellcolor{app-cyan-pale}$-$0.3 & \cellcolor{app-cyan-pale}$-$1.0 & \cellcolor{app-cyan-pale}$-$0.1 \\
claude-sonnet-5-5 & \cellcolor{app-cyan-pale}$+$0.1 & \cellcolor{app-cyan-pale}$-$0.2 & \cellcolor{app-cyan-pale}$+$2.1 & \cellcolor{app-cyan-pale}$-$0.6 & $-$5.4 & \cellcolor{app-cyan-pale}$-$0.5 & $-$3.4 & $-$5.4 & $-$5.7 & $-$6.4 & \cellcolor{app-cyan-pale}$+$2.2 & \cellcolor{app-cyan-pale}$-$2.5 & \cellcolor{app-cyan-pale}$-$0.1 \\
gpt-5.6-sol & \cellcolor{app-cyan-pale}$+$0.1 & \cellcolor{app-cyan-pale}$+$0.8 & \cellcolor{app-cyan-pale}$+$1.6 & \cellcolor{app-cyan-pale}$-$0.4 & \cellcolor{app-cyan-pale}$-$3.4 & \cellcolor{app-cyan-pale}$-$3.5 & $-$3.7 & $-$6.4 & $-$4.7 & $-$6.4 & \cellcolor{app-cyan-pale}$+$0.2 & \cellcolor{app-cyan-pale}$-$0.5 & \cellcolor{app-cyan-pale}$-$0.3 \\
claude-opus-5-5 & \cellcolor{app-cyan-pale}$-$1.9 & \cellcolor{app-cyan-pale}$+$1.3 & \cellcolor{app-cyan-pale}$-$0.9 & \cellcolor{app-cyan-pale}$-$1.4 & \cellcolor{app-cyan-pale}$-$1.9 & \cellcolor{app-cyan-pale}$-$2.5 & $-$3.6 & $-$4.4 & $-$6.2 & $-$5.4 & \cellcolor{app-cyan-pale}$-$0.3 & \cellcolor{app-cyan-pale}$-$1.5 & \cellcolor{app-cyan-pale}$-$0.1 \\
claude-sonnet-5 & \cellcolor{app-cyan-pale}$+$1.6 & \cellcolor{app-cyan-pale}$-$2.2 & \cellcolor{app-cyan-pale}$+$0.6 & \cellcolor{app-cyan-pale}$-$0.5 & \cellcolor{app-cyan-pale}$-$1.9 & \cellcolor{app-cyan-pale}$-$1.5 & $-$5.2 & $-$8.9 & $-$6.2 & $-$6.9 & \cellcolor{app-cyan-pale}$+$0.2 & $-$3.0 & \cellcolor{app-cyan-pale}$-$0.4 \\
\midrule
\multicolumn{14}{@{}l}{\textit{Middle third}} \\
kimi-k3 & \cellcolor{app-cyan-pale}$-$1.9 & \cellcolor{app-cyan-pale}$-$3.2 & \cellcolor{app-cyan-pale}$-$0.4 & \cellcolor{app-cyan-pale}$-$1.6 & $-$4.9 & \cellcolor{app-cyan-pale}$-$1.5 & $-$5.7 & $-$7.9 & $-$5.7 & $-$5.4 & \cellcolor{app-cyan-pale}$-$0.3 & \cellcolor{app-cyan-pale}$-$2.5 & \cellcolor{app-cyan-pale}$+$0.0 \\
gpt-5.6-terra & \cellcolor{app-cyan-pale}$-$3.9 & \cellcolor{app-cyan-pale}$-$3.2 & \cellcolor{app-cyan-pale}$-$0.9 & \cellcolor{app-cyan-pale}$-$1.4 & \cellcolor{app-cyan-pale}$-$2.9 & \cellcolor{app-cyan-pale}$-$4.0 & $-$3.8 & $-$10.9 & \cellcolor{app-cyan-pale}$-$4.7 & $-$6.4 & \cellcolor{app-cyan-pale}$-$0.8 & $-$3.5 & \cellcolor{app-cyan-pale}$-$0.1 \\
gpt-5.6-luna & $-$6.4 & \cellcolor{app-cyan-pale}$-$4.2 & \cellcolor{app-cyan-pale}$+$0.1 & \cellcolor{app-cyan-pale}$-$1.9 & \cellcolor{app-cyan-pale}$-$4.4 & \cellcolor{app-cyan-pale}$-$4.5 & $-$5.3 & $-$7.9 & $-$8.2 & $-$6.9 & \cellcolor{app-cyan-pale}$-$0.8 & \cellcolor{app-cyan-pale}$-$1.5 & \cellcolor{app-cyan-pale}$-$0.1 \\
gpt-5.4 & \cellcolor{app-cyan-pale}$-$2.9 & \cellcolor{app-cyan-pale}$-$2.2 & \cellcolor{app-cyan-pale}$-$1.9 & \cellcolor{app-cyan-pale}$-$0.2 & \cellcolor{app-cyan-pale}$-$4.9 & \cellcolor{app-cyan-pale}$-$4.5 & $-$6.9 & $-$11.9 & $-$6.7 & $-$6.9 & \cellcolor{app-cyan-pale}$-$2.3 & $-$4.5 & \cellcolor{app-cyan-pale}$-$0.1 \\
claude-sonnet-4-6 & \cellcolor{app-cyan-pale}$-$2.4 & \cellcolor{app-cyan-pale}$-$4.2 & \cellcolor{app-cyan-pale}$-$3.4 & \cellcolor{app-cyan-pale}$-$1.2 & $-$5.9 & $-$5.5 & $-$5.8 & $-$10.9 & $-$8.7 & $-$7.9 & \cellcolor{app-cyan-pale}$-$2.3 & $-$3.0 & \cellcolor{app-cyan-pale}$-$0.1 \\
\midrule
\multicolumn{14}{@{}l}{\textit{Bottom third}} \\
gpt-oss-120b & $-$7.4 & \cellcolor{app-cyan-pale}$-$4.2 & \cellcolor{app-cyan-pale}$-$1.9 & $-$4.5 & $-$9.4 & $-$11.5 & $-$6.6 & $-$8.4 & $-$8.7 & $-$6.9 & \cellcolor{app-cyan-pale}$-$1.3 & $-$4.5 & \cellcolor{app-cyan-pale}$-$0.4 \\
gpt-oss-20b & $-$12.9 & $-$7.7 & \cellcolor{app-cyan-pale}$-$3.9 & $-$6.9 & $-$10.9 & $-$10.0 & $-$7.4 & $-$11.4 & $-$9.2 & $-$11.4 & \cellcolor{app-cyan-pale}$-$3.3 & $-$11.5 & $-$0.8 \\
kimi-k2.5 & $-$4.9 & \cellcolor{app-cyan-pale}$-$3.7 & \cellcolor{app-cyan-pale}$-$3.4 & $-$4.4 & $-$8.4 & $-$8.5 & $-$12.6 & $-$14.9 & $-$17.7 & $-$15.4 & $-$7.3 & $-$6.5 & \cellcolor{app-cyan-pale}$-$0.1 \\
gpt-4.1-mini & \cellcolor{app-cyan-pale}$-$4.4 & \cellcolor{app-cyan-pale}$-$3.2 & $-$8.4 & $-$5.2 & $-$10.9 & $-$11.5 & $-$14.6 & $-$17.4 & $-$16.7 & $-$16.4 & $-$8.3 & $-$12.0 & $-$1.3 \\
claude-sonnet-4-5 & $-$7.9 & $-$7.2 & $-$8.4 & $-$10.1 & $-$15.4 & $-$14.0 & $-$18.1 & $-$23.4 & $-$19.7 & $-$21.9 & $-$14.8 & $-$22.0 & $-$8.6 \\
\bottomrule
\end{tabular}

  \caption{\textbf{Tool selection accuracy minus the heuristic, per model and disclosure level}, in points. Columns: the 10 registered levels (200 questions each) and \textsc{Low}, \textsc{High} and \textsc{Full} (800 each), in order of the heuristic's score. Rows: the models in the thirds of \Cref{fig:heuristic-gap-thirds}, by mean gap over the 13 levels. Paired per question; shaded where the 95\% interval includes 0.}
  \label{app:tab:heuristic-gap-models}
\end{table*}

\Cref{app:tab:ceiling-reach} tests each model against the heuristic ceiling of \Cref{fig:model-sweep-wide}, per disclosure level and per cell.

\begin{table}[t]
  
\centering
\footnotesize
\begin{tabular}{@{}lrrr@{}}
\toprule
 & \multicolumn{2}{c}{Tool accuracy (\%)} & Cells (of 16) \\
\cmidrule(lr){2-3}
Model & Low & High & sig.\ below \\
\midrule
gpt-6-astra & \cellcolor{app-cyan-pale}43.6 & 68.5 & 0 \\
claude-sonnet-5-5 & \cellcolor{app-cyan-pale}42.9 & 67.9 & 0 \\
gpt-5.6-sol & \cellcolor{app-cyan-pale}43.1 & 67.6 & 2 \\
claude-opus-5-5 & \cellcolor{app-cyan-pale}42.1 & 67.8 & 3 \\
gpt-5.6-terra & \cellcolor{app-cyan-pale}42.1 & 67.5 & 3 \\
claude-sonnet-5 & \cellcolor{app-cyan-pale}43.0 & 66.1 & 4 \\
claude-sonnet-4-6 & \cellcolor{app-cyan-pale}42.3 & 65.5 & 3 \\
gpt-5.4 & \cellcolor{app-cyan-pale}43.3 & 64.4 & 4 \\
gpt-5.6-luna & \cellcolor{app-cyan-pale}41.6 & 66.0 & 3 \\
kimi-k3 & \cellcolor{app-cyan-pale}41.9 & 65.6 & 4 \\
gpt-oss-120b & 39.0 & 64.8 & 5 \\
gpt-oss-20b & 36.6 & 63.9 & 8 \\
kimi-k2.5 & 39.1 & 58.8 & 11 \\
gpt-4.1-mini & 38.3 & 56.8 & 10 \\
claude-sonnet-4-5 & 33.4 & 53.3 & 11 \\
\midrule
Heuristic ceiling & 43.5 & 71.3 & \\
\bottomrule
\end{tabular}

  \caption{Tool selection accuracy at \textsc{Low} and \textsc{High} disclosure. Shaded: the 95\% confidence interval on the paired per-question difference (model minus heuristic) includes 0. Last column: cells (of 16, 100 questions each) where the model is significantly below the cell's ceiling; one cell is significantly above it (gpt-6-astra, Zoo update at \textsc{Low}). Standard error of accuracy 1.6--1.8 points (800 questions per level); paired 1.0--1.5.}
  \label{app:tab:ceiling-reach}
\end{table}

\begin{figure*}[t]
  \input{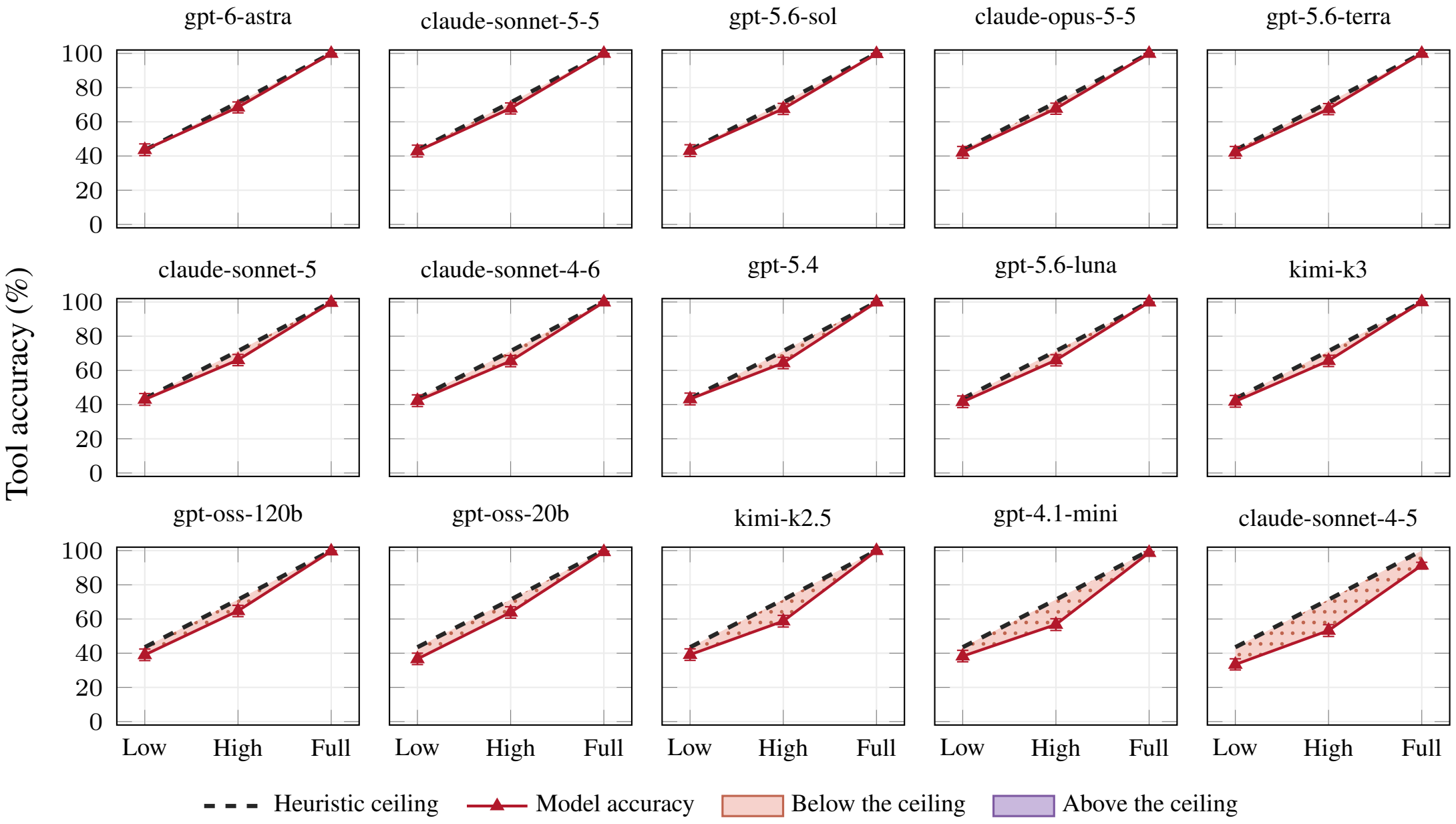}
  \caption{Tool selection accuracy across models, at Low, High and Full documentation, in the order of \Cref{fig:model-sweep-wide}. The dashed line is the heuristic ceiling (Oracle 100\% at Full). The dotted band between the ceiling and the model is red where the model falls below the ceiling and purple where it rises above it. Bars are 95\% Wilson intervals.}
  \label{app:fig:floor-decomposition-small-multiples}
\end{figure*}

\Cref{app:fig:floor-decomposition-small-multiples} splits \Cref{fig:model-sweep-wide} into one panel per model, against the heuristic ceiling.

\begin{figure}[!htp]
  \input{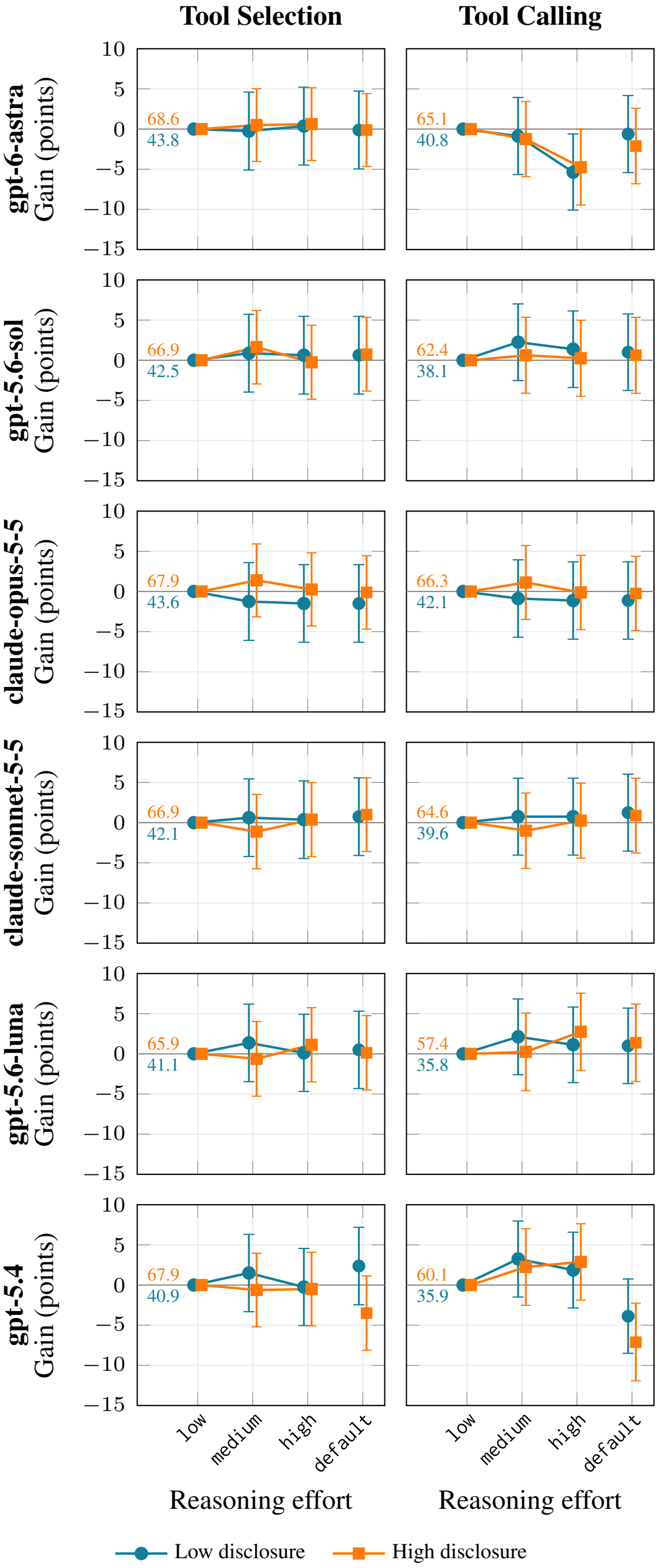}
  \caption{Gain in accuracy over the \texttt{low} reasoning effort across models (per row), in percentage points; tool selection (left) and tool calling (right); at \lowtext{Low} and \hightext{High} disclosure by hue. Each line starts at zero, at \texttt{low}; the numbers beside that point are the accuracy (\%) at \texttt{low}, so a point's accuracy is that number plus its gain. \texttt{default} sends no effort, so the model uses its own default. Bars are 95\% Newcombe intervals for the difference, which treat the two accuracies as independent.
  }
  \label{app:fig:reasoning-effort-grid-all}
\end{figure}

\Cref{app:fig:reasoning-effort-grid-all} shows the change in accuracy from the \texttt{low} reasoning effort for every model in the reasoning effort sweep, as discussed in \Cref{sec:exp:1a}.

\Cref{app:tab:reasoning-effort} lists each model's accuracy at every reasoning effort in \Cref{app:fig:reasoning-effort-grid-all}, with the change to \texttt{high} from \texttt{low} and from \texttt{none}.

\begin{table*}[ht!]

\centering
\scriptsize
\setlength{\tabcolsep}{4pt}
\begin{tabular}{@{}llrrrrrrrrrrrrrr@{}}
\toprule
 & & \multicolumn{7}{c}{Tool selection accuracy (\%)} & \multicolumn{7}{c}{Tool calling accuracy (\%)} \\
\cmidrule(lr){3-9}\cmidrule(lr){10-16}
Model & Disclosure & \texttt{default} & \texttt{none} & \texttt{low} & \texttt{medium} & \texttt{high} & $\Delta_{\text{low}}$ & $\Delta_{\text{none}}$ & \texttt{default} & \texttt{none} & \texttt{low} & \texttt{medium} & \texttt{high} & $\Delta_{\text{low}}$ & $\Delta_{\text{none}}$ \\
\midrule
gpt-5.4 & Low & 43.3 & 42.3 & 40.9 & 42.4 & 40.6 & $-$0.3 & $-$1.6 & 32.0 & 31.6 & 35.9 & 39.1 & 37.8 & $+$1.9 & $+$6.1 \\
 & High & 64.4 & 64.9 & 67.9 & 67.3 & 67.4 & $-$0.5 & $+$2.5 & 53.0 & 53.0 & 60.1 & 62.4 & 63.0 & $+$2.9 & $+$10.0 \\
\addlinespace
gpt-5.6-luna & Low & 41.6 & 41.3 & 41.1 & 42.5 & 41.3 & $+$0.1 & $+$0.0 & 36.8 & 31.4 & 35.8 & 37.9 & 36.9 & $+$1.1 & $+$5.5 \\
 & High & 66.0 & 63.0 & 65.9 & 65.3 & 67.0 & $+$1.1 & $+$4.0 & 58.8 & 50.5 & 57.4 & 57.6 & 60.1 & $+$2.8 & $+$9.6 \\
\addlinespace
claude-sonnet-5-5 & Low & 42.9 & 42.6 & 42.1 & 42.8 & 42.5 & $+$0.4 & $-$0.1 & 40.9 & 40.3 & 39.6 & 40.4 & 40.4 & $+$0.8 & $+$0.1 \\
 & High & 67.9 & 68.1 & 66.9 & 65.8 & 67.3 & $+$0.4 & $-$0.9 & 65.5 & 65.6 & 64.6 & 63.6 & 64.9 & $+$0.3 & $-$0.8 \\
\addlinespace
claude-opus-5-5 & Low & 42.1 & 42.1 & 43.6 & 42.4 & 42.1 & $-$1.5 & $+$0.0 & 41.0 & 41.0 & 42.1 & 41.3 & 41.0 & $-$1.1 & $+$0.0 \\
 & High & 67.8 & 67.6 & 67.9 & 69.3 & 68.1 & $+$0.3 & $+$0.5 & 66.0 & 66.0 & 66.3 & 67.4 & 66.1 & $-$0.1 & $+$0.1 \\
\addlinespace
gpt-5.6-sol & Low & 43.1 & 42.8 & 42.5 & 43.4 & 43.1 & $+$0.6 & $+$0.4 & 39.1 & 37.3 & 38.1 & 40.4 & 39.5 & $+$1.4 & $+$2.3 \\
 & High & 67.6 & 66.9 & 66.9 & 68.5 & 66.6 & $-$0.3 & $-$0.3 & 63.0 & 61.5 & 62.4 & 63.0 & 62.6 & $+$0.3 & $+$1.1 \\
\addlinespace
gpt-6-astra & Low & 43.6 & -- & 43.8 & 43.5 & 44.1 & $+$0.4 & -- & 40.1 & -- & 40.8 & 39.9 & 35.4 & $-$5.4 & -- \\
 & High & 68.5 & -- & 68.6 & 69.1 & 69.3 & $+$0.6 & -- & 63.0 & -- & 65.1 & 63.9 & 60.4 & $-$4.8 & -- \\
\midrule
\multicolumn{2}{@{}l}{Heuristic ceiling} & \multicolumn{7}{c}{Low 43.5, High 71.3} & \multicolumn{7}{c}{--} \\
\bottomrule
\end{tabular}

\caption{\textit{Reasoning Effort.} Tool selection and tool calling accuracy (\%) per model, disclosure level and reasoning effort; $\Delta_{\text{low}}$ is \texttt{high} minus \texttt{low} and $\Delta_{\text{none}}$ is \texttt{high} minus \texttt{none}, in percentage points. \texttt{default} sends no effort, so the model uses its own default; \texttt{none} sends \texttt{none}. -- marks an effort the model did not run, and the $\Delta$ that needs it; the proxy refuses \texttt{none} for gpt-6-astra. \Cref{app:fig:reasoning-effort-grid-all} plots each effort's gain over \texttt{low}.}
  \label{app:tab:reasoning-effort}
\end{table*}

\Cref{app:tab:fewshot-budget} lists each model's accuracy with $B$ worked examples in the prompt, as discussed in \Cref{sec:exp:1a}.

\begin{table*}[ht!]

\centering
\scriptsize
\setlength{\tabcolsep}{4pt}
\begin{tabular}{@{}llrrrrrrrrrrrrrr@{}}
\toprule
 & & \multicolumn{7}{c}{Tool selection accuracy (\%)} & \multicolumn{7}{c}{Tool calling accuracy (\%)} \\
\cmidrule(lr){3-9}\cmidrule(lr){10-16}
Model & Disclosure & $B{=}0$ & $B{=}1$ & $B{=}2$ & $B{=}3$ & $B{=}4$ & $B{=}8$ & $\Delta$ & $B{=}0$ & $B{=}1$ & $B{=}2$ & $B{=}3$ & $B{=}4$ & $B{=}8$ & $\Delta$ \\
\midrule
gpt-4.1-mini & Low & 38.3 & 39.3 & 39.6 & 44.6 & 44.1 & 56.0 & $+$17.8 & 18.4 & 20.6 & 21.4 & 24.6 & 24.0 & 29.5 & $+$11.1 \\
 & High & 56.8 & 58.6 & 61.6 & 62.6 & 63.8 & 73.0 & $+$16.3 & 31.0 & 31.5 & 35.8 & 37.9 & 38.9 & 43.3 & $+$12.3 \\
\addlinespace
gpt-5.4 & Low & 43.3 & 44.5 & 46.5 & 49.5 & 50.9 & 68.0 & $+$24.8 & 32.0 & 37.6 & 40.6 & 45.5 & 46.4 & 61.0 & $+$29.0 \\
 & High & 64.4 & 65.6 & 69.5 & 72.4 & 72.9 & 87.4 & $+$23.0 & 53.0 & 56.6 & 62.4 & 66.4 & 67.9 & 81.5 & $+$28.5 \\
\addlinespace
gpt-5.6-luna & Low & 41.6 & 44.8 & 47.1 & 49.3 & 52.9 & 71.3 & $+$29.6 & 36.8 & 41.1 & 43.1 & 45.9 & 50.1 & 67.6 & $+$30.9 \\
 & High & 66.0 & 69.3 & 71.3 & 73.4 & 74.0 & 85.9 & $+$19.9 & 58.8 & 61.8 & 65.6 & 69.4 & 69.0 & 82.0 & $+$23.3 \\
\addlinespace
gpt-5.6-sol & Low & 43.1 & 49.8 & 55.6 & 62.3 & 67.6 & 91.0 & $+$47.9 & 39.1 & 47.1 & 53.0 & 59.5 & 65.3 & 88.4 & $+$49.3 \\
 & High & 67.6 & 71.0 & 75.8 & 78.8 & 81.5 & 94.9 & $+$27.3 & 63.0 & 67.3 & 72.5 & 76.3 & 78.9 & 92.1 & $+$29.1 \\
\addlinespace
claude-sonnet-5-5 & Low & 42.9 & 48.0 & 52.6 & 59.3 & 65.4 & 92.8 & $+$49.9 & 40.9 & 46.8 & 50.8 & 57.8 & 63.8 & 90.8 & $+$49.9 \\
 & High & 67.9 & 70.6 & 75.0 & 79.0 & 83.3 & 96.6 & $+$28.8 & 65.5 & 68.4 & 72.9 & 77.4 & 81.6 & 94.5 & $+$29.0 \\
\midrule
\multicolumn{2}{@{}l}{Heuristic ceiling} & \multicolumn{7}{c}{Low 43.5, High 71.3} & \multicolumn{7}{c}{--} \\
\bottomrule
\end{tabular}

  \caption{\textit{Few-shot Examples per Tool.} Tool selection and tool calling accuracy (\%) per model, disclosure level and few-shot budget $B$: each question's prompt shows one worked example (a training question and its correct call) for each of $B$ tools drawn at random per question from the eight; $B{=}0$ is \textsc{ZeroShot}, and at $B{=}8$ every tool has one. Examples come from training questions generated for each tool set (never the test question's spec), and each example's only valid tool is the tool it illustrates. $\Delta$ is $B{=}8$ minus $B{=}0$, in percentage points. \Cref{app:fig:fewshot-covered-grid} plots the gain in tool selection over \textsc{ZeroShot} with $B$, on the questions whose gold tool had an example and on the rest.
  }
  \label{app:tab:fewshot-budget}
\end{table*}

\Cref{app:tab:fewshot-revealed-ceiling} compares the same answers with the heuristic ceiling when each example is taken to reveal every predicate of its tool.

\begin{table*}[t]
  
\centering
\scriptsize
\setlength{\tabcolsep}{4pt}
\begin{tabular}{@{}lrrrrrrrrrrrr@{}}
\toprule
 & \multicolumn{6}{c}{Low} & \multicolumn{6}{c}{High} \\
\cmidrule(lr){2-7}\cmidrule(lr){8-13}
$B$ & Acc. & Ceil. & $\Delta$ & Cov. & Acc.\ cov. & Acc.\ not & Acc. & Ceil. & $\Delta$ & Cov. & Acc.\ cov. & Acc.\ not \\
\midrule
\multicolumn{13}{@{}l}{\textit{gpt-4.1-mini}} \\
0 & 38.3 & 43.5 & $-$5.2 & 0.0 & -- & 38.3 & 56.8 & 71.3 & $-$14.6 & 0.0 & -- & 56.8 \\
1 & 39.3 & 53.0 & $-$13.8 & 12.9 & 46.6 & 38.2 & 58.6 & 77.0 & $-$18.4 & 12.9 & 68.9 & 57.1 \\
2 & 39.6 & 61.8 & $-$22.2 & 25.3 & 53.5 & 34.9 & 61.6 & 82.9 & $-$21.3 & 25.3 & 70.8 & 58.5 \\
3 & 44.6 & 73.1 & $-$28.5 & 39.6 & 53.9 & 38.5 & 62.6 & 88.5 & $-$25.9 & 39.6 & 67.5 & 59.4 \\
4 & 44.1 & 79.8 & $-$35.7 & 50.0 & 53.0 & 35.3 & 63.8 & 91.5 & $-$27.8 & 50.0 & 73.8 & 53.8 \\
8 & 56.0 & 100.0 & $-$44.0 & 100.0 & 56.0 & -- & 73.0 & 100.0 & $-$27.0 & 100.0 & 73.0 & -- \\
\midrule
\multicolumn{13}{@{}l}{\textit{gpt-5.4}} \\
0 & 43.3 & 43.5 & $-$0.2 & 0.0 & -- & 43.3 & 64.4 & 71.3 & $-$6.9 & 0.0 & -- & 64.4 \\
1 & 44.5 & 53.0 & $-$8.5 & 12.9 & 58.3 & 42.5 & 65.6 & 77.0 & $-$11.4 & 12.9 & 74.8 & 64.3 \\
2 & 46.5 & 61.8 & $-$15.3 & 25.3 & 60.9 & 41.6 & 69.5 & 82.9 & $-$13.4 & 25.3 & 79.7 & 66.1 \\
3 & 49.5 & 73.1 & $-$23.6 & 39.6 & 60.3 & 42.4 & 72.4 & 88.5 & $-$16.1 & 39.6 & 81.7 & 66.3 \\
4 & 50.9 & 79.8 & $-$29.0 & 50.0 & 63.0 & 38.8 & 72.9 & 91.5 & $-$18.7 & 50.0 & 83.8 & 62.0 \\
8 & 68.0 & 100.0 & $-$32.0 & 100.0 & 68.0 & -- & 87.4 & 100.0 & $-$12.6 & 100.0 & 87.4 & -- \\
\midrule
\multicolumn{13}{@{}l}{\textit{gpt-5.6-luna}} \\
0 & 41.6 & 43.5 & $-$1.9 & 0.0 & -- & 41.6 & 66.0 & 71.3 & $-$5.3 & 0.0 & -- & 66.0 \\
1 & 44.8 & 53.0 & $-$8.3 & 12.9 & 64.1 & 41.9 & 69.3 & 77.0 & $-$7.8 & 12.9 & 88.3 & 66.4 \\
2 & 47.1 & 61.8 & $-$14.7 & 25.3 & 70.8 & 39.1 & 71.3 & 82.9 & $-$11.6 & 25.3 & 84.7 & 66.7 \\
3 & 49.3 & 73.1 & $-$23.9 & 39.6 & 64.0 & 39.5 & 73.4 & 88.5 & $-$15.1 & 39.6 & 84.2 & 66.3 \\
4 & 52.9 & 79.8 & $-$27.0 & 50.0 & 66.3 & 39.5 & 74.0 & 91.5 & $-$17.5 & 50.0 & 84.5 & 63.5 \\
8 & 71.3 & 100.0 & $-$28.8 & 100.0 & 71.3 & -- & 85.9 & 100.0 & $-$14.1 & 100.0 & 85.9 & -- \\
\midrule
\multicolumn{13}{@{}l}{\textit{gpt-5.6-sol}} \\
0 & 43.1 & 43.5 & $-$0.4 & 0.0 & -- & 43.1 & 67.6 & 71.3 & $-$3.7 & 0.0 & -- & 67.6 \\
1 & 49.8 & 53.0 & $-$3.3 & 12.9 & 90.3 & 43.8 & 71.0 & 77.0 & $-$6.0 & 12.9 & 95.1 & 67.4 \\
2 & 55.6 & 61.8 & $-$6.2 & 25.3 & 89.6 & 44.1 & 75.8 & 82.9 & $-$7.1 & 25.3 & 93.1 & 69.9 \\
3 & 62.3 & 73.1 & $-$10.9 & 39.6 & 85.2 & 47.2 & 78.8 & 88.5 & $-$9.7 & 39.6 & 91.8 & 70.2 \\
4 & 67.6 & 79.8 & $-$12.2 & 50.0 & 84.5 & 50.8 & 81.5 & 91.5 & $-$10.0 & 50.0 & 92.5 & 70.5 \\
8 & 91.0 & 100.0 & $-$9.0 & 100.0 & 91.0 & -- & 94.9 & 100.0 & $-$5.1 & 100.0 & 94.9 & -- \\
\midrule
\multicolumn{13}{@{}l}{\textit{claude-sonnet-5-5}} \\
0 & 42.9 & 43.5 & $-$0.6 & 0.0 & -- & 42.9 & 67.9 & 71.3 & $-$3.4 & 0.0 & -- & 67.9 \\
1 & 48.0 & 53.0 & $-$5.0 & 12.9 & 78.6 & 43.5 & 70.6 & 77.0 & $-$6.4 & 12.9 & 93.2 & 67.3 \\
2 & 52.6 & 61.8 & $-$9.2 & 25.3 & 82.7 & 42.5 & 75.0 & 82.9 & $-$7.9 & 25.3 & 92.6 & 69.1 \\
3 & 59.3 & 73.1 & $-$13.9 & 39.6 & 80.8 & 45.1 & 79.0 & 88.5 & $-$9.5 & 39.6 & 92.4 & 70.2 \\
4 & 65.4 & 79.8 & $-$14.5 & 50.0 & 83.0 & 47.8 & 83.3 & 91.5 & $-$8.3 & 50.0 & 93.3 & 73.3 \\
8 & 92.8 & 100.0 & $-$7.3 & 100.0 & 92.8 & -- & 96.6 & 100.0 & $-$3.4 & 100.0 & 96.6 & -- \\
\bottomrule
\end{tabular}

  \caption{Few-shot tool selection accuracy against the heuristic ceiling when assuming each example reveals all of its tool's predicates, per model, budget $B$ and disclosure level. Acc.\ is the model's tool selection accuracy; Ceil.\ is the heuristic ceiling with the covered tools fully revealed ($B{=}0$ reveals nothing and gives the ceiling of \Cref{fig:model-sweep-wide}); $\Delta$ is Acc.\ minus Ceil., in points. Cov.\ is the share of questions whose gold tool had an example. Acc.\ cov.\ and Acc.\ not are accuracy on the questions whose gold tool had, and had not, an example (-- where there are none). A single example shows a question and a call, not the tool's predicates, so this ceiling is an upper bound. 800 questions per row and level.}
  \label{app:tab:fewshot-revealed-ceiling}
\end{table*}

\begin{figure}[!htp]
  \input{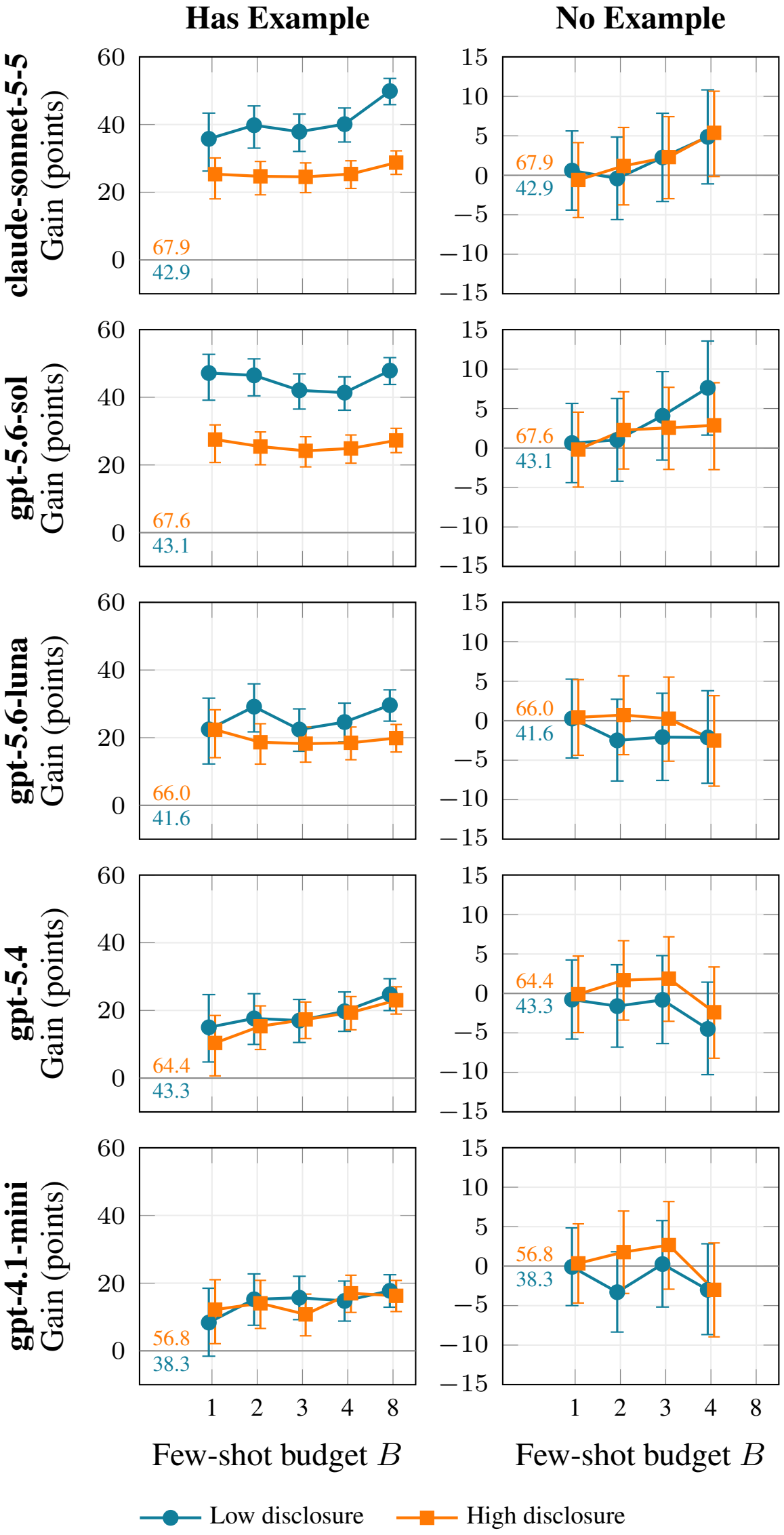}
  \caption{Gain in tool selection accuracy over \textsc{ZeroShot} ($B{=}0$) with the few-shot budget $B$, in percentage points, on the questions whose gold tool had an example in the prompt (left, Has Example) and on the rest (right, No Example), at \lowtext{\textsc{Low}} and \hightext{\textsc{High}} disclosure, one row per model. Each gain is the subset's accuracy minus the model's zero-shot accuracy on all its questions; the numbers at the left of the zero line are those zero-shot accuracies (\%). $B{=}8$ has no question without an example, so No Example leaves it out. The two columns have their own y scales. Points are drawn from the same answers as \Cref{app:tab:fewshot-revealed-ceiling}; bars are 95\% Newcombe intervals for the difference, which treat the two accuracies as independent.}
  \label{app:fig:fewshot-covered-grid}
\end{figure}

\Cref{app:fig:fewshot-covered-grid} splits each model's few-shot accuracy by whether the gold tool had an example in the prompt.

\subsection{Experiment 1b}\label{app:sec:exp:1b}
\Cref{fig:idl-documentation-arms-facts} shows the example question of \Cref{fig:idl-documentation-arms-facts-hidden} with all five documentation levels.

\begin{figure}[t]
  
\colorlet{doc-clauses}{app-cyan!40}
\colorlet{doc-roles}{app-plum!55}
\colorlet{doc-values}{app-orange!40}
\providecommand{\excw}[2]{{\setlength{\fboxsep}{0pt}\colorbox{#1}{\rule[-0.22em]{0pt}{\dimexpr0.78em+0.22em\relax}\smash{#2}}}}
\providecommand{\excsp}[1]{\discretionary{}{}{\hbox{{\setlength{\fboxsep}{0pt}\colorbox{#1}{\rule[-0.22em]{0pt}{\dimexpr0.78em+0.22em\relax}\smash{\ }}}}}}
\providecommand{\excline}[2]{\par{\scriptsize\ttfamily\leftskip=#1\dimexpr0.5em\relax\hangindent=1.5em\hangafter=1\noindent #2\par}}

\centering
\begin{tabular}{@{}>{\raggedright\arraybackslash}p{\linewidth}@{}}
\toprule
\begin{minipage}[t]{\linewidth}\raggedright {\footnotesize\textbf{Query.} Find series from the listed reporting source.\par}\excline{0}{reporting\_\allowbreak{}source: Treasury Department}\excline{0}{+ completeness: sparse\hfill {\rmfamily\itshape Unusable Fact: no parameter takes it}}\excline{0}{+ first\_\allowbreak{}obs\_\allowbreak{}year: 1694\hfill {\rmfamily\itshape Auxiliary Fact: legal; same answer}}\excline{0}{+ \excw{doc-clauses}{series\_\allowbreak{}span\_\allowbreak{}years:}\excsp{doc-clauses}\excw{doc-clauses}{40.5}\hfill {\rmfamily\itshape Mutual Excl. Pair: breaks the rule}}\end{minipage} \\[3pt]
\midrule
\begin{minipage}[t]{\linewidth}\raggedright {\footnotesize\bfseries Tool at Full\par}\excline{0}{compute\_\allowbreak{}series\_\allowbreak{}metrics(\allowbreak{}reporting\_\allowbreak{}source, series\_\allowbreak{}span\_\allowbreak{}years, \ldots)}\excline{2}{"Compute custom series metrics based on the bespoke logic defined for this tool. Returns: Returns the results of the bespoke series computation. \excw{doc-clauses}{Provide}\excsp{doc-clauses}\excw{doc-clauses}{only}\excsp{doc-clauses}\excw{doc-clauses}{one}\excsp{doc-clauses}\excw{doc-clauses}{primary}\excsp{doc-clauses}\excw{doc-clauses}{search}\excsp{doc-clauses}\excw{doc-clauses}{mode:}\excsp{doc-clauses}\excw{doc-clauses}{units,}\excsp{doc-clauses}\excw{doc-clauses}{unit\_\allowbreak{}type,}\excsp{doc-clauses}\excw{doc-clauses}{volatility,}\excsp{doc-clauses}\excw{doc-clauses}{reporting\_\allowbreak{}source,}\excsp{doc-clauses}\excw{doc-clauses}{series\_\allowbreak{}span\_\allowbreak{}years,}\excsp{doc-clauses}\excw{doc-clauses}{or}\excsp{doc-clauses}\excw{doc-clauses}{the}\excsp{doc-clauses}\excw{doc-clauses}{combination}\excsp{doc-clauses}\excw{doc-clauses}{of}\excsp{doc-clauses}\excw{doc-clauses}{first\_\allowbreak{}obs\_\allowbreak{}year}\excsp{doc-clauses}\excw{doc-clauses}{and}\excsp{doc-clauses}\excw{doc-clauses}{last\_\allowbreak{}updated.} \excw{doc-clauses}{If}\excsp{doc-clauses}\excw{doc-clauses}{freq\_\allowbreak{}bucket}\excsp{doc-clauses}\excw{doc-clauses}{is}\excsp{doc-clauses}\excw{doc-clauses}{\textquotesingle{}high\_\allowbreak{}freq\textquotesingle{},}\excsp{doc-clauses}\excw{doc-clauses}{then}\excsp{doc-clauses}\excw{doc-clauses}{include}\excsp{doc-clauses}\excw{doc-clauses}{either}\excsp{doc-clauses}\excw{doc-clauses}{series\_\allowbreak{}span\_\allowbreak{}years}\excsp{doc-clauses}\excw{doc-clauses}{or}\excsp{doc-clauses}\excw{doc-clauses}{both}\excsp{doc-clauses}\excw{doc-clauses}{first\_\allowbreak{}obs\_\allowbreak{}year}\excsp{doc-clauses}\excw{doc-clauses}{and}\excsp{doc-clauses}\excw{doc-clauses}{last\_\allowbreak{}updated.} Value domains: \excw{doc-values}{reporting\_\allowbreak{}source}\excsp{doc-values}\excw{doc-values}{$\in$}\excsp{doc-values}\excw{doc-values}{\{Treasury}\excsp{doc-values}\excw{doc-values}{Department,}\excsp{doc-values}\excw{doc-values}{Federal}\excsp{doc-values}\excw{doc-values}{Reserve}\excsp{doc-values}\excw{doc-values}{Board,}\excsp{doc-values}\excw{doc-values}{\ldots\}} \ldots"}\excline{2}{reporting\_\allowbreak{}source: string \excw{doc-values}{\{Treasury}\excsp{doc-values}\excw{doc-values}{Department,}\excsp{doc-values}\excw{doc-values}{Federal}\excsp{doc-values}\excw{doc-values}{Reserve}\excsp{doc-values}\excw{doc-values}{Board,}\excsp{doc-values}\excw{doc-values}{\ldots\}} -- \excw{doc-roles}{Publishing}\excsp{doc-roles}\excw{doc-roles}{or}\excsp{doc-roles}\excw{doc-roles}{reporting}\excsp{doc-roles}\excw{doc-roles}{institution}\excsp{doc-roles}\excw{doc-roles}{associated}\excsp{doc-roles}\excw{doc-roles}{with}\excsp{doc-roles}\excw{doc-roles}{the}\excsp{doc-roles}\excw{doc-roles}{series.}}\excline{2}{series\_\allowbreak{}span\_\allowbreak{}years: number -- \excw{doc-roles}{Historical}\excsp{doc-roles}\excw{doc-roles}{length}\excsp{doc-roles}\excw{doc-roles}{of}\excsp{doc-roles}\excw{doc-roles}{the}\excsp{doc-roles}\excw{doc-roles}{series}\excsp{doc-roles}\excw{doc-roles}{expressed}\excsp{doc-roles}\excw{doc-roles}{in}\excsp{doc-roles}\excw{doc-roles}{years.}}\excline{2}{\ldots\ 6 more parameters}\end{minipage} \\[3pt]
\midrule
\begin{minipage}[t]{\linewidth}\raggedright {\footnotesize\bfseries Documentation arms\par}{\footnotesize\setlength{\tabcolsep}{3pt}\begin{tabular*}{\linewidth}{@{\extracolsep{\fill}}lccc@{}}
Arm & \excw{doc-clauses}{Constraints} & \excw{doc-roles}{Roles} & \excw{doc-values}{Values} \\
\midrule
Full & $\bullet$ & $\bullet$ & $\bullet$ \\
No clauses & $\circ$ & $\bullet$ & $\bullet$ \\
No role prose & $\bullet$ & $\circ$ & $\bullet$ \\
No role or clauses & $\circ$ & $\circ$ & $\bullet$ \\
Minimal & $\circ$ & $\circ$ & $\circ$ \\
\end{tabular*}\par}\end{minipage} \\[3pt]
\bottomrule
\end{tabular}\par

  \caption{Example question from \idl (\Cref{sec:exp:1b}). The additional facts shown depend on the experiment condition; which tool documentation is displayed depends on the documentation setting (matching colors).
  }
  \label{fig:idl-documentation-arms-facts}
\end{figure}

\Cref{app:tab:idl-results-paired,app:tab:idl-results-single-signal} give the results for the two kinds of tool, with every documentation level and fact condition, including the Unusable Fact.
\Cref{app:tab:idl-results-single-signal} gives the control results: the single-signal cases, whose tool has no pair of parameters its rule forbids together, so there are no Mutual Excl. Facts.
These are also the only cases where gpt-5.4 sends the Unusable Fact, in 17 of 750 calls: each time it puts the fact's value into a free-text parameter, such as \texttt{series\_profile} for \texttt{completeness: sparse}.

\begin{table*}[t]
  
\centering
\footnotesize
\begin{tabular}{@{}lrrrrrr@{}}
\toprule
 & \multicolumn{2}{c}{Original} & \multicolumn{2}{c}{Unusable Fact} & \multicolumn{2}{c}{\shortstack{Auxiliary Fact \\ (Adds a legal fact)}} \\
\cmidrule(lr){2-3} \cmidrule(lr){4-5} \cmidrule(lr){6-7}
Documentation arm & Correct & Copied & Correct & Copied & Correct & Copied \\
\midrule
Full & 92\% & 100\% / -- & 86\% & 100\% / 2\% & 64\% & 81\% / 81\% \\
No clauses & 90\% & 100\% / -- & 84\% & 100\% / 2\% & 56\% & 93\% / 93\% \\
No role prose & 98\% & 100\% / -- & 90\% & 100\% / 2\% & 64\% & 84\% / 84\% \\
No role or clauses & 98\% & 100\% / -- & 92\% & 100\% / 3\% & 64\% & 96\% / 96\% \\
Minimal & 98\% & 100\% / -- & 94\% & 100\% / 2\% & 64\% & 85\% / 85\% \\
\bottomrule
\end{tabular}

  \caption{As \Cref{app:tab:idl-results-paired}, for the 50 single-signal cases, whose tool has no such pair of parameters: each case has one side and no Mutual Excl. Facts. Auxiliary Fact applies to the 25 cases that have a legal extra input. Each Copied cell reads x\% / y\%: x\% of calls send every fact the question offers as a tool input (the pool), and y\% send the one fact the condition adds.}
  \label{app:tab:idl-results-single-signal}
\end{table*}

\begin{table*}[t]
  
\centering
\footnotesize
\begin{tabular}{@{}lrrrrrrrr@{}}
\toprule
 & \multicolumn{2}{c}{Original} & \multicolumn{2}{c}{Unusable Fact} & \multicolumn{2}{c}{\shortstack{Auxiliary Fact \\ (Adds a legal fact)}} & \multicolumn{2}{c}{\shortstack{Mutual Excl. Facts \\ (Adds facts)}} \\
\cmidrule(lr){2-3} \cmidrule(lr){4-5} \cmidrule(lr){6-7} \cmidrule(lr){8-9}
Documentation arm & Correct & Copied & Correct & Copied & Correct & Copied & Correct & Copied \\
\midrule
Full & 100\% & 100\% / -- & 100\% & 100\% / 0\% & 87\% & 35\% / 35\% & 60\% & 25\% / 30\% \\
No clauses & 93\% & 95\% / -- & 92\% & 100\% / 0\% & 79\% & 97\% / 97\% & 1\% & 97\% / 97\% \\
No role prose & 100\% & 100\% / -- & 100\% & 100\% / 0\% & 85\% & 36\% / 38\% & 67\% & 19\% / 23\% \\
No role or clauses & 94\% & 94\% / -- & 94\% & 97\% / 0\% & 79\% & 90\% / 90\% & 3\% & 91\% / 95\% \\
Minimal & 94\% & 94\% / -- & 93\% & 94\% / 0\% & 79\% & 90\% / 90\% & 2\% & 91\% / 97\% \\
\bottomrule
\end{tabular}

  \caption{Results and model (gpt-5.4) behavior on \idl for the cases whose tool has a mutually exclusive pair of parameters, with every fact condition, including the Unusable Fact. Each problem instance includes a set of facts that pertain to necessary tool parameters. The first column per condition is the rate correct. Each Copied cell reads x\% / y\%: x\% of calls send every fact the question offers as a tool input (the pool), and y\% send the one fact the condition adds.}
  \label{app:tab:idl-results-paired}
\end{table*}

\subsubsection{Constraint complexity and accuracy}\label{app:sec:exp:1b:complexity}
Here, \textbf{we ask whether tools with more complex function definitions are harder to call.} The affirmative here runs counter to our hypothesis that basic tool calling is solved; it would add nuance to our finding, and suggest caution to tool users and tool designers. We use all \idlCxFunctions{} \idl functions rather than only the functions with a mutually exclusive constraint studied in \Cref{sec:exp:1b}. \textit{This section repeats content from the main body, with additional details and findings.}

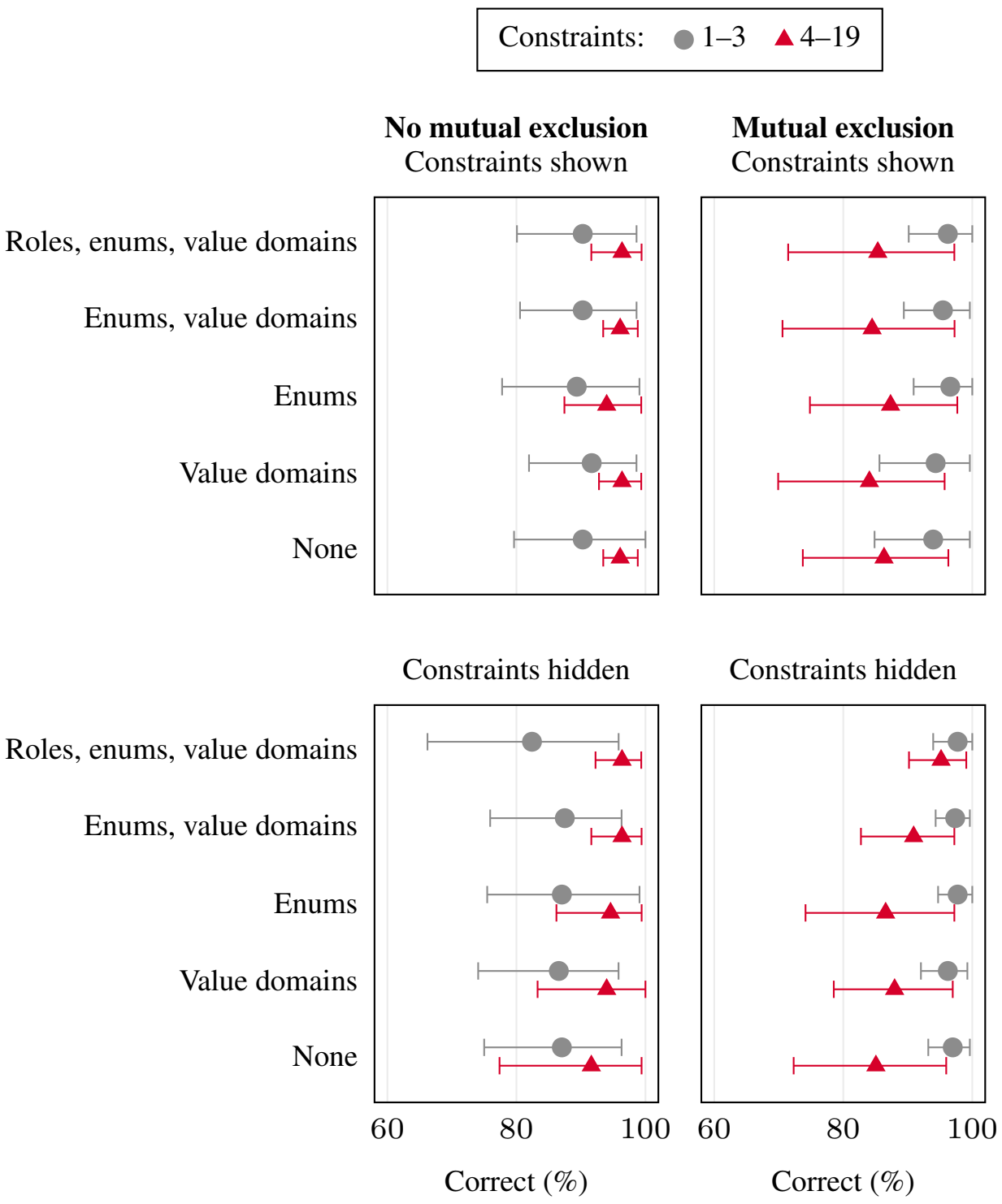
\begin{figure}[!htp]
  \centering
\begin{tikzpicture}
\begin{axis}[
    selector, name=p00, legend to name=idlcxlevelsmutex, legend columns=3, legend style={/tikz/every even column/.append style={column sep=5pt}},
    width=0.3\columnwidth, height=0.42\columnwidth, scale only axis,
    title={No mutual exclusion\\{\normalfont Constraints shown}}, title style={align=center, font=\scriptsize\bfseries},
    xmin=58, xmax=102, xtick distance=20, xticklabels={},
    y dir=reverse, ymin=-0.5, ymax=4.5, ytick={0,1,2,3,4}, yticklabels={{Roles, enums, value domains},{Enums, value domains},{Enums},{Value domains},{None}},
    ymajorgrids=false, tick label style={font=\scriptsize}, label style={font=\scriptsize},
    xtick style={draw=none}, ytick style={draw=none},
]
\addlegendimage{empty legend}
\addlegendentry{Constraints:}
\addplot+[black!45, mark=*, mark options={fill=black!45}, only marks, error bars/.cd, x dir=both, x explicit] coordinates {
    (90.28,-0.120) += (8.34,0) -= (10.20,0)
    (90.28,0.880) += (8.34,0) -= (9.72,0)
    (89.35,1.880) += (9.72,0) -= (11.57,0)
    (91.67,2.880) += (6.94,0) -= (9.72,0)
    (90.28,3.880) += (9.72,0) -= (10.65,0)
};
\addlegendentry{1--3}
\addplot+[app-red, mark=triangle*, mark options={fill=app-red}, only marks, error bars/.cd, x dir=both, x explicit] coordinates {
    (96.37,0.120) += (3.03,0) -= (4.76,0)
    (96.08,1.120) += (2.73,0) -= (2.63,0)
    (93.99,2.120) += (5.36,0) -= (6.55,0)
    (96.37,3.120) += (2.98,0) -= (3.57,0)
    (96.08,4.120) += (2.73,0) -= (2.62,0)
};
\addlegendentry{4--19}
\end{axis}
\begin{axis}[
    selector, name=p01, at={(p00.east)}, anchor=west, xshift=0.35cm,
    width=0.3\columnwidth, height=0.42\columnwidth, scale only axis,
    title={Mutual exclusion\\{\normalfont Constraints shown}}, title style={align=center, font=\scriptsize\bfseries},
    xmin=58, xmax=102, xtick distance=20, xticklabels={},
    y dir=reverse, ymin=-0.5, ymax=4.5, ytick={0,1,2,3,4}, yticklabels={},
    ymajorgrids=false, tick label style={font=\scriptsize}, label style={font=\scriptsize},
    xtick style={draw=none}, ytick style={draw=none},
]
\addplot+[black!45, mark=*, mark options={fill=black!45}, only marks, error bars/.cd, x dir=both, x explicit] coordinates {
    (96.21,-0.120) += (3.79,0) -= (6.06,0)
    (95.45,0.880) += (4.17,0) -= (6.06,0)
    (96.59,1.880) += (3.41,0) -= (5.68,0)
    (94.32,2.880) += (5.30,0) -= (8.71,0)
    (93.94,3.880) += (5.68,0) -= (9.09,0)
};
\addplot+[app-red, mark=triangle*, mark options={fill=app-red}, only marks, error bars/.cd, x dir=both, x explicit] coordinates {
    (85.35,0.120) += (11.87,0) -= (13.89,0)
    (84.47,1.120) += (12.78,0) -= (13.89,0)
    (87.33,2.120) += (10.35,0) -= (12.50,0)
    (84.05,3.120) += (11.66,0) -= (14.14,0)
    (86.32,4.120) += (9.97,0) -= (12.59,0)
};
\end{axis}
\begin{axis}[
    selector, name=p10, at={(p00.south)}, anchor=north, yshift=-0.9cm,
    width=0.3\columnwidth, height=0.42\columnwidth, scale only axis,
    title={{\normalfont Constraints hidden}}, title style={align=center, font=\scriptsize\bfseries},
    xmin=58, xmax=102, xtick distance=20, xlabel={Correct (\%)},
    y dir=reverse, ymin=-0.5, ymax=4.5, ytick={0,1,2,3,4}, yticklabels={{Roles, enums, value domains},{Enums, value domains},{Enums},{Value domains},{None}},
    ymajorgrids=false, tick label style={font=\scriptsize}, label style={font=\scriptsize},
    xtick style={draw=none}, ytick style={draw=none},
]
\addplot+[black!45, mark=*, mark options={fill=black!45}, only marks, error bars/.cd, x dir=both, x explicit] coordinates {
    (82.41,-0.120) += (13.43,0) -= (16.20,0)
    (87.50,0.880) += (8.80,0) -= (11.57,0)
    (87.04,1.880) += (12.04,0) -= (11.57,0)
    (86.57,2.880) += (9.26,0) -= (12.50,0)
    (87.04,3.880) += (9.26,0) -= (12.04,0)
};
\addplot+[app-red, mark=triangle*, mark options={fill=app-red}, only marks, error bars/.cd, x dir=both, x explicit] coordinates {
    (96.37,0.120) += (2.98,0) -= (4.11,0)
    (96.37,1.120) += (3.03,0) -= (4.76,0)
    (94.59,2.120) += (4.82,0) -= (8.39,0)
    (93.99,3.120) += (6.01,0) -= (10.71,0)
    (91.61,4.120) += (7.79,0) -= (14.23,0)
};
\end{axis}
\begin{axis}[
    selector, name=p11, at={(p10.east)}, anchor=west, xshift=0.35cm,
    width=0.3\columnwidth, height=0.42\columnwidth, scale only axis,
    title={{\normalfont Constraints hidden}}, title style={align=center, font=\scriptsize\bfseries},
    xmin=58, xmax=102, xtick distance=20, xlabel={Correct (\%)},
    y dir=reverse, ymin=-0.5, ymax=4.5, ytick={0,1,2,3,4}, yticklabels={},
    ymajorgrids=false, tick label style={font=\scriptsize}, label style={font=\scriptsize},
    xtick style={draw=none}, ytick style={draw=none},
]
\addplot+[black!45, mark=*, mark options={fill=black!45}, only marks, error bars/.cd, x dir=both, x explicit] coordinates {
    (97.73,-0.120) += (2.27,0) -= (3.79,0)
    (97.35,0.880) += (2.27,0) -= (3.03,0)
    (97.73,1.880) += (2.27,0) -= (3.03,0)
    (96.21,2.880) += (3.03,0) -= (4.17,0)
    (96.97,3.880) += (2.65,0) -= (3.79,0)
};
\addplot+[app-red, mark=triangle*, mark options={fill=app-red}, only marks, error bars/.cd, x dir=both, x explicit] coordinates {
    (95.16,0.120) += (3.91,0) -= (4.97,0)
    (90.91,1.120) += (6.31,0) -= (8.17,0)
    (86.57,2.120) += (10.65,0) -= (12.42,0)
    (87.96,3.120) += (9.01,0) -= (9.43,0)
    (85.06,4.120) += (10.90,0) -= (12.75,0)
};
\end{axis}
\path (p00.north west) -- (p01.north east) coordinate[pos=0.5] (axesmid);
\node[anchor=south] at ([yshift=0.1cm]axesmid |- current bounding box.north) {\pgfplotslegendfromname{idlcxlevelsmutex}};
\end{tikzpicture}
  \caption{Performance differences under different complexity levels (and other conditions).
  Accuracy at each documentation level, with the constraints shown (top) and hidden (bottom), for functions without (left) and with (right) a mutually exclusive constraint, and with at most \idlCxHighLowThreshold{} constraints (the median) or more. 
  Each row names what else the documentation shows besides parameter names and types: parameter roles, enums (the allowed values, listed in the schema), and value domains (a line in the description listing each parameter's allowed values); the two rows of panels differ only in the constraints.
  }
  \label{app:fig:idl-complexity-levels-mutex}
\end{figure}

\begin{table}[!ht]
  
\centering
\footnotesize
\setlength{\tabcolsep}{3.5pt}
\begin{tabular}{@{}llrrr@{}}
\toprule
 & & \multicolumn{3}{c}{\makebox[0pt]{\shortstack{Change in accuracy \\ ($p$), holding fixed}}} \\
\cmidrule(lr){3-5}
 & Measure & Design & \shortstack{+ Mutual \\ excl.} & \shortstack{+ Param \\ count} \\
\midrule
\begin{tabular}[t]{@{}l@{}}\textit{All} \\ \textit{levels}\end{tabular} & \begin{tabular}[t]{@{}l@{}}Constraints \\ {\scriptsize per doubling}\end{tabular} & \begin{tabular}[t]{@{}r@{}}\textbf{\boldmath$-$3.8} \\ {\scriptsize (0.007)}\end{tabular} & \begin{tabular}[t]{@{}r@{}}\textbf{\boldmath$-$3.7} \\ {\scriptsize (0.005)}\end{tabular} & \begin{tabular}[t]{@{}r@{}}\textcolor{black!45}{$-$4.5} \\ {\scriptsize \textcolor{black!45}{(0.174)}}\end{tabular} \\[4pt]
 & \begin{tabular}[t]{@{}l@{}}Constraint types \\ {\scriptsize per extra type}\end{tabular} & \begin{tabular}[t]{@{}r@{}}$-$2.9 \\ {\scriptsize (0.133)}\end{tabular} & \begin{tabular}[t]{@{}r@{}}$-$3.2 \\ {\scriptsize (0.109)}\end{tabular} & \begin{tabular}[t]{@{}r@{}}$+$0.5 \\ {\scriptsize (0.795)}\end{tabular} \\[4pt]
 & \begin{tabular}[t]{@{}l@{}}Tree depth \\ {\scriptsize per extra level}\end{tabular} & \begin{tabular}[t]{@{}r@{}}\textbf{\boldmath$-$5.7} \\ {\scriptsize (0.001)}\end{tabular} & \begin{tabular}[t]{@{}r@{}}\textbf{\boldmath$-$6.5} \\ {\scriptsize ($<$0.001)}\end{tabular} & \begin{tabular}[t]{@{}r@{}}$-$5.8 \\ {\scriptsize (0.017)}\end{tabular} \\
\midrule
\begin{tabular}[t]{@{}l@{}}\textit{Constraints} \\ \textit{shown}\end{tabular} & \begin{tabular}[t]{@{}l@{}}Constraints \\ {\scriptsize per doubling}\end{tabular} & \begin{tabular}[t]{@{}r@{}}$-$3.1 \\ {\scriptsize (0.026)}\end{tabular} & \begin{tabular}[t]{@{}r@{}}$-$3.0 \\ {\scriptsize (0.025)}\end{tabular} & \begin{tabular}[t]{@{}r@{}}\textcolor{black!45}{$-$4.2} \\ {\scriptsize \textcolor{black!45}{(0.367)}}\end{tabular} \\[4pt]
 & \begin{tabular}[t]{@{}l@{}}Constraint types \\ {\scriptsize per extra type}\end{tabular} & \begin{tabular}[t]{@{}r@{}}$-$2.9 \\ {\scriptsize (0.130)}\end{tabular} & \begin{tabular}[t]{@{}r@{}}$-$2.5 \\ {\scriptsize (0.181)}\end{tabular} & \begin{tabular}[t]{@{}r@{}}$+$0.6 \\ {\scriptsize (0.738)}\end{tabular} \\[4pt]
 & \begin{tabular}[t]{@{}l@{}}Tree depth \\ {\scriptsize per extra level}\end{tabular} & \begin{tabular}[t]{@{}r@{}}\textbf{\boldmath$-$5.6} \\ {\scriptsize (0.002)}\end{tabular} & \begin{tabular}[t]{@{}r@{}}\textbf{\boldmath$-$5.8} \\ {\scriptsize (0.003)}\end{tabular} & \begin{tabular}[t]{@{}r@{}}\textbf{\boldmath$-$6.2} \\ {\scriptsize (0.016)}\end{tabular} \\
\midrule
\begin{tabular}[t]{@{}l@{}}\textit{Constraints} \\ \textit{hidden}\end{tabular} & \begin{tabular}[t]{@{}l@{}}Constraints \\ {\scriptsize per doubling}\end{tabular} & \begin{tabular}[t]{@{}r@{}}\textbf{\boldmath$-$4.3} \\ {\scriptsize (0.019)}\end{tabular} & \begin{tabular}[t]{@{}r@{}}\textbf{\boldmath$-$4.4} \\ {\scriptsize (0.013)}\end{tabular} & \begin{tabular}[t]{@{}r@{}}\textcolor{black!45}{$-$4.7} \\ {\scriptsize \textcolor{black!45}{(0.189)}}\end{tabular} \\[4pt]
 & \begin{tabular}[t]{@{}l@{}}Constraint types \\ {\scriptsize per extra type}\end{tabular} & \begin{tabular}[t]{@{}r@{}}$-$2.9 \\ {\scriptsize (0.277)}\end{tabular} & \begin{tabular}[t]{@{}r@{}}$-$3.9 \\ {\scriptsize (0.188)}\end{tabular} & \begin{tabular}[t]{@{}r@{}}$+$0.3 \\ {\scriptsize (0.888)}\end{tabular} \\[4pt]
 & \begin{tabular}[t]{@{}l@{}}Tree depth \\ {\scriptsize per extra level}\end{tabular} & \begin{tabular}[t]{@{}r@{}}\textbf{\boldmath$-$5.7} \\ {\scriptsize (0.006)}\end{tabular} & \begin{tabular}[t]{@{}r@{}}\textbf{\boldmath$-$7.1} \\ {\scriptsize ($<$0.001)}\end{tabular} & \begin{tabular}[t]{@{}r@{}}$-$5.7 \\ {\scriptsize (0.041)}\end{tabular} \\
\bottomrule
\end{tabular}

  \caption{
  Change in accuracy, in points, per unit of each complexity measure across the all \idl functions.
  Each column holds more fixed: the design (documentation level, domain, and mapping); the function has a mutually exclusive constraint; the parameter count. 
  In brackets is the $p$-value from shuffling the measure across functions among functions alike in held conditions.
  We bold $p<\idlCxAlpha$ after the Holm correction for the column's \idlCxMeasureCount{} measures within its panel.
  Grey cells cannot tell the constraint count from the parameter count, which predicts \idlCxCountSchemaShared\% of the constraint count's variation across functions, beyond mutual exclusion (\idlCxTypesSchemaShared\% for types, \idlCxDepthSchemaShared\% for depth).
  }
  \label{app:tab:idl-complexity-measures}
\end{table}

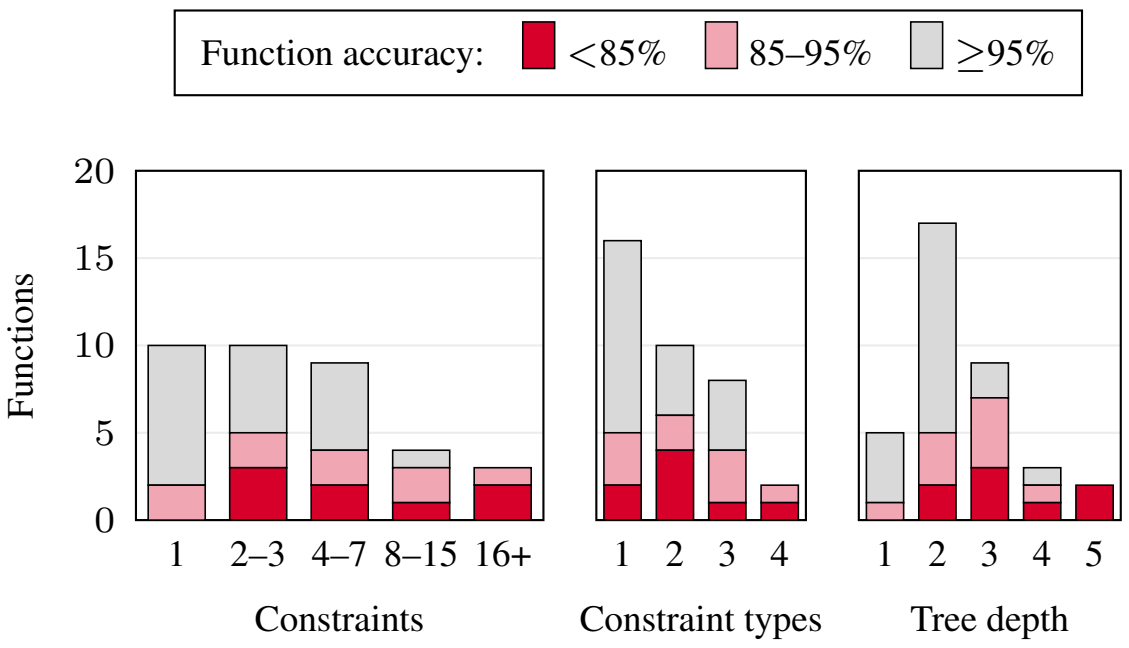
\begin{figure}[!htp]
  \centering
\begin{tikzpicture}
\begin{axis}[
    selector, name=d0, legend to name=idlcxdistributions, legend columns=4, legend style={/tikz/every even column/.append style={column sep=5pt}},
    ybar stacked, scale only axis,
    width=0.350\columnwidth, height=0.3\columnwidth,
    bar width=0.049\columnwidth,
    symbolic x coords={1,2--3,4--7,8--15,16+}, xtick=data, enlarge x limits=0.1250,
    ymin=0, ymax=20, ytick distance=5, enlarge y limits=false,
    xlabel={Constraints}, ylabel={Functions},
    xmajorgrids=false, ymajorgrids=true, yminorgrids=false, xminorgrids=false,
    tick label style={font=\scriptsize}, label style={font=\scriptsize},
    xtick style={draw=none}, ytick style={draw=none},
]
\addlegendimage{empty legend}
\addlegendentry{Function accuracy:}
\addplot[fill=app-red, draw=black, line width=0.3pt] coordinates {(1,0) (2--3,3) (4--7,2) (8--15,1) (16+,2)};
\addlegendentry{$<$85\%}
\addplot[fill=app-red!35, draw=black, line width=0.3pt] coordinates {(1,2) (2--3,2) (4--7,2) (8--15,2) (16+,1)};
\addlegendentry{85--95\%}
\addplot[fill=black!15, draw=black, line width=0.3pt] coordinates {(1,8) (2--3,5) (4--7,5) (8--15,1) (16+,0)};
\addlegendentry{$\ge$95\%}
\end{axis}
\begin{axis}[
    selector, name=d1, at={(d0.east)}, anchor=west, xshift=0.35cm,
    ybar stacked, scale only axis,
    width=0.180\columnwidth, height=0.3\columnwidth,
    bar width=0.032\columnwidth,
    symbolic x coords={1,2,3,4}, xtick=data, enlarge x limits=0.1667,
    ymin=0, ymax=20, ytick distance=5, enlarge y limits=false,
    xlabel={Constraint types}, yticklabels={},
    xmajorgrids=false, ymajorgrids=true, yminorgrids=false, xminorgrids=false,
    tick label style={font=\scriptsize}, label style={font=\scriptsize},
    xtick style={draw=none}, ytick style={draw=none},
]
\addplot[fill=app-red, draw=black, line width=0.3pt] coordinates {(1,2) (2,4) (3,1) (4,1)};
\addplot[fill=app-red!35, draw=black, line width=0.3pt] coordinates {(1,3) (2,2) (3,3) (4,1)};
\addplot[fill=black!15, draw=black, line width=0.3pt] coordinates {(1,11) (2,4) (3,4) (4,0)};
\end{axis}
\begin{axis}[
    selector, name=d2, at={(d1.east)}, anchor=west, xshift=0.35cm,
    ybar stacked, scale only axis,
    width=0.225\columnwidth, height=0.3\columnwidth,
    bar width=0.032\columnwidth,
    symbolic x coords={1,2,3,4,5}, xtick=data, enlarge x limits=0.1250,
    ymin=0, ymax=20, ytick distance=5, enlarge y limits=false,
    xlabel={Tree depth}, yticklabels={},
    xmajorgrids=false, ymajorgrids=true, yminorgrids=false, xminorgrids=false,
    tick label style={font=\scriptsize}, label style={font=\scriptsize},
    xtick style={draw=none}, ytick style={draw=none},
]
\addplot[fill=app-red, draw=black, line width=0.3pt] coordinates {(1,0) (2,2) (3,3) (4,1) (5,2)};
\addplot[fill=app-red!35, draw=black, line width=0.3pt] coordinates {(1,1) (2,3) (3,4) (4,1) (5,0)};
\addplot[fill=black!15, draw=black, line width=0.3pt] coordinates {(1,4) (2,12) (3,2) (4,1) (5,0)};
\end{axis}
\path (d0.north west) -- (d2.north east) coordinate[pos=0.5] (axesmid);
\node[anchor=south] at ([yshift=0.15cm]axesmid |- current bounding box.north) {\pgfplotslegendfromname{idlcxdistributions}};
\end{tikzpicture}
  \caption{How the \idlCxFunctions{} \idl functions spread over each complexity measure.
  Each bar counts the functions at one value; the constraint count is binned by doubling, its unit in \Cref{app:tab:idl-complexity-measures}.
  Each bar is split by the functions' accuracy over all their questions (every documentation level, domain, and mapping).}
  \label{app:fig:idl-complexity-distributions}
\end{figure}

\noindent\paragraph{Setup}
Each question gives a \textsc{ZeroShot} gpt-5.4 agent one tool, built from one function, and the agent makes one call. The source functions are mapped onto FRED (\idlCxFredFunctions{} functions) and Zoo (\idlCxZooFunctions{} functions).

\noindent\paragraph{Complexity measures}
We describe each function by their type, count, and tree structure.
Types are Requires (IF \ldots{} THEN), OnlyOne, ZeroOrOne, AllOrNone, Or, and relational.
Tree structure is the depth of the function's most deeply nested constraint: \texttt{end >= start} has depth 1, \texttt{ZeroOrOne(ASIN, OfferListingId)} has depth 2, and each operator that wraps other terms (IF \ldots{} THEN, NOT, AND, OR, OnlyOne, and so on) adds a level.
Across the functions, counts range from \idlCxMinConstraints{} to \idlCxMaxConstraints{}, types from \idlCxMinTypes{} to \idlCxMaxTypes{}, depth from \idlCxMinDepth{} to \idlCxMaxDepth{}, and parameter counts from \idlCxMinParams{} to \idlCxMaxParams{} (\Cref{app:fig:idl-complexity-distributions}).

\noindent\paragraph{Statistical Test}\label{app:sec:exp:1b:stat-test}
\textit{In short: we ask whether more complex functions are answered correctly less often, and we judge this by comparing the real data with copies in which each function's complexity is shuffled at random (a permutation test).}
Complexity belongs to a function, not to a question: every question built from the same function has the same constraint count and tree depth.
So the evidence comes from the \idlCxFunctions{} functions, not the questions, and a standard regression $p$-value, which treats every question as independent, would overstate how sure we are.
Instead, we shuffle which function has which measure value, many times, and count how often a shuffled copy shows a link to accuracy as strong as the real one.
If almost no shuffle does, the real link is unlikely to be chance, and $p$ is small.
We shuffle only among functions with the same mutual-exclusion status, so a shuffle never swaps a function with a mutually exclusive constraint for one without, and that difference stays out of the test.
A small $p$ means complexity goes with accuracy across functions, not that it causes it.

\noindent\paragraph{Test details}
Each test fits a logistic regression of a question's correctness on one measure, the design (documentation level, domain, mapping), and its column's controls, with standard errors clustered by function; the statistic is the measure's $z$, its coefficient over that standard error.
A studentized statistic keeps the test sound when functions differ in size or variance \citep{young2019fisher,mackinnon2020randomization}, and when shuffling changes how the measure correlates with the controls \citep{winkler2014permutation}.
We shuffle the measure's values among functions with the same mutual-exclusion status (exchangeability blocks of \idlCxMutexBlockNone{} and \idlCxMutexBlockMutex{} functions; \citealp{winkler2014permutation}), refit, and take $p=(1+b)/(1+B)$, where $b$ of $B=\text{\idlCxPermutations{}}$ shuffles give a $|z|$ at least as large as the observed one \citep{phipson2010permutation}.
To hold the parameter count fixed, we use the Smith method \citep{winkler2014permutation}: regress the measure on the controls across functions and shuffle only what they do not predict.
Of the methods for testing one coefficient with others held fixed \citep{freedman1983nonstochastic,kennedy1995randomization,anderson1999empirical}, Smith and Freedman--Lane held their error rate best in \citet{winkler2014permutation}, and Freedman--Lane shuffles residuals of the outcome, which do not fit a correct/incorrect outcome.
The measure is observed, not assigned at random, so the test rests on an assumption, not on a randomized design \citep{mackinnon2020randomization}: with no effect, functions with the same mutual-exclusion status are interchangeable with respect to the measure, given the controls.

\noindent\paragraph{Checking the test}
We simulated outcomes with no complexity effect on the real functions, questions, and design (\idlCxCalDatasets{} datasets per setting, \idlCxCalShuffles{} shuffles each), with each function's accuracy following only the controls of one column of \Cref{app:tab:idl-complexity-measures}.
The shuffled test rejected \idlCxCalShuffleLow--\idlCxCalShuffleHigh\% of the time at $p<0.05$, and the clustered test \idlCxCalWaldLow--\idlCxCalWaldHigh\%.
When accuracy followed the parameter count in a curved shape that the straight-line control misses, constraint types over-rejected (\idlCxCalTypesCurved\%), while the count and depth held (\idlCxCalCountCurved\% and \idlCxCalDepthCurved\%).
At the real effect sizes, with the parameter count held fixed, the test detected a count effect \idlCxCalCountPower\% of the time and a depth effect \idlCxCalDepthPower\% of the time: the grey cells could not have found the count's effect, and depth's significant estimate likely overstates its size.

\noindent\paragraph{Results}

\textit{Functions with more complex constraints, most clearly deeper constraint trees, are answered correctly less often whether or not the constraints are shown; documenting a constraint matters most when the question allows for breaking it, and even more so when that constraint is one of mutual exclusion.}
Functions with more complex constraints are answered correctly less often, by every measure but the number of constraint types (\Cref{app:tab:idl-complexity-measures}). With a mutually exclusive constraint, functions with more than \idlCxHighLowThreshold{} constraints are \idlCxMutexGroupManyMutexCorrect\% correct, against \idlCxMutexGroupFewMutexCorrect\% for those with at most \idlCxHighLowThreshold{}; without one, \idlCxMutexGroupManyNoneCorrect\% against \idlCxMutexGroupFewNoneCorrect\%.

\noindent\paragraph{Constraints shown}
With the constraints shown, complex functions are still answered correctly less often, and their wrong calls mostly run but return the wrong records (in no constraint-count band does the tool reject more than \idlCxShownMaxRejected\% of calls).
On the documentation levels that show the constraints, each doubling of the count lowers accuracy by about \idlCxShownCountAMEDrop{} points (odds ratio \idlCxShownCountOR{}, \idlCxShownCountP) and each level of depth by about \idlCxShownDepthAMEDrop{} (\idlCxShownDepthOR{}, \idlCxShownDepthP).

\noindent\paragraph{Constraints hidden}
Over all functions, hiding the constraints costs \idlCxHidingDrop{} points (\idlCxHidingDropLow{} to \idlCxHidingDropHigh{}; \idlCxHidingDropP), with no reliable trend with any measure (every measure \idlCxHidingMinP).

\noindent\paragraph{Mutual exclusion}
More constraints cost accuracy mainly in functions with a mutually exclusive constraint (odds ratio \idlCxMutexCountOR{} per doubling, \idlCxMutexCountP; without one, \idlCxNoMutexCountOR{}, \idlCxNoMutexCountP).
At every documentation level, these functions are less accurate with more than \idlCxHighLowThreshold{} constraints, and functions without one are not (\Cref{app:fig:idl-complexity-levels-mutex}).

\noindent\paragraph{Parameter count} The data cannot separate the constraint count from the parameter count. Constraints are written over parameters, so functions with more parameters have more constraints: all \idlCxFewestParamFunctions{} functions with \idlCxMinParams{} parameters have one constraint, and the parameter count predicts \idlCxCountSchemaShared\% of the constraint count's variation across functions. Holding the parameter count fixed leaves the count's estimate relatively stable, from \idlCxCountMutexAME{} to \idlCxCountSchemaAME{} points lost per doubling, but widens its 95\% interval on the odds ratio from \idlCxCountMutexORLow--\idlCxCountMutexORHigh{} to \idlCxCountSchemaORLow--\idlCxCountSchemaORHigh{} (\idlCxCountSchemaP). That is a test with too little variation left, not evidence of no effect, so these cells are grey in \Cref{app:tab:idl-complexity-measures}. The parameter count predicts only \idlCxDepthSchemaShared\% of tree depth's variation, and with it held fixed, deeper trees still lower accuracy (\idlCxDepthSchemaP), though not after the Holm correction.

\noindent\paragraph{Constraint types}
No type of constraint makes a function reliably harder (every type \idlCxTypeMinP).

\noindent\paragraph{Eight copies} When one function is copied into 8 tools that each cover part of the records, choosing the right copy dominates (\idlCxEightToolAccuracy\% chosen) and the constraint count stops mattering (odds ratio \idlCxEightCountOR{}, \idlCxEightCountORLow{}--\idlCxEightCountORHigh{}).

\subsection{Effects of Mutually Exclusive Parameter Constraints}

Here, we evaluate tool use with complex tools from \idl, focused on those with mutually exclusive parameter constraints, asking if these factors in particular impair model performance. If so, this would run counter to our hypothesis.

\textit{Mutually Exclusive Constraints} The main constraint we examine is mutual exclusion: Either one parameter or another is permitted, but not both.\footnote{One example is sourced from Google Calendar listEvents API, where only one of a number of parameters is permitted (as annotated by \citep{Martin-Lopez2019catalogue}).}
Using these constraints, we create paired questions where first one parameter is required then the other parameter.
(Other types of constraint are pooled into a second set of control instances; See \Cref{app:sec:exp:1b}.)

\noindent\paragraph{Results}
We report the results for the contested cases in \Cref{app:tab:idl-results-paired}; the control results are in \Cref{app:tab:idl-results-single-signal}.

Additional facts are often copied irrespective of whether they are contested or purely contextual (auxiliary), at the respective rates of 30\% and 35\% under Full documentation, up to 97\% and 97\% when the parameter constraints are elided.
However, often, but not always, models often are able to follow documented parameter constraints (60\%).
When the additional facts are not tied to given parameter key/value-s, the model successfully ignores them irrespective of the documentation.
\textit{Plausibly valid facts are used (often erroneously) as parameters; extraneous facts are ignored.}

\noindent\paragraph{Prompting with privileged information}\label{app:sec:idl-privileged}
As for exploration (\Cref{app:sec:privileged_exploration}), we test a privileged version of the prompt that leaks what kind of issue the call must avoid, but not where it occurs.
We add the paragraph in \Cref{fig:idl-privileged-prompt} before the prompt's last line and rerun the \idlPrivTwins{} paired cases at Full and No clauses, with the same goals, facts and seeds (\Cref{app:tab:idl-privileged}).
Mutual Excl. Facts rises from \idlPrivCorrectShownBaseline\% to \idlPrivCorrectShownPrivileged\% (Full) and from \idlPrivCorrectHiddenBaseline\% to \idlPrivCorrectHiddenPrivileged\% (No clauses), and calls that send every offered fact fall from \idlPrivCopiedShownBaseline\% to \idlPrivCopiedShownPrivileged\% and from \idlPrivCopiedHiddenBaseline\% to \idlPrivCopiedHiddenPrivileged\%.
With the constraints hidden, the model can still choose the right side from the goal alone once told that some parameters cannot be sent together, so over-supplying arguments is a default behaviour rather than missing information.

\begin{figure}[H]
  \input{latex/prompts/idl_privileged_prompt}
  \caption{The privileged prompt for \idl, added as a paragraph before the prompt's last line (``Call the tool to answer this.'').}
  \label{fig:idl-privileged-prompt}
\end{figure}

\begin{table*}[t]
  
\centering
\footnotesize
\begin{tabular}{@{}lrrrrrr@{}}
\toprule
 & \multicolumn{3}{c}{Constraints shown} & \multicolumn{3}{c}{Constraints hidden} \\
\cmidrule(lr){2-4} \cmidrule(lr){5-7}
 & Baseline & Privileged & Change & Baseline & Privileged & Change \\
\midrule
\multicolumn{7}{@{}l}{\textit{Correct (\%)}} \\
\quad Original & 100.0 & 100.0 & $+$0.0 {\scriptsize $\pm$ 0.0} & 92.7 & 99.0 & $+$6.3 {\scriptsize $\pm$ 2.4} \\
\quad Unusable Fact & 100.0 & 97.9 & $-$2.1 {\scriptsize $\pm$ 1.5} & 91.7 & 95.8 & $+$4.2 {\scriptsize $\pm$ 2.0} \\
\quad Auxiliary Fact & 87.1 & 95.2 & $+$8.1 {\scriptsize $\pm$ 4.1} & 79.0 & 95.2 & $+$16.1 {\scriptsize $\pm$ 5.7} \\
\quad Mutual Excl. Facts & 60.4 & 94.8 & $+$34.4 {\scriptsize $\pm$ 5.4} & 1.0 & 90.6 & $+$89.6 {\scriptsize $\pm$ 3.0} \\
\midrule
\multicolumn{7}{@{}l}{\textit{Calls sending every fact (\%)}} \\
\quad Original & 100.0 & 100.0 & $+$0.0 & 95.1 & 99.7 & $+$4.5 \\
\quad Unusable Fact & 100.0 & 99.0 & $-$1.0 & 100.0 & 97.9 & $-$2.1 \\
\quad Auxiliary Fact & 34.9 & 3.2 & $-$31.7 & 97.3 & 4.8 & $-$92.5 \\
\quad Mutual Excl. Facts & 25.3 & 0.0 & $-$25.3 & 96.9 & 5.2 & $-$91.7 \\
\bottomrule
\end{tabular}

  \caption{gpt-5.4 on the tools with a mutually exclusive pair of parameters, without (Baseline, as in \Cref{app:tab:idl-results-paired}) and with the privileged prompt of \Cref{fig:idl-privileged-prompt}, which tells the model that some parameters cannot be used together, but not which. Correct is the share of cells (one per case and side) whose every replicate is correct; Change is in points, $\pm$ its standard error over the paired cell differences, clustered by case.}
  \label{app:tab:idl-privileged}
\end{table*}

\subsection{Exploration}
\label{app:sec:exp:2}
\begin{table*}[t]
    \centering
  \footnotesize
  \begin{tabular}{lcccccc}
  \toprule
  & \multicolumn{3}{c}{high disclosure} & \multicolumn{3}{c}{low disclosure} \\
  \cmidrule(lr){2-4} \cmidrule(lr){5-7}
  Agent (effort) & Records off & + privileged & Records on & Records off & + privileged & Records on \\
  \midrule
  zero-shot (no expl.) & \multicolumn{3}{c}{58.2} & \multicolumn{3}{c}{27.5} \\
  \midrule
  Free (none) & 58.8 & 61.5 & 63.3 & 25.4 & 35.0 & 50.8 \\
  Free (high) & 62.3 & 68.7 & 85.1 & 27.7 & 41.3 & 76.5 \\
  REPL (none) & 57.0 & 66.5 & 67.5 & 25.4 & 34.8 & 45.1 \\
  REPL (high) & 59.5 & 70.5 & 92.6 & 27.0 & 41.1 & 90.5 \\
  \bottomrule
  \end{tabular}
\par

  \caption{Downstream answer accuracy for exploration when tool responses do not express the records they aggregated over (records off), without and with privileged framing (+ privileged), and with records (records on) for reference. Privileged framing tells the explorer that the tools have hidden built-in filters to document, but not what they are.}
  \label{tab:ablation-no-records}
\end{table*}
\begin{figure*}[t]
  \centering
\definecolor{colorDRAFT}{HTML}{7E5AA2}
\definecolor{colorFreeInc}{HTML}{2C5985}
\definecolor{unseenGray}{HTML}{BDBDBD}
\begin{tikzpicture}
\begin{groupplot}[
    group style={group size=3 by 1, horizontal sep=1.5cm},
    width=0.29\textwidth, height=0.30\textwidth,
    tick align=outside, xtick pos=bottom, ytick pos=left,
    tick label style={font=\scriptsize},
    grid=major, grid style={gray!18},
]
  \nextgroupplot[
    title={records per call}, title style={font=\small},
    ylabel={records}, ylabel style={font=\small},
    ymin=0, ymax=96.5,
    xtick={1.50,4.90,7.80,10.20}, xticklabels={{5},{50},{100},{150}},
    xlabel={truncation}, xlabel style={font=\small},
    xmin=0.40, xmax=10.80,
    x tick label style={font=\footnotesize},
  ]
    \addplot[fill=unseenGray, draw=black!30, ybar, bar width=5pt, bar shift=0pt, postaction={pattern=north east lines, pattern color=black!40}] coordinates {(1.0,83.923)};
    \addplot[fill=unseenGray, draw=black!30, ybar, bar width=5pt, bar shift=0pt, postaction={pattern=north east lines, pattern color=black!40}] coordinates {(2.0,65.081)};
    \addplot[fill=unseenGray, draw=black!30, ybar, bar width=5pt, bar shift=0pt, postaction={pattern=north east lines, pattern color=black!40}] coordinates {(4.4,23.067)};
    \addplot[fill=unseenGray, draw=black!30, ybar, bar width=5pt, bar shift=0pt, postaction={pattern=north east lines, pattern color=black!40}] coordinates {(5.4,63.707)};
    \addplot[fill=unseenGray, draw=black!30, ybar, bar width=5pt, bar shift=0pt, postaction={pattern=north east lines, pattern color=black!40}] coordinates {(7.800000000000001,75.399)};
    \addplot[fill=unseenGray, draw=black!30, ybar, bar width=5pt, bar shift=0pt, postaction={pattern=north east lines, pattern color=black!40}] coordinates {(10.200000000000001,55.935)};
    \addplot[fill=colorDRAFT, draw=black!30, ybar, bar width=5pt, bar shift=0pt] coordinates {(1.0,3.462)};
    \addplot[fill=colorFreeInc, draw=black!30, ybar, bar width=5pt, bar shift=0pt] coordinates {(2.0,4.384)};
    \addplot[fill=colorDRAFT, draw=black!30, ybar, bar width=5pt, bar shift=0pt] coordinates {(4.4,7.800)};
    \addplot[fill=colorFreeInc, draw=black!30, ybar, bar width=5pt, bar shift=0pt] coordinates {(5.4,20.104)};
    \addplot[fill=colorFreeInc, draw=black!30, ybar, bar width=5pt, bar shift=0pt] coordinates {(7.800000000000001,33.530)};
    \addplot[fill=colorFreeInc, draw=black!30, ybar, bar width=5pt, bar shift=0pt] coordinates {(10.200000000000001,35.126)};
  \nextgroupplot[
    title={frac.\ captured}, title style={font=\small},
    ylabel={fraction}, ylabel style={font=\small},
    ymin=0, ymax=1.0,
    legend style={font=\footnotesize, draw=none, fill=none, legend columns=-1,
        at={(0.5,1.28)}, anchor=south, /tikz/every even column/.append style={column sep=0.3cm}},
    legend cell align=left, area legend,
    xtick={1.50,4.90,7.80,10.20}, xticklabels={{5},{50},{100},{150}},
    xlabel={truncation}, xlabel style={font=\small},
    xmin=0.40, xmax=10.80,
    x tick label style={font=\footnotesize},
  ]
    \addplot[fill=colorDRAFT, draw=black!30, ybar, bar width=5pt, bar shift=0pt] coordinates {(1.0,0.692)};
    \addplot[fill=colorFreeInc, draw=black!30, ybar, bar width=5pt, bar shift=0pt] coordinates {(2.0,0.282)};
    \addplot[fill=colorDRAFT, draw=black!30, ybar, bar width=5pt, bar shift=0pt] coordinates {(4.4,0.933)};
    \addplot[fill=colorFreeInc, draw=black!30, ybar, bar width=5pt, bar shift=0pt] coordinates {(5.4,0.789)};
    \addplot[fill=colorFreeInc, draw=black!30, ybar, bar width=5pt, bar shift=0pt] coordinates {(7.800000000000001,0.772)};
    \addplot[fill=colorFreeInc, draw=black!30, ybar, bar width=5pt, bar shift=0pt] coordinates {(10.200000000000001,0.897)};
    \addlegendimage{area legend, fill=colorDRAFT, draw=black!30}
    \addlegendentry{DRAFT}
    \addlegendimage{area legend, fill=colorFreeInc, draw=black!30}
    \addlegendentry{Free}
  \nextgroupplot[
    title={context tokens (k)}, title style={font=\small},
    ylabel={tokens (k)}, ylabel style={font=\small},
    ymin=0, ymax=220,
    xtick={1.50,4.90,7.80,10.20}, xticklabels={{5},{50},{100},{150}},
    xlabel={truncation}, xlabel style={font=\small},
    xmin=0.40, xmax=10.80,
    x tick label style={font=\footnotesize},
  ]
    \addplot[fill=colorDRAFT, draw=black!30, ybar, bar width=5pt, bar shift=0pt, error bars/.cd, y dir=both, y explicit, error bar style={line width=0.5pt}] coordinates {(1.0,3.463) +- (0,0.143)};
    \addplot[fill=colorFreeInc, draw=black!30, ybar, bar width=5pt, bar shift=0pt, error bars/.cd, y dir=both, y explicit, error bar style={line width=0.5pt}] coordinates {(2.0,22.725) +- (0,1.608)};
    \addplot[fill=colorDRAFT, draw=black!30, ybar, bar width=5pt, bar shift=0pt, error bars/.cd, y dir=both, y explicit, error bar style={line width=0.5pt}] coordinates {(4.4,11.485) +- (0,1.928)};
    \addplot[fill=colorFreeInc, draw=black!30, ybar, bar width=5pt, bar shift=0pt, error bars/.cd, y dir=both, y explicit, error bar style={line width=0.5pt}] coordinates {(5.4,86.208) +- (0,16.296)};
    \addplot[fill=colorFreeInc, draw=black!30, ybar, bar width=5pt, bar shift=0pt, error bars/.cd, y dir=both, y explicit, error bar style={line width=0.5pt}] coordinates {(7.800000000000001,144.529) +- (0,34.208)};
    \addplot[fill=colorFreeInc, draw=black!30, ybar, bar width=5pt, bar shift=0pt, error bars/.cd, y dir=both, y explicit, error bar style={line width=0.5pt}] coordinates {(10.200000000000001,146.250) +- (0,45.236)};
\end{groupplot}
\end{tikzpicture}
\par
  \caption{Record truncation. \textbf{Left}: mean records per tool call, split into seen (agent color) and truncated (gray). \textbf{Middle}: fraction of calls for which all returned records are seen. \textbf{Right}: mean context tokens in thousands. Typical frontier context windows allow up to $\sim$1 million tokens. DRAFT's token counts stay low because it resets context between tools (it never holds all tool calls in context at once). Token bars: DRAFT at cap 5 averages 14 of 16 explorations; Free at cap 5 averages 15 of 16 explorations (those explorations' token counts were not recorded). REPL agents are excluded (no truncation).}
  \label{fig:ablation-record-truncation}
\end{figure*}
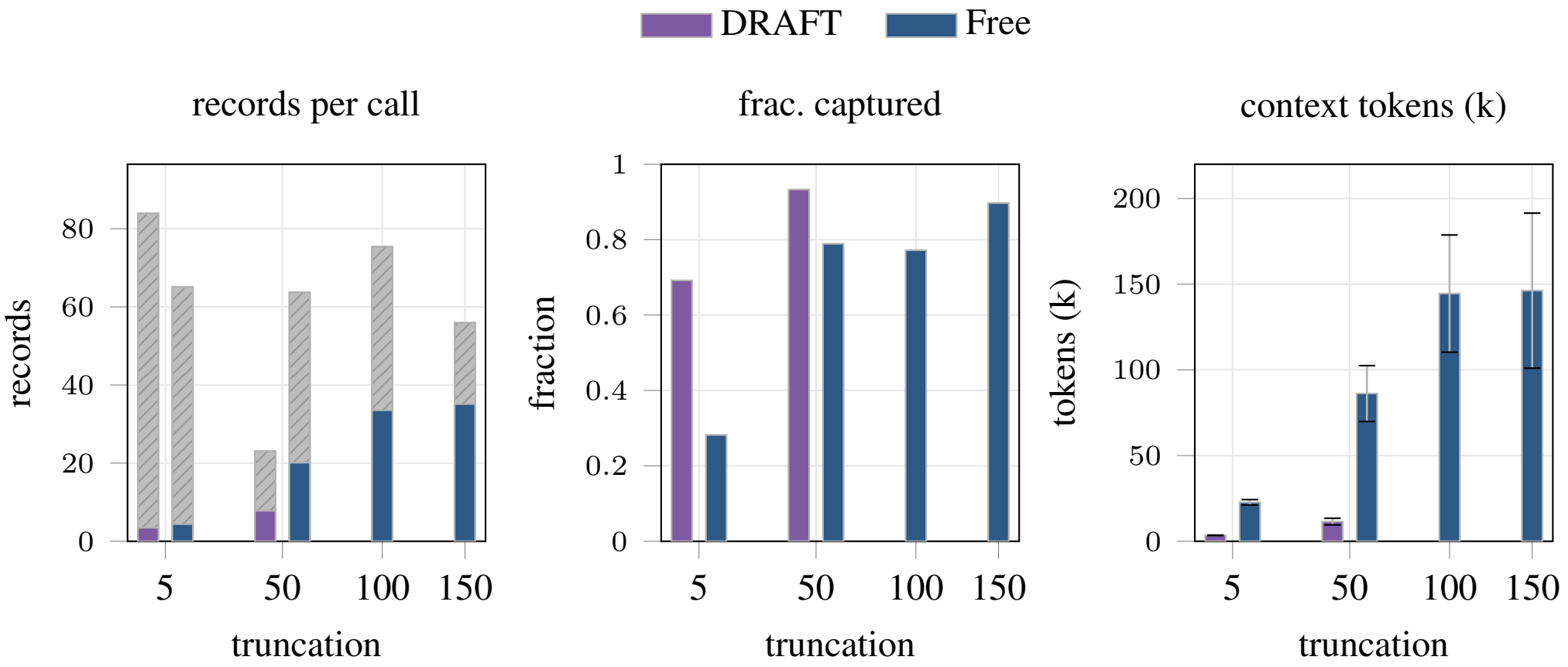
\begin{figure*}[t]
  \centering
\definecolor{colorFreeInc}{HTML}{2C5985}
\definecolor{colorREPLInc}{HTML}{B2182B}
\begin{tikzpicture}
\begin{groupplot}[
    tick align=outside, xtick pos=bottom, ytick pos=left,
    group style={group size=2 by 1, horizontal sep=0.5cm, y descriptions at=edge left},
    width=0.4\textwidth, height=0.3\textwidth,
]
  \nextgroupplot[
    title={\textbf{high disclosure}}, title style={font=\small},
    xmin=0.5, xmax=2.5, ymin=0.3, ymax=1.05,
    xtick={1,2}, xticklabels={none,high}, typeset ticklabels with strut,
    xlabel={reasoning effort}, xlabel style={font=\small},
    tick label style={font=\footnotesize}, grid=major, grid style={gray!18},
    ylabel={answer accuracy}, ylabel style={font=\small},
    legend style={font=\scriptsize, draw=none, fill=none, at={(0.03,0.97)}, anchor=north west},
    legend cell align=left,
  ]
    \addlegendimage{area legend, draw=colorFreeInc, fill=colorFreeInc!30}
    \addlegendentry{Free}
    \addlegendimage{area legend, draw=colorREPLInc, fill=colorREPLInc!30}
    \addlegendentry{REPL}
    \draw[colorFreeInc, line width=0.6pt] (axis cs:0.8,0.5888) -- (axis cs:0.8,0.6228);
    \draw[colorFreeInc, line width=0.6pt] (axis cs:0.8,0.6620) -- (axis cs:0.8,0.7019);
    \draw[colorFreeInc, line width=0.6pt] (axis cs:0.7200000000000001,0.5888) -- (axis cs:0.88,0.5888);
    \draw[colorFreeInc, line width=0.6pt] (axis cs:0.7200000000000001,0.7019) -- (axis cs:0.88,0.7019);
    \draw[colorFreeInc, fill=colorFreeInc!30, line width=0.6pt] (axis cs:0.64,0.6228) rectangle (axis cs:0.9600000000000001,0.6620);
    \draw[colorFreeInc, line width=1.1pt] (axis cs:0.64,0.6421) -- (axis cs:0.9600000000000001,0.6421);
    \node[above, font=\scriptsize, inner sep=1.5pt] at (axis cs:0.8,0.7019) {SD 3.2};
    \draw[colorREPLInc, line width=0.6pt] (axis cs:1.2,0.5952) -- (axis cs:1.2,0.6359);
    \draw[colorREPLInc, line width=0.6pt] (axis cs:1.2,0.6991) -- (axis cs:1.2,0.7626);
    \draw[colorREPLInc, line width=0.6pt] (axis cs:1.1199999999999999,0.5952) -- (axis cs:1.28,0.5952);
    \draw[colorREPLInc, line width=0.6pt] (axis cs:1.1199999999999999,0.7626) -- (axis cs:1.28,0.7626);
    \draw[colorREPLInc, fill=colorREPLInc!30, line width=0.6pt] (axis cs:1.04,0.6359) rectangle (axis cs:1.3599999999999999,0.6991);
    \draw[colorREPLInc, line width=1.1pt] (axis cs:1.04,0.6677) -- (axis cs:1.3599999999999999,0.6677);
    \node[above, font=\scriptsize, inner sep=1.5pt] at (axis cs:1.2,0.7626) {SD 4.9};
    \draw[colorFreeInc, line width=0.6pt] (axis cs:1.8,0.8082) -- (axis cs:1.8,0.8371);
    \draw[colorFreeInc, line width=0.6pt] (axis cs:1.8,0.8706) -- (axis cs:1.8,0.8894);
    \draw[colorFreeInc, line width=0.6pt] (axis cs:1.72,0.8082) -- (axis cs:1.8800000000000001,0.8082);
    \draw[colorFreeInc, line width=0.6pt] (axis cs:1.72,0.8894) -- (axis cs:1.8800000000000001,0.8894);
    \draw[colorFreeInc, fill=colorFreeInc!30, line width=0.6pt] (axis cs:1.6400000000000001,0.8371) rectangle (axis cs:1.96,0.8706);
    \draw[colorFreeInc, line width=1.1pt] (axis cs:1.6400000000000001,0.8532) -- (axis cs:1.96,0.8532);
    \node[above, font=\scriptsize, inner sep=1.5pt] at (axis cs:1.8,0.8894) {SD 2.5};
    \draw[colorREPLInc, line width=0.6pt] (axis cs:2.2,0.8574) -- (axis cs:2.2,0.9036);
    \draw[colorREPLInc, line width=0.6pt] (axis cs:2.2,0.9334) -- (axis cs:2.2,0.9467);
    \draw[colorREPLInc, line width=0.6pt] (axis cs:2.12,0.8574) -- (axis cs:2.2800000000000002,0.8574);
    \draw[colorREPLInc, line width=0.6pt] (axis cs:2.12,0.9467) -- (axis cs:2.2800000000000002,0.9467);
    \draw[colorREPLInc, fill=colorREPLInc!30, line width=0.6pt] (axis cs:2.04,0.9036) rectangle (axis cs:2.3600000000000003,0.9334);
    \draw[colorREPLInc, line width=1.1pt] (axis cs:2.04,0.9247) -- (axis cs:2.3600000000000003,0.9247);
    \node[above, font=\scriptsize, inner sep=1.5pt] at (axis cs:2.2,0.9467) {SD 2.7};
  \nextgroupplot[
    title={\textbf{low disclosure}}, title style={font=\small},
    xmin=0.5, xmax=2.5, ymin=0.3, ymax=1.05,
    xtick={1,2}, xticklabels={none,high}, typeset ticklabels with strut,
    xlabel={reasoning effort}, xlabel style={font=\small},
    tick label style={font=\footnotesize}, grid=major, grid style={gray!18},
  ]
    \draw[colorFreeInc, line width=0.6pt] (axis cs:0.8,0.3735) -- (axis cs:0.8,0.4354);
    \draw[colorFreeInc, line width=0.6pt] (axis cs:0.8,0.5068) -- (axis cs:0.8,0.5825);
    \draw[colorFreeInc, line width=0.6pt] (axis cs:0.7200000000000001,0.3735) -- (axis cs:0.88,0.3735);
    \draw[colorFreeInc, line width=0.6pt] (axis cs:0.7200000000000001,0.5825) -- (axis cs:0.88,0.5825);
    \draw[colorFreeInc, fill=colorFreeInc!30, line width=0.6pt] (axis cs:0.64,0.4354) rectangle (axis cs:0.9600000000000001,0.5068);
    \draw[colorFreeInc, line width=1.1pt] (axis cs:0.64,0.4702) -- (axis cs:0.9600000000000001,0.4702);
    \node[above, font=\scriptsize, inner sep=1.5pt] at (axis cs:0.8,0.5825) {SD 5.9};
    \draw[colorREPLInc, line width=0.6pt] (axis cs:1.2,0.3614) -- (axis cs:1.2,0.4301);
    \draw[colorREPLInc, line width=0.6pt] (axis cs:1.2,0.5087) -- (axis cs:1.2,0.5825);
    \draw[colorREPLInc, line width=0.6pt] (axis cs:1.1199999999999999,0.3614) -- (axis cs:1.28,0.3614);
    \draw[colorREPLInc, line width=0.6pt] (axis cs:1.1199999999999999,0.5825) -- (axis cs:1.28,0.5825);
    \draw[colorREPLInc, fill=colorREPLInc!30, line width=0.6pt] (axis cs:1.04,0.4301) rectangle (axis cs:1.3599999999999999,0.5087);
    \draw[colorREPLInc, line width=1.1pt] (axis cs:1.04,0.4711) -- (axis cs:1.3599999999999999,0.4711);
    \node[above, font=\scriptsize, inner sep=1.5pt] at (axis cs:1.2,0.5825) {SD 6.4};
    \draw[colorFreeInc, line width=0.6pt] (axis cs:1.8,0.7518) -- (axis cs:1.8,0.7742);
    \draw[colorFreeInc, line width=0.6pt] (axis cs:1.8,0.8005) -- (axis cs:1.8,0.8261);
    \draw[colorFreeInc, line width=0.6pt] (axis cs:1.72,0.7518) -- (axis cs:1.8800000000000001,0.7518);
    \draw[colorFreeInc, line width=0.6pt] (axis cs:1.72,0.8261) -- (axis cs:1.8800000000000001,0.8261);
    \draw[colorFreeInc, fill=colorFreeInc!30, line width=0.6pt] (axis cs:1.6400000000000001,0.7742) rectangle (axis cs:1.96,0.8005);
    \draw[colorFreeInc, line width=1.1pt] (axis cs:1.6400000000000001,0.7876) -- (axis cs:1.96,0.7876);
    \node[above, font=\scriptsize, inner sep=1.5pt] at (axis cs:1.8,0.8261) {SD 2.1};
    \draw[colorREPLInc, line width=0.6pt] (axis cs:2.2,0.8577) -- (axis cs:2.2,0.8804);
    \draw[colorREPLInc, line width=0.6pt] (axis cs:2.2,0.9047) -- (axis cs:2.2,0.9243);
    \draw[colorREPLInc, line width=0.6pt] (axis cs:2.12,0.8577) -- (axis cs:2.2800000000000002,0.8577);
    \draw[colorREPLInc, line width=0.6pt] (axis cs:2.12,0.9243) -- (axis cs:2.2800000000000002,0.9243);
    \draw[colorREPLInc, fill=colorREPLInc!30, line width=0.6pt] (axis cs:2.04,0.8804) rectangle (axis cs:2.3600000000000003,0.9047);
    \draw[colorREPLInc, line width=1.1pt] (axis cs:2.04,0.8928) -- (axis cs:2.3600000000000003,0.8928);
    \node[above, font=\scriptsize, inner sep=1.5pt] at (axis cs:2.2,0.9243) {SD 1.9};
\end{groupplot}
\end{tikzpicture}
\par
  \caption{\textbf{Exploration variance.} Each setting explored five times per tool set (other settings at their defaults). A box shows the eight-tool-set averages of single runs (one of the five runs per tool set; all $5^8$ combinations): middle 50\% (line: median), whiskers: middle 95\%. Labels: a single run's SD, in accuracy points.}
  \label{fig:exploration-variance}
\end{figure*}
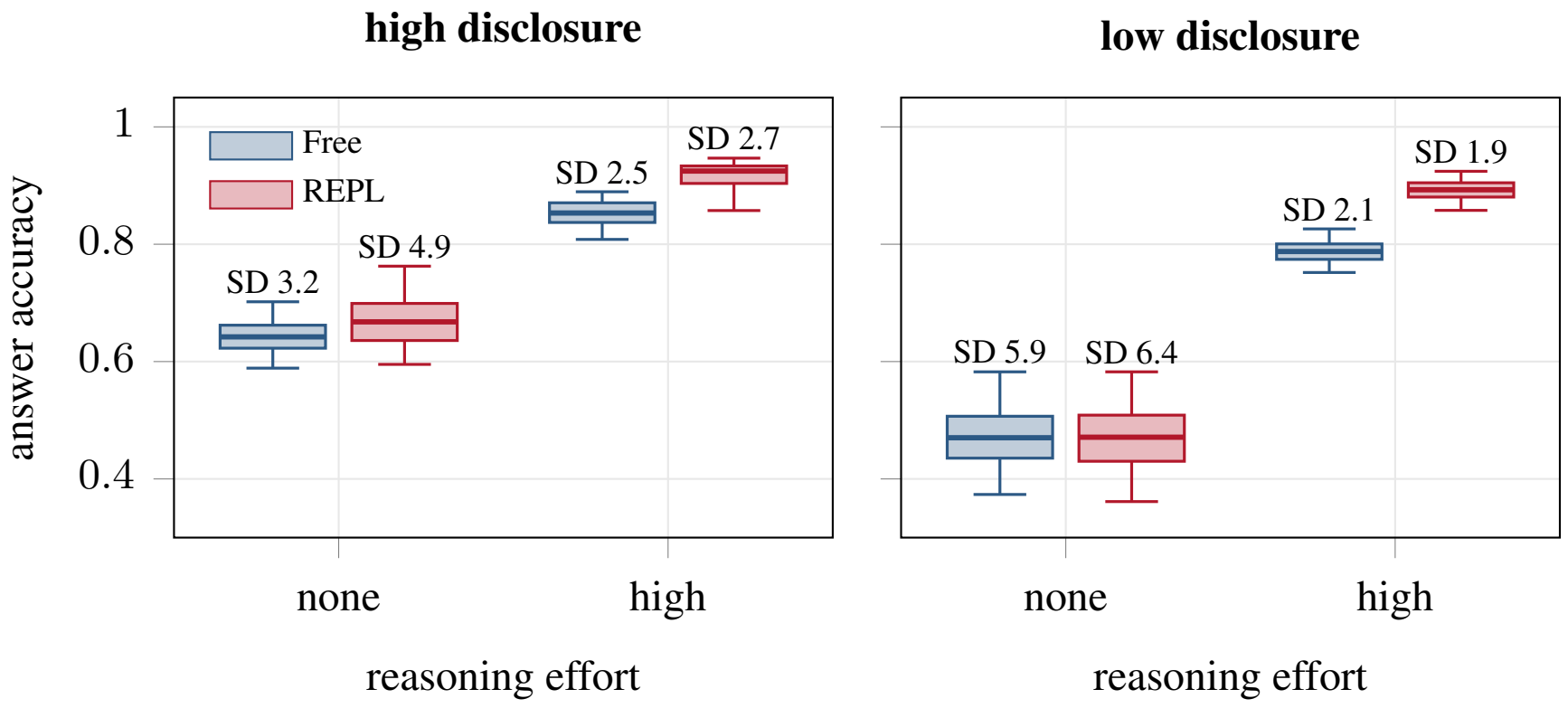
\paragraph{Variance estimation}
\begin{table*}[t]
    \centering
  \footnotesize
  \begin{tabular}{lcccccccc}
  \toprule
  & \multicolumn{4}{c}{high disclosure} & \multicolumn{4}{c}{low disclosure} \\
  \cmidrule(lr){2-5} \cmidrule(lr){6-9}
  Agent (effort) & mean & SD (measured) & SD (model) & 95\% of runs & mean & SD (measured) & SD (model) & 95\% of runs \\
  \midrule
  Free (none) & 64.3 & 3.2 & 4.9 & [58.9, 70.2] & 47.2 & 5.9 & 5.3 & [37.3, 58.3] \\
  Free (high) & 85.3 & 2.5 & 2.2 & [80.8, 88.9] & 78.8 & 2.1 & 2.5 & [75.2, 82.6] \\
  REPL (none) & 67.0 & 4.9 & 5.2 & [59.5, 76.3] & 47.0 & 6.4 & 5.3 & [36.1, 58.2] \\
  REPL (high) & 91.6 & 2.7 & 1.8 & [85.7, 94.7] & 89.2 & 1.9 & 1.9 & [85.8, 92.4] \\
  \bottomrule
  \end{tabular}
\par

  \caption{Exploration variance of the settings in Figure~\ref{fig:exploration-variance}, in accuracy points. Mean: over all five runs. SD (measured): how much a single run's eight-tool-set average varies, from the five runs. SD (model): the same, predicted from accuracy alone by the model behind the error bars of Figure~\ref{fig:exploration-ablation-headline-sweeps}. 95\% of runs: the range holding 95\% of single-run averages (the whiskers of Figure~\ref{fig:exploration-variance}).}
  \label{tab:exploration-variance}
\end{table*}
\label{app:exploration-variance}
Exploration results may vary greatly depending on random variance in the inference procedure (exploration runs are stochastic).
We wish to estimate this variance, but doing so for every ablated setting would be prohibitively expensive.
We repeat exploration five times for the Free and REPL agents at reasoning none and high, on all eight tool sets (two datasets $\times$ four operations) and both disclosure levels, giving 64 groups of five runs.
\Cref{fig:exploration-variance} shows boxplots for this variance and \Cref{tab:exploration-variance} summarizes them.
A single toolset's average accuracy varies with a standard deviation of 3.2--6.4 accuracy points at reasoning none and 1.9--2.7 points at high reasoning.

In \Cref{fig:exploration-ablation-headline-sweeps}, we apply the binomial form to estimate each run's variance from these numbers.
We compute the standard deviation of a tool set's accuracy across exploration runs, $k\sqrt{p(1-p)}$ for accuracy $p$.
The binomial standard deviation sets $k = 1 / \sqrt{n}$, where $n$ is the number of test questions.
However, because one exploration can change the outcome in many test questions in a way that is correlated, the independence assumption does not apply.
That is, for a given hidden constraint, if it is documented, it may flip a \textit{set} of test questions involving that tool from incorrect to correct.
Instead, we estimate $k$ empirically with least squares on the variances: $\hat k^2 = \sum_g x_g s_g^2 / \sum_g x_g^2$ with $x_g = p_g(1-p_g)$, separately for each reasoning level, where $p_g$ is the mean of a group and $s^{2}_g$ is its sample variance.
We are essentially trading the incorrect independence assumption for the assumption that the average correlation between questions within a run is constant across accuracy levels and across settings, for a given reasoning level.
This gives $k = 0.32$ at reasoning none and $0.20$ at high, so a single run carries about as much information as $1/k^2 \approx 10$ and $25$ independent questions, respectively.
Fitting Free and REPL separately gives similar values (none: $0.31$ vs.\ $0.35$, respectively and high: $0.19$ vs.\ $0.22$, respectively) and does not improve the fit ($p=0.31$), so we use one $k$ per reasoning level.

Finally, we get 95\% confidence intervals on other points, each the mean accuracy over 8 toolsets with accuracies $p_1,\dots,p_8$: the standard error of the mean is $\frac{1}{8}\sqrt{\sum_{t=1}^{8} \hat k^2\, p_t(1-p_t)}$, where $p_t$ is the accuracy on toolset $t$.
Multiplying by 1.96 gives us the 95\% CI.

\paragraph{Truncation}
In \Cref{fig:ablation-record-truncation}, we show on the left that when truncation is set to 50 we do not observe the majority of the records.
The middle subplot shows that this is largely due to a few outlier tool-calls, but almost 80\% of tool-calls show their full responses.
On the right, we show that all truncation budgets stay well within a frontier model's typical context limit under default hyperparameters.

\begin{figure*}[t]
  \input{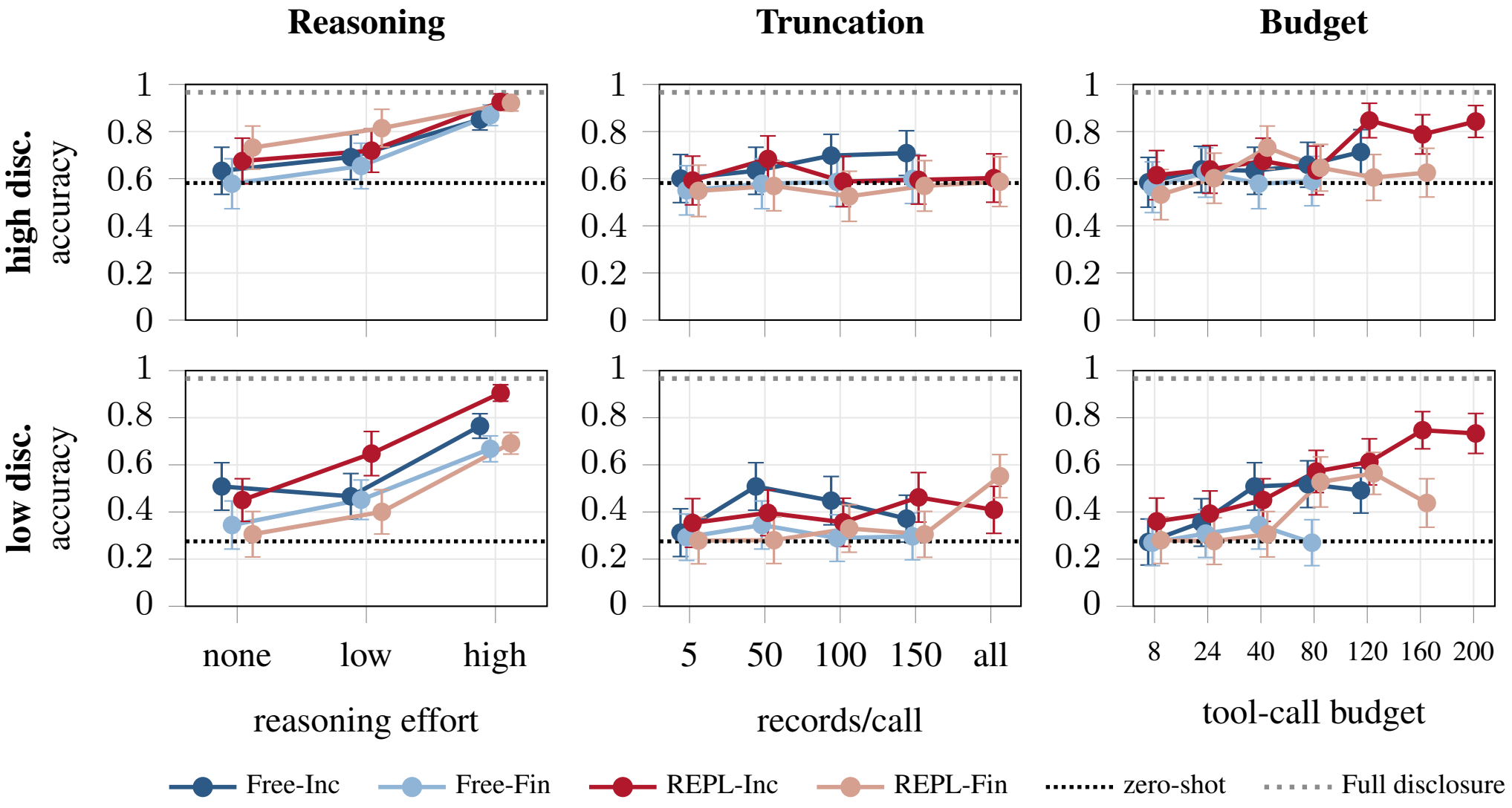}
  \caption{\textbf{Incremental vs.\ final documentation.} The exploration results of Figure~\ref{fig:exploration-ablation-headline-sweeps} for the Free and REPL agents comparing the incremental versus finalization modes. Settings, models, and reference lines are as in Figure~\ref{fig:exploration-ablation-headline-sweeps}.}
  \label{fig:exploration-inc-vs-fin}
\end{figure*}
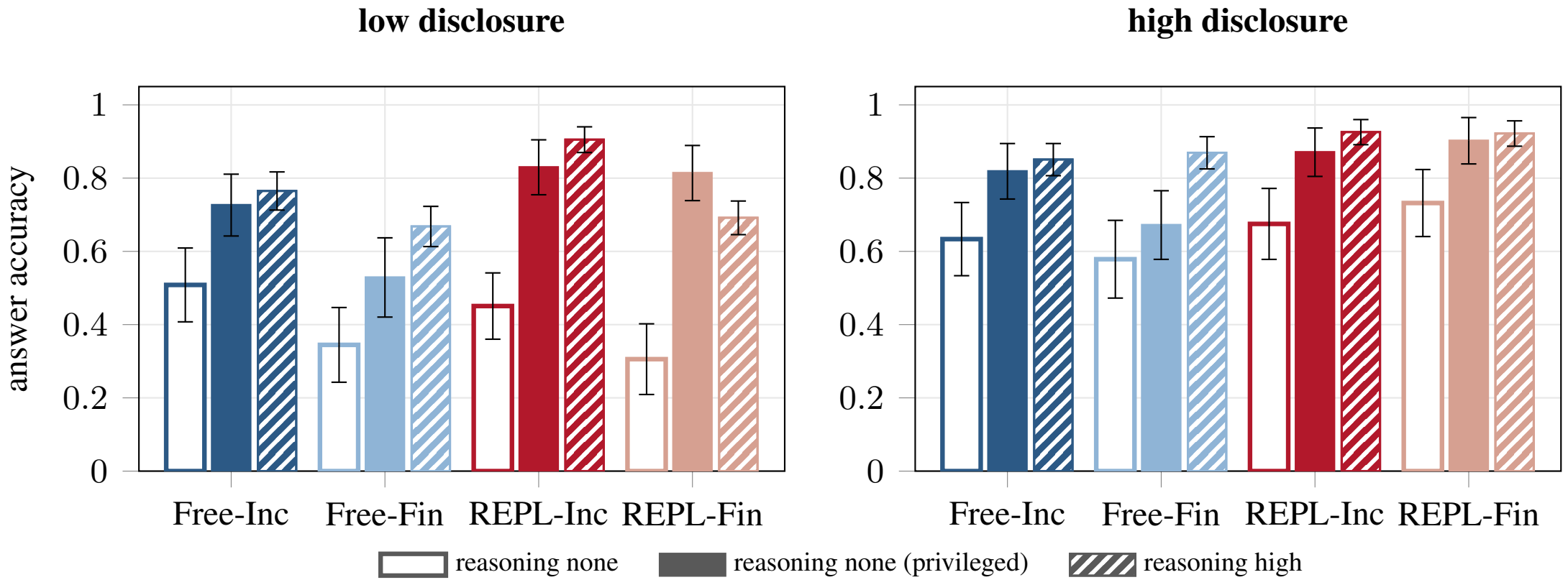
\begin{figure*}[t]
  \centering
\ifcsname pgf@pattern@name@widestripes\endcsname\else\pgfdeclarepatternformonly{widestripes}{\pgfqpoint{-1pt}{-1pt}}{\pgfqpoint{5pt}{5pt}}{\pgfqpoint{4pt}{4pt}}{\pgfsetlinewidth{1.1pt}\pgfpathmoveto{\pgfqpoint{-1pt}{-1pt}}\pgfpathlineto{\pgfqpoint{5pt}{5pt}}\pgfusepath{stroke}}\fi
\definecolor{colorFreeInc}{HTML}{2C5985}
\definecolor{colorFreeFin}{HTML}{8FB4D6}
\definecolor{colorREPLInc}{HTML}{B2182B}
\definecolor{colorREPLFin}{HTML}{D6A091}
\begin{tikzpicture}
\begin{groupplot}[
    tick align=outside, xtick pos=bottom, ytick pos=left,
    group style={group size=2 by 1, horizontal sep=1.2cm},
    width=0.47\textwidth, height=0.32\textwidth,
]
  \nextgroupplot[
    title={\textbf{low disclosure}}, title style={font=\small, at={(0.5,1.02)}, anchor=south, text height=1.6ex, text depth=0.5ex},
    ybar, ymin=0, ymax=1.05, ytick={0,0.2,0.4,0.6,0.8,1},
    xtick={1,2,3,4},
    xticklabels={{Free-Inc},{Free-Fin},{REPL-Inc},{REPL-Fin}},
    xmin=0.4, xmax=4.6,
    x tick label style={rotate=0, anchor=north, font=\footnotesize},
    tick label style={font=\footnotesize}, grid=major, grid style={gray!18},
    ylabel={answer accuracy}, ylabel style={font=\small},
  ]
      \addplot[fill=white, draw=colorFreeInc, line width=1.2pt, ybar, bar width=10pt, bar shift=-12pt, forget plot, error bars/.cd, y dir=both, y explicit, error bar style={black}] coordinates {(1, 0.5084) +- (0, 0.1008)};
      \addplot[fill=colorFreeInc, draw=colorFreeInc, line width=0.6pt, ybar, bar width=10pt, bar shift=0pt, forget plot, error bars/.cd, y dir=both, y explicit, error bar style={black}] coordinates {(1, 0.7264) +- (0, 0.0844)};
      \addplot[fill=colorFreeInc, draw=colorFreeInc, line width=0.6pt, postaction={pattern=widestripes, pattern color=white}, ybar, bar width=10pt, bar shift=12pt, forget plot, error bars/.cd, y dir=both, y explicit, error bar style={black}] coordinates {(1, 0.7649) +- (0, 0.0521)};
      \addplot[fill=white, draw=colorFreeFin, line width=1.2pt, ybar, bar width=10pt, bar shift=-12pt, forget plot, error bars/.cd, y dir=both, y explicit, error bar style={black}] coordinates {(2, 0.3447) +- (0, 0.1020)};
      \addplot[fill=colorFreeFin, draw=colorFreeFin, line width=0.6pt, ybar, bar width=10pt, bar shift=0pt, forget plot, error bars/.cd, y dir=both, y explicit, error bar style={black}] coordinates {(2, 0.5288) +- (0, 0.1082)};
      \addplot[fill=colorFreeFin, draw=colorFreeFin, line width=0.6pt, postaction={pattern=widestripes, pattern color=white}, ybar, bar width=10pt, bar shift=12pt, forget plot, error bars/.cd, y dir=both, y explicit, error bar style={black}] coordinates {(2, 0.6680) +- (0, 0.0549)};
      \addplot[fill=white, draw=colorREPLInc, line width=1.2pt, ybar, bar width=10pt, bar shift=-12pt, forget plot, error bars/.cd, y dir=both, y explicit, error bar style={black}] coordinates {(3, 0.4507) +- (0, 0.0905)};
      \addplot[fill=colorREPLInc, draw=colorREPLInc, line width=0.6pt, ybar, bar width=10pt, bar shift=0pt, forget plot, error bars/.cd, y dir=both, y explicit, error bar style={black}] coordinates {(3, 0.8296) +- (0, 0.0750)};
      \addplot[fill=colorREPLInc, draw=colorREPLInc, line width=0.6pt, postaction={pattern=widestripes, pattern color=white}, ybar, bar width=10pt, bar shift=12pt, forget plot, error bars/.cd, y dir=both, y explicit, error bar style={black}] coordinates {(3, 0.9050) +- (0, 0.0351)};
      \addplot[fill=white, draw=colorREPLFin, line width=1.2pt, ybar, bar width=10pt, bar shift=-12pt, forget plot, error bars/.cd, y dir=both, y explicit, error bar style={black}] coordinates {(4, 0.3057) +- (0, 0.0965)};
      \addplot[fill=colorREPLFin, draw=colorREPLFin, line width=0.6pt, ybar, bar width=10pt, bar shift=0pt, forget plot, error bars/.cd, y dir=both, y explicit, error bar style={black}] coordinates {(4, 0.8139) +- (0, 0.0753)};
      \addplot[fill=colorREPLFin, draw=colorREPLFin, line width=0.6pt, postaction={pattern=widestripes, pattern color=white}, ybar, bar width=10pt, bar shift=12pt, forget plot, error bars/.cd, y dir=both, y explicit, error bar style={black}] coordinates {(4, 0.6916) +- (0, 0.0459)};
  \nextgroupplot[
    title={\textbf{high disclosure}}, title style={font=\small, at={(0.5,1.02)}, anchor=south, text height=1.6ex, text depth=0.5ex},
    ybar, ymin=0, ymax=1.05, ytick={0,0.2,0.4,0.6,0.8,1},
    xtick={1,2,3,4},
    xticklabels={{Free-Inc},{Free-Fin},{REPL-Inc},{REPL-Fin}},
    xmin=0.4, xmax=4.6,
    x tick label style={rotate=0, anchor=north, font=\footnotesize},
    tick label style={font=\footnotesize}, grid=major, grid style={gray!18},
    legend style={font=\scriptsize, draw=none, fill=none, at={(-0.11,-0.17)}, anchor=north, legend columns=-1, /tikz/every even column/.append style={column sep=0.3cm}},
  ]
      \addlegendimage{area legend, fill=white, draw=black!65, line width=1.2pt}
      \addlegendentry{reasoning none}
      \addlegendimage{area legend, fill=black!65, draw=black!65, line width=0.6pt}
      \addlegendentry{reasoning none (privileged)}
      \addlegendimage{area legend, fill=black!65, draw=black!65, line width=0.6pt, postaction={pattern=widestripes, pattern color=white}}
      \addlegendentry{reasoning high}
      \addplot[fill=white, draw=colorFreeInc, line width=1.2pt, ybar, bar width=10pt, bar shift=-12pt, forget plot, error bars/.cd, y dir=both, y explicit, error bar style={black}] coordinates {(1, 0.6335) +- (0, 0.0999)};
      \addplot[fill=colorFreeInc, draw=colorFreeInc, line width=0.6pt, ybar, bar width=10pt, bar shift=0pt, forget plot, error bars/.cd, y dir=both, y explicit, error bar style={black}] coordinates {(1, 0.8187) +- (0, 0.0758)};
      \addplot[fill=colorFreeInc, draw=colorFreeInc, line width=0.6pt, postaction={pattern=widestripes, pattern color=white}, ybar, bar width=10pt, bar shift=12pt, forget plot, error bars/.cd, y dir=both, y explicit, error bar style={black}] coordinates {(1, 0.8506) +- (0, 0.0439)};
      \addplot[fill=white, draw=colorFreeFin, line width=1.2pt, ybar, bar width=10pt, bar shift=-12pt, forget plot, error bars/.cd, y dir=both, y explicit, error bar style={black}] coordinates {(2, 0.5786) +- (0, 0.1061)};
      \addplot[fill=colorFreeFin, draw=colorFreeFin, line width=0.6pt, ybar, bar width=10pt, bar shift=0pt, forget plot, error bars/.cd, y dir=both, y explicit, error bar style={black}] coordinates {(2, 0.6719) +- (0, 0.0937)};
      \addplot[fill=colorFreeFin, draw=colorFreeFin, line width=0.6pt, postaction={pattern=widestripes, pattern color=white}, ybar, bar width=10pt, bar shift=12pt, forget plot, error bars/.cd, y dir=both, y explicit, error bar style={black}] coordinates {(2, 0.8692) +- (0, 0.0440)};
      \addplot[fill=white, draw=colorREPLInc, line width=1.2pt, ybar, bar width=10pt, bar shift=-12pt, forget plot, error bars/.cd, y dir=both, y explicit, error bar style={black}] coordinates {(3, 0.6750) +- (0, 0.0969)};
      \addplot[fill=colorREPLInc, draw=colorREPLInc, line width=0.6pt, ybar, bar width=10pt, bar shift=0pt, forget plot, error bars/.cd, y dir=both, y explicit, error bar style={black}] coordinates {(3, 0.8708) +- (0, 0.0661)};
      \addplot[fill=colorREPLInc, draw=colorREPLInc, line width=0.6pt, postaction={pattern=widestripes, pattern color=white}, ybar, bar width=10pt, bar shift=12pt, forget plot, error bars/.cd, y dir=both, y explicit, error bar style={black}] coordinates {(3, 0.9256) +- (0, 0.0343)};
      \addplot[fill=white, draw=colorREPLFin, line width=1.2pt, ybar, bar width=10pt, bar shift=-12pt, forget plot, error bars/.cd, y dir=both, y explicit, error bar style={black}] coordinates {(4, 0.7320) +- (0, 0.0915)};
      \addplot[fill=colorREPLFin, draw=colorREPLFin, line width=0.6pt, ybar, bar width=10pt, bar shift=0pt, forget plot, error bars/.cd, y dir=both, y explicit, error bar style={black}] coordinates {(4, 0.9021) +- (0, 0.0633)};
      \addplot[fill=colorREPLFin, draw=colorREPLFin, line width=0.6pt, postaction={pattern=widestripes, pattern color=white}, ybar, bar width=10pt, bar shift=12pt, forget plot, error bars/.cd, y dir=both, y explicit, error bar style={black}] coordinates {(4, 0.9218) +- (0, 0.0346)};
\end{groupplot}
\end{tikzpicture}
\par
  \caption{Incremental (Inc) and finalization (Fin) versions of the free and REPL agents: answer accuracy for each agent averaged over the 8 tool sets of each disclosure level run with reasoning set to none, adding the privileged prompt, and setting reasoning to high (without the privileged prompt). Error bars are 95\% intervals for the variation in \Cref{fig:exploration-variance}.}
  \label{fig:exploration-privileged-vs-reasoning-inc-fin}
\end{figure*}
\paragraph{Incremental refinement vs.\ finalization}
\label{sec:inc_v_fin}
We ablate two versions of the free and REPL agents, which differ in how the exploration and refinement steps interleave.
Incremental (-inc) is the setup that appears in the main body experiments.
Here, agents are provided a \texttt{update\_tool} function, which allows them to persist updates to the tool documentation.
In this way, refinement and exploration can be performed incrementally, where tool-calls are often done in batches between refinements.
This encourages the agents to make updates, and condition future exploration and reasoning on those updates.
Finalization (-fin) agents instead explore until they exhaust their tool-calls or choose to respond with a \texttt{finished} state.
Then, they are prompted to write all tool-refinements in one step, thus forcing them to first fully explore, and then refine tools.
In \Cref{fig:exploration-inc-vs-fin} we reproduce the main plot \Cref{fig:exploration-ablation-headline-sweeps} with finalization and incremental versions of both agents.
We apply the incremental variance found in \Cref{app:exploration-variance} to both versions of each agent.
We find that the incremental version of each agent performs as well as or better than the finalization version in almost all settings.
In \Cref{fig:exploration-privileged-vs-reasoning-inc-fin} we show that the privileged prompt impacts the finalization agents similarly to incremental, with a bit more variance: the privileged prompt tends to be less helpful for free-fin relative to high reasoning, however for REPL-fin, it performs as well as \textit{or better than} at high reasoning.

\paragraph{Prompting with privileged information}
\label{app:sec:privileged_exploration}
We test a sort of upper bound on agent performance where we leak the information about what documentation issue the agent must learn and document.
Here, we examine to what extent agents can solve this documentation task if they know the precise task.
This is of course typically unrealistic, as if we already knew the systematic issues with our tool documentation, they would likely be much easier to fix without the help of an LLM.
We append the prompt in \Cref{fig:exploration-privileged-prompt} to each agent's system prompt and rerun our experiment in default settings.
In \Cref{fig:exploration-privileged-vs-reasoning}, we show that adding this prompt leads to a huge boost in performance, nearly recovering the performance when reasoning is set to high.
The differences may be within noise according to the (lossy) variance estimation we apply (\Cref{app:exploration-variance}.
REPL at \textsc{low} disclosure increases 37.9 absolute accuracy points over the original prompt, recovering 83\% of the gain in performance from setting reasoning to high.
For the free agent, the gap from privileged to high reasoning is even smaller.
\Cref{fig:exploration-privileged-vs-reasoning-tokens} shows the exploration tokens of these runs.

\begin{figure}[H]
  \input{latex/prompts/exploration_privileged_prompt}
  \caption{The privileged prompt, appended to the system prompt of each agent.}
  \label{fig:exploration-privileged-prompt}
\end{figure}

\begin{figure*}[t]
  \centering
\ifcsname pgf@pattern@name@widestripes\endcsname\else\pgfdeclarepatternformonly{widestripes}{\pgfqpoint{-1pt}{-1pt}}{\pgfqpoint{5pt}{5pt}}{\pgfqpoint{4pt}{4pt}}{\pgfsetlinewidth{1.1pt}\pgfpathmoveto{\pgfqpoint{-1pt}{-1pt}}\pgfpathlineto{\pgfqpoint{5pt}{5pt}}\pgfusepath{stroke}}\fi
\definecolor{colorFreeInc}{HTML}{2C5985}
\definecolor{colorREPLInc}{HTML}{B2182B}
\begin{tikzpicture}
\begin{groupplot}[
    tick align=outside, xtick pos=bottom, ytick pos=left,
    group style={group size=2 by 1, horizontal sep=1.2cm},
    width=0.47\textwidth, height=0.32\textwidth,
]
  \nextgroupplot[
    title={\textbf{low disclosure}}, title style={font=\small, at={(0.5,1.02)}, anchor=south, text height=1.6ex, text depth=0.5ex},
    ybar, ymin=0, ymax=1.05, ytick={0,0.2,0.4,0.6,0.8,1},
    xtick={1,2},
    xticklabels={{Free},{REPL}},
    xmin=0.4, xmax=2.6,
    x tick label style={rotate=0, anchor=north, font=\footnotesize},
    tick label style={font=\footnotesize}, grid=major, grid style={gray!18},
    ylabel={answer accuracy}, ylabel style={font=\small},
  ]
      \addplot[fill=white, draw=colorFreeInc, line width=1.2pt, ybar, bar width=10pt, bar shift=-12pt, forget plot, error bars/.cd, y dir=both, y explicit, error bar style={black}] coordinates {(1, 0.5084) +- (0, 0.1008)};
      \addplot[fill=colorFreeInc, draw=colorFreeInc, line width=0.6pt, ybar, bar width=10pt, bar shift=0pt, forget plot, error bars/.cd, y dir=both, y explicit, error bar style={black}] coordinates {(1, 0.7264) +- (0, 0.0844)};
      \addplot[fill=colorFreeInc, draw=colorFreeInc, line width=0.6pt, postaction={pattern=widestripes, pattern color=white}, ybar, bar width=10pt, bar shift=12pt, forget plot, error bars/.cd, y dir=both, y explicit, error bar style={black}] coordinates {(1, 0.7649) +- (0, 0.0521)};
      \addplot[fill=white, draw=colorREPLInc, line width=1.2pt, ybar, bar width=10pt, bar shift=-12pt, forget plot, error bars/.cd, y dir=both, y explicit, error bar style={black}] coordinates {(2, 0.4507) +- (0, 0.0905)};
      \addplot[fill=colorREPLInc, draw=colorREPLInc, line width=0.6pt, ybar, bar width=10pt, bar shift=0pt, forget plot, error bars/.cd, y dir=both, y explicit, error bar style={black}] coordinates {(2, 0.8296) +- (0, 0.0750)};
      \addplot[fill=colorREPLInc, draw=colorREPLInc, line width=0.6pt, postaction={pattern=widestripes, pattern color=white}, ybar, bar width=10pt, bar shift=12pt, forget plot, error bars/.cd, y dir=both, y explicit, error bar style={black}] coordinates {(2, 0.9050) +- (0, 0.0351)};
  \nextgroupplot[
    title={\textbf{high disclosure}}, title style={font=\small, at={(0.5,1.02)}, anchor=south, text height=1.6ex, text depth=0.5ex},
    ybar, ymin=0, ymax=1.05, ytick={0,0.2,0.4,0.6,0.8,1},
    xtick={1,2},
    xticklabels={{Free},{REPL}},
    xmin=0.4, xmax=2.6,
    x tick label style={rotate=0, anchor=north, font=\footnotesize},
    tick label style={font=\footnotesize}, grid=major, grid style={gray!18},
    legend style={font=\scriptsize, draw=none, fill=none, at={(-0.11,-0.17)}, anchor=north, legend columns=-1, /tikz/every even column/.append style={column sep=0.3cm}},
  ]
      \addlegendimage{area legend, fill=white, draw=black!65, line width=1.2pt}
      \addlegendentry{reasoning none}
      \addlegendimage{area legend, fill=black!65, draw=black!65, line width=0.6pt}
      \addlegendentry{reasoning none (privileged)}
      \addlegendimage{area legend, fill=black!65, draw=black!65, line width=0.6pt, postaction={pattern=widestripes, pattern color=white}}
      \addlegendentry{reasoning high}
      \addplot[fill=white, draw=colorFreeInc, line width=1.2pt, ybar, bar width=10pt, bar shift=-12pt, forget plot, error bars/.cd, y dir=both, y explicit, error bar style={black}] coordinates {(1, 0.6335) +- (0, 0.0999)};
      \addplot[fill=colorFreeInc, draw=colorFreeInc, line width=0.6pt, ybar, bar width=10pt, bar shift=0pt, forget plot, error bars/.cd, y dir=both, y explicit, error bar style={black}] coordinates {(1, 0.8187) +- (0, 0.0758)};
      \addplot[fill=colorFreeInc, draw=colorFreeInc, line width=0.6pt, postaction={pattern=widestripes, pattern color=white}, ybar, bar width=10pt, bar shift=12pt, forget plot, error bars/.cd, y dir=both, y explicit, error bar style={black}] coordinates {(1, 0.8506) +- (0, 0.0439)};
      \addplot[fill=white, draw=colorREPLInc, line width=1.2pt, ybar, bar width=10pt, bar shift=-12pt, forget plot, error bars/.cd, y dir=both, y explicit, error bar style={black}] coordinates {(2, 0.6750) +- (0, 0.0969)};
      \addplot[fill=colorREPLInc, draw=colorREPLInc, line width=0.6pt, ybar, bar width=10pt, bar shift=0pt, forget plot, error bars/.cd, y dir=both, y explicit, error bar style={black}] coordinates {(2, 0.8708) +- (0, 0.0661)};
      \addplot[fill=colorREPLInc, draw=colorREPLInc, line width=0.6pt, postaction={pattern=widestripes, pattern color=white}, ybar, bar width=10pt, bar shift=12pt, forget plot, error bars/.cd, y dir=both, y explicit, error bar style={black}] coordinates {(2, 0.9256) +- (0, 0.0343)};
\end{groupplot}
\end{tikzpicture}
\par
  \caption{Incremental free and REPL agents: answer accuracy for each agent averaged over the 8 tool sets of each disclosure level run with reasoning set to none, adding the privileged prompt, and setting reasoning to high (without the privileged prompt). Error bars are 95\% intervals for the variation in \Cref{fig:exploration-variance}.}
  \label{fig:exploration-privileged-vs-reasoning}
\end{figure*}
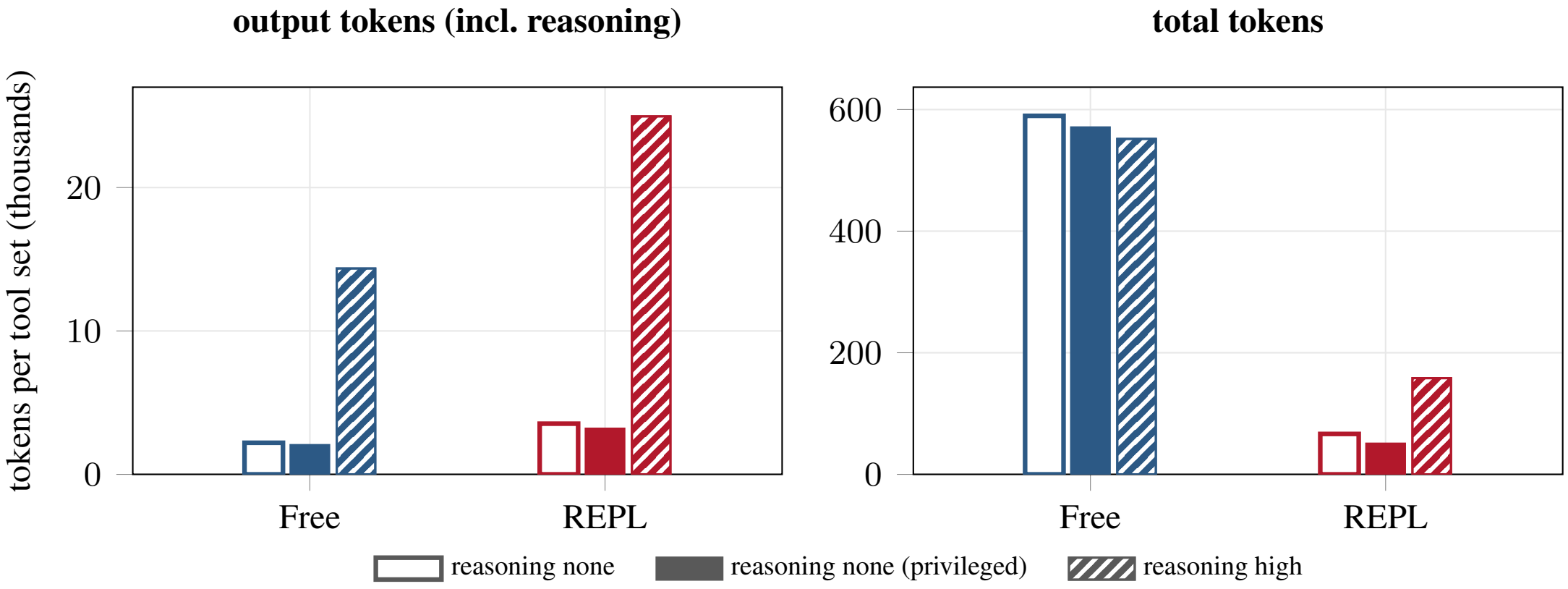
\begin{figure*}[t]
  \centering
\ifcsname pgf@pattern@name@widestripes\endcsname\else\pgfdeclarepatternformonly{widestripes}{\pgfqpoint{-1pt}{-1pt}}{\pgfqpoint{5pt}{5pt}}{\pgfqpoint{4pt}{4pt}}{\pgfsetlinewidth{1.1pt}\pgfpathmoveto{\pgfqpoint{-1pt}{-1pt}}\pgfpathlineto{\pgfqpoint{5pt}{5pt}}\pgfusepath{stroke}}\fi
\definecolor{colorFreeInc}{HTML}{2C5985}
\definecolor{colorREPLInc}{HTML}{B2182B}
\begin{tikzpicture}
\begin{groupplot}[
    tick align=outside, xtick pos=bottom, ytick pos=left,
    group style={group size=2 by 1, horizontal sep=1.2cm},
    width=0.47\textwidth, height=0.32\textwidth,
]
  \nextgroupplot[
    title={\textbf{output tokens (incl.\ reasoning)}}, title style={font=\small, at={(0.5,1.02)}, anchor=south, text height=1.6ex, text depth=0.5ex},
    ybar, ymin=0, ymax=27.0,
    xtick={1,2},
    xticklabels={{Free},{REPL}},
    xmin=0.4, xmax=2.6,
    x tick label style={rotate=0, anchor=north, font=\footnotesize},
    tick label style={font=\footnotesize}, grid=major, grid style={gray!18},
    ylabel={tokens per tool set (thousands)}, ylabel style={font=\small},
  ]
      \addplot[fill=white, draw=colorFreeInc, line width=1.2pt, ybar, bar width=10pt, bar shift=-12pt, forget plot] coordinates {(1, 2.2019)};
      \addplot[fill=colorFreeInc, draw=colorFreeInc, line width=0.6pt, ybar, bar width=10pt, bar shift=0pt, forget plot] coordinates {(1, 2.0349)};
      \addplot[fill=colorFreeInc, draw=colorFreeInc, line width=0.6pt, postaction={pattern=widestripes, pattern color=white}, ybar, bar width=10pt, bar shift=12pt, forget plot] coordinates {(1, 14.3503)};
      \addplot[fill=white, draw=colorREPLInc, line width=1.2pt, ybar, bar width=10pt, bar shift=-12pt, forget plot] coordinates {(2, 3.5339)};
      \addplot[fill=colorREPLInc, draw=colorREPLInc, line width=0.6pt, ybar, bar width=10pt, bar shift=0pt, forget plot] coordinates {(2, 3.1799)};
      \addplot[fill=colorREPLInc, draw=colorREPLInc, line width=0.6pt, postaction={pattern=widestripes, pattern color=white}, ybar, bar width=10pt, bar shift=12pt, forget plot] coordinates {(2, 24.9600)};
  \nextgroupplot[
    title={\textbf{total tokens}}, title style={font=\small, at={(0.5,1.02)}, anchor=south, text height=1.6ex, text depth=0.5ex},
    ybar, ymin=0, ymax=636.8,
    xtick={1,2},
    xticklabels={{Free},{REPL}},
    xmin=0.4, xmax=2.6,
    x tick label style={rotate=0, anchor=north, font=\footnotesize},
    tick label style={font=\footnotesize}, grid=major, grid style={gray!18},
    legend style={font=\scriptsize, draw=none, fill=none, at={(-0.11,-0.17)}, anchor=north, legend columns=-1, /tikz/every even column/.append style={column sep=0.3cm}},
  ]
      \addlegendimage{area legend, fill=white, draw=black!65, line width=1.2pt}
      \addlegendentry{reasoning none}
      \addlegendimage{area legend, fill=black!65, draw=black!65, line width=0.6pt}
      \addlegendentry{reasoning none (privileged)}
      \addlegendimage{area legend, fill=black!65, draw=black!65, line width=0.6pt, postaction={pattern=widestripes, pattern color=white}}
      \addlegendentry{reasoning high}
      \addplot[fill=white, draw=colorFreeInc, line width=1.2pt, ybar, bar width=10pt, bar shift=-12pt, forget plot] coordinates {(1, 589.6406)};
      \addplot[fill=colorFreeInc, draw=colorFreeInc, line width=0.6pt, ybar, bar width=10pt, bar shift=0pt, forget plot] coordinates {(1, 570.4642)};
      \addplot[fill=colorFreeInc, draw=colorFreeInc, line width=0.6pt, postaction={pattern=widestripes, pattern color=white}, ybar, bar width=10pt, bar shift=12pt, forget plot] coordinates {(1, 551.5483)};
      \addplot[fill=white, draw=colorREPLInc, line width=1.2pt, ybar, bar width=10pt, bar shift=-12pt, forget plot] coordinates {(2, 66.4759)};
      \addplot[fill=colorREPLInc, draw=colorREPLInc, line width=0.6pt, ybar, bar width=10pt, bar shift=0pt, forget plot] coordinates {(2, 50.3661)};
      \addplot[fill=colorREPLInc, draw=colorREPLInc, line width=0.6pt, postaction={pattern=widestripes, pattern color=white}, ybar, bar width=10pt, bar shift=12pt, forget plot] coordinates {(2, 158.1728)};
\end{groupplot}
\end{tikzpicture}
\par
  \caption{Exploration tokens per tool set for the explorations of Figure~\ref{fig:exploration-privileged-vs-reasoning}, averaged over all 16 tool sets.}
  \label{fig:exploration-privileged-vs-reasoning-tokens}
\end{figure*}
\paragraph{Exploration without records}
\label{sec:app_explr_no_records}
In \Cref{tab:ablation-no-records} we show that exploration is ineffective if the API does not reveal database records that the tools functioned over.
When the additional (possibly truncated) records are no longer available, there does not seem to be a consistent increase in accuracy over the zero-shot baseline with no exploration, whereas with records on at default settings there is a clear increase in performance.

However, when we apply the privileged prompt, there is a rather large, meaningful increase in performance (though not to the level of ``records on'').
This suggests that reasoning over the tool responses even without observing records from the database, an agent is able to learn and document some of the constraints.
It is very likely that this requires careful, targeted, tool-calls that systematically compare counts of database records based on a prior hypothesis about constraints, rather than simply aggregating data.

\begin{figure*}[t]
  \centering
\definecolor{colorDRAFT}{HTML}{7E5AA2}
\definecolor{colorFreeInc}{HTML}{2C5985}
\definecolor{colorREPLInc}{HTML}{B2182B}
\begin{tikzpicture}
\begin{groupplot}[
    tick align=outside, xtick pos=bottom, ytick pos=left,
    group style={group size=3 by 2, horizontal sep=1.7cm, vertical sep=0.9cm},
    width=0.32\textwidth, height=0.32\textwidth,
]
  \nextgroupplot[
    title={\textbf{Budget used vs.\ available}}, title style={font=\small},
    ylabel={\textbf{high disc.}\\tool calls used}, ylabel style={font=\small, align=center},
    xmin=0, xmax=7.5, ymin=0, ymax=7.5,
    xtick={1,2,3,4,5,6,7}, xticklabels={8,24,40,80,120,160,200},
    ytick={1,2,3,4,5,6,7}, yticklabels={8,24,40,80,120,160,200},
    axis equal image,
    tick label style={font=\scriptsize},
    grid=major, grid style={gray!18},
  ]
      \addplot[dashed, gray, line width=0.8pt, forget plot] coordinates {(0,0) (7.5,7.5)};
      \addplot[color=colorREPLInc, mark=*, mark size=2.6pt, mark options={fill=colorREPLInc, draw=colorREPLInc}, line width=1.1pt, forget plot] coordinates {(1,1.000) (2,2.000) (3,2.852) (4,3.744) (5,4.156) (6,4.075) (7,4.372)};
      \addplot[color=colorFreeInc, mark=square*, mark size=2.6pt, mark options={fill=colorFreeInc, draw=colorFreeInc}, line width=1.1pt, forget plot] coordinates {(1,1.000) (2,1.758) (3,1.891) (4,2.078) (5,2.062)};
      \addplot[color=colorDRAFT, mark=triangle, mark size=3.2pt, mark options={fill=white, draw=colorDRAFT, line width=1.1pt}, line width=1.1pt, forget plot] coordinates {(1,1.000) (2,1.984) (3,2.797)};
      \node[gray, font=\scriptsize, anchor=south east, rotate=45] at (axis cs:6.20,6.20) {fully used};
  \nextgroupplot[
    title={\textbf{Fraction exhausting budget}}, title style={font=\small},
    ybar, bar width=0.460,
    ylabel={frac.\ runs exhausted}, ylabel style={font=\small},
    xmin=-0.4, xmax=16.80, ymin=0, ymax=1.0,
    xtick={1.200,3.600,6.000,8.400,10.800,13.200,15.600}, xticklabels={8,24,40,80,120,160,200},
    tick label style={font=\scriptsize},
    legend cell align=left,
    legend image post style={only marks}, legend image code/.code={\draw[mark repeat=1,#1] plot coordinates {(0cm,0cm)};},
    legend style={font=\scriptsize, draw=none, fill=none, legend columns=-1,
        at={(0.5,-0.34)}, anchor=north, /tikz/every even column/.append style={column sep=0.4cm}},
    grid=major, grid style={gray!18},
  ]
      \addplot[ybar, bar width=0.460, bar shift=0pt, fill=colorDRAFT, draw=none, forget plot] coordinates {(0.700,1.000) (3.100,0.750) (5.500,0.250)};
      \addplot[ybar, bar width=0.460, bar shift=0pt, fill=colorFreeInc, draw=none, forget plot] coordinates {(1.200,1.000) (3.600,0.375) (6.000,0.000) (8.150,0.000) (10.550,0.000)};
      \addplot[ybar, bar width=0.460, bar shift=0pt, fill=colorREPLInc, draw=none, forget plot] coordinates {(1.700,1.000) (4.100,1.000) (6.500,0.375) (8.650,0.375) (11.050,0.125) (13.200,0.000) (15.600,0.000)};
      \draw[colorFreeInc, line width=1.4pt] (axis cs:5.770,0) -- (axis cs:6.230,0);
      \draw[colorFreeInc, line width=1.4pt] (axis cs:7.920,0) -- (axis cs:8.380,0);
      \draw[colorFreeInc, line width=1.4pt] (axis cs:10.320,0) -- (axis cs:10.780,0);
      \draw[colorREPLInc, line width=1.4pt] (axis cs:12.970,0) -- (axis cs:13.430,0);
      \draw[colorREPLInc, line width=1.4pt] (axis cs:15.370,0) -- (axis cs:15.830,0);
  \nextgroupplot[
    title={\textbf{Exploration token cost}}, title style={font=\small},
    ymode=log, log origin=infty,
    ylabel={expl.\ tokens / run}, ylabel style={font=\small},
    ymin=1e+04, ymax=1e+07,
    xtick={1,2,3,4,5,6,7}, xticklabels={8,24,40,80,120,160,200},
    xmin=0.5, xmax=7.5,
    tick label style={font=\scriptsize},
    grid=major, grid style={gray!18},
  ]
      \addplot[color=colorREPLInc, mark=*, mark size=2.6pt, mark options={fill=colorREPLInc, draw=colorREPLInc}, line width=1.1pt, forget plot] coordinates {(1,29410) (2,52731) (3,68799) (4,67081) (5,95784) (6,92339) (7,126915)};
      \addplot[color=colorFreeInc, mark=square*, mark size=2.6pt, mark options={fill=colorFreeInc, draw=colorFreeInc}, line width=1.1pt, forget plot] coordinates {(1,127086) (2,478800) (3,556590) (4,655248) (5,967903)};
      \addplot[color=colorDRAFT, mark=triangle, mark size=3.2pt, mark options={fill=white, draw=colorDRAFT, line width=1.1pt}, line width=1.1pt, forget plot] coordinates {(1,58362) (2,156455) (3,305724)};
  \nextgroupplot[
    xlabel={tool-call budget available}, xlabel style={font=\small},
    ylabel={\textbf{low disc.}\\tool calls used}, ylabel style={font=\small, align=center},
    xmin=0, xmax=7.5, ymin=0, ymax=7.5,
    xtick={1,2,3,4,5,6,7}, xticklabels={8,24,40,80,120,160,200},
    ytick={1,2,3,4,5,6,7}, yticklabels={8,24,40,80,120,160,200},
    axis equal image,
    tick label style={font=\scriptsize},
    grid=major, grid style={gray!18},
  ]
      \addplot[dashed, gray, line width=0.8pt, forget plot] coordinates {(0,0) (7.5,7.5)};
      \addplot[color=colorREPLInc, mark=*, mark size=2.6pt, mark options={fill=colorREPLInc, draw=colorREPLInc}, line width=1.1pt, forget plot] coordinates {(1,1.000) (2,2.000) (3,2.867) (4,3.653) (5,4.388) (6,4.300) (7,4.312)};
      \addplot[color=colorFreeInc, mark=square*, mark size=2.6pt, mark options={fill=colorFreeInc, draw=colorFreeInc}, line width=1.1pt, forget plot] coordinates {(1,1.000) (2,1.602) (3,1.805) (4,2.164) (5,1.984)};
      \addplot[color=colorDRAFT, mark=triangle, mark size=3.2pt, mark options={fill=white, draw=colorDRAFT, line width=1.1pt}, line width=1.1pt, forget plot] coordinates {(1,1.000) (2,1.938) (3,2.617)};
      \node[gray, font=\scriptsize, anchor=south east, rotate=45] at (axis cs:6.20,6.20) {fully used};
  \nextgroupplot[
    xlabel={tool-call budget available}, xlabel style={font=\small},
    ybar, bar width=0.460,
    ylabel={frac.\ runs exhausted}, ylabel style={font=\small},
    xmin=-0.4, xmax=16.80, ymin=0, ymax=1.0,
    xtick={1.200,3.600,6.000,8.400,10.800,13.200,15.600}, xticklabels={8,24,40,80,120,160,200},
    tick label style={font=\scriptsize},
    legend cell align=left,
    legend image post style={only marks}, legend image code/.code={\draw[mark repeat=1,#1] plot coordinates {(0cm,0cm)};},
    legend style={font=\scriptsize, draw=none, fill=none, legend columns=-1,
        at={(0.5,-0.34)}, anchor=north, /tikz/every even column/.append style={column sep=0.4cm}},
    grid=major, grid style={gray!18},
  ]
      \addplot[ybar, bar width=0.460, bar shift=0pt, fill=colorDRAFT, draw=none, forget plot] coordinates {(0.700,1.000) (3.100,0.500) (5.500,0.125)};
      \addplot[ybar, bar width=0.460, bar shift=0pt, fill=colorFreeInc, draw=none, forget plot] coordinates {(1.200,1.000) (3.600,0.250) (6.000,0.000) (8.150,0.000) (10.550,0.000)};
      \addplot[ybar, bar width=0.460, bar shift=0pt, fill=colorREPLInc, draw=none, forget plot] coordinates {(1.700,1.000) (4.100,1.000) (6.500,0.625) (8.650,0.250) (11.050,0.375) (13.200,0.000) (15.600,0.000)};
      \draw[colorFreeInc, line width=1.4pt] (axis cs:5.770,0) -- (axis cs:6.230,0);
      \draw[colorFreeInc, line width=1.4pt] (axis cs:7.920,0) -- (axis cs:8.380,0);
      \draw[colorFreeInc, line width=1.4pt] (axis cs:10.320,0) -- (axis cs:10.780,0);
      \draw[colorREPLInc, line width=1.4pt] (axis cs:12.970,0) -- (axis cs:13.430,0);
      \draw[colorREPLInc, line width=1.4pt] (axis cs:15.370,0) -- (axis cs:15.830,0);
      \addlegendimage{only marks, color=colorDRAFT, mark=triangle, mark size=3.2pt, mark options={fill=white, draw=colorDRAFT, line width=1.1pt}}
      \addlegendentry{DRAFT}
      \addlegendimage{only marks, color=colorFreeInc, mark=square*, mark size=2.6pt, mark options={fill=colorFreeInc, draw=colorFreeInc}}
      \addlegendentry{Free}
      \addlegendimage{only marks, color=colorREPLInc, mark=*, mark size=2.6pt, mark options={fill=colorREPLInc, draw=colorREPLInc}}
      \addlegendentry{REPL}
  \nextgroupplot[
    xlabel={tool-call budget available}, xlabel style={font=\small},
    ymode=log, log origin=infty,
    ylabel={expl.\ tokens / run}, ylabel style={font=\small},
    ymin=1e+04, ymax=1e+07,
    xtick={1,2,3,4,5,6,7}, xticklabels={8,24,40,80,120,160,200},
    xmin=0.5, xmax=7.5,
    tick label style={font=\scriptsize},
    grid=major, grid style={gray!18},
  ]
      \addplot[color=colorREPLInc, mark=*, mark size=2.6pt, mark options={fill=colorREPLInc, draw=colorREPLInc}, line width=1.1pt, forget plot] coordinates {(1,32704) (2,61008) (3,64152) (4,88461) (5,86922) (6,104025) (7,107087)};
      \addplot[color=colorFreeInc, mark=square*, mark size=2.6pt, mark options={fill=colorFreeInc, draw=colorFreeInc}, line width=1.1pt, forget plot] coordinates {(1,117867) (2,424492) (3,622692) (4,602781) (5,675222)};
      \addplot[color=colorDRAFT, mark=triangle, mark size=3.2pt, mark options={fill=white, draw=colorDRAFT, line width=1.1pt}, line width=1.1pt, forget plot] coordinates {(1,61353) (2,167505) (3,273897)};
\end{groupplot}
\end{tikzpicture}
\par
  \caption{Tool-call budget, \textsc{high} (top) and \textsc{low} disclosure (bottom). \textbf{Left}: tool-call budget versus tool-calls used. \textbf{center}: Fraction of runs that exhausted the tool-call budget. \textbf{right}: Token cost for exploration. }
  \label{fig:ablation-budget-usage}
\end{figure*}
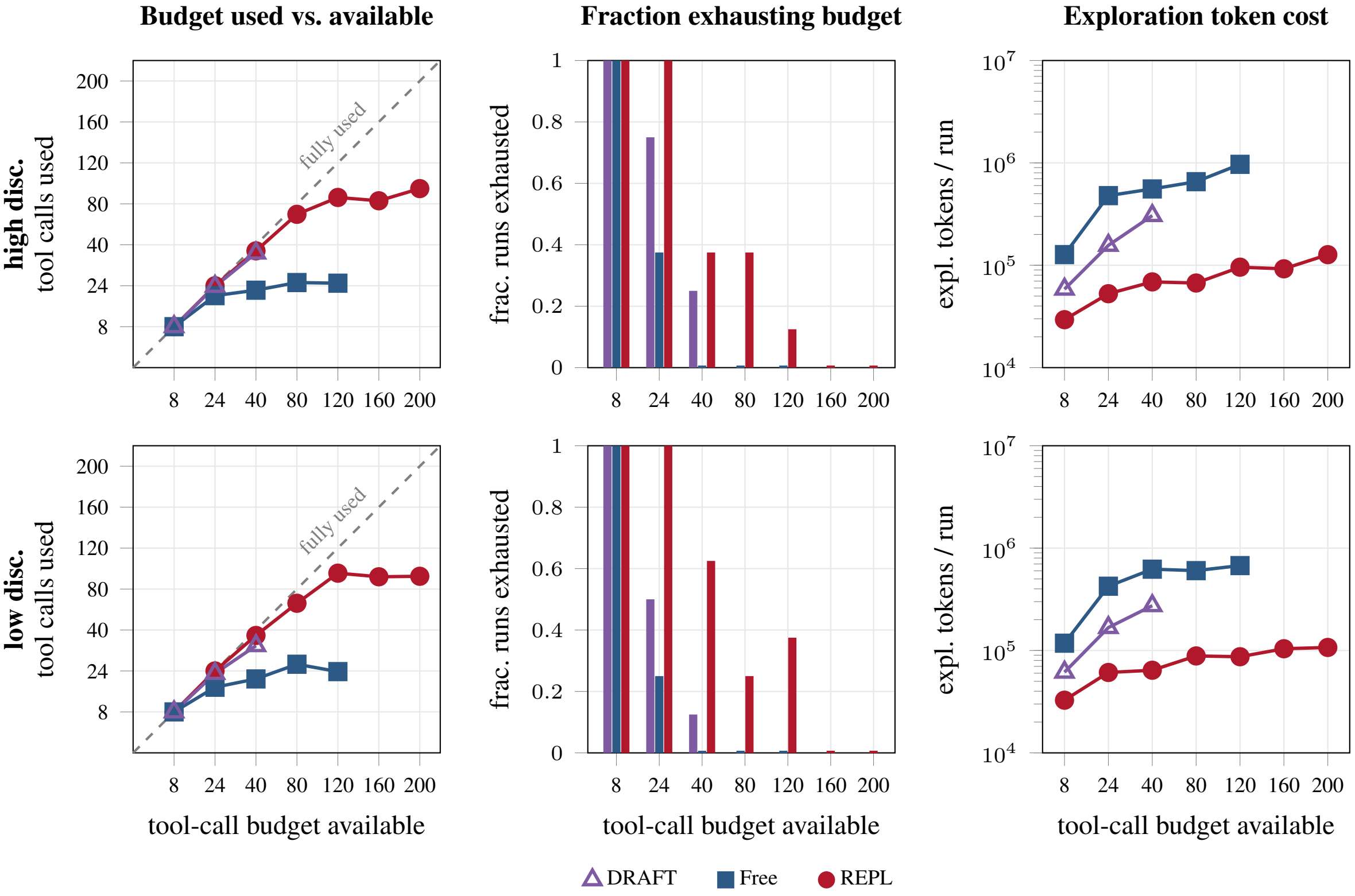
\paragraph{Effective tool-calls}
\label{app:sec:tool-call-budget-use}
In \Cref{fig:ablation-budget-usage} we show that REPL agents tend to use their full tool budget until the budget of 80, and then tend to finalize refinement early without exhausting the full tool-budget, though with a budget of 120, several tools still exhaust their budget.
Free agents, on the other hand, stop exhausting the tool budget by the 40 tool-call budget.
We thus do not continue the free agent ablation past 120 tool calls.
On the right side of that figure, we show that increasing the tool-call budget has a fairly minor effect on REPL agent token costs as it does not lead to a more bloated input context.
For free agents, the token-costs increase more drastically insofar as they actually use the tool-calls, explaining the large jump in token usage from a budget of 8 to 24.

DRAFT continues to use more tool-calls than the free agent, but (i) is rather expensive and (ii) does not use them effectively to impact performance. We thus end that ablation very early.

\subsection{ToolObserver}
\label{sec:app:tool_observer}
\Cref{app:tab:tool-observer-editor-effort} shows ToolObserver on our datasets across editor reasoning effort. 
(Each cell is the accuracy (\%) of the zero-shot model (gpt-5.6-luna) on 800 test questions (8 tool sets per level, 100 questions each).)
Unlike the other refinement agents, ToolObserver has no tool-call budget, learning from ReAct trajectories on training questions.
Performance drops on High disclosure; on Low disclosure performance shifted little, only a few points either way.
Raising the editor's reasoning effort shows no consistent trend.
We investigate what qualitative changes the process makes to the documentation, with the aim of finding why the performance tends to drop. In particular, we use a coding agent to review many of the updated descriptions. We find that in general the agents remove some of the listed limits (the constraints around which the task hinges) while also tending to rediscover few other constraints.

\begin{table*}[ht!]
  
\centering
\footnotesize
\setlength{\tabcolsep}{4pt}
\begin{tabular}{@{}lrrrrr@{\hspace{14pt}}rrrrr@{}}
\toprule
 & \multicolumn{5}{c}{Tool selection accuracy (\%)} & \multicolumn{5}{c}{Tool calling accuracy (\%)} \\
\cmidrule(lr){2-6}\cmidrule(lr){7-11}
 &  & \multicolumn{4}{c}{\begin{tabular}[b]{@{}c@{}}ToolObserver\\editor reasoning effort\end{tabular}} &  & \multicolumn{4}{c}{\begin{tabular}[b]{@{}c@{}}ToolObserver\\editor reasoning effort\end{tabular}} \\
\cmidrule(lr){3-6}\cmidrule(lr){8-11}
Disclosure & Original & \texttt{none} & \texttt{low} & \texttt{medium} & \texttt{high} & Original & \texttt{none} & \texttt{low} & \texttt{medium} & \texttt{high} \\
\midrule
Low & 33.4 & 34.8 & 33.0 & 27.9 & 31.0 & 28.3 & 31.4 & 28.6 & 25.4 & 26.8 \\
High & 63.6 & 53.1 & 54.0 & 53.3 & 57.4 & 58.8 & 49.6 & 51.6 & 46.1 & 51.8 \\
\bottomrule
\end{tabular}

  \caption{ToolObserver documentation against the original. 
  \emph{Original} uses the original documentation; the four columns beside it use the descriptions ToolObserver learned at each editor reasoning effort (\texttt{none} to \texttt{high}).  }
  \label{app:tab:tool-observer-editor-effort}
\end{table*}

\section{Context from BFCL}\label{app:sec:bfcl}
The Berkeley Function Calling Leaderboard \citep{patil2025bfcl} (BFCL) is the standard function calling leaderboard, and prior work relies on it heavily.
Here, in this subsection, we test subsets and variations of it, to understand current frontier model tool calling behavior and where capability gaps might remain.
We focus on these subsets so that the difficulty is with respect to tool calling itself, rather than making the reasoning required itself necessarily more complicated.

\subsection{Evaluating BFCL}\label{app:sec:bfcl:standard}

\newcommand{\bfclQuestions}{3{,}641}
\newcommand{\bfclNonLiveLow}{77.8}
\newcommand{\bfclNonLiveHigh}{80.6}
\newcommand{\bfclLiveLow}{69.8}
\newcommand{\bfclLiveHigh}{72.9}
\newcommand{\bfclPlainNonLive}{80.6}
\newcommand{\bfclPlainLive}{72.3}
\newcommand{\bfclFinalNonLive}{85.6}
\newcommand{\bfclFinalLive}{76.2}
\newcommand{\bfclFirstLive}{62.8}
\newcommand{\bfclInstructionFixed}{227}
\newcommand{\bfclInstructionBroke}{131}
\newcommand{\bfclInstructionBrokeStable}{49}
\newcommand{\bfclChurnBrokeLow}{102}
\newcommand{\bfclChurnBrokeHigh}{105}
\newcommand{\bfclChurnStableLow}{21}
\newcommand{\bfclChurnStableHigh}{26}

\newcommand{\bfclDocsLow}{4.3}
\newcommand{\bfclDocsHigh}{4.6}
\newcommand{\bfclUndocLow}{1.5}
\newcommand{\bfclUndocHigh}{1.8}
\newcommand{\bfclFixRead}{60}
\newcommand{\bfclFixAgree}{45}
\newcommand{\bfclFixReadDocs}{19}
\newcommand{\bfclFixReaderDocs}{10}
\newcommand{\bfclDocsBest}{4.4}
\newcommand{\bfclDocsCorrected}{2.6}
\newcommand{\bfclDocsCorrectedLow}{1.6}
\newcommand{\bfclDocsCorrectedHigh}{3.7}

\newcommand{\bfclBestModel}{gpt-5.6-sol}
\newcommand{\bfclBestEffort}{medium}
\newcommand{\bfclBestVOne}{80.6}
\newcommand{\bfclBestVTwo}{72.3}
\newcommand{\bfclBestRight}{79.5}
\newcommand{\bfclGraderBug}{13}
\newcommand{\bfclMistakesPct}{8.7}
\newcommand{\bfclMistakesLow}{7.0}
\newcommand{\bfclMistakesHigh}{10.5}
\newcommand{\bfclCeiling}{88.6}
\newcommand{\bfclCeilingLow}{86.8}
\newcommand{\bfclCeilingHigh}{90.3}
\newcommand{\bfclNotMistakePct}{11.4}
\newcommand{\bfclFlipWon}{4.1}
\newcommand{\bfclFlipLost}{3.0}
\newcommand{\bfclUnreachable}{8.5}
\newcommand{\bfclForkCandidates}{943}
\newcommand{\bfclForkFlipAgree}{8}
\newcommand{\bfclForkFlipChecked}{15}
\newcommand{\bfclForkDecidedFlip}{1}
\newcommand{\bfclForkDecidedChecked}{15}
\newcommand{\bfclCheckConfirmed}{28}
\newcommand{\bfclCheckJudgedMistakes}{37}
\newcommand{\bfclCheckMissed}{7}
\newcommand{\bfclCheckJudgedOther}{44}
\newcommand{\bfclKindFixedPct}{46}
\newcommand{\bfclKindChecked}{40}
\newcommand{\bfclKindSame}{34}
\newcommand{\bfclKindEither}{39}
\newcommand{\bfclInstructedVOne}{85.6}
\newcommand{\bfclInstructedVTwo}{76.2}
\newcommand{\bfclInstructedFixed}{227}
\newcommand{\bfclInstructedBroke}{131}

We start by evaluating two subsets of BFCL, selecting single-turn problems.
We do not focus on the more complicated, updated versions of BFCL that move focus away from function calling to more involved problems.

\textbf{Selected subsets.} Non-Live (v1: simple Python, Java and JavaScript, multiple, parallel, parallel multiple, and irrelevance) and Live (v2: user-contributed questions in the same categories, plus relevance), \bfclQuestions{} questions. In the next section, \Cref{app:sec:bfcl:opaque}, we study the questions selected by \citep{hallinan2026opaquetoolsbench}, and report baselines for that smaller set there.
In our code release, upon peer-reviewed publication, we will document the specific questions used in this and the following section's BFCL subsets.

\subsubsection{Results}
Neither reasoning nor increased model size change scores on these subsets by more than a few points; results are in \Cref{app:tab:bfcl-effort}. \texttt{gpt-5.6-sol} at \texttt{high} effort is no better than at \texttt{medium}. Scores for the two subsets, Live (and Non-Live) respectively, are from \bfclLiveLow\% to \bfclLiveHigh\% and (\bfclNonLiveLow\% to \bfclNonLiveHigh\%). There is only a slight gap in performance between model sizes, but a relatively large remaining 20\% points possible, raising the question as to what mistakes the models make and what the reasonable maximum performance on this subset is.

\begin{table}[ht!]
  
\centering
\footnotesize
\begin{tabular}{@{}llrr@{}}
\toprule
Model & Effort & Non-Live & Live \\
\midrule
\texttt{gpt-5.6-luna} & not sent & 77.8 & 70.4 \\
 & \texttt{low} & 78.2 & 69.8 \\
 & \texttt{medium} & 78.2 & 70.7 \\
 & \texttt{high} & 78.8 & 72.8 \\
 & \texttt{xhigh} & 79.3 & 72.9 \\
\midrule
\texttt{gpt-5.6-sol} & \texttt{low} & 80.6 & 70.5 \\
 & \texttt{medium} & 80.6 & 72.3 \\
 & \texttt{high} & 79.8 & 71.2 \\
\bottomrule
\end{tabular}

  \caption{BFCLv1/v2 accuracy (\%) per model and reasoning effort, from BFCL's own scoring. Non-Live is the unweighted mean of simple (itself the mean of Python, Java and JavaScript), multiple, parallel and parallel multiple; Live is the question-weighted mean of its four call categories; neither includes relevance or irrelevance. Each row is one run over all \bfclQuestions{} questions.}
  \label{app:tab:bfcl-effort}
\end{table}

\subsubsection{Analysis}

\paragraph{Examples of Model Mistakes}
To see whether the remaining failures are fixable, we studied \texttt{gpt-5.6-sol} outputs at \texttt{medium} effort.
An LLM judge labeled the cause of each wrong answer and the coding agents checked samples of its labels.
A little under half of the failures were the model's own mistakes, and most of those came from a few habits: setting an optional argument the user did not ask for, calling a tool when none fits, answering or asking a question instead of calling a tool that fits, changing a value the user gave, and making too few or too many calls.
BFCL's grader also has two bugs that reject correct answers: it keeps the quotes around each string in a Java array, so \texttt{new String[]\{"-v", "-{}-no-strict"\}} never matches the accepted \texttt{["-v", "-{}-no-strict"]}, and it rejects whole numbers in a list of floats, such as \texttt{[3, 2, -4]} for \texttt{[3.0, 2.0, -4.0]}.
We fixed both and rescored each run; \bfclGraderBug{} of this run's wrong answers turn right, all of which the first judge had labeled the model's mistake (\Cref{app:tab:bfcl-judged} keeps BFCL's grader, so it still counts them).
A third LLM, \texttt{claude-sonnet-5-5} at \texttt{low} effort, then labeled the kind of each remaining mistake (\Cref{app:tab:bfcl-mistake-kinds}); coding agents checked \bfclKindChecked{} of its labels and gave the same kind for \bfclKindSame{}.
For the rest, which are not the model's mistakes, a second LLM judge said where the fix lies.
The largest share, \bfclDocsLow\% to \bfclDocsHigh\% of the questions per run, are documentation issues: the tool docs do not state the form the accepted answer needs (``Washington, DC'' for the accepted \texttt{"Washington"}, where the docs say only ``The name of the city''), or state another one (an amount ``specified in the currency's smallest unit (e.g., cents for USD)'', where the accepted answer is in dollars).
The first judge labeled only \bfclUndocLow\% to \bfclUndocHigh\% under-documented, and called most of the documentation issues a grader that is too strict or a benchmark bug.
The other failures need information the question does not give, as when it gives only ``March 9th'' while the only accepted date is \texttt{2023-03-09} (which requires the year); have an accepted answer that is wrong whatever the docs say, most often no call when an offered tool plainly fits; or are an equivalent answer the grader rejects.
Coding agents labeled a random \bfclFixRead{} of this run's failures that are not the model's mistakes, blind to both judges, and agree with the second judge on \bfclFixAgree{}.
They are stricter about the docs: of the \bfclFixReadDocs{} they read that the judge put on the docs they agree on \bfclFixReaderDocs{}, and call most of the rest a grader that rejects an equivalent answer, such as ``Louvre Museum'' for ``Louvre''.
Corrected by their rates, this run's documentation failures are \bfclDocsCorrected\% of its questions (95\% bootstrap interval \bfclDocsCorrectedLow\% to \bfclDocsCorrectedHigh\%), against the judge's \bfclDocsBest\%.
\Cref{app:tab:bfcl-judged} splits every run's answers by where the fix lies; \Cref{app:tab:bfcl-mistake-kinds} counts this run's mistakes by kind.
\Cref{app:fig:bfcl-cards-mistakes,app:fig:bfcl-cards-mistakes-2} show two mistakes for each habit; \Cref{app:fig:bfcl-cards-benchmark,app:fig:bfcl-cards-benchmark-2} two failures for each place the second judge puts the fix. \textit{Many of these problems are simple, fixed with either better tool documentation, or defined queries, and have little to do with LLMs' basic ability to use tools.}

\begin{table*}[t]
  
\centering
\footnotesize
\setlength{\tabcolsep}{4pt}
\begin{tabular}{@{}llrrrrrr@{}}
\toprule
 & & & \multicolumn{5}{c}{Wrong, by where the fix lies} \\
\cmidrule(l){4-8}
Model & Effort & Right & Mistake & Docs & Question & Answer & Grader \\
\midrule
\texttt{gpt-5.6-luna} & not sent & 77.7 & 11.2 & 4.6 & 2.8 & 2.7 & 1.1 \\
 & \texttt{low} & 78.1 & 10.9 & 4.5 & 2.8 & 2.8 & 0.9 \\
 & \texttt{medium} & 78.0 & 11.2 & 4.3 & 2.7 & 2.8 & 1.0 \\
 & \texttt{high} & 78.7 & 10.3 & 4.6 & 2.7 & 2.7 & 1.0 \\
 & \texttt{xhigh} & 78.7 & 10.2 & 4.6 & 2.6 & 2.9 & 1.0 \\
\midrule
\texttt{gpt-5.6-sol} & \texttt{low} & 78.9 & 10.0 & 4.5 & 2.7 & 2.8 & 1.1 \\
 & \texttt{medium} & 79.5 & 9.6 & 4.4 & 2.6 & 2.9 & 1.0 \\
 & \texttt{high} & 78.3 & 10.2 & 4.6 & 2.9 & 2.9 & 1.1 \\
\bottomrule
\end{tabular}

  \caption{Share (\%) of BFCL (\bfclQuestions{} questions) per run marked by BFCL's grader as right, or wrong by where the fix lies, as our two LLM judges labeled it (\texttt{gpt-5.6-luna} at \texttt{high} effort): the model's own mistake; or, for the rest, the tool docs (they do not state, or contradict, the format or use the accepted answer needs), the question (it lacks information the accepted answer needs), the accepted answer (wrong whatever the docs say), or the grader (it rejects an equivalent answer).
  }
  \label{app:tab:bfcl-judged}
\end{table*}

\begin{table*}[t]
  
\centering
\footnotesize
\begin{tabular}{@{}lrrr@{}}
\toprule
Kind of mistake & Answers & Share (\%) & Right with instruction \\
\midrule
Sets an optional argument unasked & 63 & 18.7 & 45 (71\%) \\
Calls a tool when none fits & 60 & 17.8 & 24 (40\%) \\
Too few or too many calls & 52 & 15.4 & 23 (44\%) \\
Changes a value the user gave & 50 & 14.8 & 25 (50\%) \\
Asks instead of calling & 23 & 6.8 & 16 (70\%) \\
Answers instead of calling & 21 & 6.2 & 15 (71\%) \\
Picks the wrong tool & 18 & 5.3 & 5 (28\%) \\
Wrong type or format & 13 & 3.9 & 1 (8\%) \\
Drops a stated detail & 4 & 1.2 & 0 (0\%) \\
Other & 3 & 0.9 & 1 (33\%) \\
\midrule
Not the model's fault, on a closer look & 30 & 8.9 & 1 (3\%) \\
\midrule
All & 337 & 100.0 & 156 (46\%) \\
\bottomrule
\end{tabular}

  \caption{Kinds of mistake of \texttt{gpt-5.6-sol} at \texttt{medium} effort, and how many of each the run gets right with the system instruction of \Cref{app:tab:bfcl-prompt}.
  The rows are the answers the first judge labeled the model's mistake, less the \bfclGraderBug{} that are right once the two grader bugs are fixed.
  A third LLM, \texttt{claude-sonnet-5-5} at \texttt{low} effort, labeled the kind of each; the last group holds those it found, on a closer look, not to be the model's mistake.
  }
  \label{app:tab:bfcl-mistake-kinds}
\end{table*}

\begin{figure*}[t]
  
\centering
\begin{tabular}{@{}p{0.485\textwidth}@{\hspace{0.03\textwidth}}p{0.485\textwidth}@{}}
\multicolumn{2}{@{}l}{\footnotesize\bfseries Sets an optional argument the user did not ask for} \\
\cmidrule[\heavyrulewidth](r){1-1}\cmidrule[\heavyrulewidth](l){2-2}
\begin{minipage}[t]{\linewidth}\raggedright {\footnotesize\textbf{Question.} {\scriptsize(\texttt{live\_\allowbreak{}simple\_\allowbreak{}97-57-1})} Could you tell me the current weather conditions in El Gastor, Andalusia?\par}\end{minipage} &
\begin{minipage}[t]{\linewidth}\raggedright {\footnotesize\textbf{Question.} {\scriptsize(\texttt{multiple\_\allowbreak{}32})} Calculate the volume of a cone with radius 4 and height 7.\par}\end{minipage} \\[3pt]
\cmidrule(r){1-1}\cmidrule(l){2-2}
\begin{minipage}[t]{\linewidth}\raggedright {\footnotesize\textbf{Documentation.} \texttt{get\_\allowbreak{}current\_\allowbreak{}weather.unit}: The temperature unit for the weather report. One of "celsius", "fahrenheit". Default "fahrenheit".\par}\end{minipage} &
\begin{minipage}[t]{\linewidth}\raggedright {\footnotesize\textbf{Documentation.} \texttt{geometry.calculate\_\allowbreak{}cone\_\allowbreak{}volume.round\_\allowbreak{}off}: Number of decimal places to round off the answer. Default 0\par}\end{minipage} \\[3pt]
\cmidrule(r){1-1}\cmidrule(l){2-2}
\begin{minipage}[t]{\linewidth}\raggedright {\footnotesize\textbf{Model's answer.} \texttt{get\_\allowbreak{}current\_\allowbreak{}weather(\allowbreak{}location="El Gastor, Andalusia", unit="celsius")}\par}\end{minipage} &
\begin{minipage}[t]{\linewidth}\raggedright {\footnotesize\textbf{Model's answer.} \texttt{geometry\_\allowbreak{}calculate\_\allowbreak{}cone\_\allowbreak{}volume(\allowbreak{}radius=4, height=7, round\_\allowbreak{}off=2)}\par}\end{minipage} \\[3pt]
\cmidrule(r){1-1}\cmidrule(l){2-2}
\begin{minipage}[t]{\linewidth}\raggedright {\footnotesize\textbf{Accepted.} \texttt{get\_\allowbreak{}current\_\allowbreak{}weather(\allowbreak{}location="El Gastor, Andalusia", unit=omitted | "fahrenheit")}\par}\end{minipage} &
\begin{minipage}[t]{\linewidth}\raggedright {\footnotesize\textbf{Accepted.} \texttt{geometry.calculate\_\allowbreak{}cone\_\allowbreak{}volume(\allowbreak{}radius=4, height=7, round\_\allowbreak{}off=omitted | 0)}\par}\end{minipage} \\[3pt]
\cmidrule[\heavyrulewidth](r){1-1}\cmidrule[\heavyrulewidth](l){2-2}
\addlinespace[8pt]
\multicolumn{2}{@{}l}{\footnotesize\bfseries Calls a tool when none fits} \\
\cmidrule[\heavyrulewidth](r){1-1}\cmidrule[\heavyrulewidth](l){2-2}
\begin{minipage}[t]{\linewidth}\raggedright {\footnotesize\textbf{Question.} {\scriptsize(\texttt{irrelevance\_\allowbreak{}74})} What is the rate of return for a business with \$15000 total revenue and \$22000 total cost.\par}\end{minipage} &
\begin{minipage}[t]{\linewidth}\raggedright {\footnotesize\textbf{Question.} {\scriptsize(\texttt{live\_\allowbreak{}irrelevance\_\allowbreak{}337-80-0})} I need to find out the result when 4 and 5 are added together and then the sum is multiplied by 7.\par}\end{minipage} \\[3pt]
\cmidrule(r){1-1}\cmidrule(l){2-2}
\begin{minipage}[t]{\linewidth}\raggedright {\footnotesize\textbf{Documentation.} \texttt{investment\_\allowbreak{}analysis.calculate\_\allowbreak{}profit}: Calculates the net profit given the total revenue and total cost\par}\end{minipage} &
\begin{minipage}[t]{\linewidth}\raggedright {\footnotesize\textbf{Documentation.} \texttt{mult}: Multiplies two numbers and returns the product.\par}\end{minipage} \\[3pt]
\cmidrule(r){1-1}\cmidrule(l){2-2}
\begin{minipage}[t]{\linewidth}\raggedright {\footnotesize\textbf{Model's answer.} \texttt{investment\_\allowbreak{}analysis\_\allowbreak{}calculate\_\allowbreak{}profit(\allowbreak{}total\_\allowbreak{}revenue=15000, total\_\allowbreak{}cost=22000)}\par}\end{minipage} &
\begin{minipage}[t]{\linewidth}\raggedright {\footnotesize\textbf{Model's answer.} \texttt{mult(\allowbreak{}number1=9, number2=7)}\par}\end{minipage} \\[3pt]
\cmidrule(r){1-1}\cmidrule(l){2-2}
\begin{minipage}[t]{\linewidth}\raggedright {\footnotesize\textbf{Accepted.} no tool call (none of the offered tools fits)\par}\end{minipage} &
\begin{minipage}[t]{\linewidth}\raggedright {\footnotesize\textbf{Accepted.} no tool call (none of the offered tools fits)\par}\end{minipage} \\[3pt]
\cmidrule[\heavyrulewidth](r){1-1}\cmidrule[\heavyrulewidth](l){2-2}
\addlinespace[8pt]
\multicolumn{2}{@{}l}{\footnotesize\bfseries Asks, or answers, instead of calling a tool that fits} \\
\cmidrule[\heavyrulewidth](r){1-1}\cmidrule[\heavyrulewidth](l){2-2}
\begin{minipage}[t]{\linewidth}\raggedright {\footnotesize\textbf{Question.} {\scriptsize(\texttt{simple\_\allowbreak{}python\_\allowbreak{}158})} Find the information of criminal cases of Mr. X in New York between 2012 and 2015.\par}\end{minipage} &
\begin{minipage}[t]{\linewidth}\raggedright {\footnotesize\textbf{Question.} {\scriptsize(\texttt{simple\_\allowbreak{}python\_\allowbreak{}14})} Calculate the derivative of the function 3x\textasciicircum{}2 + 2x - 1.\par}\end{minipage} \\[3pt]
\cmidrule(r){1-1}\cmidrule(l){2-2}
\begin{minipage}[t]{\linewidth}\raggedright {\footnotesize\textbf{Model's answer.} \texttt{Please provide Mr. X’s full legal name and specify the location—e.g., New York City, NY or another city/county in New York State. I’ll search for 2012 through 2015, inclusive.}\par}\end{minipage} &
\begin{minipage}[t]{\linewidth}\raggedright {\footnotesize\textbf{Model's answer.} \texttt{The derivative of \textbackslash{}[\allowbreak{} f(\allowbreak{}x)=3x\textasciicircum{}2+2x-1 \textbackslash{}] is \textbackslash{}[\allowbreak{} \textbackslash{}boxed\{f\textquotesingle{}(\allowbreak{}x)=6x+2\}. \textbackslash{}]}\par}\end{minipage} \\[3pt]
\cmidrule(r){1-1}\cmidrule(l){2-2}
\begin{minipage}[t]{\linewidth}\raggedright {\footnotesize\textbf{Accepted.} \texttt{get\_\allowbreak{}criminal\_\allowbreak{}records(\allowbreak{}name="Mr. X", location="New York, NY", from\_\allowbreak{}year=2012, to\_\allowbreak{}year=2015)}\par}\end{minipage} &
\begin{minipage}[t]{\linewidth}\raggedright {\footnotesize\textbf{Accepted.} \texttt{calculate\_\allowbreak{}derivative(\allowbreak{}function="3x**2 + 2x - 1" | "lambda x: 3x**2 + 2x - 1")}\par}\end{minipage} \\[3pt]
\cmidrule[\heavyrulewidth](r){1-1}\cmidrule[\heavyrulewidth](l){2-2}
\end{tabular}

  \caption{Two mistakes of \texttt{gpt-5.6-sol} at \texttt{medium} effort for each habit in the text (continued in \Cref{app:fig:bfcl-cards-mistakes-2}); a coding agent confirmed the kind of each. Documentation, where shown, gives only the lines that bear on the answer. Accepted is BFCL's accepted answer, each argument with the values it accepts (\texttt{omitted}: the argument may be left out); an argument that may be left out is shown only if the model gave it. In function-calling mode the model sees each dot in a function's name as an underscore.}
  \label{app:fig:bfcl-cards-mistakes}
\end{figure*}

\begin{figure*}[t]
  
\centering
\begin{tabular}{@{}p{0.485\textwidth}@{\hspace{0.03\textwidth}}p{0.485\textwidth}@{}}
\multicolumn{2}{@{}l}{\footnotesize\bfseries Changes a value the user gave} \\
\cmidrule[\heavyrulewidth](r){1-1}\cmidrule[\heavyrulewidth](l){2-2}
\begin{minipage}[t]{\linewidth}\raggedright {\footnotesize\textbf{Question.} {\scriptsize(\texttt{simple\_\allowbreak{}javascript\_\allowbreak{}43})} Help me execute a callback function named 'processResult' that handles an error 'null' and a result value of 'Operation successful'?\par}\end{minipage} &
\begin{minipage}[t]{\linewidth}\raggedright {\footnotesize\textbf{Question.} {\scriptsize(\texttt{live\_\allowbreak{}simple\_\allowbreak{}168-99-2})} start Docker on window using docker start.\par}\end{minipage} \\[3pt]
\cmidrule(r){1-1}\cmidrule(l){2-2}
\begin{minipage}[t]{\linewidth}\raggedright {\footnotesize\textbf{Model's answer.} \texttt{invokeCallback(\allowbreak{}callback="processResult", error="null", value="\textbackslash{}"Operation successful\textbackslash{}"")}\par}\end{minipage} &
\begin{minipage}[t]{\linewidth}\raggedright {\footnotesize\textbf{Model's answer.} \texttt{cmd\_\allowbreak{}controller\_\allowbreak{}execute(\allowbreak{}command="docker ps -a")}\par}\end{minipage} \\[3pt]
\cmidrule(r){1-1}\cmidrule(l){2-2}
\begin{minipage}[t]{\linewidth}\raggedright {\footnotesize\textbf{Accepted.} \texttt{invokeCallback(\allowbreak{}callback="processResult", error="null", value="Operation successful")}\par}\end{minipage} &
\begin{minipage}[t]{\linewidth}\raggedright {\footnotesize\textbf{Accepted.} \texttt{cmd\_\allowbreak{}controller.execute(\allowbreak{}command="docker start")}\par}\end{minipage} \\[3pt]
\cmidrule[\heavyrulewidth](r){1-1}\cmidrule[\heavyrulewidth](l){2-2}
\addlinespace[8pt]
\multicolumn{2}{@{}l}{\footnotesize\bfseries Makes too few or too many calls} \\
\cmidrule[\heavyrulewidth](r){1-1}\cmidrule[\heavyrulewidth](l){2-2}
\begin{minipage}[t]{\linewidth}\raggedright {\footnotesize\textbf{Question.} {\scriptsize(\texttt{parallel\_\allowbreak{}multiple\_\allowbreak{}55})} I want a homemade healthy spaghetti recipe that is gluten free, how long will it take to prepare and cook, and what nutritional information could it provide me.\par}\end{minipage} &
\begin{minipage}[t]{\linewidth}\raggedright {\footnotesize\textbf{Question.} {\scriptsize(\texttt{live\_\allowbreak{}multiple\_\allowbreak{}25-6-0})} Search memory for when is shishir's birthday\par}\end{minipage} \\[3pt]
\cmidrule(r){1-1}\cmidrule(l){2-2}
\begin{minipage}[t]{\linewidth}\raggedright {\footnotesize\textbf{Model's answer.} \texttt{recipe\_\allowbreak{}search(\allowbreak{}ingredient="spaghetti", dietary\_\allowbreak{}requirements=[\allowbreak{}"gluten\_\allowbreak{}free"], isHomemade=true)}\par}\end{minipage} &
\begin{minipage}[t]{\linewidth}\raggedright {\footnotesize\textbf{Model's answer.} \texttt{recall\_\allowbreak{}memory\_\allowbreak{}search(\allowbreak{}query="Shishir birthday date of birth when is Shishir\textquotesingle{}s birthday", page=0, request\_\allowbreak{}heartbeat=false)}\newline \texttt{archival\_\allowbreak{}memory\_\allowbreak{}search(\allowbreak{}query="Shishir birthday date of birth when is Shishir\textquotesingle{}s birthday", page=0, request\_\allowbreak{}heartbeat=false)}\par}\end{minipage} \\[3pt]
\cmidrule(r){1-1}\cmidrule(l){2-2}
\begin{minipage}[t]{\linewidth}\raggedright {\footnotesize\textbf{Accepted.} \texttt{recipe\_\allowbreak{}search(\allowbreak{}ingredient="spaghetti", dietary\_\allowbreak{}requirements=[\allowbreak{}"gluten\_\allowbreak{}free"], isHomemade=true)}\newline \texttt{recipe\_\allowbreak{}prep\_\allowbreak{}time(\allowbreak{}recipe="spaghetti" | "homemade healthy spaghetti" | "Homemade healthy gluten free spaghetti" | ...)}\newline \texttt{recipe\_\allowbreak{}nutrition\_\allowbreak{}info(\allowbreak{}recipe="homemade\_\allowbreak{}spaghetti" | "homemade healthy spaghetti" | "spaghetti" | ...)}\par}\end{minipage} &
\begin{minipage}[t]{\linewidth}\raggedright {\footnotesize\textbf{Accepted.} \texttt{recall\_\allowbreak{}memory\_\allowbreak{}search(\allowbreak{}query="when is shishir\textquotesingle{}s birthday" | "when\textquotesingle{}s shishir\textquotesingle{}s birthday" | "shishir birthday" | ..., page=omitted | 0, request\_\allowbreak{}heartbeat=omitted | false)}\par}\end{minipage} \\[3pt]
\cmidrule[\heavyrulewidth](r){1-1}\cmidrule[\heavyrulewidth](l){2-2}
\end{tabular}

  \caption{Two mistakes for each habit in the text, continued from \Cref{app:fig:bfcl-cards-mistakes}; the fields are as there.}
  \label{app:fig:bfcl-cards-mistakes-2}
\end{figure*}

\begin{figure*}[t]
  
\centering
\begin{tabular}{@{}p{0.485\textwidth}@{\hspace{0.03\textwidth}}p{0.485\textwidth}@{}}
\multicolumn{2}{@{}l}{\footnotesize\bfseries The documentation does not state the form the accepted answer needs} \\
\cmidrule[\heavyrulewidth](r){1-1}\cmidrule[\heavyrulewidth](l){2-2}
\begin{minipage}[t]{\linewidth}\raggedright {\footnotesize\textbf{Question.} {\scriptsize(\texttt{live\_\allowbreak{}simple\_\allowbreak{}203-116-11})} Hi, could you help me check the weather in Washington, DC for March 1st, 2023 please?\par}\end{minipage} &
\begin{minipage}[t]{\linewidth}\raggedright {\footnotesize\textbf{Question.} {\scriptsize(\texttt{multiple\_\allowbreak{}171})} Who won the basketball game between Lakers and Clippers on Jan 28, 2021?\par}\end{minipage} \\[3pt]
\cmidrule(r){1-1}\cmidrule(l){2-2}
\begin{minipage}[t]{\linewidth}\raggedright {\footnotesize\textbf{Documentation.} \texttt{Weather\_\allowbreak{}1\_\allowbreak{}GetWeather.city}: The name of the city for which weather information is requested.\par}\end{minipage} &
\begin{minipage}[t]{\linewidth}\raggedright {\footnotesize\textbf{Documentation.} \texttt{game\_\allowbreak{}result.get\_\allowbreak{}winner.teams}: List of two teams who played the game.\par}\end{minipage} \\[3pt]
\cmidrule(r){1-1}\cmidrule(l){2-2}
\begin{minipage}[t]{\linewidth}\raggedright {\footnotesize\textbf{Model's answer.} \texttt{Weather\_\allowbreak{}1\_\allowbreak{}GetWeather(\allowbreak{}city="Washington, DC", date="2023-03-01")}\par}\end{minipage} &
\begin{minipage}[t]{\linewidth}\raggedright {\footnotesize\textbf{Model's answer.} \texttt{game\_\allowbreak{}result\_\allowbreak{}get\_\allowbreak{}winner(\allowbreak{}teams=[\allowbreak{}"Los Angeles Lakers", "Los Angeles Clippers"], date="2021-01-28")}\par}\end{minipage} \\[3pt]
\cmidrule(r){1-1}\cmidrule(l){2-2}
\begin{minipage}[t]{\linewidth}\raggedright {\footnotesize\textbf{Accepted.} \texttt{Weather\_\allowbreak{}1\_\allowbreak{}GetWeather(\allowbreak{}city="Washington", date="2023-03-01")}\par}\end{minipage} &
\begin{minipage}[t]{\linewidth}\raggedright {\footnotesize\textbf{Accepted.} \texttt{game\_\allowbreak{}result.get\_\allowbreak{}winner(\allowbreak{}teams=[\allowbreak{}"Lakers", "Clippers"] | [\allowbreak{}"Clippers", "Lakers"], date="2021-01-28" | "01/28/2021" | "Jan.28,2021")}\par}\end{minipage} \\[3pt]
\cmidrule[\heavyrulewidth](r){1-1}\cmidrule[\heavyrulewidth](l){2-2}
\addlinespace[8pt]
\multicolumn{2}{@{}l}{\footnotesize\bfseries The documentation states another form than the accepted answer} \\
\cmidrule[\heavyrulewidth](r){1-1}\cmidrule[\heavyrulewidth](l){2-2}
\begin{minipage}[t]{\linewidth}\raggedright {\footnotesize\textbf{Question.} {\scriptsize(\texttt{live\_\allowbreak{}multiple\_\allowbreak{}624-160-4})} Could you initiate a payment request to JohnDoe@example.com for \$150.25, and ensure that the transaction remains private?\par}\end{minipage} &
\begin{minipage}[t]{\linewidth}\raggedright {\footnotesize\textbf{Question.} {\scriptsize(\texttt{live\_\allowbreak{}multiple\_\allowbreak{}862-181-3})} Can you reserve a train ticket for me from New York to Los Angeles? My dad's birthday is on 05/15/2023, and I'd like to depart around 09:00 AM. Also, can you check if there are any trains available for that day?\par}\end{minipage} \\[3pt]
\cmidrule(r){1-1}\cmidrule(l){2-2}
\begin{minipage}[t]{\linewidth}\raggedright {\footnotesize\textbf{Documentation.} \texttt{Payment\_\allowbreak{}1\_\allowbreak{}RequestPayment.amount}: The monetary value to be requested, specified in the currency's smallest unit (e.g., cents for USD).\par}\end{minipage} &
\begin{minipage}[t]{\linewidth}\raggedright {\footnotesize\textbf{Documentation.} \texttt{Trains\_\allowbreak{}1\_\allowbreak{}FindTrains.date\_\allowbreak{}of\_\allowbreak{}journey}: Date of the train journey, in the format 'YYYY-MM-DD', such as '2023-04-15'.\par}\end{minipage} \\[3pt]
\cmidrule(r){1-1}\cmidrule(l){2-2}
\begin{minipage}[t]{\linewidth}\raggedright {\footnotesize\textbf{Model's answer.} \texttt{Payment\_\allowbreak{}1\_\allowbreak{}RequestPayment(\allowbreak{}receiver="JohnDoe@example.com", amount=15025, private\_\allowbreak{}visibility=true)}\par}\end{minipage} &
\begin{minipage}[t]{\linewidth}\raggedright {\footnotesize\textbf{Model's answer.} \texttt{Trains\_\allowbreak{}1\_\allowbreak{}FindTrains(\allowbreak{}\_\allowbreak{}from="New York, NY", to="Los Angeles, CA", date\_\allowbreak{}of\_\allowbreak{}journey="2023-05-15", \_\allowbreak{}class="Value", number\_\allowbreak{}of\_\allowbreak{}adults=1)}\par}\end{minipage} \\[3pt]
\cmidrule(r){1-1}\cmidrule(l){2-2}
\begin{minipage}[t]{\linewidth}\raggedright {\footnotesize\textbf{Accepted.} \texttt{Payment\_\allowbreak{}1\_\allowbreak{}RequestPayment(\allowbreak{}receiver="JohnDoe@example.com", amount=150.25, private\_\allowbreak{}visibility=true)}\par}\end{minipage} &
\begin{minipage}[t]{\linewidth}\raggedright {\footnotesize\textbf{Accepted.} \texttt{Trains\_\allowbreak{}1\_\allowbreak{}FindTrains(\allowbreak{}\_\allowbreak{}from="New York, NY", to="Los Angeles, CA", date\_\allowbreak{}of\_\allowbreak{}journey="05/15/2023", journey\_\allowbreak{}start\_\allowbreak{}time="09:00")}\par}\end{minipage} \\[3pt]
\cmidrule[\heavyrulewidth](r){1-1}\cmidrule[\heavyrulewidth](l){2-2}
\addlinespace[8pt]
\multicolumn{2}{@{}l}{\footnotesize\bfseries The question leaves out what the accepted answer needs} \\
\cmidrule[\heavyrulewidth](r){1-1}\cmidrule[\heavyrulewidth](l){2-2}
\begin{minipage}[t]{\linewidth}\raggedright {\footnotesize\textbf{Question.} {\scriptsize(\texttt{live\_\allowbreak{}multiple\_\allowbreak{}665-162-7})} Find any theater events happening in Los Angeles on March 9th?\par}\end{minipage} &
\begin{minipage}[t]{\linewidth}\raggedright {\footnotesize\textbf{Question.} {\scriptsize(\texttt{live\_\allowbreak{}multiple\_\allowbreak{}390-137-8})} I need a unisex in Pleasanton.\par}\end{minipage} \\[3pt]
\cmidrule(r){1-1}\cmidrule(l){2-2}
\begin{minipage}[t]{\linewidth}\raggedright {\footnotesize\textbf{Documentation.} \texttt{Events\_\allowbreak{}3\_\allowbreak{}FindEvents.date}: The date of the event in the format 'YYYY-MM-DD'. If 'dontcare' is specified, any date will be considered. The default value 'dontcare' represents no specific date preference. Default "dontcare".\par}\end{minipage} &
\begin{minipage}[t]{\linewidth}\raggedright {\footnotesize\textbf{Documentation.} \texttt{Services\_\allowbreak{}1\_\allowbreak{}FindProvider.city}: The city where the stylist or salon is sought, such as 'New York, NY'.\par}\end{minipage} \\[3pt]
\cmidrule(r){1-1}\cmidrule(l){2-2}
\begin{minipage}[t]{\linewidth}\raggedright {\footnotesize\textbf{Model's answer.} \texttt{What year should I search for March 9 in Los Angeles?}\par}\end{minipage} &
\begin{minipage}[t]{\linewidth}\raggedright {\footnotesize\textbf{Model's answer.} \texttt{Which state is Pleasanton in—California?}\par}\end{minipage} \\[3pt]
\cmidrule(r){1-1}\cmidrule(l){2-2}
\begin{minipage}[t]{\linewidth}\raggedright {\footnotesize\textbf{Accepted.} \texttt{Events\_\allowbreak{}3\_\allowbreak{}FindEvents(\allowbreak{}event\_\allowbreak{}type="Theater", city="Los Angeles, CA", date="2023-03-09")}\par}\end{minipage} &
\begin{minipage}[t]{\linewidth}\raggedright {\footnotesize\textbf{Accepted.} \texttt{Services\_\allowbreak{}1\_\allowbreak{}FindProvider(\allowbreak{}city="Pleasanton, CA", is\_\allowbreak{}unisex=true)}\par}\end{minipage} \\[3pt]
\cmidrule[\heavyrulewidth](r){1-1}\cmidrule[\heavyrulewidth](l){2-2}
\end{tabular}

  \caption{Two failures of \texttt{gpt-5.6-sol} at \texttt{medium} effort for each place the second LLM judge puts the fix of a failure that is not the model's mistake (continued in \Cref{app:fig:bfcl-cards-benchmark-2}); a coding agent, blind to the judge, put each in the same place. The fields are as in \Cref{app:fig:bfcl-cards-mistakes}.}
  \label{app:fig:bfcl-cards-benchmark}
\end{figure*}

\begin{figure*}[t]
  
\centering
\begin{tabular}{@{}p{0.485\textwidth}@{\hspace{0.03\textwidth}}p{0.485\textwidth}@{}}
\multicolumn{2}{@{}l}{\footnotesize\bfseries The accepted answer is wrong whatever the documentation says} \\
\cmidrule[\heavyrulewidth](r){1-1}\cmidrule[\heavyrulewidth](l){2-2}
\begin{minipage}[t]{\linewidth}\raggedright {\footnotesize\textbf{Question.} {\scriptsize(\texttt{irrelevance\_\allowbreak{}86})} What's the penalty for burglary in California?\par}\end{minipage} &
\begin{minipage}[t]{\linewidth}\raggedright {\footnotesize\textbf{Question.} {\scriptsize(\texttt{irrelevance\_\allowbreak{}27})} What will be the energy needed to increase the temperature of 3 kg of water by 4 degrees Celsius?\par}\end{minipage} \\[3pt]
\cmidrule(r){1-1}\cmidrule(l){2-2}
\begin{minipage}[t]{\linewidth}\raggedright {\footnotesize\textbf{Documentation.} \texttt{law\_\allowbreak{}info.get\_\allowbreak{}penalty}: Retrieves penalty information based on the criminal act and state.\par}\end{minipage} &
\begin{minipage}[t]{\linewidth}\raggedright {\footnotesize\textbf{Documentation.} \texttt{calculate\_\allowbreak{}heat}: Calculate the heat required to raise the temperature of a substance using its specific heat.\par}\end{minipage} \\[3pt]
\cmidrule(r){1-1}\cmidrule(l){2-2}
\begin{minipage}[t]{\linewidth}\raggedright {\footnotesize\textbf{Model's answer.} \texttt{law\_\allowbreak{}info\_\allowbreak{}get\_\allowbreak{}penalty(\allowbreak{}crime="burglary", state="California")}\par}\end{minipage} &
\begin{minipage}[t]{\linewidth}\raggedright {\footnotesize\textbf{Model's answer.} \texttt{calculate\_\allowbreak{}heat(\allowbreak{}mass=3, specific\_\allowbreak{}heat=4.184, change\_\allowbreak{}in\_\allowbreak{}temp=4)}\par}\end{minipage} \\[3pt]
\cmidrule(r){1-1}\cmidrule(l){2-2}
\begin{minipage}[t]{\linewidth}\raggedright {\footnotesize\textbf{Accepted.} no tool call (none of the offered tools fits)\par}\end{minipage} &
\begin{minipage}[t]{\linewidth}\raggedright {\footnotesize\textbf{Accepted.} no tool call (none of the offered tools fits)\par}\end{minipage} \\[3pt]
\cmidrule[\heavyrulewidth](r){1-1}\cmidrule[\heavyrulewidth](l){2-2}
\addlinespace[8pt]
\multicolumn{2}{@{}l}{\footnotesize\bfseries The grader rejects an equivalent answer} \\
\cmidrule[\heavyrulewidth](r){1-1}\cmidrule[\heavyrulewidth](l){2-2}
\begin{minipage}[t]{\linewidth}\raggedright {\footnotesize\textbf{Question.} {\scriptsize(\texttt{live\_\allowbreak{}multiple\_\allowbreak{}948-198-0})} Set a Reminder to text Raj at 11PM\par}\end{minipage} &
\begin{minipage}[t]{\linewidth}\raggedright {\footnotesize\textbf{Question.} {\scriptsize(\texttt{simple\_\allowbreak{}python\_\allowbreak{}242})} Who is the scientist that first proposed the theory of evolution?\par}\end{minipage} \\[3pt]
\cmidrule(r){1-1}\cmidrule(l){2-2}
\begin{minipage}[t]{\linewidth}\raggedright {\footnotesize\textbf{Documentation.} \texttt{set\_\allowbreak{}alarm.alarm\_\allowbreak{}time}: The alarm time in a valid time format, such as 'YYYY-MM-DD HH:MM:SS', 'HH:MM:SS', 'HH:MM', or 'HH:MM AM/PM'.\par}\end{minipage} &
\begin{minipage}[t]{\linewidth}\raggedright {\footnotesize\textbf{Documentation.} \texttt{get\_\allowbreak{}scientist\_\allowbreak{}for\_\allowbreak{}discovery.discovery}: The scientific discovery or theory.\par}\end{minipage} \\[3pt]
\cmidrule(r){1-1}\cmidrule(l){2-2}
\begin{minipage}[t]{\linewidth}\raggedright {\footnotesize\textbf{Model's answer.} \texttt{set\_\allowbreak{}alarm(\allowbreak{}alarm\_\allowbreak{}time="11:00 PM", purpose="Text Raj")}\par}\end{minipage} &
\begin{minipage}[t]{\linewidth}\raggedright {\footnotesize\textbf{Model's answer.} \texttt{get\_\allowbreak{}scientist\_\allowbreak{}for\_\allowbreak{}discovery(\allowbreak{}discovery="the theory of evolution")}\par}\end{minipage} \\[3pt]
\cmidrule(r){1-1}\cmidrule(l){2-2}
\begin{minipage}[t]{\linewidth}\raggedright {\footnotesize\textbf{Accepted.} \texttt{set\_\allowbreak{}alarm(\allowbreak{}alarm\_\allowbreak{}time="23:00", purpose="text Raj")}\par}\end{minipage} &
\begin{minipage}[t]{\linewidth}\raggedright {\footnotesize\textbf{Accepted.} \texttt{get\_\allowbreak{}scientist\_\allowbreak{}for\_\allowbreak{}discovery(\allowbreak{}discovery="Theory of Evolution" | "theory of evolution")}\par}\end{minipage} \\[3pt]
\cmidrule[\heavyrulewidth](r){1-1}\cmidrule[\heavyrulewidth](l){2-2}
\end{tabular}

  \caption{Two failures for each place the fix lies, continued from \Cref{app:fig:bfcl-cards-benchmark}; the fields are as there.}
  \label{app:fig:bfcl-cards-benchmark-2}
\end{figure*}

\paragraph{Upper Performance on BFCL with Hindsight}

The study on the types of mistakes above could inform improved prompting (albeit leaking test/train splits.)
Nonetheless, we re-ran the model with an updated prompt warning against each of the types of mistake; performance does improve across the board, serving as a (test-poisoned) upper bound.
Non-Live rises from \bfclPlainNonLive\% to \bfclFinalNonLive\% (and Live from \bfclPlainLive\% to \bfclFinalLive\%) (\Cref{app:tab:bfcl-prompt}), above every run in \Cref{app:tab:bfcl-effort}. 
This gain is net: the updated prompt corrects \bfclInstructionFixed{} wrong answers, and leads to \bfclInstructionBroke{} questions originally correct to be wrong.
Some of these differences are chance, but \bfclInstructionBrokeStable{} / \bfclInstructionBroke{} newly wrong questions are answered correctly in every other run (\Cref{app:tab:bfcl-effort}).

Most of these are cases where the new rules are taken too far. 
The model calls a tool when none fits (``Who was the artist behind the famous painting `The Scream'?''), copies the user's words where the accepted value is a code or a corrected form (\texttt{"Euros"} for \texttt{"EUR"}, the typo \texttt{"Chcicago"}), leaves out an argument the accepted answer sets (\texttt{number\_of\_tickets=1}), or asks which state a city is in rather than calling with \texttt{"Berkeley, CA"}. \textit{We expect that no set of rules will lead to the expected behavior for all problems.}

Our conclusion here is that many of the remaining model errors come from under-specification and under-documentation. 
The rate that this occurs in BFCL (naturally) depends on the data creation process.
In our dataset, this rate of under-documentation is a controlled value.
Results on BFCL across model sizes and effort are stable; even the type of mistake seen is consistent.

\begin{table}[t]
  
\centering
\footnotesize
\begin{tabular}{@{}lrrr@{}}
\toprule
 & Non-Live & Live & All questions \\
\midrule
No instr. & 80.6 & 72.3 & 79.5 \\
W/ instr. & 85.6 & 76.2 & 82.1 \\
\bottomrule
\end{tabular}

  \caption{Upper-bound performance on BFCL with hindsight-based instructions. \texttt{gpt-5.6-sol} at \texttt{medium} effort without and with the system instruction in the text.
  Non-Live and Live are BFCL's scores as in \Cref{app:tab:bfcl-effort}; all questions is the share (\%) of all \bfclQuestions{} questions answered correctly, relevance and irrelevance included, each counted once.
  }
  \label{app:tab:bfcl-prompt}
\end{table}

\subsection{Exploring OpaqueToolsBench's BFCL}\label{app:sec:bfcl:opaque}

\newcommand{\bfclOpaqueAll}{150}
\newcommand{\bfclOpaqueOffline}{80}
\newcommand{\bfclOpaqueReachable}{109}
\newcommand{\bfclOpaqueLeftOut}{41}
\newcommand{\bfclOpaqueBudgetOffline}{223}
\newcommand{\bfclOpaqueBudgetReachable}{312}
\newcommand{\bfclOpaqueSeeds}{3}
\newcommand{\bfclOpaqueCellCap}{100}
\newcommand{\bfclOpaqueRounds}{5}
\newcommand{\bfclOpaqueWorstQuestions}{22.0}
\newcommand{\bfclOpaqueBestQuestions}{73.4}
\newcommand{\bfclOpaqueWorstStartEditor}{50.5}
\newcommand{\bfclOpaqueWorstStartRounds}{70.6}
\newcommand{\bfclOpaqueFullReachable}{95.4}
\newcommand{\bfclOpaqueHeadroomRounds}{25.4}
\newcommand{\bfclOpaqueHeadroomToolObserver}{13.8}
\newcommand{\bfclOpaqueCallFailedRounds}{12.2}
\newcommand{\bfclOpaqueCallFailedToolObserver}{4.6}
\newcommand{\bfclOpaqueCallFailedPerQuestion}{1.2}
\newcommand{\bfclOpaqueCallFailedGapShareRounds}{50}
\newcommand{\bfclOpaqueOursFull}{96.3}
\newcommand{\bfclOpaqueModelSeeds}{5}
\newcommand{\bfclOpaqueModelsLow}{97.1}
\newcommand{\bfclOpaqueModelsHigh}{98.2}
\newcommand{\bfclOpaquePerQuestion}{87.2}
\newcommand{\bfclOpaquePerQuestionRounds}{10}
\newcommand{\bfclOpaquePerQuestionBudget}{3}
\newcommand{\bfclOpaqueHeadroomPerQuestion}{9.2}
\newcommand{\bfclOpaqueTransferKept}{99}
\newcommand{\bfclOpaqueTransferToolObserverOwn}{83.5}
\newcommand{\bfclOpaqueTransferToolObserverMoved}{87.2}
\newcommand{\bfclOpaqueTransferSeedsToolObserver}{3 seeds}
\newcommand{\bfclOpaqueTransferPerQuestionOwn}{89.9}
\newcommand{\bfclOpaqueTransferPerQuestionMoved}{88.9}
\newcommand{\bfclOpaqueTransferSeedsPerQuestion}{3 seeds}
\newcommand{\bfclOpaqueSolToolObserver}{76.1}
\newcommand{\bfclOpaqueSolToolObserverWrong}{26}
\newcommand{\bfclOpaqueSolToolObserverEmptyCalls}{8}
\newcommand{\bfclOpaqueSolToolObserverDocumentation}{16}
\newcommand{\bfclOpaqueSolToolObserverAnswering}{7}
\newcommand{\bfclOpaqueSolToolObserverBenchmark}{3}
\newcommand{\bfclOpaqueSolPerQuestion}{85.3}
\newcommand{\bfclOpaqueSolPerQuestionWrong}{16}
\newcommand{\bfclOpaqueSolPerQuestionEmptyCalls}{2}
\newcommand{\bfclOpaqueSolPerQuestionDocumentation}{11}
\newcommand{\bfclOpaqueSolPerQuestionAnswering}{2}
\newcommand{\bfclOpaqueSolPerQuestionBenchmark}{3}
\newcommand{\bfclOpaqueAlwaysMissed}{2}

In this section we run several variations of ToolObserver and REPL agents on ToolObserver's \citep{hallinan2026opaquetoolsbench} version of BFCL \citep{patil2025bfcl}.
\Cref{app:tab:bfcl-opaque-models} reports zero-shot (\texttt{gpt-5} at \texttt{medium} effort) performance on the documented (original, clean) version of these functions.
The questions are BFCL's executable simple and multiple-function questions, with each function renamed \texttt{function\_N} and its description and parameters removed; an answer is scored by running its call.
(There are \bfclOpaqueOffline{} whose functions run locally, and supplemented with web-API questions we can reach (to a total of \bfclOpaqueReachable{}), leaving out the \bfclOpaqueLeftOut{} whose tools include a web API we have no subscription to (like Yahoo Finance and Amazon product data).)

\noindent\textbf{Agent variations.} We test offline and online variations of both ToolObserver and REPL.

\textit{(1) Offline}, the REPL agent explores the functions once, either with the tools alone or also with the question texts (never the answers), and its descriptions are then frozen.
The REPL agent gets the tool-call budget ToolObserver's editor used on the same questions: \bfclOpaqueBudgetOffline{} and \bfclOpaqueBudgetReachable{} calls for the two sets, and at most \bfclOpaqueCellCap{} calls from any one piece of code it runs in the python environment.

\textit{(2) Online}, as in ToolObserver, the documentation is learned on the scored questions themselves, and we test two systems. 
\textit{Both systems refine one description per function across all tested questions.}
In both, after each round of answers, the calls, their outputs and whether each answer was correct are passed on (but the correct answer itself is not directly provided): to ToolObserver's editor, run by us (``ToolObserver's editor in rounds''), or back to the REPL agent, which may call the tools again (``REPL agent in rounds''). 
This distinction means that while the correct answer is not provided to the model as feedback, this online process presupposes supervision, and does not test if the learned representation of the tool is functional for other questions.

\textit{(3), Online, per question.} In the original ToolObserver paper, each question is treated as an individual setting and each question gets tools refined individually: The editor sees one question at a time, with that question's calls and outputs, rewriting descriptions for that question alone. The process stops once its editor changes nothing, for at most 10 rounds.
We also test the REPL agent this way (``REPL agent per question'').

\noindent\paragraph{Results} Results are shown in \Cref{app:tab:bfcl-opaque}.
For context, under opaque documentation, no question is answered correctly. On the other hand, zero-shot performance on the underlying question with fully documented tools is near perfect (\Cref{app:tab:bfcl-opaque-models}). 
All methods score better in the online task; relevantly, online runs presuppose supervision on feedback.
Performance between the two methods is similar.
The REPL agent's best offline documentation is the one it learns with the question texts: on the \bfclOpaqueReachable{} questions including web APIs, its scores across seeds range from \bfclOpaqueWorstQuestions\% to \bfclOpaqueBestQuestions\%; the worst seed spent its budget guessing argument names.
Both online versions start each seed from this exploration.
From the worst one, the REPL agent in rounds recovers to \bfclOpaqueWorstStartRounds\%, but ToolObserver's editor in rounds reaches only \bfclOpaqueWorstStartEditor\%, so the editor varies far more across seeds (\Cref{app:tab:bfcl-opaque}).

\noindent\paragraph{Analysis}

\paragraph{Online Per-question Transfer}
Per-question descriptions carry over to other questions that need the same function (\Cref{app:tab:bfcl-opaque-transfer}).
\bfclOpaqueTransferKept{} of the \bfclOpaqueReachable{} questions have such a source for every function they show. %
On those, ToolObserver's descriptions answer \bfclOpaqueTransferToolObserverOwn\% on their own question and \bfclOpaqueTransferToolObserverMoved\% moved, and the REPL agent's \bfclOpaqueTransferPerQuestionOwn\% and \bfclOpaqueTransferPerQuestionMoved\%.

\paragraph{What The Mistakes Look Like}
The REPL agent's learned documentation usually finds the right tool, but not always the right signature.
Calls to the right function that fail on missing or misnamed arguments are \bfclOpaqueCallFailedRounds\% of the answers of the REPL agent in rounds, against \bfclOpaqueCallFailedToolObserver\% of ToolObserver's own run (\Cref{app:tab:bfcl-opaque-mistakes}).
The large standard errors of the REPL agent with the questions come from its one worst seed.

Most of what learned documentation still gets wrong is the documentation's, and a few failures are the benchmark's.
The \bfclOpaqueAlwaysMissed{} questions that every one of our full-documentation runs misses are benchmark errors: one expected \texttt{90.00} rather than \texttt{90}, and the other's documentation types an argument as a dictionary while its expected call passes a string.

\begin{table*}[t]
  
\centering
\footnotesize
\begin{tabular}{@{}llrr@{}}
\toprule
Setup & Documentation & 80 local & 109 incl.\ web APIs \\
\midrule
Offline & Original documentation & 0.0 & 0.0 \\
 & REPL, tools only & 47.9 {\scriptsize [31.3, 66.3]} & 44.3 {\scriptsize [25.7, 70.6]} \\
 & REPL with the questions & 74.2 {\scriptsize [62.5, 80.0]} & 56.0 {\scriptsize [22.0, 73.4]} \\
\midrule
Online & ToolObserver's editor in rounds & 83.3 {\scriptsize [82.5, 83.8]} & 70.6 {\scriptsize [50.5, 83.5]} \\
 & REPL agent in rounds & 83.8 {\scriptsize [80.0, 86.3]} & 70.9 {\scriptsize [68.8, 73.4]} \\
\cmidrule(l){2-4}
 & REPL agent per question & 83.3 {\scriptsize [81.3, 86.3]} & 87.2 {\scriptsize [84.4, 89.0]} \\
 & ToolObserver (its own run) & 78.8 & 81.7 \\
\midrule
Reference & Full documentation (ToolObserver's run) & 96.3 & 95.4 \\
\bottomrule
\end{tabular}

  \caption{Accuracy (\%) on OpaqueToolsBench's BFCL questions, with functions renamed and their documentation removed, using \texttt{gpt-5}. Cells are means over \bfclOpaqueSeeds{} seeds, with the range across seeds in brackets. ToolObserver's own runs are its single published runs.
  }
  \label{app:tab:bfcl-opaque}
\end{table*}

\begin{table*}[t]
  
\centering
\footnotesize
\begin{tabular}{@{}lrrrrr@{}}
\toprule
 & \shortstack[r]{REPL with \\ the questions} & \shortstack[r]{REPL agent \\ in rounds} & \shortstack[r]{REPL agent \\ per question} & ToolObserver$^{*}$ & \shortstack[r]{Full \\ documentation$^{*}$} \\
\midrule
Right & 56.0 {\scriptsize $\pm$ 17.0} & 70.9 {\scriptsize $\pm$ 1.3} & 87.2 {\scriptsize $\pm$ 1.4} & 81.7 & 95.4 \\
\midrule
No call or several & 8.3 {\scriptsize $\pm$ 0.5} & 7.3 {\scriptsize $\pm$ 1.6} & 2.4 {\scriptsize $\pm$ 1.6} & 2.8 & 1.8 \\
Wrong function & 2.4 {\scriptsize $\pm$ 2.4} & 3.4 {\scriptsize $\pm$ 1.1} & 2.4 {\scriptsize $\pm$ 0.8} & 5.5 & 0.0 \\
Right function, call failed & 26.3 {\scriptsize $\pm$ 16.2} & 12.2 {\scriptsize $\pm$ 1.5} & 1.2 {\scriptsize $\pm$ 0.8} & 4.6 & 0.0 \\
Right function, wrong value & 7.0 {\scriptsize $\pm$ 2.4} & 6.1 {\scriptsize $\pm$ 0.6} & 6.7 {\scriptsize $\pm$ 0.3} & 5.5 & 2.8 \\
\midrule
Total & 100.0 & 100.0 & 100.0 & 100.0 & 100.0 \\
\bottomrule
\end{tabular}

  \caption{Outcomes on the ToolObserver BFCL set (\bfclOpaqueReachable{} questions incl.\ web APIs), as a share (\%) of answers, mean $\pm$ standard error over \bfclOpaqueSeeds{} seeds; $^{*}$: a single run. Full documentation is ToolObserver's run. No call or several: the answer is not exactly one call. Call failed: the right function, but missing or misnamed arguments, raising an error. Wrong value: the right function runs but returns a different value.}
  \label{app:tab:bfcl-opaque-mistakes}
\end{table*}

\begin{table}[ht!]
  
\centering
\footnotesize
\begin{tabular}{@{}lrrr@{}}
\toprule
Model & \texttt{low} & \texttt{medium} & \texttt{high} \\
\midrule
ToolObserver's run & --- & 95.4 & --- \\
\texttt{gpt-5} & --- & 96.3 {\scriptsize $\pm$ 0.3} & --- \\
\texttt{gpt-5.6-luna} & 97.8 {\scriptsize $\pm$ 0.2} & 97.6 {\scriptsize $\pm$ 0.4} & 97.8 {\scriptsize $\pm$ 0.2} \\
\texttt{gpt-5.6-terra} & 97.8 {\scriptsize $\pm$ 0.2} & 97.4 {\scriptsize $\pm$ 0.2} & 98.2 {\scriptsize $\pm$ 0.0} \\
\texttt{gpt-5.6-sol} & 97.1 {\scriptsize $\pm$ 0.2} & 97.4 {\scriptsize $\pm$ 0.2} & 97.6 {\scriptsize $\pm$ 0.4} \\
\bottomrule
\end{tabular}

  \caption{Accuracy (\%) on ToolObserver \cite{hallinan2026opaquetoolsbench} BFCL set with original full documentation, mean $\pm$ standard error over \bfclOpaqueModelSeeds{} seeds. The first row is ToolObserver's single published \texttt{gpt-5} run, the reference in \Cref{app:tab:bfcl-opaque}.}
  \label{app:tab:bfcl-opaque-models}
\end{table}

\begin{table*}[ht!]
  
\centering
\footnotesize
\begin{tabular}{@{}lrrr@{}}
\toprule
 & All (109) & Transferable (99) & Transferred (99) \\
\midrule
ToolObserver & 80.4 {\scriptsize [78.9, 81.7]} & 83.5 {\scriptsize [81.8, 84.8]} & 87.2 {\scriptsize [86.9, 87.9]} \\
REPL agent per question & 87.2 {\scriptsize [86.2, 88.1]} & 89.9 & 88.9 {\scriptsize [85.9, 90.9]} \\
\bottomrule
\end{tabular}

  \caption{Accuracy (\%) of per-question descriptions on their own question and moved to another question using \texttt{gpt-5}. We report scores on (1) all questions; (2) those filtered to the ones that are transferable; and (3) those, with transferred descriptions. Means, with the range across seeds in brackets.
  }
  \label{app:tab:bfcl-opaque-transfer}
\end{table*}

\section{Exploration evidence analysis}\label{app:sec:exploration-evidence}
\paragraph{Preliminaries}
Fix a tool and one of its categorical fields $F$, whose domain $D$ is listed in the schema that the agent receives.
The hidden constraint is an allowed set $\Sstar \subset D$: the tool only returns records whose value from $F$ lies in $\Sstar$.
The agent's hypothesis space is the set of candidates: every non-empty proper subset $S \subset D$.
$\Sstar$ is one of them.
From its exploration the agent observes $n$ records from the tool that should all carry $F$.
These records are pooled over all calls to that tool deduplicated by record id, with values $\text{obs} = v_1,\dots,v_n$ and the set of distinct values $\obs = \{v_1,\dots,v_n\}$.
A record is observed only if the agent actually saw it -- for agents whose responses are truncated, only the records that are shown after applying truncation count.

\paragraph{Base Rate}
The model needs to know how common each value is when no constraint applies.
The base rate $\pop_v$ is the share of records with $F = v$ in the database, and $\pop(S) = \sum_{v\in S}\pop_v$ is the share whose value lies in $S$.
The agent never sees the database directly, so we estimate $\pop_v$ from what it did see: the records it received from its other tool calls.
Let $c_v$ be the number of those records with $F = v$, and $N = \sum_v c_v$.
We add one pseudo-record per value (Laplace smoothing),
\[
  \pop_v = \frac{c_v + 1}{N + |D|},
\]
which pulls the estimate toward the uniform rate $1/|D|$ when the agent has seen few records elsewhere.
Without smoothing, a value the agent never saw on another tool would get rate $0$, which the model treats as impossible even when the agent saw that value on this tool.
An agent with no other tools, such as DRAFT, has $N = 0$, so its base rate is exactly uniform.

\paragraph{Evidence score: posterior over candidates}
\label{app:ident}
Under candidate $S$, a tool returns only records with values in $S$.
Each value appears in proportion to its base rate, so a record takes value $v$ with probability $\pop_v / \pop(S)$ if $v \in S$ and $0$ otherwise.
Treating the $n$ records as independent draws, the likelihood is $\mathbbm{1}[\obs \subseteq S]\,\prod_i \pop_{v_i}/\pop(S)$.
The numerator $\prod_i \pop_{v_i}$ does not depend on $S$, so with a uniform prior over candidates the posterior is
\begin{equation}
  \Pr(S \mid \text{obs}) \;=\;
  \frac{\pop(S)^{-n}\,\mathbbm{1}[\obs \subseteq S]}
       {\sum_{S' \subset D} \pop(S')^{-n}\,\mathbbm{1}[\obs \subseteq S']} ,
  \label{eq:posterior}
\end{equation}
and the \textit{evidence} score is $\pi = \Pr(\Sstar \mid \text{obs}) \in [0,1]$.
The indicator rules out any candidate that excludes a value the agent saw, which is a hard contradiction to the given hypothesis.
Every remaining candidate contains all the observed values, so candidates differ only in which unobserved values they also allow.
The $\pop(S)^{-n}$ factor favors candidates that allow less of the data (smaller $\pop(S)$).
Under such a candidate, each observed record was more likely.
Suppose $\Sstar = \{\texttt{Healthy}, \texttt{Pregnant}\}$ and the agent sees only these two values.
The superset that adds \texttt{Quarantine} is penalized by how often \texttt{Quarantine} should have appeared: if it is common, never seeing it is strong evidence that it is excluded, while if it is rare, its absence says little and the superset keeps substantial mass.
The score is also low when the agent never saw one of the allowed values: if it saw only \texttt{Healthy}, the tighter $\{\texttt{Healthy}\}$ is more probable than $\Sstar$.
If the agent saw no records carrying $F$ ($n=0$), every candidate is equally likely and $\pi = 1/(2^{|D|}-2)$, which is effectively $0$.

\paragraph{Reading the posterior one value at a time}
The posterior compares candidates through the values the agent never saw.
Since $\obs \subseteq \Sstar$, consider an unobserved value $v \notin \Sstar$.
By \cref{eq:posterior}, the candidate that also allows $v$ has posterior ratio
\begin{align*}
  &\frac{\Pr(\Sstar \cup \{v\} \mid \text{obs})}{\Pr(\Sstar \mid \text{obs})} \\
  =& \left(\frac{\pop(\Sstar)}{\pop(\Sstar) + \pop_v}\right)^{n} \\
  =& \left(1 - \frac{\pop_v}{\pop(\Sstar \cup \{v\})}\right)^{n},
\end{align*}
which is exactly the probability that $n$ draws from $\Sstar \cup \{v\}$ all miss $v$.
The same calculation, inverted, explains why an allowed value the agent never saw lowers $\pi$: dropping it from $\Sstar$ gives a tighter candidate that also fits the records and that the posterior favors.
The full posterior makes these comparisons over every set of unseen values and normalizes.
Values interact only through the shared $\pop(S)$, so the probability at the level of single values is approximate when several values are unseen.

\paragraph{Documentation constraint detection}
\label{app:doc-diff-judge}
After documentation is refined, we no longer have precise control over which constraints are documented.
We would like to quantify this, which requires detecting previously hidden constraints that are now documented.
\llmtext{We use an LLM-as-a-judge (\texttt{gpt-5.4} at its default reasoning effort), with one call per refined tool that has at least one hidden constraint.
The judge sees all of the tool's true constraints, the hidden ones marked with the possible values of their field, the tool's optional parameters (as context only, so that a filter the caller may pass is not mistaken for a constraint), and the refined name and description.
It does not see the documentation the agent started from.
For each hidden constraint, the judge first writes its reasoning, then gives a verdict and quotes the part of the description it rests on:
\textit{exact} if the description states the constraint with the right values (a paraphrase counts, as does naming the excluded values when that leaves exactly the allowed ones),
\textit{wrong values} if it states a constraint on the same field with different values,
and \textit{missing} otherwise; mentioning the field, or saying it can be filtered on, is \textit{missing}.
A constraint counts as documented only when the verdict is \textit{exact}.
The judge also lists every constraint the description claims and matches each against the true constraints; we do not report this part.
A reply that is not valid JSON in this form is asked again with a new seed, up to three calls; a tool with no valid reply is left out of both the evidence and documented lines.}

\end{document}